\documentclass[10pt,twocolumn,letterpaper]{article}

\usepackage[pagenumbers]{style/cvpr}

\usepackage[utf8]{inputenc}
\usepackage[T1]{fontenc}
\usepackage{url}
\usepackage{booktabs}
\usepackage{amsfonts}
\usepackage{amsmath}
\usepackage{microtype}
\usepackage{graphicx}
\usepackage{xcolor}
\usepackage{placeins}
\usepackage{adjustbox}
\usepackage{tikz}
\usepackage{array}
\usepackage{colortbl}
\usepackage{bibunits}
  \newcommand{\ours}[1]{\textcolor{accentblue}{\textbf{#1}}}
\usetikzlibrary{positioning,arrows.meta,calc}
\newcommand{\ci}[3]{#1\,{\tiny[#2,\,#3]}}
\newcommand{\va}{\mathbf{a}}
\newcommand{\vz}{\mathbf{z}}
\newcommand{\vu}{\mathbf{u}}
\newcommand{\oursbadge}{\tikz[baseline=(o.base)]\node[fill=accentblue,text=white,rounded corners=2.2pt,inner xsep=2.6pt,inner ysep=2pt,font=\sffamily\bfseries\tiny](o){ours};}
\newcommand{\vmu}{\boldsymbol{\mu}}
\newcommand{\pd}[3]{$#1$~[$#2$, $#3$]}
\newcommand{\minisection}[1]{%
  \par\noindent\textbf{#1}\enspace\ignorespaces}
\definecolor{accentblue}{rgb}{0.21,0.49,0.74}
\usepackage[pagebackref,breaklinks,colorlinks,allcolors=accentblue]{hyperref}
\hypersetup{pdftitle={Form, Shape, Alignment: What Should 3D Face Distances Preserve?},
  pdfauthor={Leonardo Pampaloni, Claudio Ferrari, Federico Nocentini, Andrea Cavallaro, Birkan Tunc, Stefano Berretti, Andreas Møgelmose}}

\definecolor{accentred}{rgb}{0.84,0.30,0.24}
\title{Form, Shape, Alignment: What Should 3D Face Distances Preserve?}

\author{
Leonardo Pampaloni$^{1}$ \quad Claudio Ferrari$^{2}$ \quad Federico Nocentini$^{3}$ \quad Andrea Cavallaro$^{4}$\\
Birkan Tunc$^{5}$ \quad Stefano Berretti$^{2}$ \quad Andreas M{\o}gelmose$^{1}$\\[0.5em]
{\normalsize $^{1}$Aalborg University, Denmark \quad $^{2}$University of Florence, Italy \quad $^{3}$Trinity College Dublin, Ireland}\\
{\normalsize $^{4}$EPFL, Switzerland \quad $^{5}$Children's Hospital of Philadelphia, USA}
}

\begin{document}

\maketitle

\begin{abstract}
Comparing face meshes is essential for studying facial variation,
retrieving similar faces and recognizing individuals.
As differences in mesh topology make direct comparison
difficult, existing methods typically align surfaces before
comparing them. Yet, alignment can
conceal meaningful differences in size and shape.
We investigate this problem and define two geometric
references without pairwise registration: form, which preserves
physical size, and shape, which removes it. We show that standard
alignment choices dictate whether a distance measures form or shape:
on unseen real subjects, removing size lowers agreement
with the form reference. Retaining size can improve identity verification, whereas human
resemblance judgments rely primarily on shape. Building on Kendall's
size-and-shape decomposition, we propose a recipe that
combines a size estimate per face with a shape distance per pair
into a form distance in millimeters, improving rigid Iterative Closest Point (ICP) and
morphable-model fits across 14 of 15 settings. Furthermore, we introduce
FORMA, a learned encoder that distills this formulation into a
single forward pass per mesh. Its fastest
variant computes all pairwise distances across 10{,}000 meshes in about a minute, with an
error similar to that of morphable-model fits, which take at least
ten times longer, while rigid ICP takes days.
\end{abstract}

\begin{figure}[t]
    \centering
    \includegraphics[width=\linewidth]{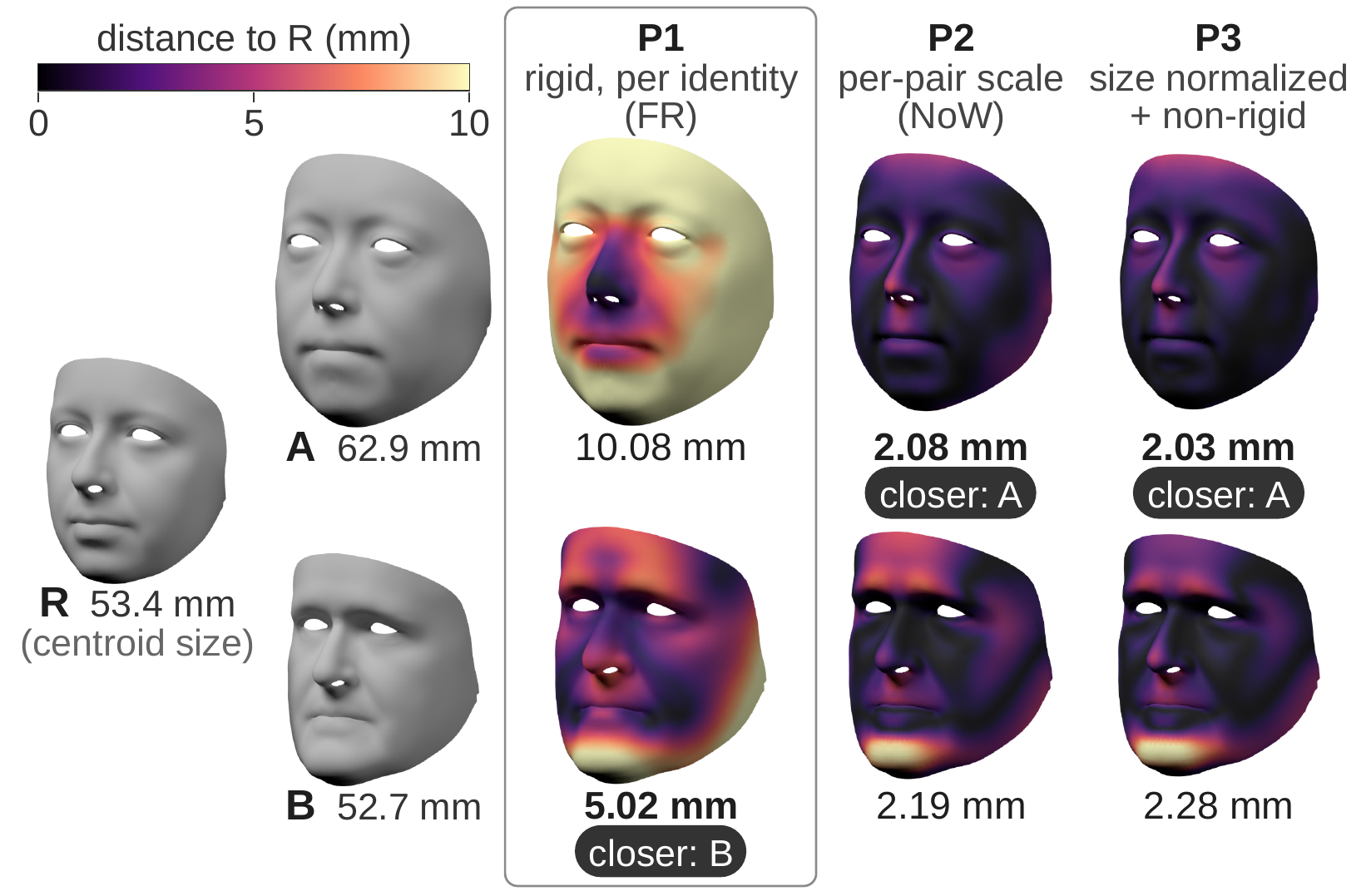}
    \caption{\textbf{Removing size changes which face is closer.} \textbf{A} has the shape of \textbf{R} but is larger; \textbf{B} has its size but different proportions. Colors: per-vertex distance to \textbf{R}. Rigid alignment (P1, as in our form reference, FR) keeps the size difference and finds \textbf{B} closer; per-pair scale (P2) and size normalization with non-rigid registration (P3) remove it, as our shape reference (SR) does, and find \textbf{A} closer, as did 75\% of the participants who rated this pair.}
    \label{fig:alignment_error}
\end{figure}

\begin{figure}[t]
    \centering
    \includegraphics[width=\linewidth]{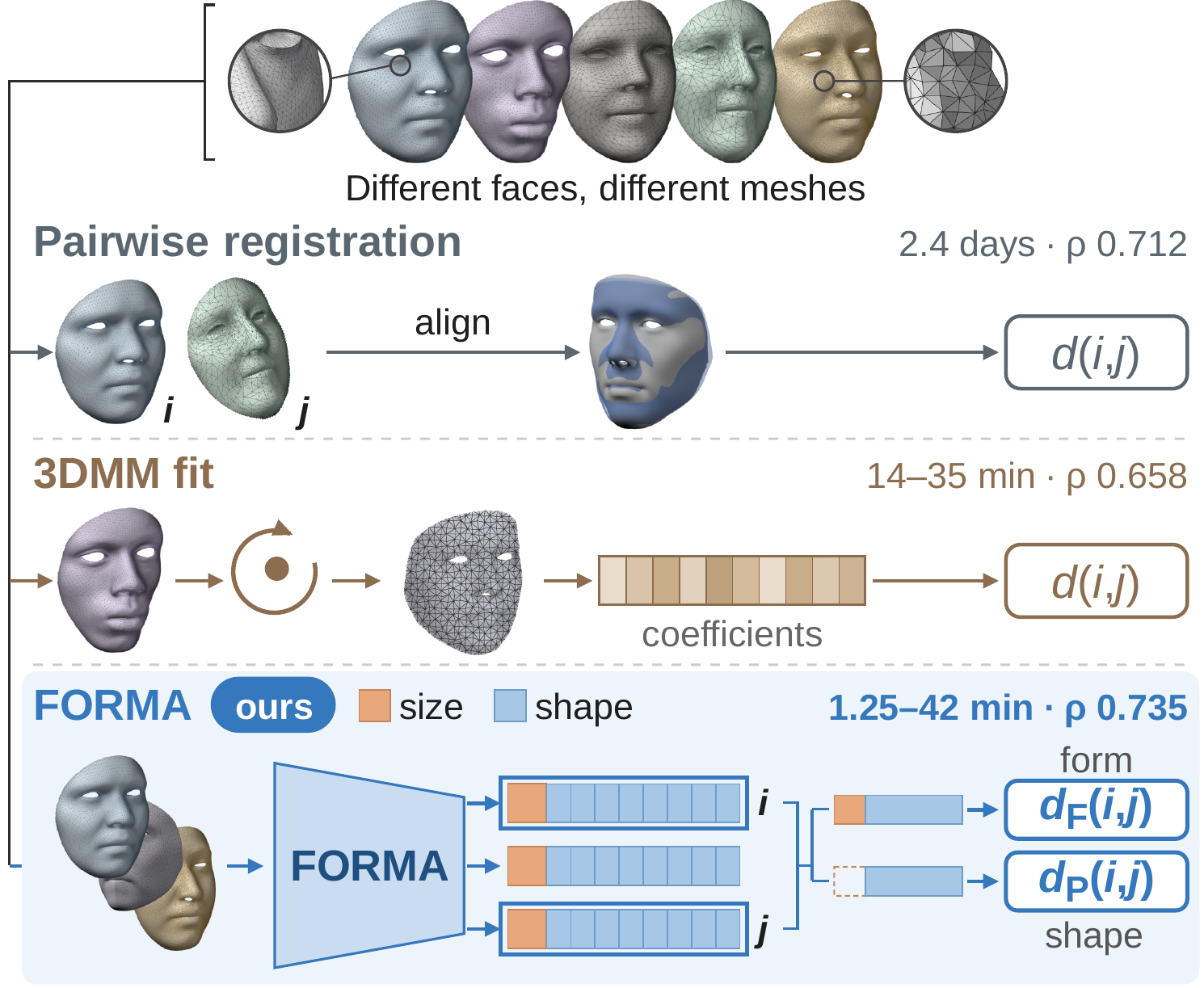}
    \caption{\textbf{Encode once, compare form and shape.} Pairwise registration aligns each mesh pair, while 3DMM fitting optimizes a model for each mesh. FORMA encodes each mesh once and compares either form (size kept) or shape (size removed). Times: all pairs of 10{,}000 meshes on one V100 node (rigid ICP projected); $\rho$: Spearman correlation with the form reference. For rigid ICP and the fits, $\rho$ is the value obtained after applying our size-and-shape composition (Sec.~\ref{sec:methods}).}
    \label{fig:teaser}
\end{figure}

\section{Introduction}
\label{sec:intro}
Comparing 3D faces is important for studying facial
variation~\cite{klingenberg2016size}, retrieving similar
faces~\cite{lee2025facialsimilarity}, and recognizing
individuals~\cite{bowyer2006survey}. However, meshes
produced by different scanners and reconstruction methods
often have different topologies, preventing direct
vertex-wise comparison. Existing approaches typically
establish correspondences through surface
registration~\cite{now,feng2018evaluation,REALY}.
Yet alignment and correspondence choices influence which
geometric differences a distance actually captures.

Consider two faces with similar proportions but different
physical sizes (Fig.~\ref{fig:alignment_error}, face R and A).
Rigid alignment preserves differences in facial size, whereas allowing scaling can remove them~\cite{now}. Non-rigid registration~\cite{amberg2007nicp} goes further by deforming one surface toward another to establish corresponding points. The deformation can then be used in two ways. One can measure distances between the corresponding points on the original, undeformed surfaces, in which case the deformation determines which points are compared. Alternatively, one can measure the residual distance after deformation, which can remove some of the geometric differences between the faces. 
Registration settings  also alter the resulting
distances, and minimizing alignment error does not
necessarily yield the most meaningful comparison.
The differences that should be preserved depend on the
task: physical size may be important for measuring facial variation and distinguishing individuals,
whereas facial proportions may be more relevant to perceived
resemblance. This raises a question:
\emph{which geometric differences should a 3D face
distance preserve?}

Statistical shape analysis~\cite{kendall1984shape,
dryden2016statistical,goodall1991procrustes,
klingenberg2016size,mitteroecker2009advances}
distinguishes \emph{form}, which captures differences
in physical size and facial proportions, from
\emph{shape}, which removes overall size to compare
proportions alone. Neither is universally preferable:
they describe different aspects of facial geometry.
To evaluate whether a distance preserves the intended
differences, we need geometric references that do not
depend on the pairwise registration method being tested.

We therefore introduce a benchmark for comparing facial
identities using fixed geometric references. We establish
1{,}478 corresponding surface points on faces with a neutral
expression,
mapping different 3D morphable models~\cite{blanz1999morphable, egger2020tdmmsurvey} to a common facial region. After aligning each identity once to a shared coordinate frame without scaling, we compute two distances between pairs of identities: the \emph{form reference} (FR), which preserves size and measures geometric differences in millimeters, and the \emph{shape reference} (SR), which compares the same points after removing centroid size. These references provide explicit criteria for
evaluating distances independently of their pairwise registration residuals. They are constructed geometric conventions, not independent anatomical ground truth.
The benchmark includes synthetic identities from
HIFI3D~\cite{bao2021hifi3d},
FaceScape~\cite{facescape,zhu2023facescape}, and
FaceVerse~\cite{wang2022faceverse}, alongside real faces
from FaMoS~\cite{bolkart2023tempeh} and
Ava-256~\cite{martinez2024ava256}. We evaluate distances
across mesh discretizations and alignment protocols,
and examine their relationship to human resemblance
judgments and identity recognition.

Our results show that alignment choices can change which methods appear more accurate, with rankings depending on whether FR or SR is used.
On 200 unseen Ava-256 subjects, per-mesh size
normalization and per-pair scale estimation reduce
Spearman agreement with FR by 0.119 and 0.127,
respectively. The effects on SR vary across datasets.
In a human study, 77\% of responses
favor the shape reference when FR and SR select
different candidates as more similar to a target.
Conversely, retaining size can improve recognition
across real scans for several registration-based
methods. These findings illustrate why the appropriate
distance depends on the intended comparison.

This distinction also suggests a simple way to obtain form
distances. A size for each face and a shape distance for each
pair are enough: Kendall's decomposition combines them into a
form distance in millimeters. Applied to rigid registration and
to refined morphable-model fits, this \emph{composition}
improves their agreement with FR in most settings.

Existing methods, however, pay a price to provide the two
ingredients: a registration for every pair, or an optimization
for every mesh. This does not scale to large collections. We
therefore introduce FORMA (Fig.~\ref{fig:teaser}), an encoder
that predicts physical size and a shape code from each
canonically oriented mesh. Both distances are then computed from
these outputs, without pairwise registration or per-mesh fitting.

Our claim for FORMA is lower cost at a similar error, not a more
accurate distance. On unseen Ava-256 subjects, its fastest
variant compares all pairs of 10{,}000 meshes in about a minute.
Morphable-model fits need at least 14 minutes, and they agree
less with FR even after our composition is applied to them.
Rigid registration with our composition has the lowest error in
millimeters, but it needs days of computation, so it is
practical only on a short list of candidates.

\noindent\textbf{Contributions.}
(i) A benchmark with explicit form and shape references
for evaluating facial distances across datasets, mesh
discretizations, and alignment protocols, showing that the
alignment protocol decides which of the two a distance measures.
(ii) A size-and-shape recipe that turns a size estimate and a
shape distance into a form distance in millimeters, and improves
registration and morphable-model fits.
(iii) FORMA, a scalable learned implementation of the
size-and-shape recipe that provides both geometric distances
from reusable mesh representations, without pairwise
registration or per-mesh model fitting.

The benchmark code, including reference generation from
licensed source data, is available at \url{https://github.com/Pampaj7/FORMA};
the weights of FORMA-Open and FORMA-DGCNN-Open will be released
there after license review.

\section{Related Work}
\label{sec:related}
\noindent\textbf{Alignment and geometric evaluation.}
Face reconstruction benchmarks measure differences between a
reconstructed surface and a scan of the same person, but use
different alignment protocols. NoW~\cite{now} estimates scale
during registration, whereas metrical NoW~\cite{mica}
preserves it. Stirling/ESRC~\cite{feng2018evaluation}
uses scaled Procrustes alignment~\cite{umeyama1991least},
while REALY~\cite{REALY} combines scaling with rigid and
non-rigid refinement. These choices can alter reconstruction
errors and method rankings~\cite{mica,REALY,10448898,
fg2025,tatarchenko2019single}. Unlike reconstruction
evaluation that compares two representations of the same
person, we study distances between different
identities using explicit form and shape references.

\noindent\textbf{Registration and reusable representations.}
Comparing meshes with different discretizations requires establishing correspondences or using distances that do not depend on them. Rigid and non-rigid ICP~\cite{besl1992icp, rusinkiewicz2001variants, amberg2007nicp, tam2013registration} and dense mapping methods~\cite{ovsjanikov2012fmaps, litany2017deepfm, cao2023ulrssm, cao2024spectral, bastian2024hybrid} follow the first approach. Currents and varifolds~\cite{vaillant2005surface, kaltenmark2017general, besnier2023meshinvariant}, and Gromov-Wasserstein distances~\cite{memoli2005isometry, memoli2011gw, flamary2021pot} offer alternatives without predefined correspondences. To avoid repeated pairwise registration, each mesh can be registered to a common template~\cite{oslejsek2025mutual} or fitted to a 3D morphable model, such as FLAME~\cite{li2017flame} or GNM Head~\cite{ploumpis2026gnmhead}.  Elastic shape analysis also produces reusable representations through per-shape optimization~\cite{hartman2023bareesa}. These approaches reduce pairwise computation, but template registration and model fitting still require optimization for each new mesh. With FORMA we instead obtain reusable size and shape representations through a single encoder pass.

\noindent\textbf{Learned geometric distances.}
Learned point-cloud distances~\cite{urbach2020dpdist} and distance-preserving embeddings~\cite{haviv2024wormhole} demonstrate how representations can be trained to reproduce chosen distance targets. Other facial representations support topology-independent modeling, registration-free capture, and expression transfer~\cite{chandran2022shapetransformers, filntisis2026mochi, wang2026domainagnostic}. Methods for facial similarity and recognition instead learn from perceptual judgments~\cite{lee2025facialsimilarity} or identity labels~\cite{zhang2019datafree, gilani2018learning}. Such objectives do not necessarily produce geometrically meaningful distances in physical units. With FORMA, instead, we learn from explicit size and shape references grounded in statistical shape analysis~\cite{kendall1984shape, dryden2016statistical}.
Table~\ref{tab:capabilities} compares representative methods in accuracy and computational cost.

\section{Benchmark and references}
\label{sec:benchmark}
Our benchmark asks which geometric differences between individuals a 3D face distance preserves. Faces with known point correspondences give two reference distances, built without pairwise registration: one preserves physical size (FR), the other compares proportions alone (SR). Methods are then evaluated on the same face meshes but with different discretizations and no access to these correspondences; their agreement with each reference shows what they preserve. 

\subsection{Form and shape references}
To construct the references, we represent each face
in its neutral (expression-free) configuration using
1{,}478 corresponding surface points. These points
describe the same facial region across identities, even
when the original meshes have different topologies.
The region is defined on the FLAME 2020
template~\cite{li2017flame} and transferred once to the mean
template of each model, with a fixed automatic map
(Supp.~\ref{supp:sec:definitions}). We then rigidly align each identity to a common
mean template, preserving its scale, and express all
coordinates in millimeters. HIFI3D and FaceVerse declare no units, so their scale has to be
fixed. We apply one factor to each model, chosen so that its mean
inter-pupillary distance is 63\,mm, the adult
average~\cite{dodgson2004ipd}. Size differences between
identities are unchanged.

We separate physical size from facial proportions.
Let $\va_i$ be the aligned points of identity $i$ and
$\vmu_i$ their area-weighted centroid. We measure size
using the centroid size $S_i=\|\va_i-\vmu_i\|_w$, where
$\|\cdot\|_w$ is an RMS norm over the points with fixed area
weights $w$, shared by all faces. $S_i$ describes the overall
spatial extent of the face. Dividing the centered points by
$S_i$ gives the normalized configuration
$\vz_i=(\va_i-\vmu_i)/S_i$, which preserves proportions while
removing overall size.

We define two distances between identities $i$ and $j$: the \emph{form reference} (FR) compares their aligned geometries, $d_{\mathrm{FR}}(i,j)=\|\va_i-\va_j\|_w$, while the \emph{shape reference} (SR) compares their normalized geometries, $d_{\mathrm{SR}}(i,j)=\|\vz_i-\vz_j\|_w$.
FR measures geometric differences in millimeters, whereas SR measures differences in proportions independently of physical size. Form ($\va_i$) and shape ($\vz_i$) are thus properties of one face; FR and SR are distances between two faces, with no pairwise alignment.
The two references are related by the classical size-and-shape decomposition~\cite{kendall1984shape,dryden2016statistical}:
\begin{equation}
 d_{\mathrm{FR}}^2(i,j)\approx (S_i-S_j)^2+
 S_iS_j\,d_{\mathrm{SR}}^2(i,j).
 \label{eq:kendall}
\end{equation}
The first term captures differences in overall facial size, while the second measures differences in shape, weighted by the sizes of the two faces. Their relative importance varies across identities and datasets (Supp., Fig.~\ref{fig:size_share}).
Consequently, removing size can substantially change how facial pairs are compared, particularly in domains where size differences are more pronounced. The approximation omits a centroid-displacement term, whose contribution is %
negligible  (Supp.~\ref{supp:sec:definitions}).

\begin{table}[t]
\centering
\scriptsize
\caption{\textbf{Agreement and cost on 200 unseen Ava-256 subjects.}
FR/SR: Spearman agreement with the form/shape reference. Err.:
median absolute error against FR (mm). Time: all pairs among
10{,}000 meshes (16 CPU cores/one V100; $^*$projected). +c: with
composition (Eq.~\eqref{eq:compose}), on refined fits for GNM and
FLAME. $^{\mathrm{p}}$Pre-specified tests, first seed. FORMA times
use Compact counterparts, include preprocessing and exclude
landmark alignment. Colors rank the methods within each row.}
\label{tab:capabilities}
\setlength{\tabcolsep}{1.9pt}
\resizebox{\linewidth}{!}{
\begin{tabular}{@{}l cc@{\hspace{5pt}}cc@{\hspace{5pt}}cc@{\hspace{5pt}}c@{\hspace{5pt}}ccc@{}}
\toprule
 & \multicolumn{2}{c}{Rigid ICP} & \multicolumn{2}{c}{GNM fit} & \multicolumn{2}{c}{FLAME fit}
 & NoW & \multicolumn{3}{c}{\ours{FORMA}\,\oursbadge} \\
\cmidrule(r{4pt}){2-3}\cmidrule(r{4pt}){4-5}\cmidrule(r{4pt}){6-7}\cmidrule{9-11}
 & std & +c & std & +c & std & +c & metr. & \ours{Cmp.}$^{\mathrm{p}}$ & \ours{Open} & \ours{DGCNN} \\
\midrule
FR\,$\uparrow$ & \cellcolor{accentred!30}.624 & \cellcolor{accentblue!30}.712 & \cellcolor{accentred!46}.479 & \cellcolor{accentblue!14}.657 & \cellcolor{accentred!38}.491 & \cellcolor{accentblue!22}.658 & \cellcolor{accentred!30}.624 & \cellcolor{accentred!14}.641 & \cellcolor{accentblue!40}\textbf{.735} & \cellcolor{accentblue!40}\textbf{.735} \\
SR\,$\uparrow$ & \cellcolor{accentred!30}.568 & \cellcolor{accentblue!22}.691 & \cellcolor{accentred!38}.434 & \cellcolor{accentblue!52}\textbf{.712} & \cellcolor{accentred!46}.421 & \cellcolor{accentblue!30}.693 & \cellcolor{accentred!22}.594 & \cellcolor{accentred!14}.663 & \cellcolor{accentblue!14}.679 & \cellcolor{accentblue!40}.707 \\
Err.\,$\downarrow$ & \cellcolor{accentred!30}3.29 & \cellcolor{accentblue!52}\textbf{0.82} & \cellcolor{accentred!22}3.15 & \cellcolor{accentblue!14}1.11 & \cellcolor{accentred!38}3.46 & \cellcolor{accentred!14}1.16 & \cellcolor{accentred!46}4.15 & \cellcolor{accentblue!30}1.06 & \cellcolor{accentblue!40}0.86 & \cellcolor{accentblue!22}1.08 \\
Time\,$\downarrow$ & \cellcolor{accentred!30}2.4d$^*$ & \cellcolor{accentred!30}2.4d$^*$ & \cellcolor{accentblue!30}29m & \cellcolor{accentblue!22}35m & \cellcolor{accentred!22}2.1h & \cellcolor{accentblue!40}14m & \cellcolor{accentred!46}26d$^*$ & \cellcolor{accentred!14}42m & \cellcolor{accentred!14}42m & \cellcolor{accentblue!52}\textbf{1.3m} \\
\bottomrule
\end{tabular}}
\end{table}

\subsection{Evaluation data and protocol}
We evaluate the extent to which different methods for computing 3D face distances agree with FR and SR. Because the methods, such as registration, model fitting, and learned representations, produce distances on different numerical scales, direct comparisons are impractical. We thus evaluate the correlation between the rankings induced by FR/SR and each method using Spearman coefficient. 

\minisection{Data collection.}
FR and SR are computed once for every pair of distinct identities within a dataset (all-vs-all, without sampling), from expression-free faces, and remain fixed across mesh discretizations and expressions. Validation uses 100 identities from each of three 3D Morphable Models: HIFI3D~\cite{bao2021hifi3d}, FaceScape~\cite{facescape,zhu2023facescape}, and FaceVerse~\cite{wang2022faceverse}. 
We also use 150 real scans from 15 FaMoS subjects~\cite{bolkart2023tempeh}, with references obtained from FLAME registrations. Ava-256~\cite{martinez2024ava256} provides 200 held-out test identities and 56 separate subjects used for baseline tests and few-shot adaptation.
To verify generalization to different discretizations and resolution, from each face we generate five meshes: \emph{original}, \emph{smoothed}, \emph{decimated}, \emph{upsampled}, and \emph{noisy}
(Supp.~\ref{supp:sec:definitions}). We evaluate all 20 ordered assignments of distinct variants per identity pair, yielding 99{,}000 comparisons per synthetic dataset and 398{,}000 on Ava-256, summing to 695{,}000 in total, before excluding failed registrations (Supp., Tab.~\ref{supp:tab:mask}). FaMoS contributes 105 identity pairs.

\minisection{Protocol.}
We compare two distances by how well each agrees with a
reference, using Spearman correlation on the same identity
pairs. We separate what we planned to test from what we explored.
Before looking at the Ava-256 test subjects, we wrote down nine
comparisons between two distances
(Supp.~Tab.~\ref{supp:tab:ava}). They ask whether removing size
lowers agreement with FR, whether the residual after non-rigid
deformation does, and whether the learned distance of
Sec.~\ref{sec:methods} agrees with the references more than
registration. Only for these nine do we claim statistical
significance, corrected for the nine tests. A test is unresolved
when more than 5\% of its comparisons fail. All other
comparisons were chosen later: we report their differences and
95\% intervals, without claiming significance.

Test identities were not used to select models or calibrate
distances, with three exceptions. The facial region used to
score composed 3DMM fits was chosen after seeing Ava-256
results. The mean template used to orient inputs is built from
all 256 Ava subjects, including test ones. On FaMoS, the region
used to fit the morphable models was chosen on the evaluated
scans (Supp.~\ref{supp:sec:ava}).

\minisection{Reference validity.}
FR and SR are built from known correspondences, so they do not
depend on the methods being evaluated. No method receives these
correspondences at test time, and FORMA is evaluated on real
subjects it never saw. The effect of removing size persists
under 18 alternative alignments, and an independent
second map on Ava-256 gives distances that correlate at 0.996
with ours (Supp.~\ref{supp:sec:gtalign},
\ref{supp:sec:definitions}). The references remain geometric
conventions, and FORMA is trained on references built the same
way (Supp.~\ref{supp:sec:circular}).

\section{Methods}
\label{sec:methods}

A form distance can be built from two ingredients: a size
for each face and a shape distance for each pair. We first
show how to combine them, then how to obtain them from
existing methods, and finally how FORMA predicts reusable
size and shape representations from each mesh.

\minisection{Form from size and shape.}
Eq.~\eqref{eq:kendall} writes FR in terms of size and SR.
Replacing them with an estimated size $\hat S_i$ per face and an
estimated shape distance $\hat d_P(i,j)$ per pair gives a form
distance:
\begin{equation}
  \hat d_k(i,j)=\sqrt{(\hat S_i-\hat S_j)^2+
  \hat S_i\hat S_j\big(k\,\hat d_P(i,j)\big)^2}.
  \label{eq:compose}
\end{equation}
The factor $k$ is needed because estimated shape distances
can be systematically smaller or larger than SR. With exact
corresponding normalized points, $k=1$ recovers the form
distance up to the centroid-displacement term omitted in
Eq.~\eqref{eq:kendall}. Otherwise, we calibrate $k$ once
per method by matching the median of $k\hat d_P$ to the
median SR on held-out synthetic pairs. Changing $k$ is
not equivalent to rescaling the final distance: it changes
the balance between size and shape and can therefore
reorder face pairs (Supp.~\ref{supp:sec:compmech}). The two ingredients are obtained differently depending
on the method.

\emph{Morphable-model fits.}
We fit GNM Head or FLAME 2023 to each mesh independently.
The fitted identity mesh has known model correspondences,
which we map to the common 1{,}478-point facial region
in the scale-preserving reference frame. The centroid
size of these points gives $\hat S_i$, while the distance
between their normalized configurations gives
$\hat d_P(i,j)$. Fitting can pull identities toward the
model mean and underestimate shape differences;
$k$ adjusts their relative contribution.

\emph{Rigid ICP.}
No morphable model is fitted. Instead, $\hat S_i$ is the
centroid size of the entire input mesh. We normalize each
mesh to unit size and perform rigid ICP between the two
surfaces. The resulting closest-point residual provides
$\hat d_P(i,j)$. This only approximates SR because it does
not compare known corresponding points. Unlike the fits,
this approach still requires registration for every mesh
pair (Supp.~\ref{supp:sec:compmech}).

\minisection{The FORMA encoder.}
FORMA replaces per-mesh fitting with a shared encoder.
From each mesh, it predicts two representations: the
physical size of the face and a code describing its shape.
Both are computed once and stored, allowing any two meshes
to be compared without pairwise registration.

\emph{Outputs and distances.}
The size head predicts the log centroid size $s_i$ of the
neutral face, giving $\hat S_i=e^{s_i}$ in millimeters.
The shape head produces a 256-dimensional code $\vu_i$.
The shape distance between two faces is the distance between
their codes, $d_P(i,j)=\delta\|\vu_i-\vu_j\|$, where
$\delta=0.244$ is the fixed normalization scale of the
training targets. Their form distance $d_F(i,j)$ is
Eq.~\eqref{eq:compose} with $d_P$ as the shape distance and a
constant $c$ in place of $k$. Unlike the fixed $\delta$, $c$ is
calibrated on held-out synthetic pairs with the same rule as
$k$; it is needed because the training losses fix code
distances only up to scale.

\emph{Input.} 
Each mesh is centered and oriented to a common face-forward frame. For meshes with known templates, we use a rigid rotation determined once from template correspondences, without scaling. FaMoS scans, instead, use seven landmarks for orientation and cropping; the estimated scale is undone to preserve physical size. Neither procedure aligns pairs of identities (Supp.~\ref{supp:sec:training}).

\emph{Architecture.}
FORMA defines the representations and training objective,
not a specific network. We evaluate
DiffusionNet~\cite{diffusionet} (four blocks of width 128)
and point-based alternatives. DiffusionNet's geometric
operators are normalized, while the input coordinates keep
the physical size. It requires no shared vertex ordering,
although invariance to remeshing is not guaranteed. Pooled
features feed the size and shape heads.

\minisection{Learning size and shape.}
The encoder is trained on synthetic faces from 3D morphable models, whose correspondences are known. For each training identity, we compute its neutral centroid size and its SR distances to the others, with the procedure of Sec.~\ref{sec:benchmark}. These are the training targets. Correspondences are used only to build them: the encoder requires no reference correspondences at inference.

Each output has its own loss. The size head regresses the log
centroid size. The shape code is trained so that code distances
follow SR, both in relative magnitude, with a stress
loss~\cite{kruskal1964mds}, and in ordering, with a ranking
loss~\cite{schroff2015facenet,hermans2017indefense}.

Two additions make the encoder robust to how a face is
presented. Different discretizations, crops and expressions of
the same identity share its neutral target, and an
identity-consistency loss pulls their codes together. Meshes
are also randomly rescaled between 0.8 and 1.25, so the size
head must track physical size instead of ignoring it
(Supp.~\ref{supp:sec:training} and~\ref{supp:sec:lossabl}).

\minisection{Training variants and encoders.}
We study three training configurations. \emph{FORMA-Compact}
is trained on identities from BFM~\cite{gerig2018bfm},
ICT-FaceKit~\cite{ict-facekit}, and GNM
Head~\cite{ploumpis2026gnmhead}. It is the model of the
pre-specified tests; the other two were trained afterwards.
\emph{FORMA-Open} uses GNM Head, ICT-FaceKit, and FLAME 2023
Open~\cite{li2017flame}, restricting training to openly
licensed models. Neither sees the three validation generators.
\emph{FORMA-Full} adds further generators, including those
three, and separate FaMoS subjects, with a larger training
budget. Its identities differ from the evaluated ones, but
its results on these datasets are in-domain.

These configurations use DiffusionNet by default.
We also implement the same size-and-shape recipe with
PointNet~\cite{qi2017pointnet} and
DGCNN~\cite{wang2019dgcnn}, which process sampled points
instead of meshes. DGCNN is evaluated with both Compact
and Open training configurations. Since training exposure
and pooling also differ, these comparisons do not isolate
architecture (Supp.~\ref{supp:sec:training}).
A late-interaction alternative is examined in
Supp.~\ref{supp:sec:late}.

\begin{table}[t]
    \centering
    \scriptsize
    \caption{\textbf{Agreement with form (FR) and shape (SR)}
(Spearman $\rho$, $\uparrow$). Ava-256 is held-out test data,
the others validation. Colors rank methods within each column
(blue: higher), not absolute agreement; grey: in-domain.
Composition (Eq.~\eqref{eq:compose}) changes only FR.
$^\dagger$Refined fit; scoring region of composed fits chosen
post hoc, FaMoS fit region chosen on the evaluated scans.
$^\ddagger$Unresolved due to failures.
$^{\mathrm{p}}$Pre-specified tests, first seed.
Bold: best per column, in-domain excluded.
Full results: Supp.~\ref{supp:sec:matrix}.}
  \label{tab:main}
  \setlength{\tabcolsep}{0pt}
\begin{tabular}{@{}w{l}{70pt}w{c}{15.7pt}@{}w{c}{15.7pt}@{\hspace{2.5pt}}w{c}{15.7pt}@{}w{c}{15.7pt}@{\hspace{2.5pt}}w{c}{15.7pt}@{}w{c}{15.7pt}@{\hspace{2.5pt}}w{c}{15.7pt}@{}w{c}{15.7pt}@{\hspace{2.5pt}}w{c}{15.7pt}@{}w{c}{15.7pt}@{}}
\toprule
 & \multicolumn{2}{c@{\hspace{2.5pt}}}{HIFI3D}
 & \multicolumn{2}{c@{\hspace{2.5pt}}}{FaceScape}
 & \multicolumn{2}{c@{\hspace{2.5pt}}}{FaceVerse}
 & \multicolumn{2}{c@{\hspace{2.5pt}}}{FaMoS}
 & \multicolumn{2}{c@{}}{Ava-256} \\
Distance
 & {\tiny FR} & {\tiny SR}
 & {\tiny FR} & {\tiny SR}
 & {\tiny FR} & {\tiny SR}
 & {\tiny FR} & {\tiny SR}
 & {\tiny FR} & {\tiny SR} \\
\midrule
\multicolumn{11}{@{}l}{\textsc{pairwise registration}}\\[0.5pt]
Rigid ICP, mm
 & .643 & \cellcolor{accentred!22}.365
 & \cellcolor{accentred!17}.453 & \cellcolor{accentred!18}.477
 & \cellcolor{accentblue!52}.337 & \cellcolor{accentblue!30}.309
 & \cellcolor{accentblue!31}.739 & \cellcolor{accentred!30}.548
 & \cellcolor{accentblue!25}.624 & .568 \\
Rigid ICP, size-norm.
 & \cellcolor{accentred!47}.358 & \cellcolor{accentblue!20}.580
 & \cellcolor{accentred!27}.416 & \cellcolor{accentred!14}.478
 & \cellcolor{accentblue!14}.290 & \cellcolor{accentblue!20}.306
 & \cellcolor{accentred!30}.601 & .612
 & \cellcolor{accentred!19}.505 & \cellcolor{accentblue!40}.691 \\
\quad + composition
 & \cellcolor{accentblue!43}.714 & \cellcolor{accentblue!20}.580
 & \cellcolor{accentred!14}.469 & \cellcolor{accentred!14}.478
 & \cellcolor{accentblue!35}.319 & \cellcolor{accentblue!20}.306
 & \cellcolor{accentblue!56}.843 & .612
 & \cellcolor{accentblue!47}.712 & \cellcolor{accentblue!40}.691 \\
NoW metrical
 & \cellcolor{accentblue!27}.697 & \cellcolor{accentred!18}.430
 & \cellcolor{accentblue!41}.675 & \cellcolor{accentblue!25}.701
 & \cellcolor{accentblue!56}.338 & \cellcolor{accentblue!35}.310
 & \cellcolor{accentblue!47}.785 & \cellcolor{accentred!18}.581
 & \cellcolor{accentblue!25}.624 & \cellcolor{accentblue!15}.594 \\
NoW original
 & \cellcolor{accentred!43}.416 & \cellcolor{accentblue!35}.620
 & \cellcolor{accentblue!27}.623 & \cellcolor{accentblue!35}.725
 & \cellcolor{accentblue!22}.300 & \cellcolor{accentblue!25}.307
 & \cellcolor{accentred!27}.609 & \cellcolor{accentblue!15}.703
 & \cellcolor{accentred!27}.497 & \cellcolor{accentblue!25}.666 \\
Pairwise NICP, mm$^\ddagger$
 & \cellcolor{accentred!29}.495 & .503
 & \cellcolor{accentred!30}.374 & \cellcolor{accentred!30}.406
 & \cellcolor{accentred!32}.201 & \cellcolor{accentred!22}.223
 & \cellcolor{accentblue!27}.719 & \cellcolor{accentblue!45}.779
 & \cellcolor{accentred!40}.444 & \cellcolor{accentred!22}.460 \\
REALY
 & \cellcolor{accentred!29}.495 & \cellcolor{accentblue!60}\textbf{.715}
 & \cellcolor{accentblue!22}.618 & \cellcolor{accentblue!30}.718
 & \cellcolor{accentblue!27}.302 & \cellcolor{accentblue!40}.312
 & \cellcolor{accentred!43}.517 & \cellcolor{accentblue!40}.776
 & n/a & n/a \\
\midrule
\multicolumn{11}{@{}l}{\textsc{per-mesh registration and fitting}}\\[0.5pt]
NICP to template
 & \cellcolor{accentred!17}.614 & \cellcolor{accentred!38}.301
 & .542 & \cellcolor{accentred!26}.436
 & \cellcolor{accentred!24}.212 & \cellcolor{accentred!42}.147
 & \cellcolor{accentred!12}.688 & \cellcolor{accentred!46}.379
 & \cellcolor{accentred!14}.515 & \cellcolor{accentred!38}.387 \\
GNM fit, standard
 & \cellcolor{accentred!20}.609 & \cellcolor{accentred!30}.336
 & \cellcolor{accentred!24}.427 & .533
 & \cellcolor{accentred!20}.213 & \cellcolor{accentred!18}.224
 & \cellcolor{accentred!37}.578 & \cellcolor{accentred!22}.572
 & \cellcolor{accentred!35}.479 & \cellcolor{accentred!26}.434 \\
\quad + refinement$^\dagger$
 & \cellcolor{accentblue!18}.673 & \cellcolor{accentblue!30}.602
 & \cellcolor{accentblue!47}.687 & \cellcolor{accentblue!60}\textbf{.853}
 & \cellcolor{accentblue!14}.290 & \cellcolor{accentblue!50}.319
 & \cellcolor{accentblue!14}.692 & \cellcolor{accentblue!55}.816
 & \cellcolor{accentblue!14}.604 & \cellcolor{accentblue!60}\textbf{.712} \\
\quad + composition$^\dagger$
 & \cellcolor{accentblue!33}.701 & \cellcolor{accentblue!30}.602
 & \cellcolor{accentblue!60}\textbf{.779} & \cellcolor{accentblue!60}\textbf{.853}
 & \cellcolor{accentblue!47}.327 & \cellcolor{accentblue!50}.319
 & \cellcolor{accentblue!37}.749 & \cellcolor{accentblue!55}.816
 & \cellcolor{accentblue!39}.657 & \cellcolor{accentblue!60}\textbf{.712} \\
FLAME fit, standard
 & \cellcolor{accentblue!14}.649 & \cellcolor{accentred!34}.303
 & \cellcolor{accentred!20}.446 & \cellcolor{accentred!22}.476
 & \cellcolor{accentred!27}.202 & \cellcolor{accentred!38}.156
 & \cellcolor{accentred!40}.565 & \cellcolor{accentred!42}.420
 & \cellcolor{accentred!30}.491 & \cellcolor{accentred!30}.421 \\
\quad + refinement$^\dagger$
 & \cellcolor{accentblue!33}.701 & \cellcolor{accentblue!25}.592
 & \cellcolor{accentblue!35}.672 & \cellcolor{accentblue!55}.826
 & \cellcolor{accentred!17}.259 & .284
 & \cellcolor{accentred!20}.682 & \cellcolor{accentblue!60}\textbf{.826}
 & \cellcolor{accentblue!18}.612 & \cellcolor{accentblue!45}.693 \\
\quad + composition$^\dagger$
 & \cellcolor{accentblue!47}.715 & \cellcolor{accentblue!25}.592
 & \cellcolor{accentblue!56}.738 & \cellcolor{accentblue!55}.826
 & \cellcolor{accentblue!14}.290 & .284
 & \cellcolor{accentblue!18}.713 & \cellcolor{accentblue!60}\textbf{.826}
 & \cellcolor{accentblue!43}.658 & \cellcolor{accentblue!45}.693 \\
\midrule
\multicolumn{11}{@{}l}{\ours{FORMA}\,\oursbadge}\\[0.5pt]
\ours{Compact}$^{\mathrm{p}}$
 & \cellcolor{accentblue!52}.749 & \cellcolor{accentblue!40}.622
 & \cellcolor{accentblue!31}.661 & \cellcolor{accentblue!45}.747
 & \cellcolor{accentblue!31}.303 & \cellcolor{accentblue!15}.286
 & \cellcolor{accentred!24}.678 & \cellcolor{accentblue!25}.740
 & \cellcolor{accentblue!35}.641 & \cellcolor{accentblue!20}.663 \\
\ours{Full}
 & \textcolor{gray}{.902} & \textcolor{gray}{.870}
 & \textcolor{gray}{.870} & \textcolor{gray}{.921}
 & \textcolor{gray}{.405} & \textcolor{gray}{.434}
 & \textcolor{gray}{.703} & \textcolor{gray}{.613}
 & \cellcolor{accentblue!56}\textbf{.735} & \cellcolor{accentblue!52}.707 \\
\ours{Open}
 & \cellcolor{accentblue!56}.759 & \cellcolor{accentblue!15}.567
 & \cellcolor{accentblue!41}.675 & \cellcolor{accentblue!40}.726
 & \cellcolor{accentblue!43}.323 & \cellcolor{accentblue!55}.338
 & \cellcolor{accentblue!37}.749 & \cellcolor{accentblue!20}.726
 & \cellcolor{accentblue!56}\textbf{.735} & \cellcolor{accentblue!35}.679 \\
\ours{DGCNN-Open}
 & \cellcolor{accentblue!60}\textbf{.806} & \cellcolor{accentblue!55}.634
 & \cellcolor{accentblue!52}.723 & \cellcolor{accentblue!50}.766
 & \cellcolor{accentblue!60}\textbf{.370} & \cellcolor{accentblue!60}\textbf{.388}
 & \cellcolor{accentblue!60}\textbf{.893} & \cellcolor{accentblue!50}.782
 & \cellcolor{accentblue!56}\textbf{.735} & \cellcolor{accentblue!52}.707 \\
\bottomrule
\end{tabular}
\end{table}

\minisection{Compared methods.}
The baselines differ in what they measure, not only in how
they find correspondences. Some measure a closest-point
residual after rigid or similarity alignment of the pair.
Others measure a residual after non-rigid deformation, a
distance between surfaces fitted or registered to a common
model, or a distance that needs no point correspondences.

Pairwise methods include rigid and non-rigid
ICP~\cite{besl1992icp,amberg2007nicp}, size-normalized ICP,
original and metrical NoW~\cite{now,mica},
Stirling/ESRC~\cite{feng2018evaluation}, REALY~\cite{REALY},
ULRSSM~\cite{cao2023ulrssm}, and
Gromov--Wasserstein~\cite{memoli2011gw}. The others use
shared-template registration,
varifolds~\cite{kaltenmark2017general}, spectral descriptors,
or rendered-face features from ArcFace~\cite{deng2019arcface},
LPIPS~\cite{lpips}, DINOv2~\cite{oquab2023dinov2},
CLIP~\cite{radford2021clip}, and DreamSim~\cite{fu2023dreamsim}.
Table~\ref{tab:main} reports a subset; all methods are in
Supp.~\ref{supp:sec:matrix}. Their hyperparameters and
renderings were selected on held-out subjects
(Supp.~\ref{supp:sec:competitors}).

The GNM Head and FLAME 2023 fits follow two steps. Non-rigid
ICP initializes the correspondences. A refinement tuned on
validation data then alternates correspondence updates and
coefficient estimation. Both fits are scored on the common
facial region (Supp.~\ref{supp:sec:competitors}).

\section{Results}
\label{sec:results}
We first examine how different alignment choices affect agreement with the two reference measures. We then compare distance estimators and evaluate their relation to human judgments of facial resemblance and identity recognition, followed by analyses of robustness and computational cost. Results from the nine tests defined in advance are reported as pre-specified; all other analyses are descriptive (Sec.~\ref{sec:benchmark}).

\subsection{Effects of alignment}
\label{sec:ladder}
\begin{figure}[!ht]
  \centering
  \includegraphics[width=\linewidth]{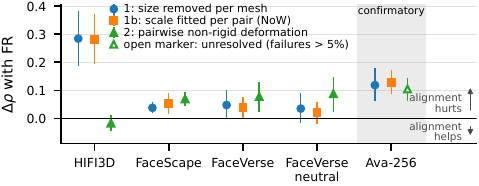}
  \caption{\textbf{What additional alignment removes.}
  Loss of Spearman agreement with FR at each step, with 95\%
  confidence intervals. Step 2 compares rigid ICP with pairwise
  non-rigid ICP on size-normalized meshes. Open marker:
  unresolved on Ava-256 because more than 5\% of registrations
  fail.}
  \label{fig:ladder}
\end{figure}

Alignment decides not only which points are compared, but also
which differences remain to be measured. We examine three
common choices (Fig.~\ref{fig:ladder}): normalizing the size of
each mesh before rigid ICP, estimating a scale for each pair as
in NoW, and measuring the residual after non-rigid ICP.

\minisection{Removing size.}
FR keeps size by construction, so some loss of agreement is expected when size is removed. We measure how large it is.
On Ava-256, normalizing each mesh before rigid ICP lowers agreement with FR by 0.119, and estimating a scale per pair lowers it by 0.127 (Fig.~\ref{fig:ladder}). Both losses are statistically significant in the pre-specified tests (Supp., Tab.~\ref{supp:tab:ava}). Size accounts for a median 17\% of squared FR on Ava-256, yet size alone orders the pairs with a correlation of 0.686 (Supp.~\ref{supp:sec:matrix}): a small part of the distance decides much of the ranking. The losses also persist under 18 alternative reference alignments and an alignment-free reference on HIFI3D and FaceScape (Supp.~\ref{supp:sec:gtalign}).

Removing size has the opposite effect on shape. Size
normalization raises agreement with SR by
\pd{0.123}{0.070}{0.173} on Ava-256, although not on FaceScape
or FaceVerse (Tab.~\ref{tab:main}). Removing size is therefore
neither better nor worse in itself: it decides whether a
distance measures form or shape. Whether size should be kept
is examined without the references in
Sec.~\ref{sec:perception}.

\minisection{Deformation versus correspondence.}
Non-rigid registration can be used in two ways, leading to opposite results.

The first measures what is left after deforming one surface
onto the other. On size-normalized meshes, this residual lowers
agreement with FR on FaceScape and FaceVerse, with no clear
loss on HIFI3D (Fig.~\ref{fig:ladder}). On Ava-256 the test is
unresolved: 9\% of the registrations fail, above the 5\%
threshold fixed in advance.

The second uses the deformation only to find corresponding
points, and measures the distance on the original, rigidly
aligned surfaces. On a FaceScape validation subsample, this
raises agreement with FR by 0.172 over rigid ICP. About one
fit in five fails and is excluded
(Supp.~\ref{supp:sec:nicpcorr}).

The correspondences found by deformation and the residual
left after it therefore answer different questions.

\subsection{Comparing form and shape distances}
\label{sec:ava}
Table~\ref{tab:main} reports the agreement of each method with
FR and SR on the five datasets. No method wins under both
references, or on every dataset. For example, FORMA-Full and
the two Open variants have the highest agreement with FR on
Ava-256, while the refined GNM fit is ahead on FaceScape.
We look first at the tests fixed in advance, then at the
size-and-shape recipe applied to existing methods, and
finally at the larger encoders.

\minisection{Pre-specified Ava-256 tests.}
Five of the nine tests compare FORMA-Compact with registration
(Supp., Tab.~\ref{supp:tab:ava}). Against rigid ICP, its
agreement with FR is higher by about 0.02 in both seeds. The
difference is not significant, and establishes neither
superiority nor equivalence. Against size-normalized rigid ICP,
its agreement with SR is slightly lower, again not
significantly. FORMA-Compact is significantly better only than
registration to a common template. The two tests against
pairwise non-rigid ICP are unresolved, because of the
registration failures described above.

FORMA-Compact is therefore not shown to be more accurate than
rigid ICP. The larger models below were trained after these
tests, and their results are descriptive.

\minisection{Registration and fitting.}
The composition in Eq.~\eqref{eq:compose} trains no network; only
the constant $k$ is calibrated, on synthetic pairs. We
first apply it to existing methods: rigid ICP and the two
refined fits. Across the five datasets, it raises agreement
with FR in 14 of 15 cases (Tab.~\ref{tab:main}). The gain is not
a rescaling, since a global factor leaves every ranking
unchanged. Existing methods attenuate shape differences relative
to size, and $k$ restores their weight, which reorders the pairs
(Supp.~\ref{supp:sec:compmech}).

On Ava-256, the recipe raises the agreement of rigid ICP with FR by \pd{0.087}{0.042}{0.138}, from 0.624 to 0.712. Its agreement with SR is that of size-normalized ICP, which is higher than that of rigid ICP. One registration per pair thus gives both a form and a shape distance. The refined GNM and FLAME fits improve as well.
The one exception is rigid ICP on FaceVerse. There, size accounts for only 4\% of squared FR, so adding it back brings little.

Two choices were made after seeing Ava-256 results: applying
the recipe to rigid ICP, and the facial region used to score
the composed fits. These gains are therefore post hoc
(Supp.~\ref{supp:sec:compmech}).

\minisection{Larger training sets.}
Trained on more data, the encoder reaches the level of the best
registration-based distance, without exceeding it. On Ava-256,
FORMA-Open, FORMA-Full and DGCNN-Open all reach an agreement of
0.735 with FR. This is clearly above rigid ICP, by 0.11. It is
not separated from composed rigid ICP: the difference is 0.02,
and its interval includes zero
(Supp.~\ref{supp:sec:training}).

The point-based DGCNN-Open ranks face pairs as well as
FORMA-Open. Its distances are less accurate in millimeters,
however, and it saw more training data, so the two encoders
cannot be compared on architecture alone
(Supp.~\ref{supp:sec:training}).

One control shows what is gained by keeping size and shape apart.
With the Compact recipe, an encoder trained on FR alone is a
strong form-only alternative (FR agreement 0.72--0.73), but it
provides no shape distance: its agreement with SR drops from
0.66 to 0.52 (Supp.~\ref{supp:sec:singlefr}). We keep the two
apart because the benchmark needs both.

Tab.~\ref{tab:mm} reports how far each form distance is from FR
in millimeters on Ava-256, where the median reference distance
is 6.6\,mm. FORMA-Open and FORMA-Full are off by a median of
0.86 and 0.87\,mm, and DGCNN-Open by 1.08\,mm. The fits are off
by more than 3\,mm as commonly used, and by 1.11 and 1.16\,mm
with refinement and composition. Rigid ICP with the composition
is slightly more accurate, at 0.82\,mm, but still registers
every pair (Tab.~\ref{tab:capabilities}).

Accuracy also depends on the dataset. Morphable-model fits are more accurate on FaceScape, and per-mesh methods agree poorly with FR on FaceVerse, where faces differ little in size (Supp., Tab.~\ref{supp:tab:mm_all}). The encoders are therefore accurate to about a millimeter on unseen real faces, close to registration but not better.

\subsection{Identity recognition}
\label{sec:perception}
FR and SR measure different things, and neither is right in
general. Which one matters depends on the task. We look at two
tasks whose answers do not come from the references. The first
is judging how much two different people resemble each other.
The second is recognizing the same person across scans.

\begin{table}[t]
  \centering
  \scriptsize
  \caption{\textbf{Form-distance accuracy on unseen Ava-256.}
  Median absolute error (Err.) and signed bias against FR, in mm;
  CCC: Lin's concordance~\cite{lin1989concordance}. Colors rank the methods within each row (bias by magnitude). Bold: best per row. ref.: refined fit; +c: refined fit with composition.}
  \label{tab:mm}
  \setlength{\tabcolsep}{1.0pt}
  \begin{tabular}{@{}l ccc@{\hspace{3pt}}ccc@{\hspace{3pt}}cccc@{}}
  \toprule
   & \multicolumn{3}{c}{GNM fit} & \multicolumn{3}{c}{FLAME fit} & \multicolumn{4}{c}{\ours{FORMA}\,\oursbadge} \\
  \cmidrule(r{3pt}){2-4}\cmidrule(r{3pt}){5-7}\cmidrule{8-11}
   & std & ref. & +c & std & ref. & +c & \ours{Cmp.} & \ours{Full} & \ours{Open} & \ours{DGCNN} \\
  \midrule
  Err.\,$\downarrow$ & \cellcolor{accentred!42}3.15 & \cellcolor{accentred!26}2.04 & \cellcolor{accentblue!20}1.11 & \cellcolor{accentred!50}3.46 & \cellcolor{accentred!34}2.16 & \cellcolor{accentred!18}1.16 & \cellcolor{accentblue!40}1.06 & \cellcolor{accentblue!50}0.87 & \cellcolor{accentblue!60}\textbf{0.86} & \cellcolor{accentblue!30}1.08 \\
  Bias & \cellcolor{accentred!42}$-$3.14 & \cellcolor{accentred!26}$-$1.97 & \cellcolor{accentblue!20}$-$0.59 & \cellcolor{accentred!50}$-$3.46 & \cellcolor{accentred!34}$-$2.15 & \cellcolor{accentred!14}$-$0.89 & \cellcolor{accentblue!50}$-$0.47 & \cellcolor{accentblue!30}$-$0.57 & \cellcolor{accentblue!60}\textbf{$-$0.41} & \cellcolor{accentred!14}$-$0.89 \\
  CCC\,$\uparrow$ & \cellcolor{accentred!42}0.29 & \cellcolor{accentred!26}0.45 & \cellcolor{accentblue!30}0.65 & \cellcolor{accentred!50}0.19 & \cellcolor{accentred!34}0.36 & \cellcolor{accentred!18}0.58 & \cellcolor{accentblue!20}0.62 & \cellcolor{accentblue!50}0.72 & \cellcolor{accentblue!60}\textbf{0.74} & \cellcolor{accentblue!30}0.68 \\
  \bottomrule
  \end{tabular}
\end{table}

\begin{table}[t]
\centering\scriptsize
\setlength{\tabcolsep}{3pt}
\caption{\textbf{Ranking stability under mesh changes} (post hoc).
$\rho_{\mathrm{rank}}$: median Spearman correlation of a query's identity ranking before and after changing its mesh. Min: worst of the six cases. Darker red: larger change; bold: best per column. Template columns use a common facial region defined by ground-truth registration. FVn: neutral FaceVerse.
$^\dagger$Refined fit with composition. $^\ast$Target template seen in training.
$^\ddagger$Mean of two seeds. Full results:
Supp., Tab.~\ref{tab:xdisc}.}
\label{tab:meshchange}
\begin{tabular}{@{}lccc@{\hspace{5pt}}ccc@{\hspace{5pt}}c@{}}
\toprule
 & \multicolumn{3}{c}{Discretization}
 & \multicolumn{3}{c}{Template} & \\
\cmidrule(r{4pt}){2-4}\cmidrule(r{4pt}){5-7}
Distance & HIFI3D & FaceSc. & FVn & HIFI3D & FaceSc. & FVn & Min\\
\midrule
Rigid ICP & \cellcolor{accentred!14}0.949 & \cellcolor{accentred!34}0.877 & \cellcolor{accentred!11}0.961 & \cellcolor{accentred!11}0.959 & \cellcolor{accentred!13}0.951 & \cellcolor{accentred!20}0.928 & \cellcolor{accentred!34}0.877\\
GNM fit +c$^\dagger$ & \textbf{0.996} & \cellcolor{accentred!4}\textbf{0.987} & \textbf{0.995} & \cellcolor{accentred!10}0.963 & \cellcolor{accentred!7}0.974 & \cellcolor{accentred!13}0.951 & \cellcolor{accentred!13}\textbf{0.951}\\
Varifold & \cellcolor{accentred!25}0.910 & \cellcolor{accentred!60}0.780 & \cellcolor{accentred!34}0.874 & \cellcolor{accentred!4}\textbf{0.984} & \cellcolor{accentred!5}\textbf{0.980} & \cellcolor{accentred!5}\textbf{0.980} & \cellcolor{accentred!60}0.780\\
\midrule
\multicolumn{8}{@{}l}{\ours{FORMA}\,\oursbadge}\\
\ours{Compact} & \cellcolor{accentred!4}0.987 & \cellcolor{accentred!17}0.938 & \cellcolor{accentred!8}0.972 & \cellcolor{accentred!7}0.973 & \cellcolor{accentred!11}0.959 & \cellcolor{accentred!13}0.954 & \cellcolor{accentred!17}0.938\\
\ours{Open}$^\ast$ & \cellcolor{accentred!4}0.985 & \cellcolor{accentred!41}0.849 & \cellcolor{accentred!30}0.890 & \cellcolor{accentred!13}0.953 & \cellcolor{accentred!38}0.860 & \cellcolor{accentred!15}0.944 & \cellcolor{accentred!41}0.849\\
\ours{DGCNN-Open}$^{\ast\ddagger}$ & \cellcolor{accentred!6}0.977 & \cellcolor{accentred!18}0.935 & \cellcolor{accentred!9}0.967 & \cellcolor{accentred!8}0.972 & \cellcolor{accentred!14}0.948 & \cellcolor{accentred!12}0.957 & \cellcolor{accentred!18}0.935\\
\bottomrule
\end{tabular}
\end{table}

\minisection{Human resemblance judgments.}
In an exploratory online study, 70 participants saw a target
face and two candidates, and chose the more similar one. Faces
were synthetic, rendered at a fixed metric scale so that size
differences were visible. On triplets where FR and SR pick
different candidates, 77\% of the responses followed SR. On
triplets where FR disagrees with size alone, 91\% followed FR.
The study supports a preference for shape when the two
references disagree, not a general ranking of resemblance
metrics (Supp.~\ref{supp:sec:human}).

\minisection{Agreement with human annotations.}
We then ask which distances make the same choices as people, on the same triplets (post hoc). Distances that remove size agree with people about as often as SR does: FORMA-Open's shape distance, size-normalized rigid ICP and DreamSim are all between 76\% and 77\%. Distances that keep size agree much less: 23\% for FORMA-Open's form distance and 45\% for rigid ICP (Supp., Tab.~\ref{supp:tab:human_agreement}).

These percentages are not a general perceptual ranking. The triplets were selected to separate the two references, and the faces come from a generator used to train FORMA, although not from its training identities. The study also had interim inspections and a larger sample than planned, which is why we treat it as exploratory (Supp.~\ref{supp:sec:human}).

\minisection{Recognizing the same person.}
The second task uses identity labels and no geometric
reference. On 150 raw FaMoS scans of 15 subjects, we test
whether two scans show the same person, with and without size.
Keeping size improves verification for all four
registration-based methods we tested, by 0.035 to 0.062 in AUC,
with intervals that exclude zero
(Supp.~Tab.~\ref{tab:famos_size}). For FORMA the gain is not
resolved.

With 15 subjects this is limited evidence, but it points in one
direction: size is not only part of FR by definition, it also
helps to tell people apart. Together with the human study, it
suggests that the two references serve different purposes:
shape for the resemblance between people, form for the identity
of one person.

\begin{table}[t]
\centering
\scriptsize
\caption{\textbf{Registration on a shortlist.}
Rank-1 on 150 FaMoS scan patches. Alone: the method ranks the
gallery. +\,ICP: rigid ICP then re-ranks its top 10. Time:
whole pipeline, projected to 10{,}000 patches. Bold: best per
row. $^*$Timed on synthetic meshes. $^\dagger$Fit region chosen
on the evaluated scans; fit times are for expressive scans,
unlike the 14--35\,min of Sec.~\ref{sec:generalization}.
Details: Supp.~\ref{supp:sec:retrieve}.}
\label{tab:retrieve_main}
\setlength{\tabcolsep}{1.8pt}
\begin{tabular}{@{}l c@{\hspace{6pt}}ccc@{\hspace{6pt}}ccc@{}}
\toprule
 & ICP, & \multicolumn{3}{c}{\ours{FORMA}\,\oursbadge} & GNM & FLAME & LPIPS \\
\cmidrule(r{4pt}){3-5}
 & all pairs & \ours{Open} & \ours{DGCNN} & \ours{DGCNN-Open} & fit$^\dagger$ & fit$^\dagger$ & (depth) \\
\midrule
Alone & 0.947 & 0.887 & 0.860 & 0.920 & \textbf{0.960} & 0.927 & 0.840 \\
+\,ICP & 0.947 & 0.947 & 0.933 & \textbf{0.953} & \textbf{0.953} & \textbf{0.953} & 0.933 \\
Time\,$\downarrow$ & 2.4d$^*$ & 31m & \textbf{8m} & \textbf{8m} & 1.1h & 4.6h & 13m \\
\bottomrule
\end{tabular}
\end{table}

\subsection{Robustness and efficiency}
\label{sec:generalization}
A distance should not depend on
how each face is meshed and must be computationally efficient for pairwise evaluations. We examine both.

\minisection{Remeshing.}
The same (real) face can be represented with different vertices, connectivity or templates. We change the mesh of a query face, keep the face itself fixed, and measure how much its ranking of the other identities changes (Tab.~\ref{tab:meshchange}). FORMA-Compact and DGCNN-Open keep rank correlations above 0.93, both when the discretization changes and when the face is resampled onto another template. FORMA-Open is less stable on FaceScape. Stability alone is not enough, however: varifolds are stable under template changes but agree poorly with FR (Supp.~\ref{supp:sec:matrix}).
This robustness has limits. The encoders can degrade substantially when the visible facial region changes or when expressions are strong (Supp.~\ref{supp:sec:xtemplate} and~\ref{supp:sec:famos_zs}).

\begin{figure}[t]
  \centering
  \includegraphics[width=\linewidth]{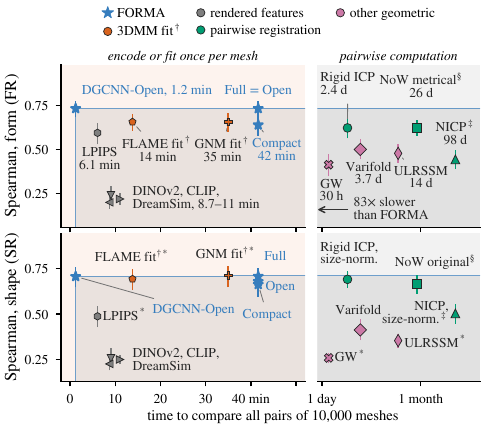}
\caption{\textbf{Agreement versus cost} on Ava-256. Spearman with
FR (top) and SR (bottom) against the time for all pairs of
10{,}000 meshes on one V100 node; pairwise and rendered-feature
times projected (Supp.~\ref{supp:sec:cost}). $^\dagger$,
$^\ddagger$: as in Tab.~\ref{tab:main}. $^\S$Uses detected
landmarks. $^*$SR from the size-normalized variant of the method,
as for the rendered features.}
  \label{fig:pareto}
    \vspace{-0.3cm}
\end{figure}

\minisection{Multi-instance matching cost.}
Comparing all pairs of 10{,}000 meshes takes 1.25 minutes with
DGCNN-Open and about 42 minutes with the DiffusionNet encoder.
Refined fits take 14 to 35 minutes, and rigid ICP a projected 2.4 days (Tab.~\ref{tab:capabilities} and
Fig.~\ref{fig:pareto}). The speed advantage therefore depends on the encoder: the point-based one is the fastest method, while the mesh-based one is slower than some fits.

\minisection{Retrieve, then verify.}
The encoder can also work together with registration instead
of replacing it. On FaMoS, FORMA-Open first ranks the whole
gallery, and rigid ICP then re-ranks only its ten best
candidates. ICP runs on 9.4\% of the pairs and recovers the
rank-1 accuracy of ICP on all pairs, 0.947
(Tab.~\ref{tab:retrieve_main}). With DGCNN-Open as the first
stage, the projected time for 10{,}000 scans is 8 minutes.
The full ranking is not recovered: mAP stays below that of ICP
on all pairs. The size of the shortlist was chosen post hoc
(Supp.~\ref{supp:sec:retrieve}).

\section{Conclusions}
\label{sec:limitations}
Comparing 3D faces requires deciding which geometric differences
a distance should preserve. Alignment makes this decision
implicitly: removing size lowers agreement with form and can
raise agreement with shape. The two serve different purposes. In
our experiments, form, which keeps size, helps to recognize the
same person across real scans, while shape agrees better with
human judgments of resemblance.

The size-and-shape composition turns this distinction into a
tool. Applied to rigid registration and to morphable-model fits,
it improves their agreement with the form reference in 14 of 15
settings, without training a network.

FORMA brings the same composition to large collections. It needs
no template, morphable model, pairwise registration or iterative
optimization, and it accepts meshes of different topologies. Its
fastest variant compares all pairs of 10{,}000 meshes in about a
minute, at an error similar to that of the refined fits. This
speed comes from working in a learned latent space instead of on
the 3D surfaces, and the choice has a price: FORMA needs a
canonical orientation, and composed rigid registration remains
slightly more accurate in millimeters. The two combine well,
with FORMA retrieving candidates and registration verifying
them. A learned distance also improves with its data: training
on more generators raised agreement with FR on unseen real
subjects from 0.64 to 0.74.

Two directions follow. The first is raw scans from different
sensors, with orientation and facial region estimated
automatically, so that the encoder runs end to end on unprocessed
data. The second is evidence at a larger scale: more identities
across sessions for recognition, and resemblance judgments on
real faces. Alignment is not a preprocessing step: it is the definition of
what is being measured.

\section*{LLM Usage Statement}
We used large language model assistants (Anthropic Claude and OpenAI GPT models) for three purposes: (i) drafting and editing the manuscript text; (ii) planning experiments; and (iii) writing parts of the source code and running experiments under author supervision. The authors defined the research questions, study designs, pre-registered protocols and conclusions, and checked all code, reported numbers and text.

{\small
\bibliographystyle{style/ieeenat_fullname_unsrt}
\bibliography{refs}
}

\clearpage
\maketitlesupplementary

\setcounter{topnumber}{99}
\begin{bibunit}[style/ieeenat_fullname_unsrt]
\makeatletter\let\Hy@backout\@gobble\makeatother
\appendix
\setcounter{figure}{0}
\setcounter{table}{0}
\setcounter{equation}{0}
\renewcommand{\thefigure}{S\arabic{figure}}
\renewcommand{\thetable}{S\arabic{table}}
\renewcommand{\theequation}{S\arabic{equation}}
\renewcommand{\theHfigure}{supp.\arabic{figure}}
\renewcommand{\theHtable}{supp.\arabic{table}}
\renewcommand{\theHequation}{supp.\arabic{equation}}
\renewcommand{\theHsection}{supp.\Alph{section}}

\makeatletter
\setcounter{topnumber}{4}\setcounter{dbltopnumber}{4}\setcounter{bottomnumber}{2}\setcounter{totalnumber}{6}
\renewcommand{\topfraction}{0.9}\renewcommand{\dbltopfraction}{0.9}\renewcommand{\bottomfraction}{0.6}
\renewcommand{\textfraction}{0.08}\renewcommand{\floatpagefraction}{0.8}\renewcommand{\dblfloatpagefraction}{0.8}
\setlength{\@fptop}{0pt}\setlength{\@dblfptop}{0pt}
\makeatother

\section{Introduction}
The supplement follows the order of the main paper and has five parts.

\noindent\textbf{References and protocol.} Sec.~\ref{supp:sec:definitions} gives the geometric definitions, the units, the evaluation populations and the size contribution of each domain. Sec.~\ref{supp:sec:compmech} explains why the size-and-shape composition improves a distance, with its sensitivity to $k$. Sec.~\ref{supp:sec:gtalign} tests the references under 18 alternative alignments and an alignment-free reference. Sec.~\ref{supp:sec:ava} reports the Ava-256 protocol: the pre-specified tests, their decision rules and the recorded deviations.

\noindent\textbf{Results and methods.} Sec.~\ref{supp:sec:matrix} contains the complete matrix of distances for FR and SR, with intervals. Sec.~\ref{supp:sec:competitors} describes the compared methods and their configuration, including landmark noise (Sec.~\ref{supp:sec:landmarks}) and the two uses of non-rigid ICP, as a residual or for correspondence (Sec.~\ref{supp:sec:nicpcorr}). Sec.~\ref{supp:sec:robust} measures the sensitivity of the baselines to their hyperparameters and of FORMA to its constant $c$. Sec.~\ref{supp:sec:training} gives the training recipe, with the loss ablation (Sec.~\ref{supp:sec:lossabl}), a test of late interaction (Sec.~\ref{supp:sec:late}) and the Full and Open models (Sec.~\ref{supp:sec:massive}).

\noindent\textbf{Millimeters and mesh changes.} Sec.~\ref{supp:sec:mm} reports form distances in millimeters on every domain, per-vertex differences and metric properties (Sec.~\ref{supp:sec:axioms}). Secs.~\ref{supp:sec:xdisc}, \ref{supp:sec:xtemplate} and~\ref{supp:sec:rankstab} cover changes of discretization, changes of template and the stability of rankings under both.

\noindent\textbf{Recognition, retrieval and adaptation.} Sec.~\ref{supp:sec:famos_zs} reports recognition on FaMoS, with and without size, and a supervised expression calibration (Sec.~\ref{supp:sec:famos_calibration}). Sec.~\ref{supp:sec:retrieve} extends the retrieve-then-verify experiment, Sec.~\ref{supp:sec:fewshot} reports few-shot adaptation, and Sec.~\ref{supp:sec:nowrank} ranks reconstruction methods on NoW.

\noindent\textbf{Validity, cost and terms.} Sec.~\ref{supp:sec:circular} discusses whether the evaluation is circular, and includes an identity check that uses no reference. Sec.~\ref{supp:sec:cost} details the timings, Sec.~\ref{supp:sec:human} the human study with its ethics statement, and Sec.~\ref{supp:sec:licences} the licenses and redistribution terms.

\noindent Section, table and figure numbers follow those cited in the main paper; a few table and subsection numbers are not used.

\section{Geometric definitions and evaluation populations}
\label{supp:sec:definitions}
This section defines the two references exactly, describes how the common facial region is built and checked, and lists which data each model saw. Both references are computed once per identity, in millimeters, on 1{,}478 points shared by all templates.

\minisection{Units.}
All coordinates are in millimeters. FaceScape, FaMoS and Ava-256 are released in millimeters. FLAME and GNM Head are converted from meters, BFM from micrometers, and ICT-FaceKit from units of about one centimeter. HIFI3D and FaceVerse declare no unit, so we scale each of them to a mean interpupillary distance of 63\,mm. After conversion, the mean interpupillary distance of every source lies between 60.8 and 67.8\,mm (Ava-256: median 66.0\,mm). Millimeter results on HIFI3D and FaceVerse depend on this anchor. Rank correlations do not.

We check the declared units against anthropometry. The median outer biocular width (ex--ex) of every source is within 10\% of adult reference values (North American values of~\cite{farkas2007craniofacial}, as tabulated in~\cite{virdi2019normative,jayaratne2013periocular}). The largest deviation is $+9.1\%$, for ICT-FaceKit. For HIFI3D and FaceVerse this check is not independent of the anchor. We do not use the inner canthal width, because its value depends on where each template places the inner canthus.

Two models have little variation in size. The coefficient of variation of centroid size is 1.6\% for FaceScape and 1.8\% for FaceVerse, against 4.5--5.3\% for HIFI3D, GNM Head, ICT-FaceKit, FLAME and BFM~2019. This explains the low median FR of FaceScape (3.0\,mm). The released models do not tell whether this reflects the populations or the way the models were built.

\minisection{Weighted configurations.}
Let $\va_{ik}\in\mathbb R^3$ be the coordinate, in millimeters and after rigid alignment, of point $k$ for identity $i$. The reference-area weights are fixed and satisfy $w_k\geq0$ and $\sum_k w_k=1$. With $\|x\|_w^2=\sum_k w_k\|x_k\|_2^2$, we define
\begin{align}
 \vmu_i&=\sum_k w_k \va_{ik}, & S_i&=\|\va_i-\vmu_i\|_w,\\
 \vz_{ik}&=(\va_{ik}-\vmu_i)/S_i, & \|\vz_i\|_w&=1.
\end{align}
FR is $\|\va_i-\va_j\|_w$ and SR is $\|\vz_i-\vz_j\|_w$ in this fixed frame. No pair is aligned again. With the same weights throughout,
\begin{align}
 \mathrm{FR}_{ij}^2={}&\|\vmu_i-\vmu_j\|_2^2+(S_i-S_j)^2\nonumber\\
 &+S_iS_j\,\mathrm{SR}_{ij}^2.
\end{align}
The approximation in Eq.~\ref{eq:kendall} omits the first term, which is a translation. Its contribution is negligible, about 1\% of FR$^2$ on Ava-256 (Supp.~\ref{supp:sec:compmech}). Coordinates, $S_i$, FR and the predicted $d_F$ are in millimeters; $\vz_i$, SR and the product $c\,d_P$ in Eq.~\ref{eq:compose} have no unit. These reference weights are not the pooling weights used during training, which depend on the input mesh.

\minisection{Validation complete-case mask.}
On the validation domains, a comparison is kept only if the reference and every internal distance are finite. Pairwise non-rigid ICP (NICP) is one of these distances, in millimeters and after size normalization, so a comparison is removed whenever that registration fails; the mask is not a per-mesh validity check. Most failures are singular systems on the upsampled variant. All methods share the same removals, and the main validation estimates are therefore conditional on a successful pairwise fit. Competitors added later do not change the mask; those with missing values are compared separately, on their own rows. Tab.~\ref{supp:tab:mask} gives the counts.
\begin{table}[tp]
\centering\scriptsize
\caption{\textbf{Validation comparisons kept after removing failures} (no-crop rows). Synthetic domains have 20 ordered variant combinations per identity pair; FaMoS has one comparison per pair.}
\label{supp:tab:mask}
\begin{tabular}{lrrr}
\toprule
Domain & Eligible & Retained & Excluded\\
\midrule
HIFI3D & 99{,}000 & 98{,}224 & 776\\
FaceScape & 99{,}000 & 88{,}724 & 10{,}276\\
FaceVerse & 99{,}000 & 99{,}000 & 0\\
FV neutral & 99{,}000 & 99{,}000 & 0\\
FaMoS & 105 & 105 & 0\\
\bottomrule
\end{tabular}
\end{table}

\minisection{Sensitivity to failures.}
Removing the failed comparisons does not change the results. To check this, we restore every removed comparison and assign each failed NICP comparison the largest finite distance of its column in the domain.

On the 99{,}000 no-crop rows of HIFI3D, the FR correlations of rigid ICP and FORMA-Compact (seed 1, calibrated) do not change. On FaceScape they change by at most 0.014. Only pairwise NICP, the method that fails, changes visibly, by up to 0.08 on FaceScape. These estimates are descriptive.

Ava-256 follows a different rule, fixed in advance. Failed comparisons stay in the primary analysis at $+\infty$, and a test is unresolved when failures exceed the thresholds (Supp.~\ref{supp:sec:ava}).

\minisection{Source roles.}
Tab.~\ref{supp:tab:source_roles} lists, for each model, the data used for training, for selection, for calibration and for testing. No evaluation identity appears in the training of any encoder. A domain marked as known therefore means a known generator or acquisition setup, not known people. All encoders are supervised with neutral references in the current unified reference space, also when their training identities come from open generators only. FaMoS needs care. FORMA-Full trains on 74 FaMoS subjects and monitors 6 others. The post hoc expression calibration uses 73 labeled identities, 69 of which FORMA-Full saw in training. The 15 test subjects are disjoint from all of these.
\begin{table*}[tp]
\centering\scriptsize
\caption{\textbf{What each FORMA model saw.} Selection: use for design choices or checkpoint selection; the evaluated checkpoints are the final EMA ones, not the best on validation. Calibration separates shape-distance calibration from later task-specific metric learning. In-domain: known generator or acquisition, new test identities. Near-domain: FaMoS for FORMA-Open, through FLAME.}
\label{supp:tab:source_roles}
\begin{tabular}{@{}lp{.20\textwidth}p{.17\textwidth}p{.20\textwidth}p{.23\textwidth}@{}}
\toprule
\ours{FORMA}\,\oursbadge & Training inputs & Selection / validation & Calibration / supervision & Test population and exposure\\
\midrule
\ours{Compact} & BFM, ICT, GNM; 5{,}793 identities & Validation informed recipe; final EMA, two seeds & Neutral SR and size; BFM excluded from size loss. Synthetic held-out distance calibration & HIFI3D, FaceScape, FaceVerse: new identities, unseen generators; FaMoS: new people, validation scans\\
\ours{Full} & Seven generators and 74 FaMoS people & Subsequent descriptive training; final EMA & Neutral SR and size, no size mask; separate held-out generator calibration & Validation generators known; FaMoS acquisition known, test people new\\
\ours{Open} & GNM, ICT, FLAME 2023 Open & Subsequent descriptive training; final EMA & Neutral SR and size in current unified space; separate held-out generator calibration & Validation generators unseen; FaMoS near-domain; test identities new\\
\ours{DGCNN} & As Compact & As Compact; three seeds & As Compact & As Compact\\
\ours{DGCNN-Open} & As Open & As Open; two seeds & As Open & As Open\\
\midrule
All & No Ava-256 evaluation identities & Compact: frozen confirmation; Full/Open: descriptive & Ava-256: 56 calibration people for template, region, reference size, landmarks and few-shot head & Ava-256: 200 new people\\
All & FaMoS training distinct from 15 test people & Post-hoc supervised FaMoS adaptation & 73 labeled calibration people: LDA/WCCN for FORMA; configuration selection for ICP/NoW & 150 scans, ten sequences/person; Full saw 69 of the 73 calibration people during encoder training\\
\bottomrule
\end{tabular}
\end{table*}

\minisection{FaMoS matrix versus recognition.}
FaMoS is used in two ways. For agreement with FR and SR, it gives 105 unordered pairs of the 15 test identities, without the five mesh variants of the synthetic protocol. For recognition, it gives a separate experiment on 150 scans and 11{,}175 unordered scan pairs. The recognition labels assess identity and do not depend on the neutral-geometry references.

\minisection{Size contribution and ranking loss.}
\label{supp:sec:size_share}
\begin{figure}[tp]
  \centering
  \includegraphics[width=\linewidth]{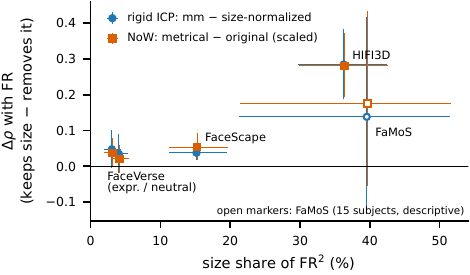}
  \caption{\textbf{Size contribution and ranking loss.} Share of the size term in FR$^2$ (Eq.~\ref{eq:kendall}) against the drop in FR correlation when size is removed, by per-mesh normalization with rigid ICP or by per-pair scaling with NoW. Intervals are 95\%. HIFI3D stands apart; the relation is not monotonic.}
  \label{fig:size_share}
\end{figure}

The weight of size in FR varies widely across domains, and the cost of removing size does not follow it proportionally. The size term accounts for 36.3\% of FR$^2$ on HIFI3D, 15.2\% on FaceScape and 3.6\% on FaceVerse (Fig.~\ref{fig:size_share}).

HIFI3D, with the largest share among these three, also loses the most FR correlation when size is removed. FaceScape and expressive FaceVerse lose little (0.038 and 0.048), although the share of FaceScape is about four times that of FaceVerse. A larger share therefore does not always mean a larger loss.

FaMoS has the largest share of all (39.6\%), but with 15 subjects its loss is not resolved (\pd{0.138}{-0.125}{0.418}).

These observations separate HIFI3D from the other validation settings. They do not establish a monotonic relation between the share of size and the loss in ranking.

\minisection{Building the common region.}
We start from the official face mask of FLAME 2020 (1{,}787
vertices) and remove the inside of the eyes and mouth with an
automatic visibility rule, which leaves 1{,}671 vertices. The
1{,}478 reference points are the vertices of this region that
are covered by the map of all eight templates: not on a
template boundary, and within 2\,mm of its surface. No vertex
was selected by hand. BFM is the most restrictive template and
alone removes 104 points.

The points are transferred once to the mean template of each
model, with the same automatic procedure. We first detect dense
2D landmarks on orthographic renders of the template and of the
FLAME mean, and lift them to the meshes, which gives 308 to 339
landmarks per template. A robust similarity fit on these
landmarks brings the template to the frame and scale of the
FLAME mean, in millimeters. The FLAME region is then deformed
onto the template skin with landmark-guided non-rigid
ICP~\cite{amberg2007nicpS}. Each deformed vertex takes the
closest point of the template surface, stored as a triangle
and its barycentric coordinates. The map is fixed: it is
computed on the mean template and applied unchanged to every
identity of that model. FLAME 2020, FLAME 2023 and FaMoS share
one topology and use the identity map. Ava-256 has its own map,
built in the same way on the mean of its 256 neutral captures.

The mean configuration $\vmu$ is the generalized Procrustes
mean of the five training domains (FLAME, BFM, ICT-FaceKit,
GNM Head and FaceScape), weighted equally and kept in the frame
and scale of the FLAME mean. The weights $w$ are the
barycentric vertex areas on $\vmu$, normalized to sum to one.
\minisection{Checking the map.}
Tab.~\ref{supp:tab:refmaps} reports two checks per template.
The residual is the distance between each deformed FLAME vertex
and its point on the template. It measures how closely the map
follows the surface, not sliding along it, so it is not a
correspondence error. The held-out landmark error is closer to
one: we leave out 20\% of the landmarks, repeat the
registration, and measure their distance. It ranges from 0.61
to 1.28\,mm.

An independent second map exists only for Ava-256, whose
topology is shared with Multiface. Its own map and the
Multiface map differ by 1.45\,mm in median (3.26\,mm at the
95th percentile). The two resulting references nevertheless
agree closely: over all 32{,}640 pairs of the 256 subjects,
their Spearman correlation is 0.996 for both FR and SR, and FR
changes by 0.10\,mm in median. No such check is available for
the other templates.

\begin{table}[tp]
\centering\scriptsize
\caption{\textbf{Reference map checks}, in millimeters at the
scale of the FLAME mean, over the 1{,}478 points.}
\label{supp:tab:refmaps}
\begin{tabular}{@{}lccc@{}}
\toprule
 & \multicolumn{2}{c}{Residual} & Held-out \\
Template & median & p95 & landmarks \\
\midrule
BFM & 0.16 & 0.59 & 0.98 \\
ICT-FaceKit & 0.15 & 0.49 & 0.85 \\
GNM Head & 0.12 & 0.46 & 0.61 \\
FaceScape & 0.17 & 0.63 & 0.94 \\
HIFI3D & 0.16 & 0.60 & 0.80 \\
FaceVerse & 0.18 & 0.65 & 1.28 \\
Multiface & 0.16 & 0.55 & 0.69 \\
Ava-256 & 0.14 & 0.48 & 0.65 \\
FLAME, FaMoS & \multicolumn{3}{c}{identity map} \\
\bottomrule
\end{tabular}
\end{table}

\minisection{Mesh variants.}
Each evaluation face is provided as five meshes, generated by
one deterministic procedure for all domains (HIFI3D, FaceScape,
FaceVerse and Ava-256). The \emph{original} is the mesh of the
source model. The \emph{smoothed} variant applies two iterations
of uniform umbrella smoothing, in which each vertex is replaced
by the average of itself and its neighbours, and then reduces the
mesh to 70\% of its triangles by quadric edge collapse. The
\emph{decimated} variant reduces the original to about 0.35
times its triangles with the same operator. The \emph{upsampled}
variant splits every triangle into four at the edge midpoints,
which leaves the geometry unchanged, and then reduces the result
to about 2.6 times the original triangle count. The \emph{noisy}
variant keeps the connectivity and adds isotropic Gaussian noise
to every vertex, with a standard deviation of 0.3\% of the
bounding-box diagonal of the mesh; its random seed depends on
the identity only. Degenerate triangles and unreferenced vertices
are removed after each decimation.

The targets are ratios, so vertex counts differ across domains.
For HIFI3D, the original has about 9{,}500 vertices, and the
smoothed, decimated and upsampled variants about 6{,}700,
3{,}300 and 24{,}400; for FaceVerse, about 28{,}600, 20{,}100,
9{,}900 and 73{,}600. Decimation roughly doubles the mean edge
length, from 1.4--2.1\,mm to 2.3--4.0\,mm. Smoothing moves
interior vertices by 0.08--0.17\,mm along the normal (root mean
square over ten identities per domain). On Ava-256, the original
is the common facial patch subdivided once, from 3{,}107 to
12{,}225 vertices, so that its edge length is close to that of
the other domains. FaMoS has no variants: its scans are cropped
to the same patch and decimated to 5{,}215 triangles.

FR and SR are computed on the 1{,}478 reference points of the
expression-free face and never use these meshes. The variants
change only the input of the evaluated methods, and the reference
is the same for all 20 ordered combinations of a pair.

\section{Why the composition helps}
\label{supp:sec:compmech}
The composition of Eq.~\ref{eq:compose} improves existing distances although it uses nothing that they do not already contain. This section explains why. Methods such as morphable-model fits recover size well but shorten shape differences, and the constant $k$ restores the weight of shape against size. This changes the order of the pairs, which a global rescaling cannot do. We then state where the explanation is only approximate, and test the sensitivity to $k$.

\minisection{Setting.}
The decomposition of Sec.~\ref{supp:sec:definitions} holds for any configurations expressed in the same frame, not only for the references. Consider an estimator, such as a 3DMM fit, that returns for each mesh a configuration $\hat \va_i$ on the same points, rigidly aligned in the same way. Let $\hat\vmu_i$ be its centroid, $\hat S_i$ its size and $\hat \vz_i$ its unit-size configuration, and let $\hat d_P(i,j)=\|\hat \vz_i-\hat \vz_j\|_w$. We call \emph{direct reading} the distance between two such configurations. It satisfies
\begin{align}
 \|\hat \va_i-\hat \va_j\|_w^2={}&\|\hat\vmu_i-\hat\vmu_j\|_2^2+(\hat S_i-\hat S_j)^2\nonumber\\
 &+\hat S_i\hat S_j\,\hat d_P(i,j)^2.
\end{align}
The composition with a constant $k$ is
\begin{equation}
 \hat d_k(i,j)^2=(\hat S_i-\hat S_j)^2+\hat S_i\hat S_j\big(k\,\hat d_P(i,j)\big)^2.
 \label{eq:dk}
\end{equation}
For $k=1$ it coincides with the direct reading, up to the translational term. The composition therefore adds no information to the direct reading: it changes only the weight of shape relative to size.

\minisection{Shortened shape differences call for $k>1$.}
Suppose that the estimator recovers size, $\hat S_i=S_i$, but shortens shape differences by a common factor $\lambda\in(0,1]$, so that $\hat d_P(i,j)=\lambda\,\mathrm{SR}_{ij}$. Estimators that shrink toward a mean behave in this way. A prior on the coefficients pulls each fitted identity toward the model mean, which shortens the differences between fitted shapes. Centroid size is a single statistic constrained by the whole surface, and it is little affected. Let $\mathrm{FR}'_{ij}$ be FR without its translational term, and let $\rho_{ij}=S_iS_j\,\mathrm{SR}_{ij}^2/\mathrm{FR}'^{2}_{ij}\in[0,1]$ be the share of shape in it. Then
\begin{equation}
 \hat d_1(i,j)=\mathrm{FR}'_{ij}\sqrt{1-(1-\lambda^2)\rho_{ij}},\qquad \hat d_{1/\lambda}(i,j)=\mathrm{FR}'_{ij}.
\end{equation}
The direct reading underestimates FR, and more so for pairs that differ in shape rather than in size. The composition with $k=1/\lambda$ removes the error for every pair.

Our calibration rule estimates $1/\lambda$ without using the test data: it matches the median of $k\hat d_P$ to the median SR on held-out synthetic pairs. It gives $k=1.569$ for the GNM fit and $1.513$ for the FLAME fit. The fits therefore shorten shape differences to about two thirds of their true length ($\lambda\approx0.64$ and $0.66$).

Three measurements on Ava-256 support the assumptions of this model. First, the translational term is negligible: it is about 1\% of FR$^2$ for the fits, and the composition with $k=1$ reproduces the Spearman correlation of the direct reading. Second, the fits recover size: the median ratio of fitted to true size is within 4\% of one. Third, shape carries most of FR: its median share of FR$^2$ is about 0.80, against 0.17 for size.

The three facts together explain the gain. The fits are accurate on the smaller term and shortened on the larger one, and $k$ corrects the larger one.

\minisection{The gain in ranking is not a rescaling.}
A global rescaling cannot improve a ranking; the composition can. Spearman correlation does not change under any strictly increasing transformation applied to all distances. No calibration of the direct reading, such as $\alpha\hat d_1$, can therefore change its rank agreement with FR.

The composition acts pair by pair. When the share of shape $\rho_{ij}$ varies across pairs, $\hat d_k$ with $k\neq1$ is not a monotone function of $\hat d_1$: two pairs with equal $\hat d_1$ but different shares of shape receive different $\hat d_k$. Under the model above, $\hat d_{1/\lambda}$ orders pairs as $\mathrm{FR}'$, whereas $\hat d_1$ orders them as $\mathrm{FR}'\sqrt{1-(1-\lambda^2)\rho}$. A gain in Spearman correlation is therefore a gain from reweighting size against shape, not from calibration.

\minisection{In millimeters, the composition beats a rescaling.}
A rescaling corrects the error on average; the composition corrects it for every pair. The relative error of a rescaled direct reading is $\alpha\sqrt{1-(1-\lambda^2)\rho_{ij}}-1$, which vanishes for all pairs only if $\rho_{ij}$ is constant. A rescaling can thus remove the median bias, but not the part of the error that depends on the share of shape, which differs between pairs. Under the same model, the composed reading has no error for any pair.

The data agree. On Ava-256 we rescale the direct reading by a constant $\alpha$, calibrated with the same rule as $k$ on the same held-out synthetic pairs. The composition is closer to FR than the rescaling for both fits, by 0.28\,mm for GNM and 0.15\,mm for FLAME in paired absolute error, with intervals below zero (Tab.~\ref{supp:tab:compmech}).

The table also lists NoW and ULRSSM, with their direct reading only. Their distances are a registration residual and a distance after the pairwise map, and they have no size term to compose. NoW underestimates FR and ULRSSM overestimates it.

\minisection{How well the explanation fits the data.}
The explanation predicts what we observe on Ava-256 to within about 0.02. It is still an approximation, because its two simplifications do not hold exactly: the fits do not recover size exactly, and they do not shorten every shape difference by the same factor.

We test it as a prediction. From the sizes that the fits recover and from how much they shorten shape, the model says how far below FR a distance should fall. We write this as the ratio of the distance to FR, and compare it with the measured ratio.

\begin{center}
\scriptsize
\begin{tabular}{@{}lcc@{}}
\toprule
Ratio to FR on Ava-256 & predicted & observed\\
\midrule
GNM fit, composed & 0.889 & 0.903 [0.873, 0.933]\\
FLAME fit, composed & 0.841 & 0.857 [0.828, 0.885]\\
GNM fit, $k=1$ & 0.667 & 0.674\\
FLAME fit, $k=1$ & 0.628 & 0.646\\
\bottomrule
\end{tabular}
\end{center}

Three facts explain why the composed fits still fall below FR (Tab.~\ref{supp:tab:compmech}).

First, the fitted sizes are noisy. In median they match the true sizes, but the individual values scatter around them. This scatter adds to the size term. A prediction that uses only the regression slope of the sizes, and ignores the scatter, is 0.06--0.08 too low.

Second, real faces are shortened more than synthetic ones. On the synthetic pairs used for calibration, the fits return about 0.64--0.66 of each shape difference, and $k$ is set to undo this. On Ava-256 they return only 0.540 and 0.554. After multiplication by $k$, shape is therefore still at about 0.85 of its true length (0.80 for rigid ICP). This is why the composed fits remain below FR, by 0.59 and 0.89\,mm.

Third, one constant cannot suit every face. The shortening depends on the generator: for the GNM fit, the calibration rule gives 0.56 on BFM pairs, 0.75 on ICT pairs and 0.62 on GNM pairs. Ava-256 behaves like BFM, the most shortened of the three (0.558 and 0.573 for the two fits). The cause is the prior of a morphable model. It shrinks some directions of variation more than others, and it cannot represent variation outside the model. A single $k$ therefore corrects the shortening only on average. The error that remains is larger when the shortening varies more from face to face, and when size is estimated less accurately.

\minisection{Rigid ICP and FORMA.}
The same reasoning applies to rigid ICP, with its own constant ($k=1.708$). Its shape term is the residual after registration, not a distance between corresponding points. Points can slide along the surface at no cost, so the residual underestimates shape differences, as the fits do. Its size is measured on the whole input mesh, which is larger than the FR region by 12\% in median, and no constant can correct this. Even so, composed rigid ICP has the lowest millimeter error on Ava-256, 0.82\,mm, just below FORMA-Open and well below rescaled ICP.

FORMA predicts size and shape separately, so it has the composed form by design, with $c$ in the role of $k$, and it shows the same picture as the fits (Tab.~\ref{supp:tab:compmech}). With $c=1$ its distances exceed FR by several millimeters. With the calibrated $c$ the median error is about 1\,mm. A small downward bias remains, because $c\,d_P$ is still below SR. The constant is calibrated on synthetic pairs, never on evaluation data.

\begin{figure*}[tp]
  \centering
  \includegraphics[width=\textwidth]{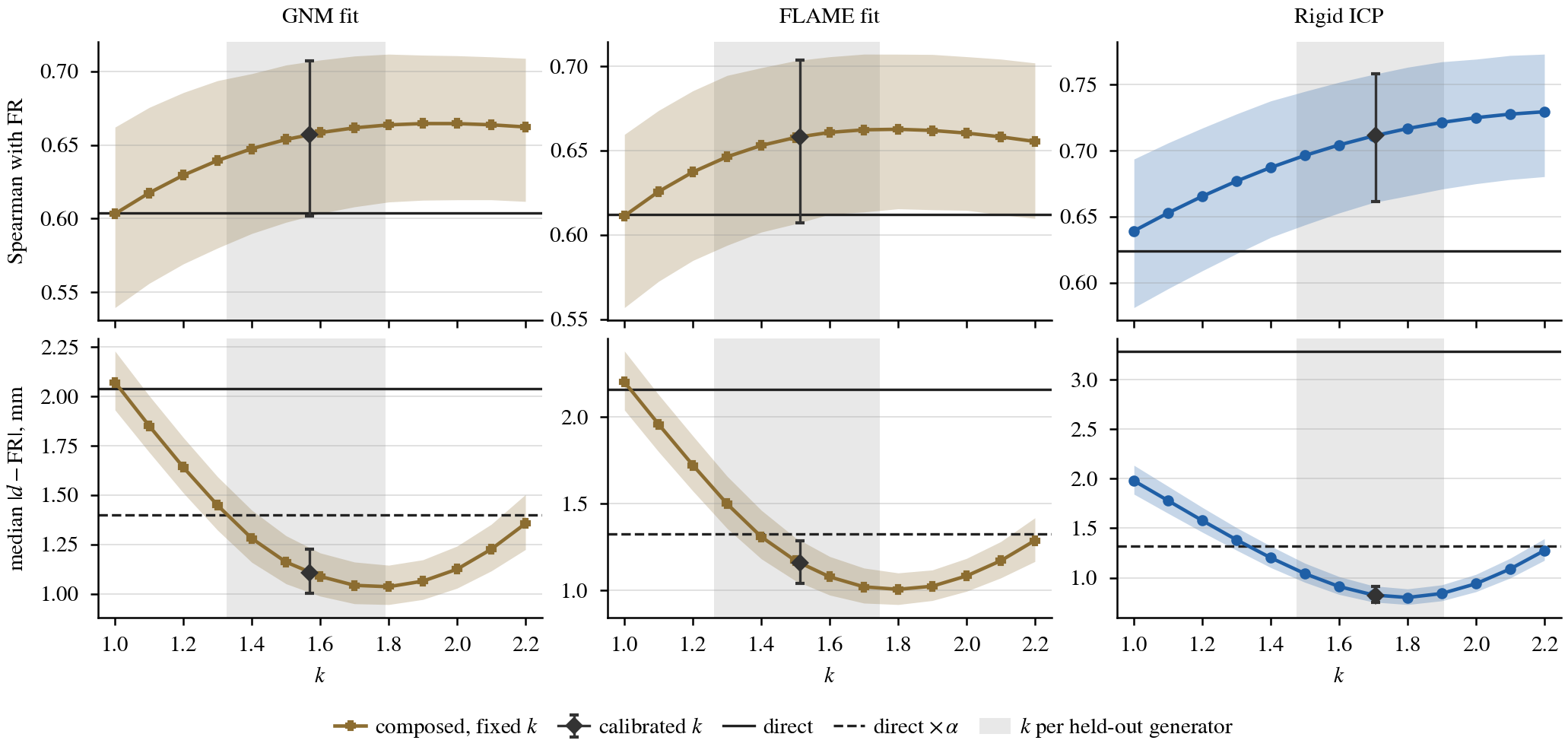}
  \caption{\textbf{Sensitivity of the composition to $k$} on Ava-256 (post hoc). Spearman with FR (top) and median $|d-\mathrm{FR}|$ (bottom) for fixed $k$, with 95\% subject-bootstrap bands. Diamond: calibrated $k$. Solid line: direct reading. Dashed line: direct reading rescaled by the global $\alpha$. Grey band: $k$ calibrated on each held-out generator separately.}
  \label{supp:fig:ksens}
\end{figure*}

\minisection{Sensitivity to $k$.}
The gain does not depend on the exact value of $k$ (Fig.~\ref{supp:fig:ksens}; paired 95\% subject-bootstrap intervals). On Ava-256, we replace the calibrated $k$ with fixed values. For both fits, the composed reading correlates better with FR than the direct reading, and has a lower median $|d-\mathrm{FR}|$, for every $k$ from 1.1 to 2.2. For rigid ICP the same holds from 1.3 for the correlation and from 1.0 for the error.

This range covers the values that calibration can plausibly give. Calibrating on each held-out generator separately gives $k$ between 1.33 and 1.79 for the GNM fit, between 1.26 and 1.75 for the FLAME fit, and between 1.48 and 1.91 for rigid ICP.

The composition also keeps its advantage over a rescaling when $k$ comes from a single generator. Three methods and three generators give nine cases. Against the rescaling by the global $\alpha$, the composition has a lower median error in seven of them; the FLAME fit with the ICT value is the only case where it is higher (\pd{+0.26}{+0.15}{+0.37}\,mm). Against a rescaling whose $\alpha$ is calibrated on the same generator, it is lower in six cases, by 0.19--1.70\,mm, and not resolved in the other three.

\minisection{Recognition without FR.}
The composition also helps the fits on a task that does not use FR. We test identity recognition on raw FaMoS scans (15 subjects, 150 scans), with the constant calibrated on held-out synthetic pairs and no recalibration (Tab.~\ref{supp:tab:famos_comp}).

For both fits, the composition raises mAP: by +0.025 [0.002, 0.049] for GNM and by +0.032 [0.013, 0.052] for FLAME. Rank-1 also rises, with intervals that reach zero.

Verification AUC does not change for any of the three methods. The paired differences range from $-$0.002 to +0.003, and all intervals include zero.

Rigid ICP is the exception. Its mAP decreases ($-$0.031 [$-$0.046, $-$0.016]) and its rank-1 is unchanged. Outside FR, the composition therefore helps the fits, but not every method.

\begin{table*}[tp]
  \centering
  \scriptsize
  \caption{\textbf{Composition on raw FaMoS recognition} (15 subjects, 150 scans, 11{,}175 pairs). The composition uses the $k$ calibrated on held-out synthetic pairs, without recalibration. $\Delta$: paired difference from the direct reading, with 95\% subject-bootstrap interval. $^\dagger$Refined fit; fit region chosen on the evaluated scans.}
  \label{supp:tab:famos_comp}
  \setlength{\tabcolsep}{2pt}
  \begin{tabular*}{\textwidth}{@{}l@{\extracolsep{\fill}}cccccc@{}}
  \toprule
  Distance & AUC & $\Delta$ & Rank-1 & $\Delta$ & mAP & $\Delta$ \\
  \midrule
  GNM fit$^\dagger$, direct & 0.917 & -- & 0.953 & -- & 0.815 & -- \\
  \quad composed, $k{=}1.569$ & 0.914 & \ci{$-$0.002}{$-$0.016}{0.014} & 0.960 & \ci{+0.007}{0.000}{0.020} & 0.840 & \ci{+0.025}{0.002}{0.049} \\
  FLAME 2023 fit$^\dagger$, direct & 0.880 & -- & 0.900 & -- & 0.739 & -- \\
  \quad composed, $k{=}1.513$ & 0.883 & \ci{+0.003}{$-$0.010}{0.019} & 0.927 & \ci{+0.027}{0.000}{0.053} & 0.771 & \ci{+0.032}{0.013}{0.052} \\
  Rigid ICP, direct & 0.895 & -- & 0.947 & -- & 0.822 & -- \\
  \quad composed, $k{=}1.708$ & 0.893 & \ci{$-$0.002}{$-$0.024}{0.017} & 0.947 & \ci{0.000}{$-$0.040}{0.040} & 0.791 & \ci{$-$0.031}{$-$0.046}{$-$0.016} \\
  \bottomrule
  \end{tabular*}
\end{table*}

\begin{table*}[tp]
  \centering
  \scriptsize
  \caption{\textbf{Direct reading, rescaling and composition} on Ava-256 (200 subjects). Top: agreement with FR of the direct reading, of the direct reading rescaled by $\alpha$ (its Spearman correlation equals that of the direct reading by construction), and of the composition with $k=1$ and with the calibrated $k$; for FORMA, $d_F$ with $c=1$ and with the calibrated $c$. Bottom: fitted against true centroid size (median ratio, regression slope, RMS ratio of pairwise size differences, which includes noise) and attenuation of shape (median $\hat d_P$ over median SR), compared with $1/k$ on the held-out synthetic pairs. For FORMA, $d_P$ is not in the units of SR, so the informative column is $c\,d_P/\mathrm{SR}$; $1/c$ is computed on the held-out pairs used to calibrate $c$ (297{,}000 for FORMA-Compact and FORMA-DGCNN, 17{,}808 for FORMA-Full, 7{,}474 for FORMA-Open and FORMA-DGCNN-Open). 95\% subject-bootstrap intervals. Colors rank the rows within each column (bias by magnitude); bold: best per column. --: not applicable (a direct reading has no constant; NoW and ULRSSM have no size term to compose). $^\dagger$Refined fit, canonical reading. $^{\mathrm{ind}}$Compact recipe with a DGCNN encoder, mean of three seeds. $^\ddagger$Rigid ICP has no fit: its size is the centroid size of the whole input mesh, compared with that of the FR region.}
  \label{supp:tab:compmech}
  \setlength{\tabcolsep}{3pt}
  \begin{tabular*}{\textwidth}{@{}ll@{\extracolsep{\fill}}ccccc@{}}
  \toprule
  Method & Reading & Constant & Spearman FR $\uparrow$ & $|d-\mathrm{FR}|$, mm $\downarrow$ & Bias, mm & CCC $\uparrow$ \\
  \midrule
\multicolumn{7}{@{}l}{\ours{FORMA}\,\oursbadge}\\
  \ours{Compact} s1 & $c{=}1$ & $c{=}1$ & \cellcolor{accentred!44}\ci{0.582}{0.516}{0.644} & \cellcolor{accentred!44}\ci{6.12}{5.72}{6.60} & \cellcolor{accentred!44}\ci{+6.12}{+5.72}{+6.60} & \cellcolor{accentred!38}\ci{0.131}{0.095}{0.172} \\
  \ours{Compact} s1 & calibrated $c$ & $c{=}0.405$ & \cellcolor{accentblue!33}\ci{0.641}{0.580}{0.702} & \cellcolor{accentblue!49}\ci{1.06}{0.94}{1.19} & \cellcolor{accentblue!49}\ci{$-$0.47}{$-$0.66}{$-$0.26} & \cellcolor{accentblue!41}\ci{0.622}{0.527}{0.686} \\
  \ours{Full} & $c{=}1$ & $c{=}1$ & \cellcolor{accentblue!45}\ci{0.660}{0.606}{0.706} & \cellcolor{accentred!41}\ci{5.54}{5.27}{5.86} & \cellcolor{accentred!41}\ci{+5.54}{+5.27}{+5.86} & \cellcolor{accentred!35}\ci{0.164}{0.122}{0.208} \\
  \ours{Full} & calibrated $c$ & $c{=}0.426$ & \cellcolor{accentblue!56}\ci{\textbf{0.735}}{0.690}{0.775} & \cellcolor{accentblue!52}\ci{0.87}{0.78}{0.96} & \cellcolor{accentblue!41}\ci{$-$0.57}{$-$0.72}{$-$0.41} & \cellcolor{accentblue!56}\ci{0.724}{0.646}{0.782} \\
  \ours{Open} & $c{=}1$ & $c{=}1$ & \cellcolor{accentred!47}\ci{0.571}{0.505}{0.630} & \cellcolor{accentred!50}\ci{12.48}{11.90}{13.10} & \cellcolor{accentred!50}\ci{+12.48}{+11.90}{+13.10} & \cellcolor{accentred!50}\ci{0.053}{0.038}{0.071} \\
  \ours{Open} & calibrated $c$ & $c{=}0.269$ & \cellcolor{accentblue!56}\ci{\textbf{0.735}}{0.687}{0.775} & \cellcolor{accentblue!56}\ci{0.86}{0.78}{0.95} & \cellcolor{accentblue!52}\ci{$-$0.41}{$-$0.57}{$-$0.25} & \cellcolor{accentblue!60}\ci{\textbf{0.736}}{0.671}{0.790} \\
  \ours{DGCNN}$^{\mathrm{ind}}$ & $c{=}1$ & $c{=}1$ & \cellcolor{accentred!41}\ci{0.599}{0.536}{0.657} & \cellcolor{accentred!38}\ci{4.52}{4.18}{4.93} & \cellcolor{accentred!38}\ci{+4.52}{+4.18}{+4.93} & \cellcolor{accentred!32}\ci{0.189}{0.139}{0.243} \\
  \ours{DGCNN}$^{\mathrm{ind}}$ & calibrated $c$ & $c{=}0.457$--$0.464$ & \cellcolor{accentblue!26}\ci{0.634}{0.575}{0.689} & \cellcolor{accentblue!37}\ci{1.12}{1.01}{1.24} & \cellcolor{accentblue!45}\ci{$-$0.55}{$-$0.74}{$-$0.33} & \cellcolor{accentblue!37}\ci{0.609}{0.521}{0.664} \\
  \ours{DGCNN-Open} & $c{=}1$ & $c{=}1$ & \cellcolor{accentred!20}\ci{0.618}{0.554}{0.672} & \cellcolor{accentred!47}\ci{8.54}{8.11}{9.00} & \cellcolor{accentred!47}\ci{+8.54}{+8.11}{+9.00} & \cellcolor{accentred!44}\ci{0.087}{0.066}{0.112} \\
  \ours{DGCNN-Open} & calibrated $c$ & $c{=}0.310$ & \cellcolor{accentblue!56}\ci{\textbf{0.735}}{0.686}{0.775} & \cellcolor{accentblue!45}\ci{1.08}{0.98}{1.19} & \cellcolor{accentblue!27}\ci{$-$0.89}{$-$1.04}{$-$0.73} & \cellcolor{accentblue!49}\ci{0.682}{0.595}{0.752} \\
  GNM fit$^\dagger$ & direct & -- & \cellcolor{accentred!34}\ci{0.604}{0.540}{0.662} & \cellcolor{accentred!20}\ci{2.04}{1.90}{2.20} & \cellcolor{accentred!20}\ci{$-$1.97}{$-$2.15}{$-$1.81} & \cellcolor{accentblue!18}\ci{0.451}{0.338}{0.552} \\
  GNM fit$^\dagger$ & direct $\times\alpha$ & $\alpha{=}1.378$ & \cellcolor{accentred!34}\ci{0.604}{0.540}{0.662} & \cellcolor{accentblue!22}\ci{1.40}{1.28}{1.54} & \cellcolor{accentblue!56}\ci{$-$0.39}{$-$0.62}{$-$0.16} & \cellcolor{accentblue!31}\ci{0.583}{0.494}{0.645} \\
  GNM fit$^\dagger$ & $k{=}1$ & $k{=}1$ & \cellcolor{accentred!38}\ci{0.603}{0.539}{0.662} & \cellcolor{accentred!23}\ci{2.07}{1.93}{2.23} & \cellcolor{accentred!23}\ci{$-$2.01}{$-$2.19}{$-$1.85} & \cellcolor{accentred!17}\ci{0.445}{0.333}{0.546} \\
  GNM fit$^\dagger$ & composed & $k{=}1.569$ & \cellcolor{accentblue!37}\ci{0.657}{0.602}{0.707} & \cellcolor{accentblue!41}\ci{1.11}{1.00}{1.23} & \cellcolor{accentblue!37}\ci{$-$0.59}{$-$0.78}{$-$0.41} & \cellcolor{accentblue!45}\ci{0.649}{0.550}{0.722} \\
  FLAME fit$^\dagger$ & direct & -- & \cellcolor{accentred!25}\ci{0.612}{0.557}{0.662} & \cellcolor{accentred!26}\ci{2.16}{2.00}{2.34} & \cellcolor{accentred!26}\ci{$-$2.15}{$-$2.33}{$-$1.98} & \cellcolor{accentred!26}\ci{0.359}{0.293}{0.419} \\
  FLAME fit$^\dagger$ & direct $\times\alpha$ & $\alpha{=}1.363$ & \cellcolor{accentred!25}\ci{0.612}{0.557}{0.662} & \cellcolor{accentblue!27}\ci{1.32}{1.21}{1.45} & \cellcolor{accentblue!33}\ci{$-$0.68}{$-$0.89}{$-$0.48} & \cellcolor{accentblue!31}\ci{0.583}{0.509}{0.644} \\
  FLAME fit$^\dagger$ & $k{=}1$ & $k{=}1$ & \cellcolor{accentred!29}\ci{0.611}{0.557}{0.660} & \cellcolor{accentred!29}\ci{2.20}{2.04}{2.38} & \cellcolor{accentred!29}\ci{$-$2.19}{$-$2.37}{$-$2.02} & \cellcolor{accentred!29}\ci{0.350}{0.284}{0.409} \\
  FLAME fit$^\dagger$ & composed & $k{=}1.513$ & \cellcolor{accentblue!41}\ci{0.658}{0.607}{0.704} & \cellcolor{accentblue!33}\ci{1.16}{1.04}{1.29} & \cellcolor{accentblue!27}\ci{$-$0.89}{$-$1.08}{$-$0.71} & \cellcolor{accentblue!26}\ci{0.576}{0.507}{0.634} \\
  Rigid ICP & direct & -- & \cellcolor{accentblue!18}\ci{0.624}{0.564}{0.673} & \cellcolor{accentred!32}\ci{3.29}{3.10}{3.50} & \cellcolor{accentred!32}\ci{$-$3.29}{$-$3.50}{$-$3.10} & \cellcolor{accentred!41}\ci{0.105}{0.078}{0.136} \\
  Rigid ICP & direct $\times\alpha$ & $\alpha{=}1.621$ & \cellcolor{accentblue!18}\ci{0.624}{0.564}{0.673} & \cellcolor{accentblue!27}\ci{1.32}{1.17}{1.50} & \cellcolor{accentblue!22}\ci{$-$1.30}{$-$1.48}{$-$1.13} & \cellcolor{accentred!20}\ci{0.381}{0.298}{0.461} \\
  Rigid ICP & $k{=}1$ & $k{=}1$ & \cellcolor{accentblue!29}\ci{0.639}{0.581}{0.694} & \cellcolor{accentred!17}\ci{1.98}{1.84}{2.13} & \cellcolor{accentred!17}\ci{$-$1.83}{$-$2.02}{$-$1.64} & \cellcolor{accentblue!22}\ci{0.524}{0.405}{0.603} \\
  Rigid ICP & composed & $k{=}1.708$ & \cellcolor{accentblue!49}\ci{0.712}{0.661}{0.758} & \cellcolor{accentblue!60}\ci{\textbf{0.82}}{0.75}{0.91} & \cellcolor{accentblue!60}\ci{\textbf{$-$0.13}}{$-$0.27}{+0.03} & \cellcolor{accentblue!52}\ci{0.695}{0.632}{0.746} \\
  NoW metrical & direct & -- & \cellcolor{accentblue!18}\ci{0.624}{0.578}{0.667} & \cellcolor{accentred!35}\ci{4.15}{3.96}{4.38} & \cellcolor{accentred!35}\ci{$-$4.15}{$-$4.38}{$-$3.96} & \cellcolor{accentred!47}\ci{0.056}{0.047}{0.064} \\
  ULRSSM, pairwise map & direct & -- & \cellcolor{accentred!50}\ci{0.479}{0.425}{0.531} & \cellcolor{accentblue!18}\ci{1.80}{1.61}{2.04} & \cellcolor{accentblue!18}\ci{+1.44}{+1.13}{+1.81} & \cellcolor{accentred!23}\ci{0.373}{0.290}{0.438} \\
  \bottomrule
  \end{tabular*}

  \vspace{4pt}
  \begin{tabular*}{\textwidth}{@{}l@{\extracolsep{\fill}}cccccc@{}}
  \toprule
  Method & $\hat S/S$ & Slope $\hat S\sim S$ & RMS ratio $\Delta\hat S/\Delta S$ & $\hat d_P/\mathrm{SR}$ & $k\hat d_P/\mathrm{SR}$ ($c\,d_P$ for FORMA) & $1/k$, $1/c$ (held-out) \\
  \midrule
  \ours{Compact} s1 & \ci{0.955}{0.950}{0.961} & \ci{0.839}{0.701}{0.979} & \ci{1.115}{0.976}{1.265} & \ci{2.302}{2.234}{2.380} & 0.933 & 2.468 \\
  \ours{Full} & \ci{0.995}{0.992}{0.998} & \ci{0.919}{0.840}{1.003} & \ci{1.057}{0.975}{1.155} & \ci{2.087}{2.038}{2.131} & 0.889 & 2.348 \\
  \ours{Open} & \ci{0.995}{0.992}{0.998} & \ci{0.939}{0.877}{1.011} & \ci{1.051}{0.988}{1.124} & \ci{3.382}{3.292}{3.472} & 0.908 & 3.723 \\
  \ours{DGCNN}$^{\mathrm{ind}}$ & \ci{0.961}{0.956}{0.966} & \ci{0.855}{0.717}{0.995} & \ci{1.154}{1.003}{1.329} & \ci{1.966}{1.907}{2.029} & 0.906 & 2.171 \\
  \ours{DGCNN-Open} & \ci{0.985}{0.981}{0.989} & \ci{0.916}{0.840}{0.997} & \ci{1.046}{0.959}{1.140} & \ci{2.688}{2.613}{2.761} & 0.834 & 3.224 \\
  GNM fit$^\dagger$ & \ci{0.975}{0.970}{0.981} & \ci{0.849}{0.743}{0.953} & \ci{1.119}{1.021}{1.225} & \ci{0.540}{0.525}{0.557} & 0.847 & 0.637 \\
  FLAME fit$^\dagger$ & \ci{0.963}{0.959}{0.968} & \ci{0.713}{0.629}{0.796} & \ci{0.958}{0.886}{1.044} & \ci{0.554}{0.538}{0.572} & 0.838 & 0.661 \\
  Rigid ICP$^\ddagger$ & \ci{1.117}{1.114}{1.122} & \ci{1.142}{1.028}{1.272} & \ci{1.321}{1.176}{1.484} & \ci{0.471}{0.461}{0.480} & 0.804 & 0.586 \\
  \bottomrule
  \end{tabular*}
\end{table*}

\section{Sensitivity of the references to canonical alignment}
\label{supp:sec:gtalign}
The two main findings do not depend on how the references are aligned. FR and SR rest on one operational choice: how each identity is aligned to the mean configuration. We change that choice in 18 ways, add a reference that needs no alignment, and repeat the main comparisons (Tabs.~\ref{supp:tab:gtalign} and~\ref{supp:tab:gtalign_keys}).

On HIFI3D and FaceScape, both findings hold in every variant. Removing size lowers the agreement of rigid ICP with FR. FORMA-Full and FORMA-Open agree with FR more than rigid ICP does.

Two results depend more on the alignment: the comparison between FORMA-Compact and rigid ICP, and the values on FaceVerse and FaMoS.

\begin{table*}[tp]
  \centering
  \scriptsize
  \caption{\textbf{Sensitivity of the references to canonical alignment} (post hoc). Left: Spearman correlation between the distances of each variant and those of the reference, over the pairs of the 100 evaluated identities. Right: Kendall $\tau$ between the method rankings obtained with the reference and with the variant (29 methods for FR, 26 for SR). EDM: alignment-free reference (EDM$_F$ against FR, size-normalized EDM$_S$ against SR). Point estimates. Shading: values below 0.95, darker for lower values. GPA mean without X: generalized Procrustes mean of the domain means, leaving out domain X. HI: HIFI3D; FS: FaceScape; FV: FaceVerse; FVn: neutral FaceVerse, which shares the FaceVerse reference.}
  \label{supp:tab:gtalign}
  \setlength{\tabcolsep}{3pt}
\begin{tabular}{@{}lcccccccccccccc@{}}
\toprule
 & \multicolumn{6}{c}{Spearman, variant vs.\ reference} & \multicolumn{8}{c}{Kendall $\tau$ of the method ranking} \\
\cmidrule(lr){2-7}\cmidrule(lr){8-15}
 & \multicolumn{3}{c}{FR} & \multicolumn{3}{c}{SR} & \multicolumn{4}{c}{FR} & \multicolumn{4}{c}{SR} \\
\cmidrule(lr){2-4}\cmidrule(lr){5-7}\cmidrule(lr){8-11}\cmidrule(lr){12-15}
Variant & HI & FS & FV & HI & FS & FV & HI & FS & FV & FVn & HI & FS & FV & FVn \\
\midrule
\multicolumn{15}{@{}l}{\textsc{alignment target $\mu$}} \\
\quad GNM Head mean & 0.998 & 0.997 & 0.999 & 0.998 & 0.998 & 1.000 & 0.980 & 0.995 & 0.961 & 0.995 & 1.000 & 1.000 & 1.000 & 0.994 \\
\quad FLAME 2023 Open template & 0.991 & 0.995 & 0.998 & 0.991 & 0.998 & 0.999 & 0.980 & 0.995 & 0.956 & 0.990 & 0.994 & 1.000 & 0.975 & 0.988 \\
\quad GPA mean without FLAME & 1.000 & 0.999 & 1.000 & 1.000 & 1.000 & 1.000 & 0.985 & 0.995 & 0.995 & 1.000 & 1.000 & 1.000 & 1.000 & 1.000 \\
\quad GPA mean without BFM & 1.000 & 0.967 & 1.000 & 1.000 & 0.978 & 1.000 & 0.995 & 0.966 & 0.990 & 1.000 & 1.000 & 0.957 & 1.000 & 0.994 \\
\quad GPA mean without ICT & 1.000 & 0.999 & 1.000 & 1.000 & 0.999 & 1.000 & 0.995 & 0.995 & 0.995 & 1.000 & 1.000 & 1.000 & 1.000 & 1.000 \\
\quad GPA mean without GNM & 1.000 & 1.000 & 1.000 & 1.000 & 1.000 & 1.000 & 1.000 & 1.000 & 0.995 & 1.000 & 1.000 & 0.994 & 1.000 & 1.000 \\
\quad GPA mean without FaceScape & 0.999 & 0.999 & 0.999 & 0.999 & 1.000 & 1.000 & 0.985 & 1.000 & 0.980 & 0.995 & 1.000 & 1.000 & 1.000 & 0.988 \\
\quad FaMoS neutral mean & 0.987 & 0.996 & 0.998 & 0.987 & 0.998 & 1.000 & 0.975 & 1.000 & 0.956 & 0.995 & 0.982 & 1.000 & 0.982 & 0.994 \\
\quad FaMoS mean, all frames & 0.978 & 0.992 & 0.995 & 0.980 & 0.997 & 0.999 & 0.975 & 0.990 & 0.951 & 0.995 & 0.982 & 1.000 & 1.000 & 0.994 \\
\midrule
\multicolumn{15}{@{}l}{\textsc{region}} \\
\quad Inner face, fit and distances & \cellcolor{accentred!13}0.936 & \cellcolor{accentred!19}0.872 & \cellcolor{accentred!32}0.726 & \cellcolor{accentred!16}0.908 & \cellcolor{accentred!19}0.874 & \cellcolor{accentred!31}0.737 & \cellcolor{accentred!18}0.882 & \cellcolor{accentred!28}0.773 & \cellcolor{accentred!33}0.719 & \cellcolor{accentred!34}0.709 & \cellcolor{accentred!14}0.926 & \cellcolor{accentred!20}0.865 & \cellcolor{accentred!30}0.748 & \cellcolor{accentred!26}0.791 \\
\quad Inner face, distances only & \cellcolor{accentred!13}0.934 & \cellcolor{accentred!17}0.891 & \cellcolor{accentred!30}0.747 & \cellcolor{accentred!15}0.914 & \cellcolor{accentred!18}0.880 & \cellcolor{accentred!31}0.742 & \cellcolor{accentred!22}0.837 & \cellcolor{accentred!26}0.798 & \cellcolor{accentred!31}0.744 & \cellcolor{accentred!32}0.729 & \cellcolor{accentred!16}0.908 & \cellcolor{accentred!21}0.852 & \cellcolor{accentred!30}0.754 & \cellcolor{accentred!26}0.791 \\
\quad 80\% (patch removed), a & 0.990 & \cellcolor{accentred!12}0.949 & 0.977 & 0.986 & 0.959 & 0.978 & 0.980 & 0.990 & 0.961 & 0.970 & 1.000 & 0.975 & 0.963 & 0.969 \\
\quad 80\% (patch removed), b & 0.996 & 0.974 & 0.995 & 0.994 & 0.979 & 0.994 & 0.980 & 0.980 & 0.951 & 0.990 & 1.000 & 0.975 & 0.975 & 0.982 \\
\quad 80\% (patch removed), c & 0.986 & \cellcolor{accentred!15}0.921 & \cellcolor{accentred!13}0.936 & 0.973 & \cellcolor{accentred!14}0.927 & \cellcolor{accentred!14}0.933 & 0.956 & 0.961 & \cellcolor{accentred!19}0.877 & \cellcolor{accentred!15}0.921 & 0.982 & 0.969 & \cellcolor{accentred!22}0.834 & \cellcolor{accentred!18}0.889 \\
\midrule
\multicolumn{15}{@{}l}{\textsc{point weights}} \\
\quad Uniform & \cellcolor{accentred!13}0.939 & \cellcolor{accentred!19}0.874 & \cellcolor{accentred!31}0.741 & \cellcolor{accentred!15}0.913 & \cellcolor{accentred!18}0.884 & \cellcolor{accentred!29}0.757 & 0.951 & \cellcolor{accentred!26}0.793 & \cellcolor{accentred!29}0.759 & \cellcolor{accentred!37}0.670 & \cellcolor{accentred!15}0.914 & \cellcolor{accentred!24}0.822 & \cellcolor{accentred!29}0.766 & \cellcolor{accentred!30}0.754 \\
\midrule
\multicolumn{15}{@{}l}{\textsc{rigid fit}} \\
\quad Least squares & 0.980 & 0.993 & 0.993 & 0.979 & 0.996 & 0.997 & 0.975 & 0.995 & \cellcolor{accentred!12}0.946 & 0.995 & 0.988 & 0.988 & 0.988 & 0.988 \\
\quad Least squares, 7 NoW landmarks & \cellcolor{accentred!15}0.914 & \cellcolor{accentred!25}0.806 & \cellcolor{accentred!28}0.772 & \cellcolor{accentred!20}0.860 & \cellcolor{accentred!25}0.811 & \cellcolor{accentred!24}0.818 & \cellcolor{accentred!16}0.911 & \cellcolor{accentred!22}0.837 & \cellcolor{accentred!33}0.714 & \cellcolor{accentred!34}0.704 & \cellcolor{accentred!16}0.908 & \cellcolor{accentred!21}0.846 & \cellcolor{accentred!25}0.809 & \cellcolor{accentred!26}0.791 \\
\quad Robust, fitted on inner face & 0.980 & 0.974 & 0.966 & 0.971 & 0.985 & 0.970 & 0.970 & 0.985 & \cellcolor{accentred!16}0.911 & 0.961 & 0.982 & 0.994 & \cellcolor{accentred!12}0.945 & \cellcolor{accentred!12}0.945 \\
\midrule
\multicolumn{15}{@{}l}{\textsc{alignment-free reference}} \\
\quad EDM & \cellcolor{accentred!15}0.916 & \cellcolor{accentred!22}0.836 & \cellcolor{accentred!27}0.787 & \cellcolor{accentred!18}0.882 & \cellcolor{accentred!21}0.855 & \cellcolor{accentred!25}0.806 & \cellcolor{accentred!29}0.764 & \cellcolor{accentred!34}0.704 & \cellcolor{accentred!48}0.557 & \cellcolor{accentred!50}0.532 & \cellcolor{accentred!18}0.889 & \cellcolor{accentred!16}0.908 & \cellcolor{accentred!34}0.711 & \cellcolor{accentred!28}0.778 \\
\bottomrule
\end{tabular}
  \par\smallskip{\footnotesize\raggedright Convergence check: a stricter IRLS convergence criterion for the robust rigid fit changes FR by at most 0.005\,mm; Spearman $\geq 0.9999999$.\par}
\end{table*}

\begin{table*}[tp]
  \centering
  \scriptsize
  \caption{\textbf{Main differences under the alignment variants}. Each row is a difference $a-b$ in Spearman correlation with FR (top) or SR (bottom). In each block, the first two rows give the effect of keeping size, and the other rows compare FORMA with rigid ICP. Reference: the difference under the reference alignment, with paired 95\% interval. Range: its smallest and largest value over the 18 variants. Holds: ``yes'' if, in all 18 variants, the interval stays on the same side of zero (or keeps including zero) as under the reference alignment; otherwise, the number of variants in which it does (shaded). EDM: the difference under the alignment-free reference, with 95\% interval. FORMA rows use the calibrated $d_F$ for FR and $d_P$ for SR. $^{\mathrm{in}}$Known generator or acquisition; evaluated identities are new. $^{\mathrm{ind}}$Compact recipe with a DGCNN encoder, mean of three seeds; DGCNN-Open: seed 1.}
  \label{supp:tab:gtalign_keys}
  \setlength{\tabcolsep}{0.7pt}
\begin{tabular}{@{}lcccccccc@{}}
\toprule
 & \multicolumn{4}{c}{HIFI3D} & \multicolumn{4}{c}{FaceScape} \\
\cmidrule(lr){2-5}\cmidrule(lr){6-9}
Difference & Reference & Range & Holds & EDM & Reference & Range & Holds & EDM \\
\midrule
\multicolumn{9}{@{}l}{\textsc{spearman with fr}} \\
ICP: mm $-$ size-norm. & \ci{+0.285}{+0.187}{+0.383} & [+0.221, +0.305] & yes & \ci{+0.403}{+0.300}{+0.504} & \ci{+0.038}{+0.018}{+0.058} & [+0.020, +0.041] & yes & \ci{+0.058}{+0.033}{+0.081} \\
NoW: metrical $-$ original & \ci{+0.281}{+0.194}{+0.372} & [+0.207, +0.300] & yes & \ci{+0.399}{+0.310}{+0.491} & \ci{+0.052}{+0.017}{+0.091} & [+0.017, +0.057] & \cellcolor{accentred!18}15/18 & \ci{+0.088}{+0.039}{+0.138} \\
\addlinespace
\ours{Compact} s1 $-$ ICP, mm & \ci{+0.106}{+0.062}{+0.154} & [+0.032, +0.114] & \cellcolor{accentred!18}16/18 & \ci{+0.165}{+0.122}{+0.218} & \ci{+0.207}{+0.160}{+0.257} & [+0.086, +0.236] & yes & \ci{+0.151}{+0.089}{+0.215} \\
\ours{Compact} s2 $-$ ICP, mm & \ci{+0.088}{+0.040}{+0.138} & [+0.018, +0.093] & \cellcolor{accentred!18}14/18 & \ci{+0.143}{+0.092}{+0.195} & \ci{+0.216}{+0.166}{+0.266} & [+0.085, +0.230] & yes & \ci{+0.162}{+0.096}{+0.235} \\
\ours{Full}$^{\mathrm{in}}$ $-$ ICP, mm & \ci{+0.259}{+0.215}{+0.310} & [+0.204, +0.263] & yes & \ci{+0.313}{+0.263}{+0.375} & \ci{+0.416}{+0.366}{+0.467} & [+0.261, +0.421] & yes & \ci{+0.387}{+0.330}{+0.442} \\
\ours{Open} $-$ ICP, mm & \ci{+0.116}{+0.066}{+0.165} & [+0.064, +0.127] & yes & \ci{+0.200}{+0.150}{+0.252} & \ci{+0.221}{+0.162}{+0.282} & [+0.093, +0.228] & yes & \ci{+0.246}{+0.174}{+0.315} \\
\ours{DGCNN}$^{\mathrm{ind}}$ $-$ ICP, mm & \ci{+0.070}{+0.028}{+0.114} & [+0.003, +0.077] & \cellcolor{accentred!18}14/18 & \ci{+0.131}{+0.089}{+0.180} & \ci{+0.105}{+0.061}{+0.152} & [$-$0.004, +0.127] & \cellcolor{accentred!18}14/18 & \ci{+0.096}{+0.048}{+0.151} \\
\ours{DGCNN-Open} $-$ ICP, mm & \ci{+0.163}{+0.120}{+0.213} & [+0.108, +0.167] & yes & \ci{+0.229}{+0.180}{+0.286} & \ci{+0.270}{+0.204}{+0.332} & [+0.133, +0.281] & yes & \ci{+0.276}{+0.196}{+0.354} \\
\midrule
\multicolumn{9}{@{}l}{\textsc{spearman with sr}} \\
ICP: mm $-$ size-norm. & \ci{$-$0.215}{$-$0.287}{$-$0.147} & [$-$0.217, $-$0.178] & yes & \ci{$-$0.149}{$-$0.224}{$-$0.076} & \ci{$-$0.001}{$-$0.011}{+0.009} & [$-$0.011, +0.003] & yes & \ci{+0.009}{$-$0.002}{+0.020} \\
NoW: metrical $-$ original & \ci{$-$0.190}{$-$0.252}{$-$0.132} & [$-$0.191, $-$0.155] & yes & \ci{$-$0.114}{$-$0.179}{$-$0.054} & \ci{$-$0.024}{$-$0.040}{$-$0.008} & [$-$0.046, $-$0.018] & \cellcolor{accentred!18}17/18 & \ci{$-$0.011}{$-$0.028}{+0.009} \\
\addlinespace
\ours{Compact} s1 $-$ ICP, size-norm. & \ci{+0.041}{$-$0.005}{+0.091} & [$-$0.000, +0.057] & \cellcolor{accentred!18}16/18 & \ci{+0.048}{$-$0.005}{+0.100} & \ci{+0.269}{+0.217}{+0.317} & [+0.129, +0.301] & yes & \ci{+0.258}{+0.195}{+0.321} \\
\ours{Full}$^{\mathrm{in}}$ $-$ ICP, size-norm. & \ci{+0.290}{+0.242}{+0.340} & [+0.220, +0.302] & yes & \ci{+0.334}{+0.279}{+0.392} & \ci{+0.443}{+0.395}{+0.496} & [+0.279, +0.453] & yes & \ci{+0.441}{+0.384}{+0.498} \\
\ours{Open} $-$ ICP, size-norm. & \ci{$-$0.013}{$-$0.085}{+0.051} & [$-$0.059, $-$0.002] & yes & \ci{+0.020}{$-$0.052}{+0.093} & \ci{+0.248}{+0.202}{+0.297} & [+0.133, +0.258] & yes & \ci{+0.234}{+0.177}{+0.293} \\
\ours{DGCNN}$^{\mathrm{ind}}$ $-$ ICP, size-norm. & \ci{+0.047}{+0.002}{+0.095} & [+0.003, +0.059] & \cellcolor{accentred!18}13/18 & \ci{+0.054}{+0.002}{+0.110} & \ci{+0.179}{+0.131}{+0.225} & [+0.066, +0.203] & yes & \ci{+0.176}{+0.123}{+0.229} \\
\ours{DGCNN-Open} $-$ ICP, size-norm. & \ci{+0.054}{+0.003}{+0.105} & [+0.006, +0.055] & \cellcolor{accentred!18}10/18 & \ci{+0.060}{+0.001}{+0.120} & \ci{+0.288}{+0.240}{+0.333} & [+0.174, +0.299] & yes & \ci{+0.270}{+0.212}{+0.326} \\
\bottomrule
\end{tabular}
\end{table*}

\minisection{Setup.}
Each variant changes one choice of the reference alignment and recomputes FR and SR on the same subjects. The method distances, the comparisons and the bootstrap replicates are those of Tab.~\ref{tab:main} (non-crop rows). Seventeen variants were defined before the results were computed; the variant with distances on the inner face only, the alignment-free reference and the convergence check were added later. The analysis is post hoc and does not include Ava-256.

\minisection{Variants.}
Nine variants change the alignment target and leave the area weights of $\mu$ unchanged. The targets are: the GNM Head model mean; the FLAME 2023 Open template; five means computed by generalized Procrustes analysis (GPA)~\cite{gower1975gpa} on the stored domain means of the reference space, each leaving out one of the five domains (FLAME, BFM, ICT-FaceKit, GNM Head and FaceScape, whose GPA mean is $\mu$); the mean of the neutral scans of the 80 FaMoS training subjects; and the mean of all their stored frames, expressions included. These targets lie 0.18--2.37\,mm RMS from $\mu$. Leave-one-out means that include the FLAME domain use the FLAME 2020 mean already stored in the reference space.

Five variants change the region, with weights restricted to it and renormalized. In one, alignment and distances use the inner face only (1{,}155 points, 54\% of the area; a box around the eyes and mouth). In a second, the robust fit uses the full region and the distances the inner face only. In the other three, both use 80\% of the points, after removing the 20\% nearest to a random centre (three seeds; 86--93\% of the area).

One variant replaces the area weights with uniform weights, in alignment and distances.

Three variants change the rigid fit and keep distances on the full region with area weights. The fits are: least squares instead of the robust fit; least squares on the seven NoW landmarks only, applied to the full region; and the robust fit estimated on the inner face, applied to the full region.

Two checks complete the set. The first is a reference that needs no alignment: Euclidean distance-matrix analysis (EDM) on 400 area-sampled points of the region, which compares internal distances. EDM$_F$ is compared with FR, and size-normalized EDM$_S$ with SR. The second repeats the robust fit with convergence required at the last update (at most 2{,}000 iterations).

\minisection{Results.}
The references barely change with the choice of mean mesh: correlations with the reference are at least 0.967 (Tab.~\ref{supp:tab:gtalign}). The region on which distances are measured matters more. With distances on the inner face only, correlations are 0.73--0.94.

On HIFI3D and FaceScape, the two findings keep a 95\% interval above zero in all 18 variants and with EDM (Tab.~\ref{supp:tab:gtalign_keys}). The advantage of FORMA-Compact over rigid ICP on HIFI3D is positive in every variant, and resolved in 16 of 18 for seed 1 and in 14 of 18 for seed 2. On FaMoS, which has 15 subjects, EDM places FORMA-Compact below rigid ICP.

FR and SR match the training targets of FORMA. The variants therefore measure sensitivity to the definition of the references, not external validity (Supp.~\ref{supp:sec:circular}).

\section{Ava-256 protocol}
\label{supp:sec:ava}
Of the nine pre-specified tests on Ava-256, three are confirmed, three are not, and three are unresolved because pairwise non-rigid ICP fails too often (Tab.~\ref{supp:tab:ava}). This section gives the rules behind them: the data split, the statistical procedure, the decision rules, and what changed after the protocol was fixed.

\minisection{Data and split.} We use one neutral session for each of 256 subjects. An ordering of the subject identifiers, fixed before the evaluation, assigns 56 subjects to calibration and 200 to evaluation. The evaluation subjects give 19{,}900 identity pairs. The calibration subjects support the NICP template, the fit region, the reference centroid size, the geometric landmark definitions and the few-shot head of test R6.

With the same mesh-variant code as in validation, we create six discretizations per subject: the five variants of Sec.~\ref{supp:sec:definitions} and one cropped variant, which the protocol analyzes separately. This gives 1{,}200 evaluation meshes.

\minisection{Tests.}
A test compares two distances through the difference $\Delta$ between their Spearman correlations with a reference. We resample subjects $B$ times and record the share of replicates in which the difference is not positive:
\begin{equation}
 \widehat p=\frac{1}{B}\sum_{b=1}^{B}\mathbf1\{\Delta^{(b)}\leq0\},\qquad B=1{,}000.
\end{equation}
This is a bootstrap approximation of a one-sided test in the positive direction, not a permutation probability. Its resolution is 0.001: a recorded zero means that no replicate was nonpositive, not that the probability is zero.

The nine tests are corrected with Holm's procedure, separately for each encoder seed, at a one-sided level of 0.025. Holm orders the nine values within a seed and compares the $r$th with $0.025/(10-r)$, stopping at the first non-rejection. The thresholds therefore run from 0.00278 for the smallest value to 0.025 for the largest.

The smallest thresholds are close to the resolution of the bootstrap, so decisions near them have limited Monte Carlo precision. For example, R2a has 1 and 0 nonpositive replicates out of 1{,}000 for seeds 1 and 2. The failure rules below can still override a rejection. The plotted 95\% percentile intervals are marginal, not simultaneous over the nine tests.

\minisection{Scope of the intervals.}
Subjects are the unit of resampling, and therefore of generalization. The 398{,}000 Ava-256 comparisons are dependent measurements on 200 subjects, not independent samples.

The other analyses of the paper follow the same principle. Validation and cross-template rank correlations resample identities and reuse the same replicates across methods. In the cross-template analysis, an identity drawn $n_i$ times gives its rows with identity $j$ the weight $n_i n_j$, with ranks computed as for repeated rows; rank-1 intervals keep the eligible gallery fixed and weight the query identities only.

Two kinds of interval have a narrower scope. FaMoS recognition intervals resample the 15 test people, so they describe that population. Adaptation intervals are conditional on the chosen calibration people, the fitted adaptation and the selected configuration. They do not include the uncertainty of repeating the selection of calibration subjects or the encoder training.

\begin{figure}[tp]
  \centering
  \includegraphics[width=\linewidth]{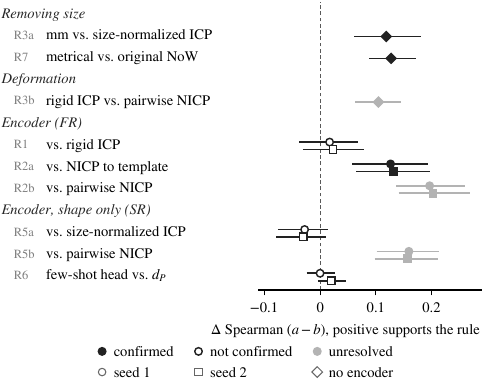}
  \caption{\textbf{Pre-specified tests on Ava-256.}
  Paired Spearman differences and 95\% subject-bootstrap intervals
  for the nine tests. ``Encoder'' is FORMA-Compact, which uses DiffusionNet and is the only model in these tests; the DGCNN encoders were tested separately (Supp.~\ref{supp:sec:training}). Filled markers: confirmed. Open markers: not
  confirmed. Grey markers: unresolved. Circles and squares: Compact
  seeds 1 and 2. Diamonds: tests that do not involve the encoder.
  Exact values: Tab.~\ref{supp:tab:ava}.}
  \label{fig:ava}
\end{figure}

\minisection{Decision rules.} Fig.~\ref{fig:ava} and Tab.~\ref{supp:tab:ava} report the nine tests and their outcomes.

\begin{table*}[tp]
  \centering
  \scriptsize
  \caption{\textbf{Pre-specified tests on Ava-256}, exact values of Fig.~\ref{fig:ava}. Paired differences $a-b$ in Spearman correlation with the indicated reference, with 95\% intervals; 200 subjects and 398{,}000 comparisons. Holm correction over the nine tests, per seed; tests that do not involve the encoder are computed once. $^\ddagger$Pairwise NICP has 9.06\% non-finite comparisons, above the 5\% threshold fixed in advance.}
  \label{supp:tab:ava}
  \setlength{\tabcolsep}{5pt}

\begin{tabular}{llccl}
\toprule
Rule & Contrast ($a-b$) & seed 1 & seed 2 & Outcome \\
\midrule
R1 (FR) & $d_F$ cal. $-$ rigid ICP, mm & \ci{+0.017}{$-$0.038}{+0.069} & \ci{+0.023}{$-$0.031}{+0.079} & not confirmed \\
R2a (FR) & $d_F$ cal. $-$ NICP to a template, mm & \ci{+0.126}{+0.057}{+0.194} & \ci{+0.133}{+0.065}{+0.197} & \textbf{confirmed} \\
R2b (FR) & $d_F$ cal. $-$ pairwise NICP, mm & \ci{+0.197}{+0.136}{+0.260} & \ci{+0.203}{+0.141}{+0.269} & unresolved$^\ddagger$ \\
R3a (FR) & rigid ICP: mm $-$ size-normalized & \multicolumn{2}{c}{\ci{+0.119}{+0.061}{+0.181}} & \textbf{confirmed} \\
R3b (FR) & size-norm.: rigid ICP $-$ pairwise NICP & \multicolumn{2}{c}{\ci{+0.105}{+0.063}{+0.145}} & unresolved$^\ddagger$ \\
R5a (SR) & $d_P$ $-$ rigid ICP, size-normalized & \ci{$-$0.028}{$-$0.076}{+0.013} & \ci{$-$0.031}{$-$0.078}{+0.011} & not confirmed \\
R5b (SR) & $d_P$ $-$ pairwise NICP, size-normalized & \ci{+0.159}{+0.101}{+0.214} & \ci{+0.157}{+0.098}{+0.211} & unresolved$^\ddagger$ \\
R6 (SR) & few-shot head $-$ $d_P$ ($k{=}56$) & \ci{$-$0.000}{$-$0.024}{+0.026} & \ci{+0.020}{$-$0.004}{+0.046} & not confirmed \\
R7 (FR) & NoW: metrical $-$ original & \multicolumn{2}{c}{\ci{+0.127}{+0.088}{+0.172}} & \textbf{confirmed} \\
\bottomrule
\end{tabular}
\end{table*}

Three rules decide the outcomes. First, a test that does not depend on the seed is confirmed only when Holm rejects in both seed families and its difference is positive. Second, failed pairwise comparisons receive the maximal distance. Third, a test is unresolved when it involves a method with more than 2\% failed meshes or 5\% non-finite comparisons.

The protocol was amended twice before the evaluation. The test on cropped meshes (R4) was moved outside the confirmatory family, and the 56 calibration subjects were allowed to support the few-shot head and the geometric landmark definitions.

\minisection{Descriptive comparisons.} Beyond the nine tests, we report differences without a verdict. They are listed in the unnumbered table below.

\begin{center}
\scriptsize
\parbox{\linewidth}{\textbf{Descriptive comparisons on Ava-256.} Differences $a-b$ in Spearman correlation with FR or SR, with paired 95\% intervals. FORMA-Compact: seed 1 (FR correlation 0.641; seed 2: 0.647). The fits are scored with their canonical reading.}\\[4pt]
\begin{tabular}{@{}lc@{}}
\toprule
Difference on Ava-256 & $\Delta$ [95\% interval]\\
\midrule
\multicolumn{2}{@{}l}{\textsc{fr, larger models against the composed fits}}\\
\ours{Full} $-$ GNM fit & \pd{+0.078}{+0.036}{+0.119}\\
\ours{Open} $-$ GNM fit & \pd{+0.078}{+0.027}{+0.125}\\
\ours{Full} $-$ FLAME fit & \pd{+0.077}{+0.031}{+0.118}\\
\ours{Open} $-$ FLAME fit & \pd{+0.077}{+0.028}{+0.124}\\
\midrule
\multicolumn{2}{@{}l}{\textsc{fr, \ours{compact} (seed 1) against each method}}\\
$-$ NoW metrical & \pd{+0.017}{-0.034}{+0.064}\\
$-$ GNM fit, composed & \pd{-0.016}{-0.069}{+0.032}\\
$-$ FLAME fit, composed & \pd{-0.017}{-0.076}{+0.037}\\
$-$ LPIPS (depth) & \pd{+0.045}{-0.002}{+0.093}\\
$-$ ULRSSM & \pd{+0.162}{+0.111}{+0.209}\\
$-$ Gromov--Wasserstein & \pd{+0.227}{+0.166}{+0.285}\\
\midrule
\multicolumn{2}{@{}l}{\textsc{sr}}\\
\ours{Compact} $d_P$ $-$ GNM fit & \pd{-0.049}{-0.099}{-0.003}\\
\bottomrule
\end{tabular}
\end{center}

Under FR, FORMA-Full and FORMA-Open exceed both composed fits, with intervals above zero. FORMA-Compact is not resolved from metrical NoW, from the two composed fits or from LPIPS on depth renders: all four intervals include zero. It is well above ULRSSM and Gromov--Wasserstein, and above the tested CLIP, DINOv2 and DreamSim features (Supp.~\ref{sec:perceptual}).

Under SR, the GNM fit exceeds the $d_P$ of FORMA-Compact. For the larger models, no difference from the declared readings of the fits is resolved.

In cost, the encoder avoids pairwise registration and stays in the range of morphable-model fitting: with DiffusionNet, it takes 1.2 and 3.0 times as long as the refined GNM and FLAME fits.

\minisection{Where the test identities were used.}
The test identities were not used to select models or to calibrate distances, with three exceptions. First, the region on which the composed fits are scored was chosen after the Ava-256 results of both readings were available (Supp.~\ref{supp:sec:competitors}, Tab.~\ref{supp:tab:fit_readings}). Second, the mean template that orients the Ava-256 inputs is built from all 256 subjects, including the test ones. This choice has little effect on the template (post hoc check): the mean of the 56 calibration subjects alone differs from it by 0.45\,mm RMS in shape and by 0.36$^\circ$ in orientation, on the face region with area weights and from the same starting capture, which is within the range of random groups of 56 subjects. The check keeps the correspondences computed with the template of all subjects. Third, on FaMoS, the fit region of the morphable models was selected by a vote over the 15 evaluated scans, so the FaMoS fit results are in-sample (Supp.~\ref{supp:sec:competitors}).

\minisection{What changed after the protocol was fixed.}
The protocol and the evaluation code were fixed before the evaluation, and the confirmatory analysis ran once. Later analyses added options to the same code, active only when selected; post hoc recomputations reproduce the confirmatory correlations to numerical precision. Every Ava-256 result obtained with the later code is post hoc or has its own pre-specification. One deviation is recorded: some protocol distances were computed on CPU nodes other than the one specified, with numerical differences below one millimeter in the validation checks. The protocol and the record of these checks are in the code repository.

\section{Complete matrix}
\label{supp:sec:matrix}
Tabs.~\ref{supp:tab:full_fr} and~\ref{supp:tab:full_sr} report every distance we evaluated, against FR and against SR, with 95\% intervals. They extend Tab.~\ref{tab:main} with neutral FaceVerse, size-only controls, other readings of the fits, generic 3D descriptors and control encoders. They use the same pairs, comparison masks and bootstrap replicates as Tab.~\ref{tab:main}, with the calibrated $d_F$ of FORMA for FR and $d_P$ for SR. This section defines their rows and symbols.

One label differs from the main paper. In Tabs.~\ref{tab:capabilities} and~\ref{tab:mm}, the column DGCNN reports FORMA-DGCNN-Open. In this supplementary material, DGCNN is the DGCNN encoder trained with the Compact recipe, and DGCNN-Open the one trained with the Open recipe.

\minisection{Row definitions.}
Two kinds of row concern size. \emph{Size alone} is $|\hat S_i-\hat S_j|$, computed from the centroid sizes of the input meshes. A \emph{composition} row applies Eq.~\ref{eq:compose} to the row above it. For rigid ICP, it combines the size-normalized distance with the input centroid sizes. For the refined fits, it uses the centroid sizes of the fitted meshes. Its constant is calibrated on the same held-out synthetic pairs as the $c$ of FORMA-Compact. Composition rows report FR only, and the SR score of a refined fit is in the row above.

The morphable-model fits appear in three forms. A \emph{standard} fit uses non-rigid ICP to fix correspondences to the model template and then estimates identity coefficients. The frozen Ava-256 run computed these fits, and we evaluated their identity meshes post hoc. A \emph{refined} fit keeps the model in the optimization loop, and its distances are computed on the resulting identity meshes. A \emph{coefficients} row reports distances between the fitted coefficients. Tab.~\ref{supp:tab:fit_ladder} shows the effect of refinement and of the composition step by step.

Two normalizations remove size. \emph{Size-normalized} distances scale each mesh to the reference centroid size of the domain. \emph{Pre-shape} distances compare unit-size configurations, as SR does. On FaMoS, the template for NICP is built post hoc from the 80 FaMoS training subjects, as for the millimeter reading.

The remaining rows are controls and other encoders. The \emph{single FR embedding} is the Compact recipe with one 256-dimensional code trained on FR, without a size head (Supp.~\ref{supp:sec:singlefr}). OpenShape and Uni3D use point clouds in the canonical frame of each domain. The FORMA-DGCNN row is the mean of three seeds with the Compact recipe. Its validation scores come from the encoder ablation; in the same rerun, DiffusionNet reached FR correlations of 0.711 on HIFI3D, 0.653 on FaceScape and 0.302 on FaceVerse (Supp.~\ref{supp:sec:training}). Its Ava-256 result is indicative, under an amendment specified in advance.

\minisection{Colors and symbols.}
Colors rank the methods within each column, from best (blue) to worst (red), and bold marks the best ranked value. In-domain cells and the oracle size are not ranked.

A cell is in-domain ($^{\mathrm{in}}$) when the generator or the acquisition setup is known and the evaluated identities are new. FaMoS needs care for two reasons. It has 15 subjects, so its intervals are wide. Its meshes are FLAME registrations, so the shared model family may favor the FLAME fit and the Open variants, which train on FLAME 2023 Open. The FaMoS cell of FORMA-Open is therefore near-domain.

The symbols are the same in both tables, and three of them mark choices made after the protocol. The symbol $^\dagger$ marks the refinement of the fits and the calibration of the encoder. Both are post hoc and were fixed before Ava-256. For the composed fits, the canonical region used to compute distances was chosen after seeing the Ava-256 results; the weight $k$ is calibrated on that region, on synthetic pairs only. On FaMoS, the fitting region was selected on the evaluated scans (Supp.~\ref{supp:sec:competitors}).

The symbol $^\P$ marks models trained after the confirmation of FORMA-Compact; their Ava-256 results are descriptive. The symbol $^\star$ marks a distance that was not declared for Ava-256. For the ULRSSM map to a template, the declared distance is its SR (0.472). For the size-normalized ULRSSM pairwise map, the undeclared SR is 0.354.

Two symbols describe the data. The symbol $^\ddagger$ marks Ava-256 comparisons that are unresolved because more than 5\% of the distances are non-finite. The symbol $^\S$ marks landmark-based protocols, whose landmarks are exact on synthetic validation data and detected on FaMoS and Ava-256.

Some rows are descriptive without carrying a symbol. The coefficient rows and the single-FR control on Ava-256, and the OpenShape and Uni3D rows, were computed post hoc.

\minisection{REALY on Ava-256.}
REALY has no result on Ava-256. The protocol checks that the mean mesh of the 56 calibration subjects is in the expected frame, by comparing it with the REALY template. The median distance was 4.74\,mm, above the 2.0\,mm limit. The protocol therefore excluded REALY from all 398{,}000 evaluation pairs, and its cells are marked n/a.

\begin{table}[tp]
  \centering
  \scriptsize
  \caption{\textbf{From standard to strengthened morphable-model fits} (Spearman with FR, $\uparrow$). Each row adds one step: refinement with the model in the loop, then the composition of Eq.~\ref{eq:compose}. FORMA-Compact (seed 1), FORMA-Open, FORMA-Full and FORMA-DGCNN-Open (seed 1) are shown with their analogous step, the calibration of $d_F$; the last three were trained after the confirmation of FORMA-Compact, and the in-domain cells of FORMA-Full (grey) are not ranked. Identity meshes are scored on the canonical FR region. Colors rank all rows within each column; bold: best per column. $^\dagger$Post hoc on validation, fixed before Ava-256; the canonical scoring of the composed fits was chosen after Ava-256. FaMoS and intervals: Tab.~\ref{supp:tab:full_fr}.}
  \label{supp:tab:fit_ladder}
  \setlength{\tabcolsep}{2pt}
  \begin{tabular*}{\linewidth}{@{\extracolsep{\fill}}lcccc@{}}
  \toprule
  Reading & HIFI3D & FaceScape & FaceVerse & Ava-256 \\
  \midrule
  \multicolumn{5}{@{}l}{\textsc{gnm head fit}} \\
  \hspace{3pt}original, coefficients & \cellcolor{accentred!29}0.619 & \cellcolor{accentred!34}0.488 & \cellcolor{accentred!34}0.220 & \cellcolor{accentred!36}0.492 \\
  \hspace{3pt}original, identity mesh & \cellcolor{accentred!34}0.609 & \cellcolor{accentred!45}0.427 & \cellcolor{accentred!40}0.213 & \cellcolor{accentred!45}0.479 \\
  \hspace{3pt}$^\dagger$refined, identity mesh & \cellcolor{accentblue!19}0.673 & \cellcolor{accentblue!30}0.687 & \cellcolor{accentred!21}0.290 & \cellcolor{accentred!23}0.604 \\
  \hspace{3pt}$^\dagger$refined, size + shape & \cellcolor{accentblue!30}0.701 & \cellcolor{accentblue!60}\textbf{0.779} & \cellcolor{accentblue!40}0.327 & \cellcolor{accentblue!31}0.657 \\
  \midrule
  \multicolumn{5}{@{}l}{\textsc{flame 2023 fit}} \\
  \hspace{3pt}original, coefficients & \cellcolor{accentred!45}0.566 & \cellcolor{accentred!50}0.385 & \cellcolor{accentred!50}0.174 & \cellcolor{accentred!50}0.448 \\
  \hspace{3pt}original, identity mesh & \cellcolor{accentred!19}0.649 & \cellcolor{accentred!40}0.446 & \cellcolor{accentred!45}0.202 & \cellcolor{accentred!41}0.491 \\
  \hspace{3pt}$^\dagger$refined, identity mesh & \cellcolor{accentblue!30}0.701 & \cellcolor{accentred!19}0.672 & \cellcolor{accentred!29}0.259 & \cellcolor{accentred!18}0.612 \\
  \hspace{3pt}$^\dagger$refined, size + shape & \cellcolor{accentblue!40}0.715 & \cellcolor{accentblue!53}0.738 & \cellcolor{accentred!21}0.290 & \cellcolor{accentblue!37}0.658 \\
  \midrule
  \multicolumn{5}{@{}l}{\ours{Compact}} \\
  \hspace{3pt}$d_F$, $c{=}1$ & \cellcolor{accentred!24}0.642 & \cellcolor{accentblue!30}0.687 & \cellcolor{accentblue!19}0.297 & \cellcolor{accentred!27}0.582 \\
  \hspace{3pt}$^\dagger$$d_F$, calibrated $c$ & \cellcolor{accentblue!46}0.749 & \cellcolor{accentred!29}0.661 & \cellcolor{accentblue!26}0.303 & \cellcolor{accentblue!25}0.641 \\
  \midrule
  \multicolumn{5}{@{}l}{\ours{Open}} \\
  \hspace{3pt}$d_F$, $c{=}1$ & \cellcolor{accentred!50}0.546 & \cellcolor{accentred!24}0.663 & \cellcolor{accentblue!46}0.330 & \cellcolor{accentred!32}0.571 \\
  \hspace{3pt}$^\dagger$$d_F$, calibrated $c$ & \cellcolor{accentblue!53}0.759 & \cellcolor{accentblue!19}0.675 & \cellcolor{accentblue!33}0.323 & \cellcolor{accentblue!54}\textbf{0.735} \\
  \midrule
  \multicolumn{5}{@{}l}{\ours{Full}} \\
  \hspace{3pt}$d_F$, $c{=}1$ & \textcolor{gray}{0.827} & \textcolor{gray}{0.844} & \textcolor{gray}{0.423} & \cellcolor{accentblue!42}0.660 \\
  \hspace{3pt}$^\dagger$$d_F$, calibrated $c$ & \textcolor{gray}{0.902} & \textcolor{gray}{0.870} & \textcolor{gray}{0.405} & \cellcolor{accentblue!54}\textbf{0.735} \\
  \midrule
  \multicolumn{5}{@{}l}{\ours{DGCNN-Open}} \\
  \hspace{3pt}$d_F$, $c{=}1$ & \cellcolor{accentred!40}0.589 & \cellcolor{accentblue!40}0.705 & \cellcolor{accentblue!60}\textbf{0.381} & \cellcolor{accentblue!19}0.618 \\
  \hspace{3pt}$^\dagger$$d_F$, calibrated $c$ & \cellcolor{accentblue!60}\textbf{0.806} & \cellcolor{accentblue!46}0.723 & \cellcolor{accentblue!53}0.370 & \cellcolor{accentblue!54}\textbf{0.735} \\
  \bottomrule
  \end{tabular*}
\end{table}

\begin{table*}[tp]
  \centering
  \scriptsize
  \caption{\textbf{All distances against FR} (Spearman correlation, no-crop rows, 95\% subject-bootstrap intervals). Colors rank the methods within each column, from \colorbox{accentblue!60}{best} to \colorbox{accentred!50}{worst}. Bold: best per column; in-domain cells (grey) and the oracle size are not ranked. n/a: REALY failed its frame check on Ava-256. Row definitions and symbols: text of Supp.~\ref{supp:sec:matrix}.}
  \label{supp:tab:full_fr}
  \begin{adjustbox}{max width=\textwidth, max totalheight=0.9\textheight}
\begin{tabular}{lcccccc}
\toprule
Distance & HIFI3D & FaceScape & FaceVerse & FV neutral & FaMoS & Ava-256 \\
\midrule
\multicolumn{7}{l}{\textsc{pairwise alignment}} \\
Rigid ICP + Chamfer, mm & \cellcolor{accentblue!29}\ci{0.643}{0.572}{0.702} & \cellcolor{accentred!18}\ci{0.453}{0.389}{0.514} & \cellcolor{accentblue!56}\ci{0.337}{0.262}{0.410} & \cellcolor{accentblue!56}\ci{0.409}{0.326}{0.481} & \cellcolor{accentblue!40}\ci{0.739}{0.362}{0.914} & \cellcolor{accentblue!34}\ci{0.624}{0.564}{0.673} \\
Rigid ICP + Chamfer, size-normalized & \cellcolor{accentred!36}\ci{0.358}{0.276}{0.438} & \cellcolor{accentred!23}\ci{0.416}{0.344}{0.485} & \cellcolor{accentblue!31}\ci{0.290}{0.218}{0.358} & \cellcolor{accentblue!40}\ci{0.374}{0.293}{0.449} & \cellcolor{accentred!24}\ci{0.601}{0.254}{0.815} & \cellcolor{accentred!20}\ci{0.505}{0.441}{0.566} \\
\quad + composition (Eq.~\ref{eq:compose}) & \cellcolor{accentblue!44}\ci{0.714}{0.635}{0.778} & \cellcolor{accentred!17}\ci{0.469}{0.410}{0.523} & \cellcolor{accentblue!46}\ci{0.319}{0.241}{0.391} & \cellcolor{accentblue!50}\ci{0.397}{0.308}{0.477} & \cellcolor{accentblue!58}\ci{0.843}{0.623}{0.941} & \cellcolor{accentblue!50}\ci{0.712}{0.661}{0.758} \\
Pairwise NICP, mm & \cellcolor{accentred!27}\ci{0.495}{0.423}{0.569} & \cellcolor{accentred!26}\ci{0.374}{0.305}{0.446} & \cellcolor{accentred!27}\ci{0.201}{0.128}{0.277} & \cellcolor{accentred!20}\ci{0.278}{0.194}{0.360} & \cellcolor{accentblue!38}\ci{0.719}{0.418}{0.874} & \cellcolor{accentred!32}\ci{0.444}{0.389}{0.497}$^\ddagger$ \\
Pairwise NICP, size-normalized & \cellcolor{accentred!35}\ci{0.376}{0.296}{0.465} & \cellcolor{accentred!27}\ci{0.346}{0.276}{0.419} & \cellcolor{accentred!21}\ci{0.212}{0.131}{0.292} & \cellcolor{accentred!17}\ci{0.286}{0.198}{0.372} & \cellcolor{accentred!27}\ci{0.584}{0.243}{0.818} & \cellcolor{accentred!35}\ci{0.401}{0.341}{0.456}$^\ddagger$ \\
NoW original (per-pair scale)$^\S$ & \cellcolor{accentred!33}\ci{0.416}{0.336}{0.495} & \cellcolor{accentblue!31}\ci{0.623}{0.535}{0.700} & \cellcolor{accentblue!37}\ci{0.300}{0.231}{0.366} & \cellcolor{accentblue!46}\ci{0.386}{0.309}{0.460} & \cellcolor{accentred!21}\ci{0.609}{0.265}{0.811} & \cellcolor{accentred!23}\ci{0.497}{0.433}{0.553} \\
NoW metrical (rigid)$^\S$ & \cellcolor{accentblue!37}\ci{0.697}{0.628}{0.753} & \cellcolor{accentblue!47}\ci{0.675}{0.610}{0.732} & \cellcolor{accentblue!58}\ci{0.338}{0.264}{0.408} & \cellcolor{accentblue!54}\ci{0.407}{0.326}{0.481} & \cellcolor{accentblue!50}\ci{0.785}{0.488}{0.925} & \cellcolor{accentblue!34}\ci{0.624}{0.578}{0.667} \\
REALY$^\S$ & \cellcolor{accentred!27}\ci{0.495}{0.402}{0.575} & \cellcolor{accentblue!29}\ci{0.618}{0.534}{0.693} & \cellcolor{accentblue!38}\ci{0.302}{0.235}{0.364} & \cellcolor{accentblue!58}\ci{0.479}{0.393}{0.557} & \cellcolor{accentred!33}\ci{0.517}{0.161}{0.707} & n/a \\
Stirling/ESRC$^\S$ & \cellcolor{accentred!32}\ci{0.463}{0.375}{0.548} & \cellcolor{accentblue!27}\ci{0.575}{0.478}{0.666} & \cellcolor{accentred!27}\ci{0.201}{0.136}{0.269} & \cellcolor{accentblue!21}\ci{0.307}{0.213}{0.402} & \cellcolor{accentred!35}\ci{0.502}{0.134}{0.757} & \cellcolor{accentred!37}\ci{0.398}{0.329}{0.461} \\
ULRSSM, pairwise map & \cellcolor{accentblue!35}\ci{0.691}{0.609}{0.757} & \cellcolor{accentred!33}\ci{0.260}{0.226}{0.290} & \cellcolor{accentred!33}\ci{0.159}{0.125}{0.191} & \cellcolor{accentred!32}\ci{0.195}{0.153}{0.233} & \cellcolor{accentblue!48}\ci{0.774}{0.532}{0.914} & \cellcolor{accentred!29}\ci{0.479}{0.425}{0.531} \\
Gromov--Wasserstein & \cellcolor{accentred!30}\ci{0.466}{0.382}{0.542} & \cellcolor{accentred!38}\ci{0.164}{0.139}{0.187} & \cellcolor{accentred!29}\ci{0.196}{0.125}{0.261} & \cellcolor{accentred!26}\ci{0.234}{0.157}{0.307} & \cellcolor{accentblue!52}\ci{0.787}{0.505}{0.920} & \cellcolor{accentred!34}\ci{0.414}{0.348}{0.477} \\
\midrule
\multicolumn{7}{l}{\textsc{per mesh}} \\
NICP to a template, mm & \cellcolor{accentblue!17}\ci{0.614}{0.506}{0.698} & \cellcolor{accentblue!19}\ci{0.542}{0.468}{0.605} & \cellcolor{accentred!21}\ci{0.212}{0.117}{0.308} & \cellcolor{accentred!27}\ci{0.223}{0.125}{0.319} & \cellcolor{accentblue!29}\ci{0.688}{0.338}{0.891} & \cellcolor{accentred!17}\ci{0.515}{0.437}{0.584} \\
ULRSSM, map to a template$^\star$ & \cellcolor{accentblue!23}\ci{0.629}{0.547}{0.697} & \cellcolor{accentred!35}\ci{0.254}{0.227}{0.278} & \cellcolor{accentred!32}\ci{0.164}{0.117}{0.212} & \cellcolor{accentred!22}\ci{0.249}{0.192}{0.301} & \cellcolor{accentblue!42}\ci{0.743}{0.440}{0.911} & \cellcolor{accentblue!22}\ci{0.576}{0.517}{0.628} \\
Varifold, mm & \cellcolor{accentred!29}\ci{0.494}{0.411}{0.567} & \cellcolor{accentred!32}\ci{0.264}{0.223}{0.299} & \cellcolor{accentblue!23}\ci{0.260}{0.201}{0.313} & \cellcolor{accentred!18}\ci{0.285}{0.223}{0.346} & \cellcolor{accentblue!29}\ci{0.688}{0.368}{0.902} & \cellcolor{accentred!22}\ci{0.501}{0.446}{0.558} \\
GNM fit + refinement$^\dagger$ & \cellcolor{accentblue!33}\ci{0.673}{0.583}{0.750} & \cellcolor{accentblue!51}\ci{0.687}{0.614}{0.758} & \cellcolor{accentblue!31}\ci{0.290}{0.195}{0.368} & \cellcolor{accentblue!27}\ci{0.330}{0.237}{0.415} & \cellcolor{accentblue!33}\ci{0.692}{0.324}{0.912} & \cellcolor{accentblue!29}\ci{0.604}{0.540}{0.662} \\
GNM fit + refinement + composition$^\dagger$ & \cellcolor{accentblue!39}\ci{0.701}{0.616}{0.772} & \cellcolor{accentblue!60}\ci{\textbf{0.779}}{0.710}{0.836} & \cellcolor{accentblue!52}\ci{0.327}{0.237}{0.402} & \cellcolor{accentblue!44}\ci{0.383}{0.289}{0.464} & \cellcolor{accentblue!45}\ci{0.749}{0.414}{0.935} & \cellcolor{accentblue!43}\ci{0.657}{0.602}{0.707} \\
FLAME 2023 fit + refinement$^\dagger$ & \cellcolor{accentblue!39}\ci{0.701}{0.611}{0.777} & \cellcolor{accentblue!44}\ci{0.672}{0.596}{0.743} & \cellcolor{accentblue!21}\ci{0.259}{0.176}{0.336} & \cellcolor{accentblue!23}\ci{0.322}{0.232}{0.407} & \cellcolor{accentblue!23}\ci{0.682}{0.316}{0.916} & \cellcolor{accentblue!31}\ci{0.612}{0.557}{0.662} \\
FLAME 2023 fit + refinement + composition$^\dagger$ & \cellcolor{accentblue!46}\ci{0.715}{0.629}{0.788} & \cellcolor{accentblue!58}\ci{0.738}{0.661}{0.806} & \cellcolor{accentblue!31}\ci{0.290}{0.208}{0.365} & \cellcolor{accentblue!35}\ci{0.362}{0.269}{0.449} & \cellcolor{accentblue!35}\ci{0.713}{0.381}{0.917} & \cellcolor{accentblue!45}\ci{0.658}{0.607}{0.704} \\
\midrule
\multicolumn{7}{l}{\textsc{rendered or learned features}} \\
ArcFace on normal renders & \cellcolor{accentred!41}\ci{0.134}{0.042}{0.233} & \cellcolor{accentred!29}\ci{0.300}{0.231}{0.370} & \cellcolor{accentred!36}\ci{0.127}{0.081}{0.175} & \cellcolor{accentred!36}\ci{0.153}{0.110}{0.198} & \cellcolor{accentred!39}\ci{0.450}{0.138}{0.667} & \cellcolor{accentred!38}\ci{0.331}{0.260}{0.388} \\
LPIPS on depth renders & \cellcolor{accentblue!19}\ci{0.615}{0.531}{0.688} & \cellcolor{accentred!30}\ci{0.278}{0.209}{0.342} & \cellcolor{accentred!35}\ci{0.137}{0.092}{0.182} & \cellcolor{accentred!35}\ci{0.160}{0.107}{0.209} & \cellcolor{accentred!26}\ci{0.599}{0.147}{0.874} & \cellcolor{accentblue!27}\ci{0.596}{0.529}{0.654} \\
DINOv2 on depth renders & \cellcolor{accentred!44}\ci{0.119}{0.085}{0.151} & \cellcolor{accentred!44}\ci{0.096}{0.060}{0.133} & \cellcolor{accentred!41}\ci{0.065}{0.026}{0.101} & \cellcolor{accentred!42}\ci{0.082}{0.042}{0.122} & \cellcolor{accentred!44}\ci{0.247}{$-$0.096}{0.580} & \cellcolor{accentred!40}\ci{0.240}{0.189}{0.293} \\
CLIP on shaded renders & \cellcolor{accentred!39}\ci{0.151}{0.106}{0.197} & \cellcolor{accentred!42}\ci{0.120}{0.083}{0.161} & \cellcolor{accentred!45}\ci{0.049}{0.019}{0.079} & \cellcolor{accentred!45}\ci{0.067}{0.039}{0.096} & \cellcolor{accentred!41}\ci{0.447}{0.077}{0.704} & \cellcolor{accentred!43}\ci{0.199}{0.162}{0.232} \\
DreamSim on shaded renders & \cellcolor{accentred!38}\ci{0.182}{0.135}{0.228} & \cellcolor{accentred!39}\ci{0.147}{0.114}{0.184} & \cellcolor{accentred!44}\ci{0.061}{0.033}{0.087} & \cellcolor{accentred!39}\ci{0.097}{0.068}{0.126} & \cellcolor{accentred!36}\ci{0.499}{0.120}{0.769} & \cellcolor{accentred!41}\ci{0.218}{0.186}{0.251} \\
\midrule
\multicolumn{7}{l}{\textsc{size alone (controls)}} \\
Estimated centroid size & \cellcolor{accentred!18}\ci{0.600}{0.498}{0.690} & \cellcolor{accentred!36}\ci{0.204}{0.136}{0.266} & \cellcolor{accentred!38}\ci{0.126}{0.037}{0.214} & \cellcolor{accentred!38}\ci{0.143}{0.045}{0.237} & \cellcolor{accentblue!37}\ci{0.715}{0.392}{0.885} & \cellcolor{accentred!20}\ci{0.505}{0.428}{0.584} \\
Oracle centroid size & \ci{0.737}{0.657}{0.802} & \ci{0.464}{0.345}{0.571} & \ci{0.209}{0.114}{0.307} & \ci{0.209}{0.114}{0.307} & \ci{0.787}{0.546}{0.900} & \ci{0.686}{0.625}{0.737} \\
\midrule
\multicolumn{7}{l}{\textsc{forma (no pairwise registration): forma-compact, forma-full, forma-open and the dgcnn variants}} \\
\ours{Compact}, $d_F$ original specification, $c{=}1$, seed 1 & \cellcolor{accentblue!27}\ci{0.642}{0.570}{0.706} & \cellcolor{accentblue!51}\ci{0.687}{0.612}{0.758} & \cellcolor{accentblue!35}\ci{0.297}{0.229}{0.362} & \cellcolor{accentblue!29}\ci{0.337}{0.256}{0.409} & \cellcolor{accentred!18}\ci{0.616}{0.222}{0.824} & \cellcolor{accentblue!26}\ci{0.582}{0.516}{0.644} \\
\ours{Compact}, Ava-256 frozen calibrated distance$^\dagger$, seed 1 & \cellcolor{accentblue!54}\ci{0.749}{0.673}{0.806} & \cellcolor{accentblue!36}\ci{0.661}{0.586}{0.727} & \cellcolor{accentblue!40}\ci{0.303}{0.229}{0.374} & \cellcolor{accentblue!31}\ci{0.341}{0.263}{0.416} & \cellcolor{accentblue!21}\ci{0.678}{0.237}{0.897} & \cellcolor{accentblue!39}\ci{0.641}{0.580}{0.702} \\
\ours{Compact}, Ava-256 frozen calibrated distance$^\dagger$, seed 2 & \cellcolor{accentblue!48}\ci{0.731}{0.657}{0.792} & \cellcolor{accentblue!42}\ci{0.669}{0.597}{0.733} & \cellcolor{accentblue!44}\ci{0.318}{0.249}{0.379} & \cellcolor{accentblue!37}\ci{0.370}{0.298}{0.440} & \cellcolor{accentblue!17}\ci{0.654}{0.214}{0.896} & \cellcolor{accentblue!41}\ci{0.647}{0.586}{0.706} \\
\ours{Full}, $d_F$ calibrated$^\P$ & \textcolor{gray}{\ci{0.902}{0.864}{0.931}} & \textcolor{gray}{\ci{0.870}{0.841}{0.894}} & \textcolor{gray}{\ci{0.405}{0.344}{0.463}} & \textcolor{gray}{\ci{0.440}{0.372}{0.506}} & \textcolor{gray}{\ci{0.703}{0.311}{0.906}} & \cellcolor{accentblue!58}\ci{\textbf{0.735}}{0.690}{0.775} \\
\ours{Open}, $d_F$ calibrated$^\P$ & \cellcolor{accentblue!58}\ci{0.759}{0.676}{0.822} & \cellcolor{accentblue!47}\ci{0.675}{0.613}{0.725} & \cellcolor{accentblue!50}\ci{0.323}{0.255}{0.389} & \cellcolor{accentblue!42}\ci{0.380}{0.293}{0.456} & \cellcolor{accentblue!45}\ci{0.749}{0.476}{0.910} & \cellcolor{accentblue!58}\ci{\textbf{0.735}}{0.687}{0.775} \\
\ours{DGCNN}, $d_F$ calibrated, mean of three seeds & \cellcolor{accentblue!42}\ci{0.713}{0.636}{0.773} & \cellcolor{accentblue!23}\ci{0.558}{0.482}{0.625} & \cellcolor{accentblue!48}\ci{0.322}{0.265}{0.374} & \cellcolor{accentblue!48}\ci{0.394}{0.330}{0.454} & \cellcolor{accentblue!25}\ci{0.685}{0.291}{0.910} & \cellcolor{accentblue!37}\ci{0.634}{0.575}{0.689} \\
\ours{DGCNN-Open}, $d_F$ calibrated$^\P$ & \cellcolor{accentblue!60}\ci{\textbf{0.806}}{0.739}{0.855} & \cellcolor{accentblue!56}\ci{0.723}{0.664}{0.770} & \cellcolor{accentblue!60}\ci{\textbf{0.370}}{0.309}{0.427} & \cellcolor{accentblue!60}\ci{\textbf{0.483}}{0.412}{0.547} & \cellcolor{accentblue!60}\ci{\textbf{0.893}}{0.725}{0.955} & \cellcolor{accentblue!58}\ci{\textbf{0.735}}{0.686}{0.775} \\
\midrule
\multicolumn{7}{l}{\textsc{3dmm fits, other variants}} \\
GNM fit, standard & \cellcolor{accentred!17}\ci{0.609}{0.501}{0.694} & \cellcolor{accentred!21}\ci{0.427}{0.342}{0.506} & \cellcolor{accentred!18}\ci{0.213}{0.121}{0.299} & \cellcolor{accentred!29}\ci{0.219}{0.126}{0.303} & \cellcolor{accentred!29}\ci{0.578}{0.122}{0.853} & \cellcolor{accentred!29}\ci{0.479}{0.401}{0.551} \\
GNM fit, standard, coefficients & \cellcolor{accentblue!21}\ci{0.619}{0.503}{0.710} & \cellcolor{accentblue!17}\ci{0.488}{0.399}{0.561} & \cellcolor{accentred!17}\ci{0.220}{0.148}{0.286} & \cellcolor{accentred!24}\ci{0.240}{0.164}{0.309} & \cellcolor{accentred!17}\ci{0.624}{0.195}{0.883} & \cellcolor{accentred!25}\ci{0.492}{0.418}{0.562} \\
GNM fit + refinement$^\dagger$ (vB), coefficients & \cellcolor{accentred!23}\ci{0.550}{0.465}{0.628} & \cellcolor{accentblue!25}\ci{0.565}{0.491}{0.636} & \cellcolor{accentblue!17}\ci{0.226}{0.134}{0.299} & \cellcolor{accentblue!18}\ci{0.299}{0.197}{0.384} & \cellcolor{accentred!23}\ci{0.606}{0.167}{0.836} & \cellcolor{accentblue!16}\ci{0.540}{0.455}{0.608} \\
FLAME 2023 fit, standard & \cellcolor{accentblue!31}\ci{0.649}{0.543}{0.735} & \cellcolor{accentred!20}\ci{0.446}{0.365}{0.516} & \cellcolor{accentred!24}\ci{0.202}{0.127}{0.274} & \cellcolor{accentred!30}\ci{0.209}{0.126}{0.289} & \cellcolor{accentred!30}\ci{0.565}{0.136}{0.855} & \cellcolor{accentred!26}\ci{0.491}{0.416}{0.553} \\
FLAME 2023 fit, standard, coefficients & \cellcolor{accentred!21}\ci{0.566}{0.444}{0.663} & \cellcolor{accentred!24}\ci{0.385}{0.299}{0.467} & \cellcolor{accentred!30}\ci{0.174}{0.109}{0.237} & \cellcolor{accentred!33}\ci{0.171}{0.102}{0.241} & \cellcolor{accentred!38}\ci{0.457}{0.064}{0.760} & \cellcolor{accentred!31}\ci{0.448}{0.380}{0.508} \\
FLAME 2023 fit + refinement$^\dagger$ (vB), coefficients & \cellcolor{accentred!20}\ci{0.585}{0.503}{0.661} & \cellcolor{accentblue!21}\ci{0.549}{0.467}{0.625} & \cellcolor{accentred!23}\ci{0.203}{0.121}{0.275} & \cellcolor{accentred!22}\ci{0.249}{0.143}{0.341} & \cellcolor{accentblue!19}\ci{0.666}{0.269}{0.878} & \cellcolor{accentblue!18}\ci{0.547}{0.477}{0.609} \\
\midrule
\multicolumn{7}{l}{\textsc{spectral and generic 3d descriptors}} \\
ShapeDNA ($k{=}50$) & \cellcolor{accentred!47}\ci{0.085}{0.051}{0.118} & \cellcolor{accentred!45}\ci{0.091}{0.061}{0.122} & \cellcolor{accentred!42}\ci{0.063}{0.036}{0.087} & \cellcolor{accentred!44}\ci{0.073}{0.036}{0.109} & \cellcolor{accentred!48}\ci{$-$0.065}{$-$0.308}{0.247} & \cellcolor{accentred!47}\ci{0.114}{0.085}{0.144} \\
HKS (global) & \cellcolor{accentred!48}\ci{0.036}{0.006}{0.070} & \cellcolor{accentred!48}\ci{0.034}{0.013}{0.056} & \cellcolor{accentred!50}\ci{0.032}{0.009}{0.053} & \cellcolor{accentred!50}\ci{0.036}{0.009}{0.063} & \cellcolor{accentred!47}\ci{$-$0.061}{$-$0.331}{0.311} & \cellcolor{accentred!49}\ci{0.084}{0.053}{0.114} \\
WKS (global) & \cellcolor{accentred!50}\ci{0.019}{0.003}{0.036} & \cellcolor{accentred!50}\ci{0.016}{0.000}{0.034} & \cellcolor{accentred!47}\ci{0.039}{0.014}{0.065} & \cellcolor{accentred!48}\ci{0.051}{0.023}{0.076} & \cellcolor{accentred!50}\ci{$-$0.124}{$-$0.400}{0.239} & \cellcolor{accentred!50}\ci{0.061}{0.039}{0.087} \\
OpenShape (PointBERT) & \cellcolor{accentred!42}\ci{0.128}{0.083}{0.178} & \cellcolor{accentred!41}\ci{0.135}{0.096}{0.176} & \cellcolor{accentred!39}\ci{0.068}{0.030}{0.111} & \cellcolor{accentred!42}\ci{0.082}{0.034}{0.130} & \cellcolor{accentred!42}\ci{0.391}{0.050}{0.708} & \cellcolor{accentred!44}\ci{0.196}{0.133}{0.258} \\
Uni3D & \cellcolor{accentred!45}\ci{0.101}{0.048}{0.153} & \cellcolor{accentred!47}\ci{0.081}{0.052}{0.113} & \cellcolor{accentred!48}\ci{0.036}{0.004}{0.066} & \cellcolor{accentred!47}\ci{0.065}{0.035}{0.094} & \cellcolor{accentred!45}\ci{0.211}{$-$0.109}{0.620} & \cellcolor{accentred!46}\ci{0.144}{0.110}{0.178} \\
\midrule
\multicolumn{7}{l}{\ours{FORMA}\textit{, other distances and runs}} \\
\ours{Compact}, $d_F$ original specification, $c{=}1$, seed 2 & \cellcolor{accentblue!25}\ci{0.631}{0.560}{0.697} & \cellcolor{accentblue!54}\ci{0.698}{0.619}{0.770} & \cellcolor{accentblue!42}\ci{0.317}{0.243}{0.383} & \cellcolor{accentblue!38}\ci{0.373}{0.293}{0.451} & \cellcolor{accentred!20}\ci{0.612}{0.191}{0.831} & \cellcolor{accentblue!24}\ci{0.581}{0.515}{0.641} \\
\ours{Full}, $d_F$ ($c{=}1$)$^\P$ & \textcolor{gray}{\ci{0.827}{0.788}{0.862}} & \textcolor{gray}{\ci{0.844}{0.803}{0.879}} & \textcolor{gray}{\ci{0.423}{0.357}{0.485}} & \textcolor{gray}{\ci{0.470}{0.390}{0.545}} & \textcolor{gray}{\ci{0.553}{0.143}{0.821}} & \cellcolor{accentblue!47}\ci{0.660}{0.606}{0.706} \\
\ours{Open}, $d_F$ ($c{=}1$)$^\P$ & \cellcolor{accentred!24}\ci{0.546}{0.459}{0.626} & \cellcolor{accentblue!38}\ci{0.663}{0.597}{0.721} & \cellcolor{accentblue!54}\ci{0.330}{0.264}{0.394} & \cellcolor{accentblue!52}\ci{0.399}{0.323}{0.471} & \cellcolor{accentred!32}\ci{0.563}{0.235}{0.783} & \cellcolor{accentblue!20}\ci{0.571}{0.505}{0.630} \\
Single FR embedding (control), seed 1 & \cellcolor{accentblue!56}\ci{0.757}{0.685}{0.817} & \cellcolor{accentblue!36}\ci{0.661}{0.593}{0.721} & \cellcolor{accentblue!25}\ci{0.282}{0.215}{0.343} & \cellcolor{accentblue!25}\ci{0.327}{0.248}{0.399} & \cellcolor{accentblue!56}\ci{0.831}{0.575}{0.949} & \cellcolor{accentblue!52}\ci{0.722}{0.670}{0.767} \\
Single FR embedding (control), seed 2 & \cellcolor{accentblue!50}\ci{0.746}{0.670}{0.809} & \cellcolor{accentblue!33}\ci{0.653}{0.585}{0.712} & \cellcolor{accentblue!19}\ci{0.258}{0.187}{0.324} & \cellcolor{accentblue!18}\ci{0.299}{0.214}{0.374} & \cellcolor{accentblue!54}\ci{0.818}{0.569}{0.944} & \cellcolor{accentblue!54}\ci{0.733}{0.680}{0.778} \\
11$\times$ identities, longer training, $d_F$ calibrated$^\dagger$ & \cellcolor{accentblue!52}\ci{0.748}{0.672}{0.808} & \cellcolor{accentblue!40}\ci{0.665}{0.596}{0.727} & \cellcolor{accentblue!27}\ci{0.289}{0.220}{0.353} & \cellcolor{accentblue!33}\ci{0.347}{0.268}{0.419} & \cellcolor{accentblue!29}\ci{0.688}{0.292}{0.902} & \cellcolor{accentblue!49}\ci{0.680}{0.623}{0.734} \\
\bottomrule
\end{tabular}
\end{adjustbox}
\end{table*}

\begin{table*}[tp]
  \centering
  \scriptsize
  \caption{\textbf{All distances against SR} (Spearman correlation, no-crop rows, 95\% subject-bootstrap intervals). Colors and bold as in Tab.~\ref{supp:tab:full_fr}; in-domain cells (grey) are not ranked. n/a: REALY failed its frame check on Ava-256. --: not a declared distance. Row definitions and symbols: text of Supp.~\ref{supp:sec:matrix}.}
  \label{supp:tab:full_sr}
  \begin{adjustbox}{max width=\textwidth, max totalheight=0.9\textheight}
\begin{tabular}{lcccccc}
\toprule
Distance & HIFI3D & FaceScape & FaceVerse & FV neutral & FaMoS & Ava-256 \\
\midrule
\multicolumn{7}{l}{\textsc{pairwise alignment}} \\
Rigid ICP + Chamfer, mm & \cellcolor{accentred!22}\ci{0.365}{0.280}{0.452} & \cellcolor{accentblue!16}\ci{0.477}{0.414}{0.533} & \cellcolor{accentblue!38}\ci{0.309}{0.234}{0.380} & \cellcolor{accentblue!38}\ci{0.383}{0.298}{0.456} & \cellcolor{accentred!31}\ci{0.548}{0.185}{0.799} & \cellcolor{accentblue!20}\ci{0.568}{0.503}{0.623} \\
Rigid ICP + Chamfer, size-normalized & \cellcolor{accentblue!24}\ci{0.580}{0.529}{0.631} & \cellcolor{accentblue!19}\ci{0.478}{0.412}{0.536} & \cellcolor{accentblue!32}\ci{0.306}{0.233}{0.376} & \cellcolor{accentblue!44}\ci{0.397}{0.320}{0.467} & \cellcolor{accentblue!16}\ci{0.612}{0.306}{0.787} & \cellcolor{accentblue!49}\ci{0.691}{0.644}{0.735} \\
Pairwise NICP, mm & \cellcolor{accentblue!19}\ci{0.503}{0.437}{0.574} & \cellcolor{accentred!24}\ci{0.406}{0.336}{0.472} & \cellcolor{accentblue!16}\ci{0.223}{0.147}{0.298} & \cellcolor{accentblue!19}\ci{0.314}{0.232}{0.391} & \cellcolor{accentblue!52}\ci{0.779}{0.525}{0.897} & \cellcolor{accentred!24}\ci{0.460}{0.402}{0.514}$^\ddagger$ \\
Pairwise NICP, size-normalized & \cellcolor{accentblue!34}\ci{0.595}{0.546}{0.648} & \cellcolor{accentred!27}\ci{0.398}{0.329}{0.464} & \cellcolor{accentblue!22}\ci{0.235}{0.158}{0.310} & \cellcolor{accentblue!22}\ci{0.323}{0.242}{0.401} & \cellcolor{accentblue!46}\ci{0.775}{0.540}{0.860} & \cellcolor{accentred!17}\ci{0.504}{0.447}{0.554}$^\ddagger$ \\
NoW original (per-pair scale)$^\S$ & \cellcolor{accentblue!44}\ci{0.620}{0.555}{0.677} & \cellcolor{accentblue!41}\ci{0.725}{0.671}{0.775} & \cellcolor{accentblue!35}\ci{0.307}{0.236}{0.377} & \cellcolor{accentblue!46}\ci{0.401}{0.326}{0.474} & \cellcolor{accentblue!22}\ci{0.703}{0.429}{0.817} & \cellcolor{accentblue!37}\ci{0.666}{0.610}{0.712} \\
NoW metrical (rigid)$^\S$ & \cellcolor{accentred!20}\ci{0.430}{0.349}{0.509} & \cellcolor{accentblue!35}\ci{0.701}{0.642}{0.753} & \cellcolor{accentblue!41}\ci{0.310}{0.234}{0.385} & \cellcolor{accentblue!38}\ci{0.383}{0.297}{0.463} & \cellcolor{accentred!24}\ci{0.581}{0.239}{0.820} & \cellcolor{accentblue!26}\ci{0.594}{0.531}{0.648} \\
REALY$^\S$ & \cellcolor{accentblue!60}\ci{\textbf{0.715}}{0.645}{0.771} & \cellcolor{accentblue!38}\ci{0.718}{0.654}{0.774} & \cellcolor{accentblue!44}\ci{0.312}{0.250}{0.368} & \cellcolor{accentblue!60}\ci{\textbf{0.521}}{0.447}{0.590} & \cellcolor{accentblue!49}\ci{0.776}{0.587}{0.887} & n/a \\
Stirling/ESRC$^\S$ & \cellcolor{accentblue!52}\ci{0.631}{0.553}{0.695} & \cellcolor{accentblue!32}\ci{0.672}{0.604}{0.736} & \cellcolor{accentred!20}\ci{0.198}{0.134}{0.263} & \cellcolor{accentblue!24}\ci{0.330}{0.246}{0.417} & \cellcolor{accentblue!44}\ci{0.756}{0.541}{0.876} & \cellcolor{accentblue!17}\ci{0.522}{0.458}{0.585} \\
ULRSSM, pairwise map, size-normalized$^\star$ & \cellcolor{accentred!18}\ci{0.479}{0.412}{0.541} & \cellcolor{accentred!35}\ci{0.283}{0.251}{0.312} & \cellcolor{accentred!31}\ci{0.158}{0.125}{0.187} & \cellcolor{accentred!31}\ci{0.198}{0.158}{0.231} & \cellcolor{accentred!29}\ci{0.560}{0.278}{0.760} & -- \\
Gromov--Wasserstein, size-normalized & \cellcolor{accentred!33}\ci{0.228}{0.183}{0.271} & \cellcolor{accentred!42}\ci{0.178}{0.146}{0.209} & \cellcolor{accentred!24}\ci{0.183}{0.122}{0.233} & \cellcolor{accentred!27}\ci{0.225}{0.160}{0.278} & \cellcolor{accentred!33}\ci{0.469}{0.099}{0.729} & \cellcolor{accentred!41}\ci{0.258}{0.229}{0.286} \\
\midrule
\multicolumn{7}{l}{\textsc{per mesh}} \\
NICP to a template, size-normalized & \cellcolor{accentred!31}\ci{0.301}{0.200}{0.393} & \cellcolor{accentred!22}\ci{0.436}{0.363}{0.508} & \cellcolor{accentred!37}\ci{0.147}{0.070}{0.216} & \cellcolor{accentred!33}\ci{0.175}{0.092}{0.257} & \cellcolor{accentred!46}\ci{0.379}{0.087}{0.647} & \cellcolor{accentred!32}\ci{0.387}{0.312}{0.450} \\
ULRSSM, map to a template (pre-shape) & \cellcolor{accentblue!16}\ci{0.482}{0.410}{0.551} & \cellcolor{accentred!33}\ci{0.301}{0.276}{0.322} & \cellcolor{accentred!29}\ci{0.166}{0.122}{0.209} & \cellcolor{accentred!24}\ci{0.253}{0.201}{0.303} & \cellcolor{accentred!18}\ci{0.609}{0.337}{0.786} & \cellcolor{accentred!21}\ci{0.472}{0.420}{0.521} \\
Varifold, mm & \cellcolor{accentred!39}\ci{0.195}{0.126}{0.261} & \cellcolor{accentred!37}\ci{0.281}{0.246}{0.313} & \cellcolor{accentblue!24}\ci{0.250}{0.193}{0.306} & \cellcolor{accentred!18}\ci{0.276}{0.211}{0.337} & \cellcolor{accentred!22}\ci{0.582}{0.170}{0.842} & \cellcolor{accentred!30}\ci{0.412}{0.356}{0.470} \\
GNM fit, standard (pre-shape) & \cellcolor{accentred!27}\ci{0.336}{0.223}{0.445} & \cellcolor{accentblue!22}\ci{0.533}{0.426}{0.627} & \cellcolor{accentblue!19}\ci{0.224}{0.137}{0.306} & \cellcolor{accentred!22}\ci{0.254}{0.168}{0.335} & \cellcolor{accentred!27}\ci{0.572}{0.212}{0.833} & \cellcolor{accentred!26}\ci{0.434}{0.359}{0.505} \\
GNM fit, standard, coefficients & \cellcolor{accentred!46}\ci{0.156}{0.047}{0.259} & \cellcolor{accentred!20}\ci{0.460}{0.376}{0.538} & \cellcolor{accentred!27}\ci{0.182}{0.104}{0.252} & \cellcolor{accentred!29}\ci{0.207}{0.127}{0.277} & \cellcolor{accentred!39}\ci{0.418}{$-$0.012}{0.772} & \cellcolor{accentred!35}\ci{0.379}{0.291}{0.463} \\
FLAME 2023 fit, standard (pre-shape) & \cellcolor{accentred!29}\ci{0.303}{0.189}{0.413} & \cellcolor{accentred!18}\ci{0.476}{0.379}{0.567} & \cellcolor{accentred!33}\ci{0.156}{0.074}{0.228} & \cellcolor{accentred!35}\ci{0.167}{0.083}{0.245} & \cellcolor{accentred!37}\ci{0.420}{0.099}{0.746} & \cellcolor{accentred!28}\ci{0.421}{0.344}{0.490} \\
FLAME 2023 fit, standard, coefficients & \cellcolor{accentred!44}\ci{0.159}{0.044}{0.268} & \cellcolor{accentred!29}\ci{0.396}{0.311}{0.476} & \cellcolor{accentred!35}\ci{0.152}{0.079}{0.218} & \cellcolor{accentred!39}\ci{0.150}{0.073}{0.223} & \cellcolor{accentred!44}\ci{0.390}{0.027}{0.713} & \cellcolor{accentred!39}\ci{0.330}{0.249}{0.409} \\
GNM fit + refinement$^\dagger$ (pre-shape) & \cellcolor{accentblue!38}\ci{0.602}{0.518}{0.676} & \cellcolor{accentblue!60}\ci{\textbf{0.853}}{0.804}{0.894} & \cellcolor{accentblue!54}\ci{0.319}{0.230}{0.394} & \cellcolor{accentblue!49}\ci{0.408}{0.315}{0.486} & \cellcolor{accentblue!57}\ci{0.816}{0.651}{0.914} & \cellcolor{accentblue!60}\ci{\textbf{0.712}}{0.648}{0.764} \\
GNM fit + refinement$^\dagger$, coefficients & \cellcolor{accentblue!57}\ci{0.674}{0.610}{0.734} & \cellcolor{accentblue!27}\ci{0.618}{0.548}{0.683} & \cellcolor{accentred!18}\ci{0.222}{0.124}{0.302} & \cellcolor{accentblue!16}\ci{0.304}{0.202}{0.390} & \cellcolor{accentblue!38}\ci{0.745}{0.418}{0.882} & \cellcolor{accentblue!29}\ci{0.626}{0.546}{0.691} \\
FLAME 2023 fit + refinement$^\dagger$ (pre-shape) & \cellcolor{accentblue!30}\ci{0.592}{0.499}{0.673} & \cellcolor{accentblue!57}\ci{0.826}{0.770}{0.876} & \cellcolor{accentblue!27}\ci{0.284}{0.200}{0.361} & \cellcolor{accentblue!38}\ci{0.383}{0.287}{0.463} & \cellcolor{accentblue!60}\ci{\textbf{0.826}}{0.668}{0.914} & \cellcolor{accentblue!51}\ci{0.693}{0.631}{0.746} \\
FLAME 2023 fit + refinement$^\dagger$, coefficients & \cellcolor{accentblue!27}\ci{0.585}{0.513}{0.652} & \cellcolor{accentblue!24}\ci{0.592}{0.512}{0.664} & \cellcolor{accentred!22}\ci{0.193}{0.108}{0.271} & \cellcolor{accentred!20}\ci{0.268}{0.159}{0.360} & \cellcolor{accentblue!26}\ci{0.714}{0.431}{0.877} & \cellcolor{accentblue!23}\ci{0.576}{0.502}{0.636} \\
\midrule
\multicolumn{7}{l}{\textsc{rendered or learned features}} \\
ArcFace on normal renders & \cellcolor{accentred!35}\ci{0.220}{0.149}{0.293} & \cellcolor{accentred!31}\ci{0.348}{0.284}{0.414} & \cellcolor{accentred!39}\ci{0.138}{0.093}{0.185} & \cellcolor{accentred!37}\ci{0.166}{0.122}{0.213} & \cellcolor{accentred!35}\ci{0.435}{0.081}{0.661} & \cellcolor{accentred!37}\ci{0.348}{0.283}{0.408} \\
LPIPS on depth renders, size-normalized & \cellcolor{accentred!24}\ci{0.349}{0.292}{0.410} & \cellcolor{accentred!39}\ci{0.264}{0.203}{0.325} & \cellcolor{accentred!42}\ci{0.112}{0.069}{0.152} & \cellcolor{accentred!42}\ci{0.140}{0.093}{0.184} & \cellcolor{accentred!48}\ci{0.246}{$-$0.148}{0.573} & \cellcolor{accentred!19}\ci{0.487}{0.428}{0.544} \\
DINOv2 on depth renders, size-normalized & \cellcolor{accentred!48}\ci{0.149}{0.122}{0.179} & \cellcolor{accentred!50}\ci{0.103}{0.070}{0.136} & \cellcolor{accentred!44}\ci{0.070}{0.030}{0.106} & \cellcolor{accentred!46}\ci{0.092}{0.051}{0.132} & \cellcolor{accentred!42}\ci{0.407}{0.077}{0.667} & \cellcolor{accentred!43}\ci{0.256}{0.206}{0.312} \\
CLIP on shaded renders, size-normalized & \cellcolor{accentred!42}\ci{0.173}{0.131}{0.215} & \cellcolor{accentred!48}\ci{0.114}{0.079}{0.154} & \cellcolor{accentred!50}\ci{0.052}{0.026}{0.079} & \cellcolor{accentred!48}\ci{0.079}{0.051}{0.110} & \cellcolor{accentred!20}\ci{0.608}{0.241}{0.809} & \cellcolor{accentred!48}\ci{0.225}{0.191}{0.256} \\
DreamSim on shaded renders, size-normalized & \cellcolor{accentred!37}\ci{0.206}{0.168}{0.246} & \cellcolor{accentred!44}\ci{0.152}{0.121}{0.186} & \cellcolor{accentred!48}\ci{0.060}{0.033}{0.086} & \cellcolor{accentred!44}\ci{0.107}{0.077}{0.134} & \cellcolor{accentblue!19}\ci{0.639}{0.323}{0.812} & \cellcolor{accentred!46}\ci{0.250}{0.223}{0.277} \\
ShapeDNA ($k{=}50$) & \cellcolor{accentred!50}\ci{0.126}{0.097}{0.151} & \cellcolor{accentred!46}\ci{0.117}{0.089}{0.144} & \cellcolor{accentred!46}\ci{0.061}{0.033}{0.086} & \cellcolor{accentred!50}\ci{0.070}{0.030}{0.105} & \cellcolor{accentred!50}\ci{$-$0.002}{$-$0.265}{0.304} & \cellcolor{accentred!50}\ci{0.129}{0.097}{0.158} \\
\midrule
\multicolumn{7}{l}{\ours{FORMA}\,\oursbadge} \\
\ours{Compact}, $d_P$, seed 1 & \cellcolor{accentblue!46}\ci{0.622}{0.550}{0.685} & \cellcolor{accentblue!49}\ci{0.747}{0.677}{0.804} & \cellcolor{accentblue!30}\ci{0.286}{0.215}{0.352} & \cellcolor{accentblue!27}\ci{0.333}{0.251}{0.405} & \cellcolor{accentblue!35}\ci{0.740}{0.548}{0.883} & \cellcolor{accentblue!34}\ci{0.663}{0.594}{0.717} \\
\ours{Compact}, $d_P$, seed 2 & \cellcolor{accentblue!41}\ci{0.613}{0.533}{0.688} & \cellcolor{accentblue!52}\ci{0.753}{0.687}{0.813} & \cellcolor{accentblue!48}\ci{0.313}{0.237}{0.377} & \cellcolor{accentblue!30}\ci{0.372}{0.291}{0.444} & \cellcolor{accentblue!32}\ci{0.728}{0.516}{0.869} & \cellcolor{accentblue!32}\ci{0.660}{0.594}{0.716} \\
\ours{Full}, $d_P$$^\P$ & \textcolor{gray}{\ci{0.870}{0.836}{0.900}} & \textcolor{gray}{\ci{0.921}{0.899}{0.939}} & \textcolor{gray}{\ci{0.434}{0.366}{0.498}} & \textcolor{gray}{\ci{0.487}{0.411}{0.559}} & \textcolor{gray}{\ci{0.613}{0.333}{0.819}} & \cellcolor{accentblue!56}\ci{0.707}{0.653}{0.754} \\
\ours{Open}, $d_P$$^\P$ & \cellcolor{accentblue!22}\ci{0.567}{0.476}{0.648} & \cellcolor{accentblue!44}\ci{0.726}{0.669}{0.775} & \cellcolor{accentblue!57}\ci{0.338}{0.270}{0.401} & \cellcolor{accentblue!53}\ci{0.410}{0.327}{0.486} & \cellcolor{accentblue!30}\ci{0.726}{0.514}{0.879} & \cellcolor{accentblue!46}\ci{0.679}{0.620}{0.731} \\
\ours{DGCNN}, $d_P$, mean of three seeds & \cellcolor{accentblue!49}\ci{0.627}{0.560}{0.690} & \cellcolor{accentblue!30}\ci{0.657}{0.584}{0.719} & \cellcolor{accentblue!52}\ci{0.317}{0.251}{0.375} & \cellcolor{accentblue!53}\ci{0.410}{0.340}{0.469} & \cellcolor{accentblue!41}\ci{0.754}{0.530}{0.880} & \cellcolor{accentblue!42}\ci{0.677}{0.614}{0.730} \\
\ours{DGCNN-Open}, $d_P$$^\P$ & \cellcolor{accentblue!54}\ci{0.634}{0.563}{0.700} & \cellcolor{accentblue!54}\ci{0.766}{0.713}{0.809} & \cellcolor{accentblue!60}\ci{\textbf{0.388}}{0.316}{0.451} & \cellcolor{accentblue!57}\ci{0.514}{0.439}{0.579} & \cellcolor{accentblue!54}\ci{0.782}{0.527}{0.913} & \cellcolor{accentblue!56}\ci{0.707}{0.647}{0.758} \\
11$\times$ identities, longer training, $d_P$ & \cellcolor{accentblue!34}\ci{0.595}{0.511}{0.671} & \cellcolor{accentblue!46}\ci{0.746}{0.686}{0.799} & \cellcolor{accentblue!48}\ci{0.313}{0.236}{0.386} & \cellcolor{accentblue!32}\ci{0.382}{0.293}{0.457} & \cellcolor{accentblue!26}\ci{0.714}{0.484}{0.867} & \cellcolor{accentblue!42}\ci{0.677}{0.613}{0.732} \\
\bottomrule
\end{tabular}
\end{adjustbox}
\end{table*}

\section{Competitor details}
\label{supp:sec:competitors}
This section describes how each compared method was configured, and reports two controls: the effect of landmark noise (Sec.~\ref{supp:sec:landmarks}) and the two ways of using non-rigid ICP (Sec.~\ref{supp:sec:nicpcorr}). All configurations were selected on subjects that are not evaluated.

\minisection{Configuration selection.} Each competitor is configured on 12 held-out subjects per domain, with their own references. We call them the pilot subjects. They are not part of the reported evaluation, and every configuration is fixed before the evaluated comparisons are computed.

\minisection{Gromov--Wasserstein.} Gromov--Wasserstein compares the internal distances of two meshes. We sample 128 points per mesh by farthest-point sampling, weight them by their Voronoi area, and use the Euclidean distances between them. The matching between the two point sets is computed with the POT library~\cite{flamary2021potS}, starting from an optimal-transport matching of the points in the canonical frame. On the pilot subjects, this start raises the pilot score, the mean of the FR and SR correlations, from 0.154 to 0.235, at 0.03\,s per comparison.

This implementation has two limits. It starts from the canonical pose, so it depends on the input alignment. Internal distances do not distinguish a face from its mirror image.

\minisection{Rendered features.}\label{sec:perceptual}
General-purpose image features agree little with FR; the exception is LPIPS on depth renders. To compare faces through images, each mesh is rendered from three views, frontal and $\pm30^\circ$, with one orthographic camera per domain in metric coordinates, so that the images preserve physical size. We try three renderings: flat shading, per-vertex normals and metric depth. The pilot selects depth for LPIPS and DINOv2, and shading for CLIP and DreamSim. For size-normalized comparisons, meshes are scaled to the reference centroid size before rendering.

On Ava-256, CLIP, DINOv2, DreamSim and ArcFace reach FR correlations between 0.20 and 0.33 (Tab.~\ref{supp:tab:full_fr}). The experiment does not tell whether this comes from the features, from the rendering or from their training data.

LPIPS on depth renders reaches 0.596 on Ava-256 and 0.615 on HIFI3D. On Ava-256, FORMA-Compact is above it by 0.045, with an interval that includes zero ([$-0.002$, $+0.093$]).

\minisection{Varifold.} The varifold distance in millimeters reaches an FR correlation of 0.501 on Ava-256, below the $d_F$ of FORMA-Compact by $0.140$ [$0.088$, $0.188$].

\minisection{ULRSSM.} The public FAUST weights of ULRSSM give low correlations on faces, from $-0.03$ to $0.34$, so we retrain it. We use the official implementation~\cite{cao2023ulrssmS} on the same generators as FORMA, with 200 fresh identities per generator, all discretizations and 100{,}000 training pairs. Before evaluation, the validation error on the generators selects vertex coordinates as input features, over the wave kernel signature.

We report two scores. The pairwise score estimates correspondences in both directions and fits a rigid transform without scale. The template score transfers each mesh to a fixed template and applies the reference construction to the transferred points.

\minisection{Morphable-model fits.} We fit GNM Head and FLAME 2023 Open to each mesh, in two ways. The \emph{standard} fit, specified first, establishes correspondences by non-rigid ICP to the model template and then estimates the coefficients on them. The \emph{refined} fit$^\dagger$ uses the same registration, re-estimates the identity coefficients and then keeps the model in the loop.

The refined fit alternates two steps five times: it recomputes the correspondences in both directions, and it re-estimates the coefficients. Three settings make it robust. The Gaussian prior on the coefficients is wider ($\sigma$ from 1 to 2\,mm). Correspondences beyond 10\,mm (GNM) or 5\,mm (FLAME) are rejected. Mesh boundaries are excluded. The fit uses no landmarks, and no expression or jaw parameters on neutral domains.

Most of the gain comes from the recomputed correspondences. For the GNM identity mesh, the FR correlation rises by 0.260 on FaceScape (to 0.687) and by 0.125 on Ava-256 (to 0.604).

The refinement was tuned on 10 subjects per synthetic validation domain, none of them evaluated, and fixed before Ava-256. On Ava-256, the 56 calibration subjects only define the fit region, which contains the model vertices within 10\,mm of the input surface. On FaMoS, the fit region was selected by a vote over the 15 evaluated scans, so the FaMoS fit results are in-sample. No fit failed and no distance was non-finite.

A refined GNM fit takes a median of 3.1\,s of CPU time per mesh, of which 2.1\,s for the registration to the model, and a refined FLAME fit takes 1.3\,s. Both run on one CPU thread and without landmarks. Unless they are marked as standard, the fit times in the paper are those of the refined fits.

\minisection{Reading the fits.} We read each fit in three ways. The first is the identity mesh, in millimeters: the identity component without expression or jaw, after a rigid fit without scale. The second is the distance between identity coefficients. The third is the size-and-shape composition of Eq.~\eqref{eq:compose}, with $S$ the centroid size of the fitted mesh and a constant $k$ in place of $c$.

The constant is $k=1.569$ for GNM and $1.513$ for FLAME. It is calibrated with the same rule as the $c$ of FORMA-Compact, on the same held-out synthetic pairs. FORMA-Full and FORMA-Open calibrate their own $c$ with the same rule on held-out pairs of their own generators (Supp.~\ref{supp:sec:training}). As for FORMA, the shape term is measured on the canonical FR region, for calibration and for evaluation, and the same composition is used in every table.

One choice is post hoc: the region on which the composed reading is evaluated. It can be the region of each model or the canonical FR region. We chose the canonical region after the Ava-256 results of both were available. The choice follows the definition of FR, and neither reading uses Ava-256 for calibration.

The two readings give close results (Tab.~\ref{supp:tab:fit_readings}). In ranking, the canonical reading favors the fits: it narrows the FR advantage of FORMA-Full over the GNM fit, from $+0.090$ to $+0.078$. In millimeters, it widens the advantage of FORMA-Full and FORMA-Open over the FLAME fit, by about 0.08\,mm.

\begin{table*}[tp]
  \centering
  \scriptsize
  \caption{\textbf{The two readings of the composed fits} (descriptive). Top rows of each block: the composed fits scored on the region of each model or on the canonical FR region, which is the reading used in this paper. Values are Spearman correlations with FR (a) or SR (b); the last column of (a) is the median absolute error in millimeters on Ava-256. For SR, the fits use the pre-shape of the fitted identity mesh. Other rows: paired differences FORMA $-$ fit under the canonical reading, with 95\% subject-bootstrap intervals. In the mm column, the difference is the median over pairs of $|e_{\mathrm{FORMA}}|-|e_{\mathrm{fit}}|$ (Supp.~\ref{supp:sec:mm}). Shading: the interval excludes zero, in favor of \colorbox{accentblue!22}{FORMA} or of \colorbox{accentred!20}{the fit}; in-domain cells are not shaded. DGCNN: FORMA-DGCNN, mean of three seeds; DGCNN-O: FORMA-DGCNN-Open, seed 1. All constants are calibrated on held-out synthetic pairs. Grey: in-domain on the validation domains and FaMoS.}
  \label{supp:tab:fit_readings}
  \setlength{\tabcolsep}{0.5pt}
\begin{tabular*}{\textwidth}{@{}ll@{\extracolsep{\fill}}cccccc@{}}
\toprule
\multicolumn{8}{@{}l}{\textsc{(a) spearman with fr, and median absolute error on ava-256}}\\
 & Reading & HIFI3D & FaceScape & FaceVerse & FaMoS & Ava-256 & mm \\
\midrule
GNM fit$^\dagger$ & model, $k{=}1.698$ & \ci{0.698}{0.612}{0.769} & \ci{0.800}{0.741}{0.847} & \ci{0.338}{0.255}{0.407} & \ci{0.753}{0.393}{0.938} & \ci{0.645}{0.588}{0.698} & \ci{1.12}{1.02}{1.24} \\
GNM fit$^\dagger$ & canonical, $k{=}1.569$ & \ci{0.701}{0.616}{0.772} & \ci{0.779}{0.710}{0.836} & \ci{0.327}{0.237}{0.402} & \ci{0.749}{0.414}{0.935} & \ci{0.657}{0.602}{0.707} & \ci{1.11}{1.00}{1.23} \\
\midrule
FLAME 2023 fit$^\dagger$ & model, $k{=}1.610$ & \ci{0.712}{0.627}{0.781} & \ci{0.731}{0.657}{0.794} & \ci{0.302}{0.222}{0.372} & \ci{0.708}{0.372}{0.923} & \ci{0.643}{0.592}{0.688} & \ci{1.10}{1.00}{1.21} \\
FLAME 2023 fit$^\dagger$ & canonical, $k{=}1.513$ & \ci{0.715}{0.629}{0.788} & \ci{0.738}{0.661}{0.806} & \ci{0.290}{0.208}{0.365} & \ci{0.713}{0.381}{0.917} & \ci{0.658}{0.607}{0.704} & \ci{1.16}{1.04}{1.29} \\
\midrule
\multicolumn{8}{@{}l}{\textsc{forma $-$ fit, canonical reading}}\\
Compact $-$ GNM & & \cellcolor{accentblue!22}\ci{+0.048}{+0.004}{+0.094} & \cellcolor{accentred!20}\ci{$-$0.118}{$-$0.180}{$-$0.061} & \ci{$-$0.024}{$-$0.100}{+0.056} & \ci{$-$0.071}{$-$0.247}{+0.036} & \ci{$-$0.016}{$-$0.069}{+0.032} & \ci{$-$0.02}{$-$0.10}{+0.07} \\
Compact $-$ FLAME & & \ci{+0.033}{$-$0.014}{+0.081} & \cellcolor{accentred!20}\ci{$-$0.078}{$-$0.149}{$-$0.011} & \ci{+0.013}{$-$0.073}{+0.102} & \ci{$-$0.035}{$-$0.226}{+0.098} & \ci{$-$0.017}{$-$0.076}{+0.037} & \ci{$-$0.07}{$-$0.15}{+0.02} \\
\addlinespace[2pt]
Full $-$ GNM & & \textcolor{gray}{\ci{+0.201}{+0.150}{+0.266}} & \textcolor{gray}{\ci{+0.091}{+0.036}{+0.149}} & \textcolor{gray}{\ci{+0.078}{+0.011}{+0.153}} & \textcolor{gray}{\ci{$-$0.045}{$-$0.231}{+0.069}} & \cellcolor{accentblue!22}\ci{+0.078}{+0.036}{+0.119} & \cellcolor{accentblue!22}\ci{$-$0.20}{$-$0.27}{$-$0.13} \\
Full $-$ FLAME & & \textcolor{gray}{\ci{+0.187}{+0.131}{+0.253}} & \textcolor{gray}{\ci{+0.131}{+0.064}{+0.198}} & \textcolor{gray}{\ci{+0.115}{+0.047}{+0.189}} & \textcolor{gray}{\ci{$-$0.009}{$-$0.201}{+0.123}} & \cellcolor{accentblue!22}\ci{+0.077}{+0.031}{+0.118} & \cellcolor{accentblue!22}\ci{$-$0.26}{$-$0.33}{$-$0.19} \\
\addlinespace[2pt]
Open $-$ GNM & & \cellcolor{accentblue!22}\ci{+0.058}{+0.005}{+0.105} & \cellcolor{accentred!20}\ci{$-$0.104}{$-$0.176}{$-$0.041} & \ci{$-$0.003}{$-$0.087}{+0.082} & \ci{+0.000}{$-$0.147}{+0.162} & \cellcolor{accentblue!22}\ci{+0.078}{+0.027}{+0.125} & \cellcolor{accentblue!22}\ci{$-$0.20}{$-$0.29}{$-$0.12} \\
Open $-$ FLAME & & \ci{+0.044}{$-$0.010}{+0.094} & \ci{$-$0.064}{$-$0.147}{+0.015} & \ci{+0.033}{$-$0.055}{+0.124} & \ci{+0.036}{$-$0.102}{+0.191} & \cellcolor{accentblue!22}\ci{+0.077}{+0.028}{+0.124} & \cellcolor{accentblue!22}\ci{$-$0.26}{$-$0.35}{$-$0.17} \\
\addlinespace[2pt]
DGCNN $-$ GNM & & \ci{+0.012}{$-$0.026}{+0.052} & \cellcolor{accentred!20}\ci{$-$0.221}{$-$0.283}{$-$0.168} & \ci{$-$0.005}{$-$0.067}{+0.060} & \ci{$-$0.064}{$-$0.191}{+0.015} & \ci{$-$0.023}{$-$0.072}{+0.022} & \ci{+0.02}{$-$0.05}{+0.10} \\
DGCNN $-$ FLAME & & \ci{$-$0.002}{$-$0.047}{+0.044} & \cellcolor{accentred!20}\ci{$-$0.180}{$-$0.247}{$-$0.124} & \ci{+0.032}{$-$0.042}{+0.103} & \ci{$-$0.028}{$-$0.157}{+0.059} & \ci{$-$0.024}{$-$0.077}{+0.023} & \ci{$-$0.02}{$-$0.10}{+0.06} \\
\addlinespace[2pt]
DGCNN-O $-$ GNM & & \cellcolor{accentblue!22}\ci{+0.105}{+0.054}{+0.161} & \ci{$-$0.056}{$-$0.129}{+0.018} & \ci{+0.044}{$-$0.019}{+0.111} & \ci{+0.144}{$-$0.042}{+0.401} & \cellcolor{accentblue!22}\ci{+0.078}{+0.030}{+0.125} & \ci{$-$0.02}{$-$0.10}{+0.06} \\
DGCNN-O $-$ FLAME & & \cellcolor{accentblue!22}\ci{+0.090}{+0.036}{+0.147} & \ci{$-$0.015}{$-$0.105}{+0.067} & \cellcolor{accentblue!22}\ci{+0.080}{+0.010}{+0.154} & \ci{+0.180}{$-$0.040}{+0.436} & \cellcolor{accentblue!22}\ci{+0.077}{+0.029}{+0.121} & \ci{$-$0.07}{$-$0.15}{+0.01} \\
\bottomrule
\end{tabular*}

\vspace{6pt}
\begin{tabular*}{\textwidth}{@{}ll@{\extracolsep{\fill}}ccccc@{}}
\toprule
\multicolumn{7}{@{}l}{\textsc{(b) spearman with sr}}\\
 & Reading & HIFI3D & FaceScape & FaceVerse & FaMoS & Ava-256 \\
\midrule
GNM fit$^\dagger$ & model, $k{=}1.698$ & \ci{0.607}{0.532}{0.679} & \ci{0.854}{0.803}{0.894} & \ci{0.327}{0.239}{0.402} & \ci{0.766}{0.592}{0.880} & \ci{0.709}{0.648}{0.758} \\
GNM fit$^\dagger$ & canonical, $k{=}1.569$ & \ci{0.602}{0.518}{0.676} & \ci{0.853}{0.804}{0.894} & \ci{0.319}{0.230}{0.394} & \ci{0.816}{0.651}{0.914} & \ci{0.712}{0.648}{0.764} \\
\midrule
FLAME 2023 fit$^\dagger$ & model, $k{=}1.610$ & \ci{0.597}{0.518}{0.673} & \ci{0.820}{0.757}{0.870} & \ci{0.293}{0.209}{0.368} & \ci{0.791}{0.626}{0.889} & \ci{0.688}{0.631}{0.737} \\
FLAME 2023 fit$^\dagger$ & canonical, $k{=}1.513$ & \ci{0.592}{0.499}{0.673} & \ci{0.826}{0.770}{0.876} & \ci{0.284}{0.200}{0.361} & \ci{0.826}{0.668}{0.914} & \ci{0.693}{0.631}{0.746} \\
\midrule
\multicolumn{7}{@{}l}{\textsc{forma $-$ fit, canonical reading}}\\
Compact $-$ GNM & & \ci{+0.020}{$-$0.038}{+0.075} & \cellcolor{accentred!20}\ci{$-$0.107}{$-$0.159}{$-$0.064} & \ci{$-$0.033}{$-$0.103}{+0.038} & \ci{$-$0.075}{$-$0.209}{+0.067} & \cellcolor{accentred!20}\ci{$-$0.049}{$-$0.099}{$-$0.003} \\
Compact $-$ FLAME & & \ci{+0.030}{$-$0.038}{+0.102} & \cellcolor{accentred!20}\ci{$-$0.079}{$-$0.138}{$-$0.025} & \ci{+0.002}{$-$0.083}{+0.088} & \ci{$-$0.086}{$-$0.224}{+0.046} & \ci{$-$0.030}{$-$0.089}{+0.025} \\
\addlinespace[2pt]
Full $-$ GNM & & \textcolor{gray}{\ci{+0.268}{+0.203}{+0.341}} & \textcolor{gray}{\ci{+0.068}{+0.031}{+0.111}} & \textcolor{gray}{\ci{+0.115}{+0.046}{+0.190}} & \textcolor{gray}{\ci{$-$0.203}{$-$0.469}{$-$0.019}} & \ci{$-$0.004}{$-$0.044}{+0.034} \\
Full $-$ FLAME & & \textcolor{gray}{\ci{+0.278}{+0.199}{+0.370}} & \textcolor{gray}{\ci{+0.095}{+0.050}{+0.150}} & \textcolor{gray}{\ci{+0.150}{+0.078}{+0.228}} & \textcolor{gray}{\ci{$-$0.213}{$-$0.486}{$-$0.028}} & \ci{+0.014}{$-$0.037}{+0.063} \\
\addlinespace[2pt]
Open $-$ GNM & & \ci{$-$0.035}{$-$0.112}{+0.035} & \cellcolor{accentred!20}\ci{$-$0.127}{$-$0.178}{$-$0.080} & \ci{+0.019}{$-$0.051}{+0.088} & \ci{$-$0.090}{$-$0.249}{+0.059} & \ci{$-$0.033}{$-$0.081}{+0.016} \\
Open $-$ FLAME & & \ci{$-$0.024}{$-$0.109}{+0.064} & \cellcolor{accentred!20}\ci{$-$0.100}{$-$0.157}{$-$0.044} & \ci{+0.054}{$-$0.026}{+0.136} & \ci{$-$0.100}{$-$0.257}{+0.040} & \ci{$-$0.014}{$-$0.074}{+0.040} \\
\addlinespace[2pt]
DGCNN $-$ GNM & & \ci{+0.025}{$-$0.022}{+0.073} & \cellcolor{accentred!20}\ci{$-$0.196}{$-$0.252}{$-$0.145} & \ci{$-$0.002}{$-$0.061}{+0.059} & \ci{$-$0.062}{$-$0.237}{+0.111} & \ci{$-$0.035}{$-$0.083}{+0.012} \\
DGCNN $-$ FLAME & & \ci{+0.035}{$-$0.026}{+0.102} & \cellcolor{accentred!20}\ci{$-$0.169}{$-$0.231}{$-$0.112} & \ci{+0.033}{$-$0.037}{+0.107} & \ci{$-$0.072}{$-$0.254}{+0.089} & \ci{$-$0.016}{$-$0.072}{+0.039} \\
\addlinespace[2pt]
DGCNN-O $-$ GNM & & \ci{+0.032}{$-$0.025}{+0.094} & \cellcolor{accentred!20}\ci{$-$0.088}{$-$0.135}{$-$0.046} & \cellcolor{accentblue!22}\ci{+0.069}{+0.009}{+0.134} & \ci{$-$0.034}{$-$0.211}{+0.121} & \ci{$-$0.005}{$-$0.056}{+0.043} \\
DGCNN-O $-$ FLAME & & \ci{+0.042}{$-$0.032}{+0.125} & \cellcolor{accentred!20}\ci{$-$0.060}{$-$0.115}{$-$0.007} & \cellcolor{accentblue!22}\ci{+0.104}{+0.036}{+0.175} & \ci{$-$0.044}{$-$0.240}{+0.102} & \ci{+0.014}{$-$0.045}{+0.067} \\
\bottomrule
\end{tabular*}
\end{table*}

\minisection{Composed rigid ICP.} The composition also improves rigid ICP. On Ava-256, its FR correlation rises from 0.624 to 0.712 (Tab.~\ref{supp:tab:full_fr}). We applied the composition to rigid ICP after the Ava-256 evaluation, so this analysis is post hoc. The shape term is the size-normalized ICP distance, $S$ is the centroid size of the whole input mesh, and the constant is calibrated with the same rule on the same held-out synthetic pairs ($k=1.708$).

Composed rigid ICP is then above the composed GNM fit and above FORMA-Compact, with intervals above zero. Its difference from the composed FLAME fit has an interval that includes zero. FORMA-Full and FORMA-Open remain slightly higher in point estimate.

On the validation domains the result is mixed. Composed rigid ICP is slightly below FORMA-Compact on HIFI3D and well below it on FaceScape. The same composition was not computed for original NoW.

\subsection{Landmark noise and the detector}
\label{supp:sec:landmarks}
Landmark-based protocols are little affected by realistic landmark errors when they end with an ICP stage.

The protocols use exact landmarks on the synthetic validation data. On FaMoS and Ava-256, a 68-point 2D detector is applied to rendered faces, and its predictions are projected back onto each mesh.

To measure the effect of landmark errors, we take a uniform 8\% subsample of the validation comparisons and compare three conditions: exact landmarks, landmarks displaced by random noise with standard deviation $\sigma$ per axis, and detected landmarks (Tab.~\ref{supp:tab:landmarks}).

The detector errs by 3.54\,mm on HIFI3D and by 2.90\,mm on FaceScape, on average over the seven NoW landmarks. Both NoW variants change little under these errors. Their final ICP stage refines the alignment given by the landmarks, which is consistent with this result. REALY and Stirling/ESRC degrade more.

Two details complete the setup. On Ava-256, detection falls back to a bounding-box estimate for 7 of 1{,}200 meshes, below the 2\% threshold fixed in advance. Landmark definitions on the FLAME topology follow the FLAME 2020 landmark embedding. They are used for FaMoS canonicalization, for the Ava-256 face patch and for the exact validation landmarks.

\begin{table}[tp]
  \centering
  \scriptsize
  \caption{\textbf{Landmark sensitivity.} Spearman correlation with FR of the landmark-based protocols, with exact landmarks, with Gaussian noise of standard deviation $\sigma$ added to them, and with detected landmarks (no-crop rows of the 8\% subsample). Shading: loss of at least 0.02 with respect to exact landmarks, darker for larger losses.}
  \label{supp:tab:landmarks}
  \setlength{\tabcolsep}{2pt}
  \begin{tabular*}{\linewidth}{@{}l@{\extracolsep{\fill}}cccccc@{}}
\toprule
 & & \multicolumn{4}{c}{Gaussian noise, mm} & \\
\cmidrule(lr){3-6}
Protocol & exact & $\sigma{=}1$ & $\sigma{=}2$ & $\sigma{=}3$ & $\sigma{=}5$ & detector \\
\midrule
\multicolumn{7}{@{}l}{\textsc{hifi3d}}\\
\quad NoW original & 0.412 & 0.411 & 0.410 & 0.410 & 0.409 & 0.413 \\
\quad NoW metrical & 0.694 & 0.694 & 0.693 & 0.692 & 0.690 & 0.685 \\
\quad REALY & 0.488 & 0.479 & \cellcolor{accentred!14}0.451 & \cellcolor{accentred!21}0.381 & \cellcolor{accentred!39}0.197 & \cellcolor{accentred!17}0.419 \\
\quad Stirling/ESRC & 0.458 & 0.447 & \cellcolor{accentred!15}0.407 & \cellcolor{accentred!21}0.346 & \cellcolor{accentred!33}0.224 & \cellcolor{accentred!18}0.375 \\
\midrule
\multicolumn{7}{@{}l}{\textsc{facescape}}\\
\quad NoW original & 0.622 & 0.621 & 0.621 & 0.621 & 0.619 & 0.616 \\
\quad NoW metrical & 0.677 & 0.676 & 0.676 & 0.676 & 0.674 & 0.678 \\
\quad REALY & 0.614 & \cellcolor{accentred!13}0.588 & \cellcolor{accentred!21}0.504 & \cellcolor{accentred!33}0.383 & \cellcolor{accentred!50}0.212 & \cellcolor{accentred!25}0.467 \\
\quad Stirling/ESRC & 0.578 & 0.574 & \cellcolor{accentred!16}0.521 & \cellcolor{accentred!24}0.436 & \cellcolor{accentred!42}0.254 & \cellcolor{accentred!19}0.490 \\
\bottomrule
\end{tabular*}
\end{table}

\subsection{Non-rigid ICP: residual versus correspondence}
\label{supp:sec:nicpcorr}
Non-rigid ICP agrees better with the references when it is used to find correspondences than when its residual is used as the distance.

Non-rigid ICP (NICP) deforms one mesh onto the other. The pairwise NICP pipeline of the main evaluation takes as distance the residual of this fit: the mean point-to-triangle distance that remains between the deformed source and the target. A second reading of the same fit, with the same settings, uses the deformation only to establish correspondences. Its distance is the mean distance between each point of the undeformed, rigidly aligned mesh and its corresponding target point, averaged over both directions. The nICP step of REALY~\cite{REALYS} uses this reading.

We evaluate the correspondence reading on the non-crop rows of the 8\% validation subsample used for the landmark study, with 95\% subject-bootstrap intervals and paired differences (Tab.~\ref{supp:tab:nicpcorr}). A comparison is excluded from every column when NICP fails in either direction. This leaves 7{,}802 of 7{,}942 rows on HIFI3D and 6{,}293 of 7{,}916 on FaceScape. On FaceScape, the second direction fails on 794 comparisons in addition to the 828 failures of the first.

Under FR, in millimeters, the correspondence reading exceeds both the residual and rigid ICP on both datasets. Under SR, after size normalization, it exceeds rigid ICP on both datasets. On HIFI3D the size-normalized residual is already above rigid ICP, and the interval of the difference between the two NICP readings includes zero.

The correspondence reading is not better than FORMA. We compare it with the uncalibrated $d_F$ of FORMA-Compact (seed 1) under FR. On HIFI3D the interval of the difference includes zero (\pd{+0.051}{-0.015}{+0.115}), and on FaceScape the correspondence reading is lower (\pd{-0.066}{-0.124}{-0.011}).

\begin{table}[tp]
  \centering
  \scriptsize
  \caption{\textbf{Pairwise NICP read as a residual or used for correspondences}, on the non-crop rows of the 8\% validation subsample. Spearman correlation with the reference; paired differences with 95\% subject-bootstrap intervals. FR uses millimeters and SR uses size-normalized coordinates. Shading: the interval of the difference excludes zero.}
  \label{supp:tab:nicpcorr}
  \setlength{\tabcolsep}{3pt}
\begin{tabular*}{\linewidth}{@{}l@{\extracolsep{\fill}}cc@{}}
\toprule
 & FR, mm & SR, size-normalized \\
\midrule
\multicolumn{3}{@{}l}{\textsc{hifi3d}} \\
\quad NICP correspondence & \ci{0.695}{0.615}{0.757} & \ci{0.634}{0.570}{0.686} \\
\quad NICP residual & \ci{0.499}{0.421}{0.577} & \ci{0.600}{0.546}{0.656} \\
\quad Rigid ICP & \ci{0.649}{0.574}{0.710} & \ci{0.585}{0.527}{0.637} \\
\addlinespace[2pt]
\quad corr.\ $-$ residual & \cellcolor{accentblue!22}\ci{+0.196}{+0.102}{+0.294} & \ci{+0.034}{$-$0.010}{+0.082} \\
\quad corr.\ $-$ rigid ICP & \cellcolor{accentblue!22}\ci{+0.046}{+0.014}{+0.082} & \cellcolor{accentblue!22}\ci{+0.049}{+0.025}{+0.074} \\
\midrule
\multicolumn{3}{@{}l}{\textsc{facescape}} \\
\quad NICP correspondence & \ci{0.632}{0.563}{0.695} & \ci{0.678}{0.615}{0.734} \\
\quad NICP residual & \ci{0.381}{0.297}{0.461} & \ci{0.410}{0.337}{0.485} \\
\quad Rigid ICP & \ci{0.460}{0.389}{0.526} & \ci{0.489}{0.422}{0.552} \\
\addlinespace[2pt]
\quad corr.\ $-$ residual & \cellcolor{accentblue!22}\ci{+0.251}{+0.199}{+0.305} & \cellcolor{accentblue!22}\ci{+0.269}{+0.216}{+0.323} \\
\quad corr.\ $-$ rigid ICP & \cellcolor{accentblue!22}\ci{+0.172}{+0.139}{+0.208} & \cellcolor{accentblue!22}\ci{+0.189}{+0.153}{+0.225} \\
\bottomrule
\end{tabular*}
\end{table}

\section{Robustness to hyperparameters}
\label{supp:sec:robust}
The results depend little on the settings of the baselines and on the exact value of $c$, the one constant of FORMA. Reasonable settings move the FR correlation of rigid ICP by at most 0.015. The calibrated $c$ is within 0.042 of the best value that could be chosen with the evaluation references. Large changes appear only when a setting changes what the pipeline measures. The analysis is descriptive and post hoc.

\minisection{Settings of the baselines.}
We change the baselines in three ways: their operational parameters, the removal of a stage, and extreme schedules for NICP, that is, extreme sequences of its stiffness values. The study uses an 8\% subsample of the HIFI3D and FaceScape comparisons, and FaMoS recognition.

Operational parameters change little. For rigid ICP we try nine settings, which vary the iterations, the initialization, the distance thresholds and the rejection rules. The FR correlation stays within a range of 0.015 [0.007, 0.030] on HIFI3D and of 0.006 [0.003, 0.010] on FaceScape. Tab.~\ref{supp:tab:operational_ranges} gives the ranges of the other baselines, with the ICP stage of NoW kept and the two extreme NICP schedules excluded. These ranges describe the configurations we evaluated, not all plausible settings.

For comparison, the two seeds of calibrated FORMA-Compact differ by 0.018 on HIFI3D and by 0.005 on FaceScape.

\begin{table}[tp]
\centering\scriptsize
\caption{\textbf{FR correlation over operational configurations}: minimum--maximum and spread of the point estimates. NICP: default, changed convergence tolerance and iteration cap. NoW: all settings except the removal of ICP. These are ranges over configurations, not confidence intervals.}
\label{supp:tab:operational_ranges}
\setlength{\tabcolsep}{2pt}
\begin{tabular}{lcccc}
\toprule
 & \multicolumn{2}{c}{HIFI3D} & \multicolumn{2}{c}{FaceScape}\\
Method & min--max & spread & min--max & spread\\
\midrule
Rigid ICP & 0.642--0.657 & 0.015 & 0.461--0.467 & 0.006\\
Pairwise NICP & 0.399--0.499 & 0.100 & 0.313--0.385 & 0.072\\
Metrical NoW & 0.639--0.684 & 0.045 & 0.635--0.676 & 0.041\\
\bottomrule
\end{tabular}
\end{table}

The other two kinds of change alter what the pipeline measures, so they are not comparable with the ranges above. Removing the ICP stage of NoW leaves only its Procrustes alignment on the landmarks, and lowers the FR correlation by 0.27 on HIFI3D and by 0.43 on FaceScape. The two extreme NICP schedules, taken from the menpo3d library, let the deformation absorb almost all the difference between the meshes. They give FR correlations near zero and a FaMoS rank-1 of zero. With these cases included, the ranges of both methods grow to between 0.27 and 0.47.

\minisection{Sensitivity to $c$.}
The calibrated $c$ is close to the best value that could be chosen. The constant $c$ is the only one that FORMA uses at inference. It is calibrated without evaluation data, as the ratio of the median reference distance to the median predicted distance on held-out pairs of the training generators: 0.405 for FORMA-Compact, 0.426 for FORMA-Full and 0.269 for FORMA-Open. We compare it with an oracle: for each domain, the value of $c$ that maximizes the FR correlation on a grid (Tab.~\ref{supp:tab:csens}). The oracle uses the evaluation references, so it is optimistic.

The oracle gains at most 0.042 in Spearman correlation over the calibrated $c$ (FORMA-DGCNN on FaceScape). Few gains have intervals that exclude zero: on FaceScape for FORMA-Compact (+0.028 and +0.032), FORMA-Open (+0.017) and FORMA-DGCNN (+0.042), and on HIFI3D, FaceVerse and neutral FaceVerse for FORMA-Full (up to +0.033). For FORMA-DGCNN-Open, every interval includes zero.

The correlation is flat over a wide range of $c$. The curves flatten above $c\approx0.5$, and the correlation drops sharply only below $c\approx0.2$, on FaceScape and FaceVerse. In our runs, the calibrated $c$ is almost always at or below the oracle value.

These changes are of the same size as the operational ranges of metrical NoW on HIFI3D and FaceScape (0.045 and 0.041), and smaller than those of pairwise NICP (0.100 and 0.072) (Tab.~\ref{supp:tab:operational_ranges}). The comparison is descriptive, and the two studies use different subsamples.

\begin{table*}[tp]
  \centering
  \scriptsize
  \caption{\textbf{Sensitivity of $d_F$ to $c$}, on the no-crop rows of the validation matrix. $\hat c$: calibrated value. $c^\star$: value that maximizes the Spearman correlation with FR on a grid from 0.01 to 3; it is chosen on the evaluation references and is therefore optimistic. $\Delta = \rho_{FR}(c^\star) - \rho_{FR}(\hat c)$, paired, with 95\% interval. Shading: the interval of $\Delta$ excludes zero, so the calibrated value is measurably below the optimum. s1, s2: seeds. $^{\mathrm{ind}}$Compact recipe with a DGCNN encoder, mean of three seeds, with $c^\star$ on the mean curve.}
  \label{supp:tab:csens}
  \setlength{\tabcolsep}{3pt}
\begin{tabular*}{\textwidth}{@{}l@{\extracolsep{\fill}}cccccc@{}}
\toprule
Model & $\hat c$ & HIFI3D & FaceScape & FaceVerse & FV neutral & FaMoS \\
\midrule
\multicolumn{7}{@{}l}{\textsc{$\Delta$: gain of $c^\star$ over $\hat c$ in spearman correlation with fr}} \\
\ours{Compact, s1} & 0.405 & \ci{+0.006}{$-$0.002}{+0.013} & \cellcolor{accentred!18}\ci{+0.028}{+0.009}{+0.046} & \ci{+0.004}{$-$0.010}{+0.019} & \ci{+0.006}{$-$0.013}{+0.025} & \ci{+0.008}{$-$0.022}{+0.052} \\
\ours{Compact, s2} & 0.405 & \ci{+0.006}{$-$0.003}{+0.015} & \cellcolor{accentred!18}\ci{+0.032}{+0.011}{+0.050} & \ci{+0.007}{$-$0.009}{+0.021} & \ci{+0.010}{$-$0.012}{+0.028} & \ci{+0.010}{$-$0.048}{+0.093} \\
\ours{Full} & 0.426 & \cellcolor{accentred!18}\ci{+0.011}{+0.004}{+0.019} & \ci{+0.001}{$-$0.002}{+0.003} & \cellcolor{accentred!18}\ci{+0.024}{+0.004}{+0.043} & \cellcolor{accentred!18}\ci{+0.033}{+0.009}{+0.055} & \ci{+0.008}{$-$0.018}{+0.045} \\
\ours{Open} & 0.269 & \ci{+0.002}{$-$0.002}{+0.006} & \cellcolor{accentred!18}\ci{+0.017}{+0.004}{+0.030} & \ci{+0.014}{$-$0.006}{+0.033} & \ci{+0.025}{$-$0.003}{+0.057} & \ci{+0.003}{$-$0.027}{+0.029} \\
\ours{DGCNN-Open, s1} & 0.310 & \ci{+0.001}{$-$0.002}{+0.004} & \ci{+0.012}{$-$0.003}{+0.025} & \ci{+0.016}{$-$0.007}{+0.039} & \ci{+0.022}{$-$0.008}{+0.055} & \ci{+0.004}{$-$0.020}{+0.024} \\
\ours{DGCNN$^{\mathrm{ind}}$} & 0.457--0.464 & \ci{+0.010}{$-$0.001}{+0.021} & \cellcolor{accentred!18}\ci{+0.042}{+0.018}{+0.063} & \ci{+0.007}{$-$0.008}{+0.021} & \ci{+0.018}{$-$0.004}{+0.040} & \ci{+0.003}{$-$0.014}{+0.019} \\
\midrule
\multicolumn{7}{@{}l}{\textsc{$c^\star$: best value on the evaluation references}} \\
\ours{Compact, s1} & 0.405 & 0.48 & 0.77 & 0.52 & 0.54 & 0.47 \\
\ours{Compact, s2} & 0.405 & 0.49 & 0.74 & 0.56 & 0.59 & 0.56 \\
\ours{Full} & 0.426 & 0.54 & 0.46 & 0.69 & 0.74 & 0.38 \\
\ours{Open} & 0.269 & 0.30 & 0.38 & 0.44 & 0.49 & 0.30 \\
\ours{DGCNN-Open, s1} & 0.310 & 0.34 & 0.41 & 0.51 & 0.55 & 0.35 \\
\ours{DGCNN$^{\mathrm{ind}}$} & 0.457--0.464 & 0.59 & 1.07 & 0.63 & 0.75 & 0.50 \\
\midrule
\multicolumn{7}{@{}l}{\textsc{range: values of $c$ within 0.01 of the maximum}} \\
\ours{Compact, s1} & 0.405 & 0.39--0.59 & 0.50--3.00 & 0.36--1.01 & 0.38--1.02 & 0.39--0.62 \\
\ours{Compact, s2} & 0.405 & 0.39--0.60 & 0.51--1.98 & 0.38--1.17 & 0.41--1.22 & 0.41--0.72 \\
\ours{Full} & 0.426 & 0.44--0.65 & 0.36--0.66 & 0.50--1.23 & 0.54--1.47 & 0.31--0.43 \\
\ours{Open} & 0.269 & 0.23--0.38 & 0.30--0.56 & 0.29--1.92 & 0.33--2.44 & 0.22--0.36 \\
\ours{DGCNN-Open, s1} & 0.310 & 0.27--0.42 & 0.32--0.59 & 0.35--2.13 & 0.37--2.50 & 0.29--0.43 \\
\ours{DGCNN$^{\mathrm{ind}}$} & 0.457--0.464 & 0.47--0.72 & 0.66--3.00 & 0.44--1.20 & 0.52--1.64 & 0.35--0.70 \\
\bottomrule
\end{tabular*}
\end{table*}

\section{Training recipe}
\label{supp:sec:training}

This section gives the recipe as implemented, with the points where FORMA-Compact, FORMA-Full and FORMA-Open differ. It then reports four controls on its design: the choice of encoder, a single code trained on FR, the loss terms, and a late-interaction variant. Model selection and calibration on synthetic pairs are separate steps, and neither uses the Ava-256 evaluation identities.

\minisection{Architecture and preprocessing.}
All three models share one architecture: four DiffusionNet blocks of width 128, spectral diffusion with 128 eigenvectors, and gradient features with learned rotations. There are no normalization layers and no effective dropout. Each factorized model has 724{,}481 parameters.

The input keeps its physical size. Coordinates are centered using areas of low-pass geometry, put in a canonical frame and divided by 100\,mm. The frame is set for each mesh on its own: by a rotation fixed once from template correspondences when the template is known, and by seven landmarks for the FaMoS scans, where the estimated scale is undone. Neither procedure aligns pairs of identities. The operators are computed on geometry scaled to unit area, with a cotangent Laplacian and lumped vertex mass. Eigenvalues are divided by the largest retained eigenvalue, and gradients by its square root. The learned diffusion times start at zero and are clamped to at least $10^{-8}$ at each forward pass.

Vertex features are then pooled into one vector per mesh. Each vertex feature passes through a bottleneck $256\to128\to256$ with ReLU. During training, Gaussian noise of standard deviation 0.01 is added to it before pooling. Pooling concatenates the area-weighted mean and the unweighted maximum over vertices. The weights of the mean are the normalized barycentric areas of the geometry reconstructed with the first 64 eigenvectors, evaluated on the augmented input.

Two heads read the pooled vector. The shape head is linear, $512\to256$, without output normalization. The size head is $512\to64\to1$ with SiLU; its final weights start at zero and its bias at the mean log centroid size.

\minisection{Targets and batches.}
The two heads have different targets. Shape training uses the neutral SR, divided by the training unit 0.244117. Size training uses the neutral log centroid size in millimeters, also for expressive or cropped views.

A local batch contains five identities with six meshes each, all from one domain. FORMA-Compact alternates equally between its three domains, in four blocks of 18 epochs. At each visit of an identity, six labels are drawn among the original mesh, the remeshed, downsampled, upsampled, noisy and cropped variants, and the available expression groups. An ICT expression group pools four expressions, and GNM has one or two expressive views. The share of expressive views is 0.2315 for ICT and 0.1968 for GNM; BFM has none.

The BFM identities of the Compact recipe need a note. They come from a remeshed archive that was aligned with scale before remeshing, so their sizes are not physical (coefficient of variation 1.9\%). The size head of FORMA-Compact, and of its DGCNN variant, is therefore not trained on them. FORMA-Full generates BFM 2019 identities on the fly, and FORMA-Open and FORMA-DGCNN-Open use no BFM.

FORMA-Full and FORMA-Open generate their data during training. Each identity gives six views, one per discretization variant, and half of them are expressive. Every domain receives the same number of steps, with a soft cap of four reuses per identity. Full samples seven generators and FaMoS; Open samples three generators. Their coefficients follow a mixture of 80\% $\mathcal N(0,1)$ and 20\% $\mathcal N(0,4)$, truncated at absolute value 3.5, whereas the ICT and GNM coefficients of Compact are untruncated standard normals. Full and Open also evaluate the forward pass in groups and include the expression flag in the label of a mesh pair. These changes of sampling and optimization come together with the longer training.

\minisection{Losses.}
The loss has four kinds of term: stress, which matches distances to their targets up to a common scale; ranking; identity consistency; and size. Write $\iota(m)$ for the identity of mesh $m$ and $\ell(m)$ for its discretization or expression label. Write $M_b$ for the six meshes of identity $b$ and $\bar \vu_b$ for their mean code.

The stress is defined on a set $P$ of eligible pairs:
\begin{equation}
 T(P)=\min\left(10,\frac1{|P|}\sum_{o\in P}
 \operatorname{SL1}(\widetilde d_o,\widetilde g_o)\right),
\end{equation}
where $\widetilde d_o=d_o/\max(\bar d_P,10^{-6})$ and $\widetilde g_o=g_o/\max(\bar g_P,10^{-6})$. Here $d_o$ is the predicted distance of pair $o$, $g_o$ is its identity target, the bars are means over $P$, and SL1 is the smooth L1 loss with transition at one. We apply it at two levels. The subject stress $L_S^{\rm subj}$ uses all ordered pairs of distinct identities, with distances $\sqrt{\|\bar \vu_a-\bar \vu_b\|^2+10^{-6}}$ between mean codes. The mesh stress $L_S^{\rm mesh}$ uses the unordered pairs of meshes $m<n$ with $\iota(m)\ne\iota(n)$ and $\ell(m)\ne\ell(n)$, with distances $\|\vu_m-\vu_n\|$. It is zero if fewer than two pairs are eligible.

The subject ranking compares triplets of identities. At each step, each distributed process draws 717 hard and 307 random triplets $(i,j,k)$ with replacement. In a hard triplet, $k$ is drawn from the three identities nearest to $i$ in the target and $j$ from the three farthest; if $j=k$, $j$ advances cyclically. In a random triplet the indices are uniform, with cyclic corrections $j\leftarrow j+1$ if $j=i$, $k\leftarrow k+2$ if $k=i$, then $k\leftarrow k+1$ if $k=j$, modulo five. We retain the triplets with $g_{ij}>g_{ik}+0.02$ and average $[0.05-(D_{ij}-D_{ik})]_+$, with $D_{ij}=\|\bar \vu_i-\bar \vu_j\|$. $L_R^{\rm subj}$ averages the hard and the random means that are not empty, and is zero when both are empty.

The mesh ranking compares pairs of observations. We draw 2{,}868 ordered pairs of distinct eligible observations, retain those whose targets differ by more than 0.02 in magnitude, and take up to 717 with the largest target difference. We add 307 random pairs of observations that pass the same threshold. For their union $Q$,
\begin{align}
 h_{oo'}&=[0.05-\operatorname{sgn}(g_o-g_{o'})(d_o-d_{o'})]_+,\\
 L_R^{\rm mesh}&=\min\left(10,\frac1{|Q|}\sum_{(o,o')\in Q}h_{oo'}\right).
\end{align}

Identity consistency pulls the meshes of one identity toward their mean code. $L_{\rm id}$ averages $\|\vu_m-\bar \vu_b\|^2/(256|M_b|)$ over the meshes of the identities with at least two labels. If there are none, it uses all identities with at least two meshes.

The size loss is
\begin{equation}
 L_{\rm size}=\frac{\sum_m v_m(s_m-\log S_{\iota(m)}-\log \va_m)^2}
 {\max(1,\sum_m v_m)},
\end{equation}
where $\va_m$ is the size factor of the augmentation, with independent $\log \va_m\sim U[\log0.8,\log1.25]$. The mask $v_m$ is zero for BFM in Compact and one otherwise; Full and Open have no size mask.

The total loss has constant weights and no warm-up:
\begin{align}
 L={}&L_S^{\rm subj}+L_S^{\rm mesh}
 +0.5(L_R^{\rm subj}+L_R^{\rm mesh})\nonumber\\
 &+0.25L_{\rm id}+L_{\rm size}.
\end{align}
Each distributed process computes its own loss, and gradients are averaged across processes.

\minisection{Augmentation.}
Two augmentations act on the input. The first is the log-uniform size factor of the size loss. The second is coordinate noise, enabled with probability 0.6 per batch. Its magnitude $\sigma$ is drawn log-uniformly from $5\times10^{-4}$ to $2\times10^{-2}$ in input units, and its type is translation, rotation or vertex jitter, with relative weights $4:2:1$. Jitter is independent $\mathcal N(0,\sigma^2)$. Rotation uses a uniform axis and an angle in $\pm(0.5+12\sigma)$ degrees. Translation has per-axis standard deviation $0.001+0.03\sigma$. The operators are not recomputed after this noise.

\minisection{Optimization and checkpoints.}
All models use Adam~\cite{kingma2015adam} with learning rate $10^{-4}$, $(\beta_1,\beta_2)=(0.9,0.999)$, $\epsilon=10^{-8}$ and coupled L2 weight decay $10^{-6}$. The global gradient norm is clipped at one. Computation uses FP32 with TF32 and no mixed-precision scaling.

The evaluated checkpoint is always the last exponential moving average (EMA) of the weights. The EMA has decay 0.999 from the first step, starts at the initial weights and has no bias correction. Best-score checkpoints are not used, and there is no early stopping.

The models differ in length and schedule. Compact uses seeds 1234 and 2345, with 21{,}096 steps each and a constant learning rate. Full and Open use seed 1234, three distributed processes and global batches of 15 identities and 90 meshes. Their learning rate drops to $10^{-5}$ at step 297{,}001 for Full and 207{,}001 for Open, for total budgets of 330{,}000 and 230{,}000 steps. Training is not deterministic.

Compact trains in about 4.9 hours on one A100 per seed. Full takes 82.9 hours, on three A100s and then on three A10s, and Open about 60.6 hours on three A10s. Over training, Full and Open used 190{,}168 and 161{,}938 identity groups, and 29.7 and 20.7 million views. These are counts of what the stream produced, not sizes of a fixed training set.

\minisection{Held-out monitoring and calibration populations.}
Monitoring and calibration use identities that are held out from training, and monitoring does not select the reported checkpoint.

FORMA-Compact holds out 1{,}200 identities (108 BFM, 992 ICT, 100 GNM). Of these, 16 BFM and 16 GNM identities are evaluated during training, for logging only. Its constant $c$ is calibrated on 100 identities per training domain, in five non-crop variants, which gives 297{,}000 eligible pairs.

FORMA-Full monitors 32 held-out identities per generator and six FaMoS training people excluded from training. FORMA-Open monitors 96 synthetic identities. Their constants are calibrated on neutral non-crop views: 567 views from seven generators for Full (17{,}808 pairs), and 241 views from three generators for Open (7{,}474 pairs).

Retraining changes the result through $c$. Five training runs of the Compact recipe, the two reported seeds and three reruns with the current code, give FR correlations on HIFI3D between 0.70 and 0.75. The difference between the reported seeds and the reruns comes from the calibrated constant, and it reverses in sign with $c=1$. The confirmatory evaluation concerns the reported checkpoints.

\minisection{Encoder ablation.}
The recipe does not require surface operators, but point encoders lose accuracy on irregular discretizations. Under the Compact recipe, we compare DiffusionNet with point encoders, which use no surface operators. Ava-256 is used only for the pre-specified transfer test below.

We first compare PointNet~\cite{qi2017pointnetS}, with three seeds per arm and an equivalence margin $\delta=0.05$~\cite{lakens2017equivalence} fixed before training. On HIFI3D and FaceVerse, the 90\% intervals of its difference from DiffusionNet are too wide to claim equivalence. On FaceScape it loses about 0.2 under both references.

A pre-specified screening with one seed then tested PointNet with stratified sampling of 4{,}096 points, random Fourier features~\cite{tancik2020fourier}, basis point sets (BPS)~\cite{prokudin2019bps}, and DGCNN~\cite{wang2019dgcnnS}. DGCNN was the best arm, and we confirmed it with three seeds (Tab.~\ref{supp:tab:pointnet}). It matches or slightly exceeds DiffusionNet on HIFI3D and FaceVerse. On FaceScape, whose discretizations are the most irregular, it loses about 0.10 and ranks identities less stably. It therefore does not meet the pre-specified recovery criterion.

Two controls qualify this loss. Stratified sampling does not change the PointNet result, so sampling noise does not explain it. All point encoders pool with input-mesh areas, not with the low-pass weights of DiffusionNet, so the loss cannot be attributed to the surface operators alone.

DGCNN is much faster. Encoding a mesh takes about thirty times less than with DiffusionNet in the same run, operators included. It is therefore a faster alternative when discretizations are regular.

\minisection{Pre-specified encoder transfer.}
We test whether the result is carried by the recipe or by the encoder. We train DGCNN with the Open recipe and compare it with FORMA-Open, which uses DiffusionNet, on Ava-256. The two encoders rank pairs equally well, but DGCNN is less accurate in millimeters. Under the criterion fixed in advance, the verdict is that they differ.

The criterion was added to the pre-specification as an amendment, before any DGCNN-Open result on Ava-256 was read. The two encoders are equivalent if the paired subject-bootstrap interval of their difference lies within $\pm0.15$\,mm for the median absolute error and within $\pm0.05$ for the FR Spearman correlation.

Under the Open recipe, the checkpoint and the constant $c$ were fixed before the Ava-256 embeddings were computed. The difference in FR correlation is within the margin, and the difference in median absolute error is outside it. The verdict is therefore \emph{different}. A second seed, outside the verdict, reproduces both outcomes.

\begin{center}
\scriptsize
\setlength{\tabcolsep}{3pt}
\begin{tabular*}{\linewidth}{@{}l@{\extracolsep{\fill}}cc@{}}
\toprule
Paired difference on Ava-256 & FR Spearman & Error, mm\\
\midrule
Equivalence margin & $\pm0.05$ & $\pm0.15$\\
\midrule
\multicolumn{3}{@{}l}{\textsc{open recipe: dgcnn-open $-$ forma-open}}\\
Seed 1 (verdict) & \ci{$-$0.001}{$-$0.020}{+0.020} & \ci{+0.226}{+0.158}{+0.296}\\
Seed 2 & \ci{+0.003}{$-$0.018}{+0.024} & \ci{+0.174}{+0.105}{+0.240}\\
\midrule
\multicolumn{3}{@{}l}{\textsc{compact recipe (indicative): dgcnn $-$ forma-compact}}\\
Mean of three seeds & \ci{$-$0.010}{$-$0.028}{+0.009} & \ci{+0.058}{+0.012}{+0.100}\\
\bottomrule
\end{tabular*}
\end{center}

The difference in millimeters comes from calibration. The constant calibrated on synthetic pairs transfers worse to Ava-256 for DGCNN, whose median bias is about twice that of FORMA-Open (Tab.~\ref{supp:tab:compmech}).

One declared deviation favors DGCNN. Because of its data-generation setup, FORMA-DGCNN-Open sees 3.4 times as many unique training views as FORMA-Open for the same number of steps. The difference in millimeters holds despite this.

Under the Compact recipe the comparison is indicative only. On Ava-256, the differences between DGCNN and DiffusionNet are within the margins. On FaceScape, DGCNN remains below DiffusionNet.

The DGCNN architecture is the same under both recipes (726{,}453 parameters, 2{,}048 sampled points, $k=20$ neighbors), so its end-to-end cost applies to both (Supp.~\ref{supp:sec:cost}).

\minisection{A single FR code.}
\label{supp:sec:singlefr}
A single code trained on FR is a strong form-only alternative, but it gives no shape distance. The control in Tab.~\ref{supp:tab:full_fr} uses the Compact recipe with one 256-dimensional code trained on FR and no size head. Its distance is $c\,\|\vz_i-\vz_j\|$, with $c$ (4.40 and 4.11) calibrated by the same rule on the same held-out pairs. Its FR targets include the 392 remeshed BFM identities, whose sizes are not physical (Supp.~\ref{supp:sec:training}); this affects its training targets, not the evaluation. Its Ava-256 results were computed after the test evaluation of FORMA.

Under FR, the single code matches FORMA-Compact on the validation domains. On Ava-256 it ranks pairs better (FR correlation 0.722 and 0.733 for the two seeds, against 0.641 and 0.647) and errs less in millimeters, by about 0.2\,mm (correlations in Tab.~\ref{supp:tab:full_fr}; errors on the validation domains in Tab.~\ref{supp:tab:mm_all}).

Under SR, it has no shape reading. Its distances agree with SR less than the $d_P$ of FORMA, by 0.13 to 0.28 depending on the domain. On Ava-256 the agreement drops from 0.66 to 0.52.

A post hoc diagnosis locates the gap under FR in the estimate of size. The calibration constant does not explain the gap: recalibrating $c$ on Ava-256 by the same rule leaves the FR correlation unchanged.

Size explains it. On Ava-256, FR is ordered largely by size. The true centroid size alone reaches a correlation of \ci{0.686}{0.625}{0.737}, and the single code is not resolved from it. The size predicted by FORMA-Compact alone reaches only 0.41. FORMA-Open estimates size better (Tab.~\ref{supp:tab:size}).

\begin{table}[tp]
  \centering
  \scriptsize
  \caption{\textbf{Encoder ablation under the Compact recipe} (validation only; Ava-256 not used). Spearman correlation, mean over three seeds per encoder; $\Delta$: difference from DiffusionNet. The point encoders use no surface operators and pool with input-mesh areas instead of DiffusionNet's low-pass weights. Stability: rank stability across discretizations on FaceScape ($d_F$ for DiffusionNet; mean of $d_F$ and $d_P$ for the point encoders; in $d_F$, DGCNN reaches 0.901). Cost: encoding per mesh on one V100, preprocessing included, measured in one run. Shading: difference from DiffusionNet of at least 0.02, \colorbox{accentred!30}{lower} or \colorbox{accentblue!18}{higher}.}
  \label{supp:tab:pointnet}
  \setlength{\tabcolsep}{2pt}
  \begin{tabular*}{\linewidth}{@{\extracolsep{\fill}}llccc@{}}
  \toprule
   & & DiffusionNet & DGCNN ($\Delta$) & PointNet ($\Delta$) \\
  \midrule
  HIFI3D    & FR & 0.711 & 0.713 (+0.002) & 0.708 ($-$0.003) \\
            & SR & 0.616 & 0.627 (+0.011) & 0.615 ($-$0.001) \\
  FaceScape & FR & 0.653 & \cellcolor{accentred!29}0.558 ($-$0.095) & \cellcolor{accentred!49}0.459 ($-$0.194) \\
            & SR & 0.757 & \cellcolor{accentred!30}0.657 ($-$0.100) & \cellcolor{accentred!50}0.556 ($-$0.201) \\
  FaceVerse & FR & 0.302 & \cellcolor{accentblue!18}0.322 (+0.020) & 0.304 (+0.002) \\
            & SR & 0.288 & \cellcolor{accentblue!18}0.317 (+0.029) & 0.289 (+0.001) \\
  \midrule
  \multicolumn{2}{@{}l}{Stability, FaceScape} & 0.932 & 0.911 & 0.858 \\
  \multicolumn{2}{@{}l}{Cost per mesh} & 258\,ms & 7.9\,ms & 6.9\,ms \\
  \bottomrule
  \end{tabular*}
\end{table}

\subsection{Loss ablation}
\label{supp:sec:lossabl}
No single loss term decides the agreement with the references. Removing the stress terms changes the scale of the codes more than their order.

\begin{figure*}[tp]
  \centering
  \includegraphics[width=\textwidth]{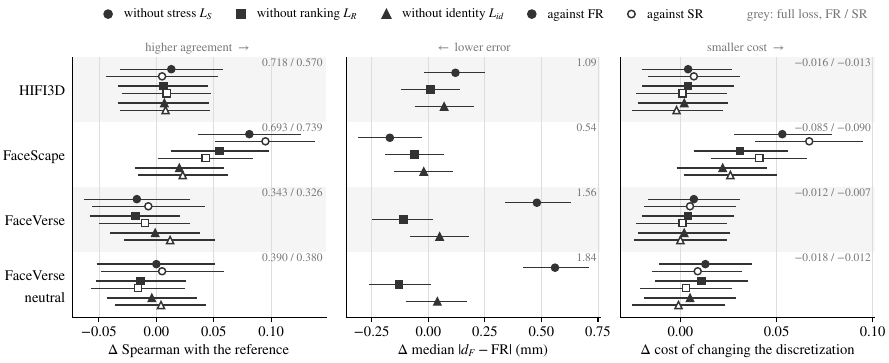}
  \caption{\textbf{Loss ablation} (shorter recipe, three seeds per arm; validation only). Each arm removes one term from the full loss: $L_S$, the stress terms; $L_R$, the ranking terms; $L_{id}$, identity consistency (Supp.~\ref{supp:sec:training}). Points: difference from the full loss, with paired 95\% intervals. Left: Spearman correlation with FR (filled) and SR (hollow). Center: median absolute error of $d_F$. Right: cost of changing the discretization ($\Delta$, pooled). Grey numbers: values of the full loss. Exact values are in the code repository.}
  \label{supp:fig:lossabl}
\end{figure*}

We remove one loss term at a time from a shorter recipe (40{,}000 steps, three seeds per arm, all on the same GPU type) and compare each arm with the full loss on the validation domains (Fig.~\ref{supp:fig:lossabl}). The reference is this shorter recipe, not FORMA-Compact. The plan, the arms and the exclusion rules were fixed before training, and no run was excluded.

On HIFI3D and FaceVerse nothing changes: every difference in Spearman correlation is within 0.02, with an interval that includes zero.

FaceScape is the exception. Without the stress terms, agreement rises there under both references, in all three seeds, and the cost of changing the discretization falls. Removing the ranking terms has a smaller effect in the same direction. Removing identity consistency barely changes the cost of changing the discretization of $d_P$. Some FaceScape intervals exclude zero only because the variance is pooled across domains.

The stress terms act on the scale of the codes. Without them, the calibrated constant $c$ grows by about a third. The millimeter error rises on FaceVerse and falls on FaceScape. These changes largely reflect the change of $c$: the stress terms are normalized by the mean distance, so they do not fix the scale. Without them, the minimum AUC across discretizations on FaceVerse also falls slightly, in all three seeds.

The reported models were trained before this ablation and use the full loss. We did not test whether a recipe without stress would be more robust on irregular discretizations at the scale of the reported models.

\subsection{Late interaction}
\label{supp:sec:late}
The pooled code is sufficient: comparing per-vertex features does not improve on it. Late interaction compares two meshes through their per-vertex features, instead of one pooled code per mesh. We test three variants on the pilot subjects: Chamfer distance on the features, Chamfer distance on a subsample, and entropic optimal transport~\cite{cuturi2013sinkhorn}. The pilot selects optimal transport. Its FR version combines the feature distance with the predicted size through a scalar chosen post hoc. Under the pre-specified analysis, this variant is below the pooled code in every evaluated domain and under both references (Tab.~\ref{supp:tab:late}).

\begin{table}[tp]
  \centering
  \scriptsize
  \caption{\textbf{Late interaction} (declared variant). Paired differences in Spearman correlation on no-crop rows, with 95\% intervals, between the late-interaction distance and the vector distance of FORMA-Compact, and between late interaction and a landmark protocol (NoW metrical for FR, REALY for SR).}
  \label{supp:tab:late}
  \setlength{\tabcolsep}{3pt}
\begin{tabular*}{\linewidth}{@{}l@{\extracolsep{\fill}}ccc@{}}
\toprule
 & & \multicolumn{2}{c}{Late interaction $-$} \\
\cmidrule(l){3-4}
Domain, reference & Seed & FORMA vector & protocol \\
\midrule
HIFI3D, FR & 1 & \ci{$-$0.087}{$-$0.121}{$-$0.053} & \ci{$-$0.035}{$-$0.080}{+0.017} \\
 & 2 & \ci{$-$0.079}{$-$0.113}{$-$0.047} & \ci{$-$0.045}{$-$0.096}{+0.008} \\
HIFI3D, SR & 1 & \ci{$-$0.169}{$-$0.241}{$-$0.104} & \ci{$-$0.262}{$-$0.349}{$-$0.178} \\
 & 2 & \ci{$-$0.169}{$-$0.243}{$-$0.102} & \ci{$-$0.271}{$-$0.365}{$-$0.181} \\
FaceScape, FR & 1 & \ci{$-$0.165}{$-$0.209}{$-$0.122} & \ci{$-$0.180}{$-$0.247}{$-$0.106} \\
 & 2 & \ci{$-$0.177}{$-$0.218}{$-$0.136} & \ci{$-$0.183}{$-$0.244}{$-$0.115} \\
FaceScape, SR & 1 & \ci{$-$0.126}{$-$0.167}{$-$0.086} & \ci{$-$0.098}{$-$0.168}{$-$0.031} \\
 & 2 & \ci{$-$0.110}{$-$0.145}{$-$0.074} & \ci{$-$0.075}{$-$0.144}{$-$0.003} \\
\bottomrule
\end{tabular*}
\end{table}

\subsection{FORMA-Full and FORMA-Open}
\label{supp:sec:massive}
Broader training improves the ranking of unseen faces. On Ava-256, FORMA-Full and FORMA-Open both reach an FR correlation of 0.735, against 0.641 for FORMA-Compact (seed 1) and 0.624 for rigid ICP.

Both gains, $+0.094$ over FORMA-Compact and $+0.111$ over rigid ICP, have intervals above zero. The two models are not separated from composed rigid ICP (Supp.~\ref{supp:sec:competitors}): FORMA-Full is higher by \pd{+0.023}{-0.011}{+0.058} and FORMA-Open by \pd{+0.024}{-0.011}{+0.059}, intervals that include zero. The two models also exceed both composed morphable-model fits, with intervals that exclude zero (Supp.~\ref{supp:sec:ava}). Tab.~\ref{supp:tab:massive} gives the comparison with FORMA-Compact on every domain.

The comparison is descriptive. It uses the same Ava-256 meshes, pairs and bootstrap replicates as the pre-specified evaluation. The distance is the calibrated $d_F$, with $c$ fixed before evaluation ($0.426$ for FORMA-Full and $0.269$ for FORMA-Open).

The two models have seen different data (Tab.~\ref{supp:tab:source_roles}). FORMA-Full has seen the validation domains and FaMoS, so its results there are in-domain. FORMA-Open has seen none of them and is zero-shot on all domains.

The gain cannot be attributed to a single choice. Generators, training duration and training mode change together between FORMA-Compact and the two larger models, and we have not isolated the effect of each.

\begin{table}[tp]
  \centering
  \scriptsize
  \caption{\textbf{FORMA-Full and FORMA-Open}: Spearman correlation with FR of the calibrated $d_F$, and paired difference from FORMA-Compact (seed 1), on no-crop rows, with 95\% subject-bootstrap intervals. Shading: the interval of the difference is above zero; in-domain differences are not shaded. Grey: known source generators or acquisition for FORMA-Full; evaluated identities are new.}
  \label{supp:tab:massive}
  \setlength{\tabcolsep}{3pt}
\begin{tabular*}{\linewidth}{@{}l@{\extracolsep{\fill}}cc@{}}
\toprule
 & FORMA-Full & FORMA-Open \\
\midrule
\multicolumn{3}{@{}l}{\textsc{spearman correlation with fr}} \\
\quad HIFI3D & \textcolor{gray}{\ci{0.902}{0.864}{0.931}} & \ci{0.759}{0.676}{0.822} \\
\quad FaceScape & \textcolor{gray}{\ci{0.870}{0.841}{0.894}} & \ci{0.675}{0.613}{0.725} \\
\quad FaceVerse & \textcolor{gray}{\ci{0.405}{0.344}{0.463}} & \ci{0.323}{0.255}{0.389} \\
\quad FV neutral & \textcolor{gray}{\ci{0.440}{0.372}{0.506}} & \ci{0.380}{0.293}{0.456} \\
\quad FaMoS & \textcolor{gray}{\ci{0.703}{0.311}{0.906}} & \ci{0.749}{0.476}{0.910} \\
\quad Ava-256 & \ci{0.735}{0.690}{0.775} & \ci{0.735}{0.687}{0.775} \\
\midrule
\multicolumn{3}{@{}l}{\textsc{difference from forma-compact, seed 1}} \\
\quad HIFI3D & \textcolor{gray}{\ci{+0.153}{+0.112}{+0.203}} & \ci{+0.011}{$-$0.024}{+0.045} \\
\quad FaceScape & \textcolor{gray}{\ci{+0.209}{+0.159}{+0.262}} & \ci{+0.014}{$-$0.043}{+0.069} \\
\quad FaceVerse & \textcolor{gray}{\ci{+0.102}{+0.034}{+0.168}} & \ci{+0.021}{$-$0.043}{+0.085} \\
\quad FV neutral & \textcolor{gray}{\ci{+0.100}{+0.030}{+0.172}} & \ci{+0.039}{$-$0.035}{+0.111} \\
\quad FaMoS & \textcolor{gray}{\ci{+0.025}{$-$0.131}{+0.232}} & \ci{+0.071}{$-$0.099}{+0.327} \\
\quad Ava-256 & \cellcolor{accentblue!22}\ci{+0.094}{+0.054}{+0.137} & \cellcolor{accentblue!22}\ci{+0.094}{+0.055}{+0.136} \\
\bottomrule
\end{tabular*}
\end{table}

\section{Agreement in millimeters}
\label{supp:sec:mm}
FORMA-Open and FORMA-Full err by less than 1\,mm on Ava-256, less than the composed fits. The main paper reports the millimeter accuracy of form distances on Ava-256 (Tab.~\ref{tab:mm}). This section extends it to the validation domains, compares FORMA with the morphable-model fits, and reports the metric properties of each distance.

\begin{table*}[tp]
  \centering
  \scriptsize
  \caption{\textbf{Form distance in millimeters on the validation domains.} Same readings and statistics as Tab.~\ref{tab:mm}, which reports Ava-256; no-crop pairs of different identities in different discretizations. Colors rank the methods within each column (bias by absolute value), from \colorbox{accentblue!60}{best} to \colorbox{accentred!50}{worst}. Not ranked: in-domain cells (grey) and the single-code control (ctl). $^\circ$FaMoS has 15 subjects and wide intervals. $^\dagger$Refined fits, scored on the canonical FR region. $^{\mathrm{ind}}$Compact recipe with a DGCNN encoder, mean of three seeds. $^{\mathrm{ctl}}$Single-code control (Supp.~\ref{supp:sec:singlefr}).}
  \label{supp:tab:mm_all}
  \setlength{\tabcolsep}{3pt}
  \begin{tabular*}{\textwidth}{@{}l@{\extracolsep{\fill}}ccccc@{}}
  \toprule
  Method & HIFI3D & FaceScape & FaceVerse & FaceVerse neutral & FaMoS$^\circ$ \\
  \midrule
  \multicolumn{6}{@{}l}{\textsc{error (mm), median of $|d-\mathrm{FR}|$ with 95\% interval $\downarrow$}} \\
  GNM fit$^\dagger$, direct & \cellcolor{accentred!45}\ci{1.72}{1.52}{1.92} & \cellcolor{accentblue!47}\ci{0.46}{0.40}{0.52} & \cellcolor{accentred!50}\ci{3.32}{3.13}{3.49} & \cellcolor{accentred!50}\ci{3.44}{3.26}{3.62} & \cellcolor{accentred!40}\ci{1.09}{0.82}{1.53} \\
  FLAME fit$^\dagger$, direct & \cellcolor{accentred!45}\ci{1.72}{1.51}{1.94} & \cellcolor{accentblue!60}\ci{0.45}{0.39}{0.51} & \cellcolor{accentred!40}\ci{3.12}{2.96}{3.29} & \cellcolor{accentred!40}\ci{3.29}{3.10}{3.46} & \cellcolor{accentred!50}\ci{1.16}{0.82}{1.63} \\
  GNM fit$^\dagger$, composed & \cellcolor{accentblue!35}\ci{0.99}{0.86}{1.12} & \cellcolor{accentred!50}\ci{0.89}{0.78}{1.01} & \cellcolor{accentred!21}\ci{1.74}{1.55}{1.93} & \cellcolor{accentred!21}\ci{1.92}{1.71}{2.14} & \cellcolor{accentred!31}\ci{0.89}{0.48}{1.50} \\
  FLAME fit$^\dagger$, composed & \cellcolor{accentblue!60}\ci{0.96}{0.83}{1.11} & \cellcolor{accentred!21}\ci{0.81}{0.71}{0.92} & \cellcolor{accentblue!22}\ci{1.58}{1.43}{1.76} & \cellcolor{accentblue!35}\ci{1.82}{1.61}{2.04} & \cellcolor{accentred!21}\ci{0.78}{0.44}{1.34} \\
  \midrule
\multicolumn{6}{@{}l}{\ours{FORMA}\,\oursbadge}\\
  \ours{Compact} & \cellcolor{accentred!21}\ci{1.08}{0.93}{1.25} & \cellcolor{accentblue!35}\ci{0.67}{0.59}{0.77} & \cellcolor{accentblue!47}\ci{1.40}{1.25}{1.56} & \cellcolor{accentblue!47}\ci{1.74}{1.56}{1.92} & \cellcolor{accentblue!29}\ci{0.73}{0.52}{1.00} \\
  \ours{Full} & \textcolor{gray}{\ci{0.54}{0.46}{0.64}} & \textcolor{gray}{\ci{0.86}{0.81}{0.92}} & \textcolor{gray}{\ci{1.51}{1.39}{1.64}} & \textcolor{gray}{\ci{1.69}{1.57}{1.82}} & \textcolor{gray}{\ci{0.65}{0.39}{0.93}} \\
  \ours{Open} & \cellcolor{accentblue!47}\ci{0.97}{0.84}{1.15} & \cellcolor{accentred!40}\ci{0.85}{0.78}{0.91} & \cellcolor{accentblue!60}\ci{1.34}{1.21}{1.47} & \cellcolor{accentblue!60}\ci{1.65}{1.51}{1.79} & \cellcolor{accentblue!47}\ci{0.64}{0.36}{1.05} \\
  \ours{DGCNN-Open} & \cellcolor{accentblue!22}\ci{1.07}{0.92}{1.25} & \cellcolor{accentblue!22}\ci{0.69}{0.62}{0.77} & \cellcolor{accentred!31}\ci{1.92}{1.77}{2.06} & \cellcolor{accentred!31}\ci{2.26}{2.12}{2.40} & \cellcolor{accentblue!60}\ci{0.50}{0.27}{0.75} \\
  \ours{DGCNN}$^{\mathrm{ind}}$ & \cellcolor{accentred!31}\ci{1.13}{0.99}{1.30} & \cellcolor{accentred!31}\ci{0.84}{0.76}{0.92} & \cellcolor{accentblue!35}\ci{1.51}{1.37}{1.65} & \cellcolor{accentblue!22}\ci{1.88}{1.71}{2.03} & \cellcolor{accentblue!29}\ci{0.73}{0.43}{1.25} \\
  Single FR$^{\mathrm{ctl}}$, seed 1 & \ci{0.92}{0.79}{1.08} & \ci{0.75}{0.66}{0.84} & \ci{1.09}{0.98}{1.23} & \ci{1.46}{1.31}{1.63} & \ci{0.56}{0.33}{0.84} \\
  Single FR$^{\mathrm{ctl}}$, seed 2 & \ci{1.00}{0.85}{1.18} & \ci{0.66}{0.59}{0.73} & \ci{1.07}{0.95}{1.21} & \ci{1.40}{1.25}{1.56} & \ci{0.62}{0.41}{0.90} \\
  \midrule
  \multicolumn{6}{@{}l}{\textsc{bias (mm), median of $d-\mathrm{FR}$}} \\
  GNM fit$^\dagger$, direct & \cellcolor{accentred!40}$-$1.69 & \cellcolor{accentblue!60}$-$0.24 & \cellcolor{accentred!50}$-$3.32 & \cellcolor{accentred!50}$-$3.44 & \cellcolor{accentred!40}$-$0.91 \\
  FLAME fit$^\dagger$, direct & \cellcolor{accentred!50}$-$1.72 & \cellcolor{accentblue!47}$-$0.25 & \cellcolor{accentred!40}$-$3.12 & \cellcolor{accentred!40}$-$3.29 & \cellcolor{accentred!50}$-$1.01 \\
  GNM fit$^\dagger$, composed & \cellcolor{accentblue!60}$-$0.73 & \cellcolor{accentred!50}0.87 & \cellcolor{accentred!21}$-$1.73 & \cellcolor{accentred!21}$-$1.92 & \cellcolor{accentred!31}0.58 \\
  FLAME fit$^\dagger$, composed & \cellcolor{accentblue!47}$-$0.77 & \cellcolor{accentred!21}0.78 & \cellcolor{accentblue!22}$-$1.55 & \cellcolor{accentblue!35}$-$1.82 & \cellcolor{accentred!21}0.43 \\
  \midrule
  \ours{Compact} & \cellcolor{accentblue!22}$-$1.03 & \cellcolor{accentblue!35}0.65 & \cellcolor{accentblue!47}$-$1.39 & \cellcolor{accentblue!47}$-$1.74 & \cellcolor{accentblue!35}$-$0.20 \\
  \ours{Full} & \textcolor{gray}{$-$0.48} & \textcolor{gray}{0.86} & \textcolor{gray}{$-$1.51} & \textcolor{gray}{$-$1.69} & \textcolor{gray}{$-$0.23} \\
  \ours{Open} & \cellcolor{accentblue!35}$-$0.94 & \cellcolor{accentred!40}0.84 & \cellcolor{accentblue!60}$-$1.32 & \cellcolor{accentblue!60}$-$1.65 & \cellcolor{accentblue!60}$-$0.10 \\
  \ours{DGCNN-Open} & \cellcolor{accentred!31}$-$1.07 & \cellcolor{accentblue!22}0.69 & \cellcolor{accentred!31}$-$1.92 & \cellcolor{accentred!31}$-$2.26 & \cellcolor{accentblue!22}$-$0.40 \\
  \ours{DGCNN}$^{\mathrm{ind}}$ & \cellcolor{accentred!21}$-$1.05 & \cellcolor{accentred!31}0.81 & \cellcolor{accentblue!35}$-$1.49 & \cellcolor{accentblue!22}$-$1.88 & \cellcolor{accentblue!47}$-$0.16 \\
  Single FR$^{\mathrm{ctl}}$, seed 1 & $-$0.87 & 0.74 & $-$1.00 & $-$1.45 & $-$0.22 \\
  Single FR$^{\mathrm{ctl}}$, seed 2 & $-$0.96 & 0.63 & $-$0.95 & $-$1.40 & $-$0.38 \\
  \midrule
  \multicolumn{6}{@{}l}{\textsc{lin's concordance (ccc) $\uparrow$}} \\
  GNM fit$^\dagger$, direct & \cellcolor{accentred!40}0.509 & \cellcolor{accentblue!60}0.644 & \cellcolor{accentred!40}0.040 & \cellcolor{accentred!50}0.040 & \cellcolor{accentred!40}0.736 \\
  FLAME fit$^\dagger$, direct & \cellcolor{accentred!50}0.505 & \cellcolor{accentblue!47}0.634 & \cellcolor{accentred!50}0.038 & \cellcolor{accentred!40}0.041 & \cellcolor{accentred!50}0.696 \\
  GNM fit$^\dagger$, composed & \cellcolor{accentblue!35}0.682 & \cellcolor{accentred!21}0.509 & \cellcolor{accentblue!16}0.131 & \cellcolor{accentblue!54}0.128 & \cellcolor{accentblue!35}0.802 \\
  FLAME fit$^\dagger$, composed & \cellcolor{accentblue!47}0.686 & \cellcolor{accentblue!29}0.516 & \cellcolor{accentblue!16}0.131 & \cellcolor{accentblue!54}0.128 & \cellcolor{accentblue!22}0.792 \\
  \midrule
  \ours{Compact} & \cellcolor{accentred!21}0.647 & \cellcolor{accentred!31}0.500 & \cellcolor{accentblue!35}0.142 & \cellcolor{accentred!21}0.113 & \cellcolor{accentred!21}0.788 \\
  \ours{Full} & \textcolor{gray}{0.874} & \textcolor{gray}{0.575} & \textcolor{gray}{0.131} & \textcolor{gray}{0.118} & \textcolor{gray}{0.801} \\
  \ours{Open} & \cellcolor{accentblue!60}0.693 & \cellcolor{accentred!40}0.450 & \cellcolor{accentblue!60}0.157 & \cellcolor{accentblue!35}0.127 & \cellcolor{accentblue!47}0.807 \\
  \ours{DGCNN-Open} & \cellcolor{accentblue!22}0.681 & \cellcolor{accentblue!29}0.516 & \cellcolor{accentred!31}0.101 & \cellcolor{accentred!31}0.086 & \cellcolor{accentblue!60}0.893 \\
  \ours{DGCNN}$^{\mathrm{ind}}$ & \cellcolor{accentred!31}0.620 & \cellcolor{accentred!50}0.381 & \cellcolor{accentblue!47}0.143 & \cellcolor{accentblue!22}0.117 & \cellcolor{accentred!31}0.775 \\
  Single FR$^{\mathrm{ctl}}$, seed 1 & 0.692 & 0.466 & 0.181 & 0.131 & 0.868 \\
  Single FR$^{\mathrm{ctl}}$, seed 2 & 0.657 & 0.500 & 0.177 & 0.126 & 0.856 \\
  \bottomrule
  \end{tabular*}
\end{table*}

\minisection{FORMA on the validation domains.}
With the calibrated $c$, $d_F$ estimates FR to within about one millimeter on most domains (Tab.~\ref{supp:tab:mm_all}). This analysis was added after the test evaluation. On HIFI3D and FaceVerse, which declare no unit, millimeters rest on the interpupillary anchor of Supp.~\ref{supp:sec:definitions}.

The error is below 1\,mm for FORMA-Open and FORMA-Full on Ava-256, and about 1\,mm for FORMA-Compact. In relative terms, the errors on HIFI3D and Ava-256 are between 10\% and 19\% of FR. The error is lowest on FaceScape and highest on FaceVerse, where it reaches 1.3--2.3\,mm.

Lin's concordance measures agreement in value, not only in order. It is highest for FORMA-Full on HIFI3D, where the model is in-domain, and low on FaceVerse, where centroid sizes vary little.

The calibration of $c$ is what makes $d_F$ an estimate in millimeters. With $c=1$, its error rises to several millimeters.

The size head is accurate to a few millimeters (Tab.~\ref{supp:tab:size}). The predicted centroid size errs by about 1\,mm for FORMA-Full and FORMA-Open on Ava-256, and by about 3\,mm for FORMA-Compact. The better estimate of FORMA-Open on Ava-256 does not extend to every domain: on HIFI3D and FaceScape its size errs by about 3\,mm, with biases of opposite sign. Outside Ava-256, FORMA-DGCNN-Open has the lowest size error among the models that are not in-domain.

With a DGCNN encoder under the Compact recipe (mean of three seeds, indicative), the errors of $d_F$ are close to those of FORMA-Compact.

\minisection{Comparison with 3DMM fits.} Millimeter comparisons require methods that estimate the same quantity. Two readings of the morphable-model fits do: FR computed directly on the fitted identity meshes, and the composed size-and-shape reading. Both are evaluated on the canonical 1{,}478-point region of FR.

On Ava-256, FORMA-Open and FORMA-Full are more accurate than the fits. They err by less than 0.9\,mm, the composed fits by more than 1.1\,mm, and the direct fits by about 2\,mm (Tab.~\ref{tab:mm}).

The paired comparison confirms it. The median of the paired differences in absolute error is between $-0.20$ and $-0.26$\,mm for the two models against the two fits, with intervals below zero (Tab.~\ref{supp:tab:fit_readings}). For FORMA-Compact and FORMA-DGCNN, the intervals include zero.

The other domains give a mixed picture. On FaMoS, FORMA errs less than the composed fits, with wide intervals. On FaceScape, the direct fits are the most accurate. On HIFI3D, the composed fits are more accurate than FORMA-Compact and close to FORMA-Open.

The composition also helps the other methods in millimeters. It halves the error of the fits on Ava-256, and it gives rigid ICP the lowest error of any method, 0.82\,mm, at the pairwise cost of rigid ICP (Supp.~\ref{supp:sec:compmech}). Chamfer distances and registration residuals do not estimate FR.

\minisection{Reading the codes point by point (exploratory).} The codes are trained for distances, not for reconstruction. As an exploratory check, a linear decoder predicts the 1{,}478 canonical points from the frozen code. For a pair of faces, the map of point-by-point differences obtained in this way agrees with that of FR about as well as the maps of the fits do. FORMA-Open exceeds the GNM fit on HIFI3D (\pd{+0.044}{+0.011}{+0.075}) and is below the fits on FaceScape.

Single faces are not reconstructed well enough. The criterion fixed beforehand was a reconstruction error at least 20\% below a size-only baseline, that is, a ratio of 0.80. The best ratio is 0.91 (0.87 with a snapping amendment).

\begin{table*}[tp]
  \centering
  \scriptsize
  \caption{\textbf{Size head.} Predicted centroid size against the centroid size of the FR reference, per mesh: mean absolute error with 95\% subject-bootstrap interval, and median bias. Colors rank the models within each column and block (error and bias by magnitude); in-domain cells (grey) are not ranked. $^{\mathrm{ind}}$Compact recipe with a DGCNN encoder, mean of three seeds. FORMA-DGCNN-Open: Open recipe, seed 1.}
  \label{supp:tab:size}
  \setlength{\tabcolsep}{3pt}
  \begin{tabular*}{\textwidth}{@{}l@{\extracolsep{\fill}}cccccc@{}}
  \toprule
  Model & HIFI3D & FaceScape & FaceVerse & FaceVerse neutral & FaMoS & Ava-256 \\
  \midrule
  \multicolumn{7}{@{}l}{\textsc{mean absolute error (mm)}} \\
  \ours{Compact} & \cellcolor{accentred!50}\ci{3.02}{2.85}{3.21} & \cellcolor{accentred!23}\ci{3.08}{2.86}{3.28} & \cellcolor{accentred!50}\ci{1.51}{1.33}{1.68} & \cellcolor{accentred!50}\ci{1.45}{1.27}{1.61} & \cellcolor{accentred!50}\ci{3.23}{2.41}{4.21} & \cellcolor{accentred!50}\ci{2.78}{2.57}{2.99} \\
  \ours{Full} & \textcolor{gray}{\ci{0.42}{0.37}{0.46}} & \textcolor{gray}{\ci{0.68}{0.62}{0.73}} & \textcolor{gray}{\ci{1.12}{1.01}{1.24}} & \textcolor{gray}{\ci{1.03}{0.93}{1.14}} & \textcolor{gray}{\ci{1.84}{1.32}{2.45}} & \cellcolor{accentblue!27}\ci{1.11}{1.00}{1.24} \\
  \ours{Open} & \cellcolor{accentred!23}\ci{2.69}{2.56}{2.84} & \cellcolor{accentred!50}\ci{3.23}{3.15}{3.30} & \cellcolor{accentblue!27}\ci{1.16}{1.05}{1.28} & \cellcolor{accentblue!27}\ci{1.15}{1.02}{1.28} & \cellcolor{accentblue!27}\ci{2.00}{1.31}{2.70} & \cellcolor{accentblue!60}\ci{1.02}{0.93}{1.11} \\
  \ours{DGCNN}$^{\mathrm{ind}}$ & \cellcolor{accentblue!27}\ci{2.31}{2.13}{2.51} & \cellcolor{accentblue!27}\ci{2.55}{2.36}{2.74} & \cellcolor{accentred!23}\ci{1.35}{1.21}{1.46} & \cellcolor{accentred!23}\ci{1.33}{1.19}{1.46} & \cellcolor{accentred!23}\ci{2.60}{1.86}{3.39} & \cellcolor{accentred!23}\ci{2.56}{2.36}{2.77} \\
  \ours{DGCNN-Open} & \cellcolor{accentblue!60}\ci{1.81}{1.71}{1.92} & \cellcolor{accentblue!60}\ci{2.26}{2.15}{2.35} & \cellcolor{accentblue!60}\ci{0.98}{0.86}{1.12} & \cellcolor{accentblue!60}\ci{0.88}{0.74}{1.02} & \cellcolor{accentblue!60}\ci{1.71}{1.41}{1.99} & \ci{1.28}{1.16}{1.39} \\
  \midrule
  \multicolumn{7}{@{}l}{\textsc{bias (mm)}} \\
  \ours{Compact} & \cellcolor{accentred!50}$-$3.08 & \cellcolor{accentred!23}3.04 & \cellcolor{accentred!50}1.39 & \cellcolor{accentred!50}1.36 & \cellcolor{accentred!50}$-$2.93 & \cellcolor{accentred!50}$-$2.56 \\
  \ours{Full} & \textcolor{gray}{$-$0.05} & \textcolor{gray}{$-$0.59} & \textcolor{gray}{$-$0.70} & \textcolor{gray}{$-$0.63} & \textcolor{gray}{$-$2.04} & \cellcolor{accentblue!27}$-$0.30 \\
  \ours{Open} & \cellcolor{accentred!23}$-$2.58 & \cellcolor{accentred!50}3.39 & \cellcolor{accentblue!27}$-$0.42 & \cellcolor{accentblue!27}$-$0.56 & \cellcolor{accentblue!27}$-$2.11 & \cellcolor{accentblue!60}$-$0.27 \\
  \ours{DGCNN}$^{\mathrm{ind}}$ & \cellcolor{accentblue!27}$-$2.38 & \cellcolor{accentblue!27}2.54 & \cellcolor{accentred!23}0.98 & \cellcolor{accentred!23}1.02 & \cellcolor{accentred!23}$-$2.54 & \cellcolor{accentred!23}$-$2.27 \\
  \ours{DGCNN-Open} & \cellcolor{accentblue!60}$-$1.82 & \cellcolor{accentblue!60}2.22 & \cellcolor{accentblue!60}$-$0.37 & \cellcolor{accentblue!60}$-$0.35 & \cellcolor{accentblue!60}$-$1.71 & $-$0.86 \\
  \bottomrule
  \end{tabular*}
\end{table*}

\subsection{Metric properties}
\label{supp:sec:axioms}
FORMA distances satisfy the triangle inequality on every triple we tested, whereas rigid ICP violates it in 0.5\% of them.

Tab.~\ref{supp:tab:axioms} tests the metric axioms on the 1{,}000 no-crop Ava-256 meshes of the 200 evaluation subjects, over all 166{,}167{,}000 unordered triples. The analysis is post hoc and descriptive. For each triple, the relative violation is $v=(d_{\max}-d_{\mathrm{mid}}-d_{\min})/d_{\max}$, with $d_{\max}$ the longest side. A value $v>0$ violates the triangle inequality. The maximum of $v$ over all triples shows how close the tightest triple comes to a violation.

Two axioms hold by construction. Symmetry and $d(a,a)=0$ hold for every method except rigid ICP, whose two directions are averaged here. No method assigns zero distance to two distinct meshes.

For the triangle inequality, the two distances of FORMA differ. $d_P$ is a Euclidean distance between codes, so it satisfies the inequality by construction, and its zero count is a check of the computation. $d_F$ and the composed fits have no such guarantee, so their zero counts are empirical results.

Rigid ICP violates the triangle inequality in 0.5\% of the triples, by up to half of the longest side. This exhaustive count covers the no-crop meshes only. With the cropped meshes included, a sample of triples gives about 1\%.

The other distances of Tab.~\ref{tab:capabilities} violate it less often. Composed rigid ICP does so in about two hundred triples, and metrical NoW, ULRSSM and LPIPS in a small share of the triples whose three distances are available. All LPIPS violations lie in triples that contain two meshes of the same subject. FORMA-DGCNN-Open has no violation with either seed.

\begin{table}[tp]
  \centering
  \scriptsize
  \caption{\textbf{Metric axioms on Ava-256.} Violations: share of the 166{,}167{,}000 triples of 1{,}000 no-crop meshes that violate the triangle inequality. Max $v$: largest relative violation (negative: no violation; closer to zero: tighter). Min $d$: smallest distance between two distinct meshes, including meshes of the same subject. It is in millimeters, except for the $d_P$ rows, where it is in the units of $d_P$; LPIPS has no unit (--). Two values: the two seeds of FORMA-DGCNN-Open, or the canonical/model-region readings of the refined fits. FORMA-Compact: seed 1. FORMA-DGCNN: largest $v$ and smallest $d$ over three seeds, none with violations. Rigid ICP: mean of both directions. $^a$Computed on the triples with all three distances: 47\% for NoW, 99\% for ULRSSM. $^b$On the pairs with a distance: 80\% for NoW (different subjects only), 99.6\% for ULRSSM.}
  \label{supp:tab:axioms}
  \setlength{\tabcolsep}{3pt}
  \begin{tabular*}{\linewidth}{@{}l@{\extracolsep{\fill}}rcc@{}}
  \toprule
  Distance & Violations & max $v$ & min $d$ \\
  \midrule
\multicolumn{4}{@{}l}{\ours{FORMA}\,\oursbadge}\\
  \ours{Compact}, $d_F$ & 0 & $-$0.0084 & 0.26 \\
  \ours{Full}, $d_F$ & 0 & $-$0.0260 & 0.83 \\
  \ours{Open}, $d_F$ & 0 & $-$0.0160 & 0.70 \\
  \ours{DGCNN}, $d_F$ & 0 & $-$0.0078 & 0.36 \\
  \ours{DGCNN-Open}, $d_F$ & 0 & $-$0.0158/$-$0.0186 & 0.54/0.56 \\
  \midrule
  \ours{Compact}, $d_P$ & 0 & $-$0.0163 & 0.012 \\
  \ours{Full}, $d_P$ & 0 & $-$0.0626 & 0.033 \\
  \ours{Open}, $d_P$ & 0 & $-$0.0404 & 0.043 \\
  \ours{DGCNN}, $d_P$ & 0 & $-$0.0238 & 0.014 \\
  \ours{DGCNN-Open}, $d_P$ & 0 & $-$0.0401/$-$0.0382 & 0.029/0.029 \\
  \midrule
  GNM fit$^\dagger$, composed & 0 & $-$0.0042/$-$0.0045 & 0.11/0.14 \\
  FLAME 2023 fit$^\dagger$, composed & 0 & $-$0.0057/$-$0.0062 & 0.14/0.15 \\
  Rigid ICP, mm & 0.548\% & $+$0.545 & 1.10 \\
  Rigid ICP, composed & 0.0001\% & $+$0.050 & 1.87 \\
  NoW metrical$^a$ & 0.121\% & $+$0.202 & 0.89$^b$ \\
  ULRSSM, pairwise$^a$ & 0.225\% & $+$0.331 & 2.42$^b$ \\
  LPIPS (depth) & 0.036\% & $+$0.133 & -- \\
  \bottomrule
  \end{tabular*}
\end{table}

\section{Discretization cost and invariance}
\label{supp:sec:xdisc}
Changing the discretization of a mesh should not change its distances. FORMA-Compact loses at most 0.045 in correlation with the references when the discretization changes, and it keeps the same identity in two discretizations closer than different identities (minimum AUC 0.98). FORMA-Open and FORMA-DGCNN lose more on FaceScape.

This section measures the two effects for every distance on the validation domains: the cost of changing the discretization (Tab.~\ref{supp:tab:xdisc}) and the invariance to it (Tab.~\ref{supp:tab:xdisc_inv}). The tables extend Tab.~\ref{tab:xdisc}. The analysis is post hoc and descriptive, and crop variants are excluded.

\minisection{Cost.}
The cost is the agreement with the references that is lost when the two meshes of a pair have different discretizations. We compare two sets of pairs of different identities. In the \emph{same-variant} set, both meshes have the same discretization (5 variants, 4{,}950 pairs each). In the \emph{different-variants} set, they have different no-crop discretizations; this is the set of Tab.~\ref{tab:main}. The cost $\Delta$ is the Spearman correlation on the second set minus that on the first, computed on the same subject-bootstrap replicates, with a paired 95\% interval. A negative value means a loss. FORMA rows use $d_F$ against FR and $d_P$ against SR.

This pooled cost can overstate the loss. It is one correlation over all pairs of a set, as in Tab.~\ref{tab:main}, so it also counts shifts in level between combinations of variants. A per-cell reading removes them: it compares the mean of the 20 correlations computed per combination with the mean of the 5 same-variant ones.

Rigid ICP on FaceScape shows the difference. Its pooled cost is \ci{$-$0.158}{$-$0.175}{$-$0.142}, but its per-cell cost is \ci{$-$0.008}{$-$0.014}{$-$0.002}: the level shifts between combinations, while the ranking within each is kept. For NoW and Stirling/ESRC the pooled $\Delta$ is even positive (+0.005 to +0.103 under FR, and up to +0.107 under SR), because the five same-variant sets differ in level more than the different-variant combinations do. In the per-cell reading their $\Delta$ stays within 0.006 in absolute value under FR, and within 0.008 under SR.

FORMA-DGCNN on FaceScape is different, because it also loses within cells. Its pooled cost of $-$0.153 is $-$0.064 per cell (seeds $-$0.038 to $-$0.079), against $-$0.038 for FORMA-Compact.

\minisection{Invariance.}
The second table needs no reference. It asks whether the same identity in two discretizations stays closer than different identities. For each of the 10 unordered pairs of no-crop variants, the AUC is the probability that the distance between the same identity in the two variants is smaller than the distance between different identities (ties count 1/2). The ratio is the median same-identity distance over the median different-identity distance. We report the minimum AUC and the median ratio over the 10 pairs.

Three notes concern single rows. For FORMA-DGCNN-Open the table reports seed 1; seed 2 gives minimum AUC 1.000, 0.996, 0.967 and 1.000 with $d_F$, and 1.000, 0.998, 0.972 and 1.000 with $d_P$, on HIFI3D, FaceScape, FaceVerse and neutral FaceVerse. The same-identity distances of REALY, Gromov--Wasserstein and pairwise ULRSSM were computed post hoc with the declared settings. The ULRSSM distances were recomputed on different GPU hardware, so its minimum AUC varies by up to $\pm$0.007.

\minisection{Symbols.}
Both tables use the symbols of Supp.~\ref{supp:sec:matrix}. The mark $^{\mathrm{in}}$ means a known generator or acquisition, with new evaluation identities. $^\P$ marks models trained after the confirmation of FORMA-Compact, whose Ava-256 results are descriptive. $^\dagger$ marks a fit or a calibration that is post hoc and was fixed before Ava-256; the canonical reading of the composed fits was chosen after Ava-256. $^\S$ marks landmarks that are exact on synthetic meshes and detected on FaMoS and Ava-256. The DGCNN rows are means over seeds, with intervals of the mean.

\begin{table*}[tp]
  \centering
  \scriptsize
  \caption{\textbf{Discretization cost, all distances and validation domains} (post hoc). Same variant: different identities, same discretization. Different variants: different identities, different no-crop discretizations. $\Delta$ = different $-$ same, in Spearman correlation, with paired 95\% interval; negative values mean that changing the discretization costs ranking agreement. (a) Spearman with FR; FORMA rows use $d_F$. (b) Spearman with SR; FORMA rows use $d_P$. Colors rank $\Delta$ by magnitude within each block. cal.: calibrated; s1, s2: seeds. --: not computed (cost: about 200 and 340 core-hours for NICP and REALY). Per-cell reading and symbols: text.}
  \label{supp:tab:xdisc}
  \setlength{\tabcolsep}{2pt}
  \begin{adjustbox}{max width=\textwidth}
\begin{tabular}{@{}lcccccccccccc@{}}
\toprule
 & \multicolumn{3}{c}{HIFI3D} & \multicolumn{3}{c}{FaceScape} & \multicolumn{3}{c}{FaceVerse} & \multicolumn{3}{c}{FV neutral} \\
\cmidrule(lr){2-4}\cmidrule(lr){5-7}\cmidrule(lr){8-10}\cmidrule(lr){11-13}
Distance & same & diff. & $\Delta$ & same & diff. & $\Delta$ & same & diff. & $\Delta$ & same & diff. & $\Delta$ \\
\midrule
\multicolumn{13}{@{}l}{\textsc{(a) spearman with fr}} \\
Rigid ICP + Chamfer, mm & 0.659 & 0.643 & \cellcolor{accentblue!16}\ci{$-$0.016}{$-$0.020}{$-$0.013} & 0.611 & 0.453 & \cellcolor{accentred!26}\ci{$-$0.158}{$-$0.175}{$-$0.142} & 0.339 & 0.337 & \cellcolor{accentblue!31}\ci{$-$0.002}{$-$0.008}{+0.004} & 0.416 & 0.409 & \cellcolor{accentblue!27}\ci{$-$0.007}{$-$0.009}{$-$0.006} \\  %
Rigid ICP + Chamfer, size-norm. & 0.384 & 0.358 & \cellcolor{accentred!25}\ci{$-$0.026}{$-$0.033}{$-$0.020} & 0.574 & 0.416 & \cellcolor{accentred!26}\ci{$-$0.158}{$-$0.177}{$-$0.140} & 0.290 & 0.290 & \cellcolor{accentblue!52}\ci{$-$0.000}{$-$0.008}{+0.007} & 0.377 & 0.374 & \cellcolor{accentblue!37}\ci{$-$0.003}{$-$0.005}{$-$0.002} \\  %
Pairwise NICP, mm & -- & 0.495 & -- & -- & 0.374 & -- & -- & 0.201 & -- & -- & 0.278 & -- \\  %
Pairwise NICP, size-norm. & -- & 0.376 & -- & -- & 0.346 & -- & -- & 0.212 & -- & -- & 0.286 & -- \\  %
NoW original (per-pair scale)$^\S$ & 0.384 & 0.416 & \cellcolor{accentred!27}\ci{+0.031}{+0.025}{+0.039} & 0.531 & 0.623 & \cellcolor{accentblue!18}\ci{+0.091}{+0.081}{+0.103} & 0.273 & 0.300 & \cellcolor{accentred!27}\ci{+0.027}{+0.017}{+0.038} & 0.348 & 0.386 & \cellcolor{accentred!27}\ci{+0.038}{+0.030}{+0.047} \\  %
NoW metrical (rigid)$^\S$ & 0.652 & 0.697 & \cellcolor{accentred!30}\ci{+0.045}{+0.041}{+0.050} & 0.573 & 0.675 & \cellcolor{accentred!20}\ci{+0.103}{+0.094}{+0.112} & 0.313 & 0.338 & \cellcolor{accentred!25}\ci{+0.024}{+0.015}{+0.034} & 0.372 & 0.407 & \cellcolor{accentred!24}\ci{+0.035}{+0.027}{+0.044} \\  %
REALY$^\S$ & -- & 0.495 & -- & -- & 0.618 & -- & -- & 0.302 & -- & -- & 0.479 & -- \\  %
Stirling/ESRC$^\S$ & 0.443 & 0.463 & \cellcolor{accentred!20}\ci{+0.020}{+0.016}{+0.026} & 0.522 & 0.575 & \cellcolor{accentblue!24}\ci{+0.052}{+0.044}{+0.061} & 0.195 & 0.201 & \cellcolor{accentblue!19}\ci{+0.005}{$-$0.004}{+0.015} & 0.299 & 0.307 & \cellcolor{accentblue!24}\ci{+0.008}{+0.006}{+0.012} \\  %
ULRSSM, pairwise map & 0.780 & 0.691 & \cellcolor{accentred!32}\ci{$-$0.089}{$-$0.108}{$-$0.074} & 0.682 & 0.260 & \cellcolor{accentred!50}\ci{$-$0.422}{$-$0.456}{$-$0.383} & 0.278 & 0.159 & \cellcolor{accentred!50}\ci{$-$0.120}{$-$0.149}{$-$0.089} & 0.381 & 0.195 & \cellcolor{accentred!50}\ci{$-$0.186}{$-$0.227}{$-$0.145} \\  %
Gromov--Wasserstein & 0.706 & 0.466 & \cellcolor{accentred!45}\ci{$-$0.240}{$-$0.271}{$-$0.214} & 0.498 & 0.164 & \cellcolor{accentred!45}\ci{$-$0.334}{$-$0.377}{$-$0.283} & 0.232 & 0.196 & \cellcolor{accentred!35}\ci{$-$0.036}{$-$0.055}{$-$0.019} & 0.324 & 0.234 & \cellcolor{accentred!40}\ci{$-$0.090}{$-$0.117}{$-$0.063} \\  %
\midrule
NICP to a template, mm & 0.616 & 0.614 & \cellcolor{accentblue!50}\ci{$-$0.002}{$-$0.003}{$-$0.001} & 0.569 & 0.542 & \cellcolor{accentblue!44}\ci{$-$0.027}{$-$0.036}{$-$0.019} & 0.212 & 0.212 & \cellcolor{accentblue!52}\ci{+0.000}{$-$0.003}{+0.003} & 0.224 & 0.223 & \cellcolor{accentblue!44}\ci{$-$0.001}{$-$0.001}{+0.000} \\  %
ULRSSM, map to a template & 0.752 & 0.629 & \cellcolor{accentred!37}\ci{$-$0.123}{$-$0.143}{$-$0.106} & 0.493 & 0.254 & \cellcolor{accentred!37}\ci{$-$0.239}{$-$0.270}{$-$0.209} & 0.230 & 0.164 & \cellcolor{accentred!45}\ci{$-$0.066}{$-$0.083}{$-$0.048} & 0.417 & 0.249 & \cellcolor{accentred!47}\ci{$-$0.168}{$-$0.200}{$-$0.135} \\  %
Varifold, mm & 0.693 & 0.494 & \cellcolor{accentred!40}\ci{$-$0.199}{$-$0.231}{$-$0.170} & 0.642 & 0.264 & \cellcolor{accentred!47}\ci{$-$0.378}{$-$0.416}{$-$0.335} & 0.277 & 0.260 & \cellcolor{accentred!22}\ci{$-$0.017}{$-$0.037}{+0.003} & 0.333 & 0.285 & \cellcolor{accentred!30}\ci{$-$0.048}{$-$0.067}{$-$0.029} \\  %
GNM fit$^\dagger$, identity mesh & 0.675 & 0.673 & \cellcolor{accentblue!55}\ci{$-$0.001}{$-$0.002}{$-$0.000} & 0.697 & 0.687 & \cellcolor{accentblue!50}\ci{$-$0.010}{$-$0.015}{$-$0.006} & 0.289 & 0.290 & \cellcolor{accentblue!52}\ci{+0.000}{$-$0.004}{+0.004} & 0.331 & 0.330 & \cellcolor{accentblue!53}\ci{$-$0.000}{$-$0.001}{+0.001} \\
GNM fit$^\dagger$, size + shape & 0.702 & 0.701 & \cellcolor{accentblue!55}\ci{$-$0.001}{$-$0.002}{$-$0.000} & 0.785 & 0.779 & \cellcolor{accentblue!55}\ci{$-$0.007}{$-$0.010}{$-$0.004} & 0.325 & 0.327 & \cellcolor{accentblue!39}\ci{+0.001}{$-$0.003}{+0.006} & 0.382 & 0.383 & \cellcolor{accentblue!53}\ci{+0.000}{$-$0.000}{+0.001} \\
FLAME 2023 fit$^\dagger$, identity mesh & 0.705 & 0.701 & \cellcolor{accentblue!44}\ci{$-$0.004}{$-$0.005}{$-$0.002} & 0.682 & 0.672 & \cellcolor{accentblue!47}\ci{$-$0.011}{$-$0.016}{$-$0.006} & 0.261 & 0.259 & \cellcolor{accentblue!31}\ci{$-$0.002}{$-$0.009}{+0.005} & 0.322 & 0.322 & \cellcolor{accentblue!53}\ci{$-$0.000}{$-$0.002}{+0.001} \\
FLAME 2023 fit$^\dagger$, size + shape & 0.718 & 0.715 & \cellcolor{accentblue!47}\ci{$-$0.003}{$-$0.004}{$-$0.001} & 0.745 & 0.738 & \cellcolor{accentblue!55}\ci{$-$0.007}{$-$0.011}{$-$0.004} & 0.291 & 0.290 & \cellcolor{accentblue!39}\ci{$-$0.001}{$-$0.007}{+0.005} & 0.363 & 0.362 & \cellcolor{accentblue!53}\ci{$-$0.000}{$-$0.002}{+0.001} \\
\midrule
ArcFace on normal renders & 0.112 & 0.134 & \cellcolor{accentred!22}\ci{+0.022}{$-$0.004}{+0.049} & 0.265 & 0.300 & \cellcolor{accentblue!40}\ci{+0.035}{+0.017}{+0.057} & 0.141 & 0.127 & \cellcolor{accentred!20}\ci{$-$0.015}{$-$0.034}{+0.002} & 0.171 & 0.153 & \cellcolor{accentred!20}\ci{$-$0.018}{$-$0.036}{+0.000} \\  %
LPIPS on depth renders & 0.713 & 0.615 & \cellcolor{accentred!35}\ci{$-$0.098}{$-$0.118}{$-$0.082} & 0.492 & 0.278 & \cellcolor{accentred!35}\ci{$-$0.215}{$-$0.251}{$-$0.171} & 0.211 & 0.137 & \cellcolor{accentred!47}\ci{$-$0.074}{$-$0.097}{$-$0.048} & 0.275 & 0.160 & \cellcolor{accentred!45}\ci{$-$0.115}{$-$0.147}{$-$0.078} \\  %
DINOv2 on depth renders & 0.368 & 0.119 & \cellcolor{accentred!50}\ci{$-$0.250}{$-$0.319}{$-$0.182} & 0.356 & 0.096 & \cellcolor{accentred!40}\ci{$-$0.260}{$-$0.322}{$-$0.196} & 0.117 & 0.065 & \cellcolor{accentred!37}\ci{$-$0.052}{$-$0.079}{$-$0.024} & 0.164 & 0.082 & \cellcolor{accentred!37}\ci{$-$0.081}{$-$0.117}{$-$0.042} \\  %
CLIP on shaded renders & 0.351 & 0.151 & \cellcolor{accentred!42}\ci{$-$0.201}{$-$0.265}{$-$0.138} & 0.316 & 0.120 & \cellcolor{accentred!32}\ci{$-$0.196}{$-$0.255}{$-$0.140} & 0.082 & 0.049 & \cellcolor{accentred!31}\ci{$-$0.033}{$-$0.066}{$-$0.002} & 0.121 & 0.067 & \cellcolor{accentred!32}\ci{$-$0.054}{$-$0.094}{$-$0.019} \\  %
DreamSim on shaded renders & 0.432 & 0.182 & \cellcolor{accentred!47}\ci{$-$0.249}{$-$0.312}{$-$0.183} & 0.441 & 0.147 & \cellcolor{accentred!42}\ci{$-$0.294}{$-$0.352}{$-$0.238} & 0.122 & 0.061 & \cellcolor{accentred!42}\ci{$-$0.061}{$-$0.092}{$-$0.028} & 0.206 & 0.097 & \cellcolor{accentred!42}\ci{$-$0.109}{$-$0.155}{$-$0.062} \\  %
\midrule
Estimated centroid size & 0.616 & 0.600 & \cellcolor{accentblue!16}\ci{$-$0.016}{$-$0.020}{$-$0.012} & 0.302 & 0.204 & \cellcolor{accentred!17}\ci{$-$0.098}{$-$0.131}{$-$0.067} & 0.131 & 0.126 & \cellcolor{accentblue!19}\ci{$-$0.005}{$-$0.013}{+0.003} & 0.149 & 0.143 & \cellcolor{accentblue!31}\ci{$-$0.005}{$-$0.012}{+0.001} \\  %
Oracle centroid size & 0.736 & 0.737 & \cellcolor{accentblue!60}\ci{+0.000}{$-$0.001}{+0.001} & 0.464 & 0.464 & \cellcolor{accentblue!60}\ci{+0.000}{$-$0.004}{+0.005} & 0.209 & 0.209 & \cellcolor{accentblue!52}\ci{+0.000}{+0.000}{+0.000} & 0.209 & 0.209 & \cellcolor{accentblue!53}\ci{+0.000}{+0.000}{+0.000} \\  %
\midrule
\multicolumn{13}{@{}l}{\ours{FORMA}\,\oursbadge}\\
\ours{Compact}, $d_F$, original specification, $c{=}1$, s1 & 0.653 & 0.642 & \cellcolor{accentblue!31}\ci{$-$0.011}{$-$0.014}{$-$0.008} & 0.724 & 0.687 & \cellcolor{accentblue!37}\ci{$-$0.037}{$-$0.047}{$-$0.029} & 0.302 & 0.297 & \cellcolor{accentred!17}\ci{$-$0.006}{$-$0.015}{+0.003} & 0.351 & 0.337 & \cellcolor{accentred!17}\ci{$-$0.014}{$-$0.019}{$-$0.009} \\  %
\ours{Compact}, $d_F$ cal.$^\dagger$, s1 & 0.760 & 0.749 & \cellcolor{accentblue!31}\ci{$-$0.011}{$-$0.014}{$-$0.009} & 0.705 & 0.661 & \cellcolor{accentblue!29}\ci{$-$0.045}{$-$0.055}{$-$0.035} & 0.306 & 0.303 & \cellcolor{accentblue!24}\ci{$-$0.003}{$-$0.011}{+0.004} & 0.352 & 0.341 & \cellcolor{accentblue!18}\ci{$-$0.011}{$-$0.015}{$-$0.007} \\  %
\ours{Compact}, $d_F$ cal.$^\dagger$, s2 & 0.744 & 0.731 & \cellcolor{accentblue!24}\ci{$-$0.014}{$-$0.016}{$-$0.011} & 0.714 & 0.669 & \cellcolor{accentblue!29}\ci{$-$0.045}{$-$0.056}{$-$0.036} & 0.320 & 0.318 & \cellcolor{accentblue!31}\ci{$-$0.002}{$-$0.009}{+0.005} & 0.380 & 0.370 & \cellcolor{accentblue!21}\ci{$-$0.009}{$-$0.012}{$-$0.007} \\  %
\ours{Full}$^{\mathrm{in}}$, $d_F$ cal.$^\P$ & 0.907 & 0.902 & \cellcolor{accentblue!40}\ci{$-$0.005}{$-$0.006}{$-$0.004} & 0.909 & 0.870 & \cellcolor{accentblue!34}\ci{$-$0.040}{$-$0.052}{$-$0.030} & 0.461 & 0.405 & \cellcolor{accentred!40}\ci{$-$0.056}{$-$0.070}{$-$0.042} & 0.512 & 0.440 & \cellcolor{accentred!35}\ci{$-$0.071}{$-$0.088}{$-$0.055} \\  %
\ours{Open}, $d_F$ cal.$^\P$ & 0.766 & 0.759 & \cellcolor{accentblue!37}\ci{$-$0.007}{$-$0.010}{$-$0.004} & 0.843 & 0.675 & \cellcolor{accentred!30}\ci{$-$0.168}{$-$0.193}{$-$0.147} & 0.356 & 0.323 & \cellcolor{accentred!31}\ci{$-$0.033}{$-$0.046}{$-$0.020} & 0.415 & 0.380 & \cellcolor{accentred!24}\ci{$-$0.035}{$-$0.047}{$-$0.023} \\  %
\ours{DGCNN} (3 seeds), $d_F$ cal. & 0.728 & 0.713 & \cellcolor{accentblue!21}\ci{$-$0.015}{$-$0.019}{$-$0.012} & 0.711 & 0.558 & \cellcolor{accentred!22}\ci{$-$0.153}{$-$0.180}{$-$0.130} & 0.322 & 0.322 & \cellcolor{accentblue!52}\ci{$-$0.000}{$-$0.006}{+0.006} & 0.396 & 0.394 & \cellcolor{accentblue!37}\ci{$-$0.003}{$-$0.004}{$-$0.001} \\
\ours{DGCNN-Open} (2 seeds), $d_F$ cal. & 0.818 & 0.807 & \cellcolor{accentblue!31}\ci{$-$0.011}{$-$0.015}{$-$0.009} & 0.796 & 0.719 & \cellcolor{accentblue!21}\ci{$-$0.077}{$-$0.092}{$-$0.062} & 0.354 & 0.355 & \cellcolor{accentblue!52}\ci{+0.000}{$-$0.006}{+0.007} & 0.469 & 0.466 & \cellcolor{accentblue!37}\ci{$-$0.003}{$-$0.005}{$-$0.001} \\
\midrule
\multicolumn{13}{@{}l}{\textsc{(b) spearman with sr}} \\
Rigid ICP + Chamfer, mm & 0.377 & 0.365 & \cellcolor{accentblue!27}\ci{$-$0.012}{$-$0.016}{$-$0.009} & 0.639 & 0.477 & \cellcolor{accentred!24}\ci{$-$0.162}{$-$0.178}{$-$0.147} & 0.310 & 0.309 & \cellcolor{accentblue!47}\ci{$-$0.001}{$-$0.006}{+0.005} & 0.390 & 0.383 & \cellcolor{accentblue!31}\ci{$-$0.007}{$-$0.009}{$-$0.005} \\  %
Rigid ICP + Chamfer, size-norm. & 0.623 & 0.580 & \cellcolor{accentred!23}\ci{$-$0.042}{$-$0.050}{$-$0.036} & 0.657 & 0.478 & \cellcolor{accentred!27}\ci{$-$0.179}{$-$0.199}{$-$0.161} & 0.305 & 0.306 & \cellcolor{accentblue!47}\ci{+0.001}{$-$0.005}{+0.008} & 0.400 & 0.397 & \cellcolor{accentblue!36}\ci{$-$0.004}{$-$0.005}{$-$0.002} \\  %
Pairwise NICP, mm & -- & 0.503 & -- & -- & 0.406 & -- & -- & 0.223 & -- & -- & 0.314 & -- \\  %
Pairwise NICP, size-norm. & -- & 0.595 & -- & -- & 0.398 & -- & -- & 0.235 & -- & -- & 0.323 & -- \\  %
NoW original (per-pair scale)$^\S$ & 0.572 & 0.620 & \cellcolor{accentred!27}\ci{+0.048}{+0.043}{+0.054} & 0.618 & 0.725 & \cellcolor{accentblue!16}\ci{+0.107}{+0.099}{+0.116} & 0.279 & 0.307 & \cellcolor{accentred!27}\ci{+0.028}{+0.018}{+0.038} & 0.362 & 0.401 & \cellcolor{accentred!24}\ci{+0.040}{+0.031}{+0.048} \\  %
NoW metrical (rigid)$^\S$ & 0.403 & 0.430 & \cellcolor{accentblue!16}\ci{+0.026}{+0.020}{+0.033} & 0.595 & 0.701 & \cellcolor{accentblue!20}\ci{+0.106}{+0.098}{+0.114} & 0.287 & 0.310 & \cellcolor{accentred!22}\ci{+0.023}{+0.014}{+0.033} & 0.350 & 0.383 & \cellcolor{accentred!19}\ci{+0.033}{+0.025}{+0.042} \\  %
REALY$^\S$ & -- & 0.715 & -- & -- & 0.718 & -- & -- & 0.312 & -- & -- & 0.521 & -- \\  %
Stirling/ESRC$^\S$ & 0.603 & 0.631 & \cellcolor{accentred!19}\ci{+0.028}{+0.023}{+0.033} & 0.611 & 0.672 & \cellcolor{accentblue!27}\ci{+0.062}{+0.054}{+0.071} & 0.189 & 0.198 & \cellcolor{accentblue!20}\ci{+0.008}{$-$0.001}{+0.017} & 0.321 & 0.330 & \cellcolor{accentblue!23}\ci{+0.009}{+0.006}{+0.012} \\  %
ULRSSM, pairwise map & 0.666 & 0.479 & \cellcolor{accentred!39}\ci{$-$0.187}{$-$0.214}{$-$0.165} & 0.676 & 0.283 & \cellcolor{accentred!50}\ci{$-$0.392}{$-$0.426}{$-$0.358} & 0.277 & 0.158 & \cellcolor{accentred!50}\ci{$-$0.119}{$-$0.147}{$-$0.090} & 0.387 & 0.198 & \cellcolor{accentred!50}\ci{$-$0.189}{$-$0.226}{$-$0.150} \\  %
Gromov--Wasserstein & 0.504 & 0.228 & \cellcolor{accentred!44}\ci{$-$0.276}{$-$0.318}{$-$0.231} & 0.428 & 0.178 & \cellcolor{accentred!42}\ci{$-$0.250}{$-$0.295}{$-$0.204} & 0.234 & 0.183 & \cellcolor{accentred!36}\ci{$-$0.051}{$-$0.070}{$-$0.031} & 0.349 & 0.225 & \cellcolor{accentred!42}\ci{$-$0.125}{$-$0.151}{$-$0.098} \\  %
\midrule
NICP to a template, mm & 0.084 & 0.083 & \cellcolor{accentblue!51}\ci{$-$0.001}{$-$0.003}{+0.001} & 0.415 & 0.399 & \cellcolor{accentblue!45}\ci{$-$0.017}{$-$0.025}{$-$0.010} & 0.152 & 0.152 & \cellcolor{accentblue!58}\ci{+0.000}{$-$0.003}{+0.003} & 0.156 & 0.156 & \cellcolor{accentblue!56}\ci{$-$0.000}{$-$0.001}{+0.000} \\  %
ULRSSM, map to a template & 0.600 & 0.482 & \cellcolor{accentred!33}\ci{$-$0.119}{$-$0.140}{$-$0.098} & 0.505 & 0.301 & \cellcolor{accentred!33}\ci{$-$0.204}{$-$0.226}{$-$0.179} & 0.228 & 0.166 & \cellcolor{accentred!42}\ci{$-$0.062}{$-$0.078}{$-$0.046} & 0.411 & 0.253 & \cellcolor{accentred!47}\ci{$-$0.159}{$-$0.189}{$-$0.130} \\  %
Varifold, mm & 0.303 & 0.195 & \cellcolor{accentred!30}\ci{$-$0.109}{$-$0.138}{$-$0.081} & 0.663 & 0.281 & \cellcolor{accentred!47}\ci{$-$0.382}{$-$0.412}{$-$0.347} & 0.264 & 0.250 & \cellcolor{accentred!17}\ci{$-$0.014}{$-$0.032}{+0.005} & 0.321 & 0.276 & \cellcolor{accentred!27}\ci{$-$0.045}{$-$0.064}{$-$0.026} \\  %
GNM fit$^\dagger$, identity mesh & 0.602 & 0.602 & \cellcolor{accentblue!60}\ci{+0.000}{$-$0.001}{+0.002} & 0.853 & 0.853 & \cellcolor{accentblue!60}\ci{+0.000}{$-$0.001}{+0.002} & 0.315 & 0.319 & \cellcolor{accentblue!29}\ci{+0.004}{$-$0.001}{+0.009} & 0.407 & 0.408 & \cellcolor{accentblue!56}\ci{+0.000}{$-$0.000}{+0.001} \\
FLAME 2023 fit$^\dagger$, identity mesh & 0.592 & 0.592 & \cellcolor{accentblue!51}\ci{$-$0.001}{$-$0.002}{+0.001} & 0.827 & 0.826 & \cellcolor{accentblue!54}\ci{$-$0.001}{$-$0.003}{+0.001} & 0.283 & 0.284 & \cellcolor{accentblue!47}\ci{+0.001}{$-$0.004}{+0.007} & 0.383 & 0.383 & \cellcolor{accentblue!49}\ci{$-$0.001}{$-$0.002}{+0.000} \\
\midrule
ArcFace on normal renders & 0.179 & 0.220 & \cellcolor{accentred!23}\ci{+0.042}{+0.018}{+0.067} & 0.310 & 0.348 & \cellcolor{accentblue!38}\ci{+0.038}{+0.018}{+0.060} & 0.152 & 0.138 & \cellcolor{accentred!17}\ci{$-$0.014}{$-$0.034}{+0.003} & 0.185 & 0.166 & \cellcolor{accentblue!16}\ci{$-$0.019}{$-$0.040}{$-$0.001} \\  %
LPIPS on depth renders & 0.523 & 0.349 & \cellcolor{accentred!36}\ci{$-$0.174}{$-$0.201}{$-$0.148} & 0.499 & 0.264 & \cellcolor{accentred!36}\ci{$-$0.235}{$-$0.265}{$-$0.202} & 0.178 & 0.112 & \cellcolor{accentred!44}\ci{$-$0.066}{$-$0.092}{$-$0.043} & 0.243 & 0.140 & \cellcolor{accentred!39}\ci{$-$0.103}{$-$0.135}{$-$0.069} \\  %
DINOv2 on depth renders & 0.435 & 0.149 & \cellcolor{accentred!47}\ci{$-$0.286}{$-$0.340}{$-$0.229} & 0.351 & 0.103 & \cellcolor{accentred!39}\ci{$-$0.248}{$-$0.316}{$-$0.178} & 0.123 & 0.070 & \cellcolor{accentred!39}\ci{$-$0.053}{$-$0.081}{$-$0.024} & 0.183 & 0.092 & \cellcolor{accentred!36}\ci{$-$0.091}{$-$0.127}{$-$0.051} \\  %
CLIP on shaded renders & 0.425 & 0.173 & \cellcolor{accentred!42}\ci{$-$0.252}{$-$0.305}{$-$0.199} & 0.316 & 0.114 & \cellcolor{accentred!30}\ci{$-$0.201}{$-$0.263}{$-$0.144} & 0.092 & 0.052 & \cellcolor{accentred!30}\ci{$-$0.040}{$-$0.072}{$-$0.008} & 0.142 & 0.079 & \cellcolor{accentred!33}\ci{$-$0.064}{$-$0.101}{$-$0.031} \\  %
DreamSim on shaded renders & 0.500 & 0.206 & \cellcolor{accentred!50}\ci{$-$0.294}{$-$0.346}{$-$0.243} & 0.472 & 0.152 & \cellcolor{accentred!44}\ci{$-$0.320}{$-$0.377}{$-$0.265} & 0.127 & 0.060 & \cellcolor{accentred!47}\ci{$-$0.067}{$-$0.097}{$-$0.033} & 0.241 & 0.107 & \cellcolor{accentred!44}\ci{$-$0.134}{$-$0.178}{$-$0.087} \\  %
\midrule
Estimated centroid size & 0.024 & 0.023 & \cellcolor{accentblue!51}\ci{$-$0.001}{$-$0.005}{+0.003} & 0.133 & 0.094 & \cellcolor{accentblue!34}\ci{$-$0.039}{$-$0.070}{$-$0.011} & 0.084 & 0.080 & \cellcolor{accentblue!29}\ci{$-$0.004}{$-$0.011}{+0.004} & 0.093 & 0.090 & \cellcolor{accentblue!44}\ci{$-$0.003}{$-$0.010}{+0.004} \\  %
Oracle centroid size & 0.074 & 0.074 & \cellcolor{accentblue!51}\ci{$-$0.001}{$-$0.002}{+0.001} & 0.118 & 0.119 & \cellcolor{accentblue!54}\ci{+0.001}{$-$0.005}{+0.006} & 0.019 & 0.019 & \cellcolor{accentblue!58}\ci{+0.000}{+0.000}{+0.000} & 0.019 & 0.019 & \cellcolor{accentblue!56}\ci{+0.000}{+0.000}{+0.000} \\  %
\midrule
\ours{Compact}, $d_P$, s1 & 0.634 & 0.622 & \cellcolor{accentblue!22}\ci{$-$0.013}{$-$0.016}{$-$0.010} & 0.789 & 0.747 & \cellcolor{accentblue!31}\ci{$-$0.042}{$-$0.053}{$-$0.035} & 0.293 & 0.286 & \cellcolor{accentblue!23}\ci{$-$0.007}{$-$0.016}{+0.001} & 0.347 & 0.333 & \cellcolor{accentblue!20}\ci{$-$0.014}{$-$0.019}{$-$0.009} \\  %
\ours{Compact}, $d_P$, s2 & 0.620 & 0.613 & \cellcolor{accentblue!38}\ci{$-$0.007}{$-$0.009}{$-$0.005} & 0.783 & 0.753 & \cellcolor{accentblue!42}\ci{$-$0.030}{$-$0.039}{$-$0.023} & 0.314 & 0.313 & \cellcolor{accentblue!47}\ci{$-$0.001}{$-$0.009}{+0.006} & 0.380 & 0.372 & \cellcolor{accentblue!27}\ci{$-$0.008}{$-$0.011}{$-$0.006} \\  %
\ours{Full}$^{\mathrm{in}}$, $d_P$$^\P$ & 0.875 & 0.870 & \cellcolor{accentblue!42}\ci{$-$0.005}{$-$0.007}{$-$0.003} & 0.937 & 0.921 & \cellcolor{accentblue!49}\ci{$-$0.016}{$-$0.023}{$-$0.011} & 0.477 & 0.434 & \cellcolor{accentred!33}\ci{$-$0.043}{$-$0.057}{$-$0.031} & 0.537 & 0.487 & \cellcolor{accentred!30}\ci{$-$0.050}{$-$0.064}{$-$0.037} \\  %
\ours{Open}, $d_P$$^\P$ & 0.578 & 0.567 & \cellcolor{accentblue!34}\ci{$-$0.010}{$-$0.015}{$-$0.006} & 0.853 & 0.726 & \cellcolor{accentred!19}\ci{$-$0.127}{$-$0.153}{$-$0.105} & 0.364 & 0.338 & \cellcolor{accentred!24}\ci{$-$0.026}{$-$0.039}{$-$0.014} & 0.448 & 0.410 & \cellcolor{accentred!22}\ci{$-$0.037}{$-$0.050}{$-$0.027} \\  %
\ours{DGCNN} (3 seeds), $d_P$ & 0.640 & 0.627 & \cellcolor{accentblue!22}\ci{$-$0.013}{$-$0.017}{$-$0.009} & 0.800 & 0.657 & \cellcolor{accentred!22}\ci{$-$0.143}{$-$0.170}{$-$0.120} & 0.315 & 0.317 & \cellcolor{accentblue!38}\ci{+0.002}{$-$0.005}{+0.008} & 0.414 & 0.410 & \cellcolor{accentblue!36}\ci{$-$0.004}{$-$0.006}{$-$0.002} \\
\ours{DGCNN-Open} (2 seeds), $d_P$ & 0.649 & 0.638 & \cellcolor{accentblue!31}\ci{$-$0.011}{$-$0.015}{$-$0.008} & 0.850 & 0.758 & \cellcolor{accentblue!23}\ci{$-$0.092}{$-$0.113}{$-$0.073} & 0.376 & 0.380 & \cellcolor{accentblue!34}\ci{+0.003}{$-$0.004}{+0.010} & 0.504 & 0.501 & \cellcolor{accentblue!44}\ci{$-$0.003}{$-$0.005}{$-$0.000} \\
\bottomrule
\end{tabular}
  \end{adjustbox}
\end{table*}

\begin{table*}[tp]
  \centering
  \scriptsize
  \caption{\textbf{Invariance to the discretization} (post hoc, descriptive; continues Tab.~\ref{supp:tab:xdisc}). Minimum AUC and median ratio over the 10 pairs of no-crop variants. AUC: probability that the same identity in two variants is closer than different identities. Ratio: median same-identity over median different-identity distance. FORMA rows: $d_F$ above, $d_P$ below. Colors rank the methods within each column (higher AUC and lower ratio are better); in-domain rows are not ranked. Symbols: text.}
  \label{supp:tab:xdisc_inv}
  \setlength{\tabcolsep}{3pt}
\begin{tabular*}{\textwidth}{@{}l@{\extracolsep{\fill}}cccccccc@{}}
\toprule
 & \multicolumn{2}{c}{HIFI3D} & \multicolumn{2}{c}{FaceScape} & \multicolumn{2}{c}{FaceVerse} & \multicolumn{2}{c}{FV neutral} \\
\cmidrule(lr){2-3}\cmidrule(lr){4-5}\cmidrule(lr){6-7}\cmidrule(lr){8-9}
Distance & AUC min & ratio & AUC min & ratio & AUC min & ratio & AUC min & ratio \\
\midrule
Rigid ICP + Chamfer, mm & \cellcolor{accentred!26}0.999 & \cellcolor{accentred!44}0.501 & \cellcolor{accentred!31}0.742 & \cellcolor{accentred!43}0.591 & \cellcolor{accentblue!31}0.977 & \cellcolor{accentred!34}0.539 & \cellcolor{accentblue!32}1.000 & \cellcolor{accentred!42}0.397 \\  %
Rigid ICP + Chamfer, size-norm. & \cellcolor{accentblue!35}1.000 & \cellcolor{accentred!48}0.562 & \cellcolor{accentred!36}0.718 & \cellcolor{accentred!46}0.611 & \cellcolor{accentblue!48}0.984 & \cellcolor{accentred!42}0.553 & \cellcolor{accentblue!32}1.000 & \cellcolor{accentred!44}0.408 \\  %
Pairwise NICP, mm & \cellcolor{accentblue!35}1.000 & \cellcolor{accentred!40}0.453 & \cellcolor{accentred!42}0.662 & \cellcolor{accentred!36}0.541 & \cellcolor{accentblue!52}0.986 & \cellcolor{accentred!44}0.554 & \cellcolor{accentblue!32}1.000 & \cellcolor{accentred!40}0.369 \\  %
Pairwise NICP, size-norm. & \cellcolor{accentblue!35}1.000 & \cellcolor{accentred!42}0.462 & \cellcolor{accentred!44}0.644 & \cellcolor{accentred!38}0.552 & \cellcolor{accentblue!59}0.990 & \cellcolor{accentred!40}0.552 & \cellcolor{accentblue!32}1.000 & \cellcolor{accentred!38}0.368 \\  %
NoW original (per-pair scale)$^\S$ & \cellcolor{accentblue!35}1.000 & \cellcolor{accentblue!55}0.067 & \cellcolor{accentblue!48}1.000 & \cellcolor{accentblue!59}0.068 & \cellcolor{accentblue!55}0.989 & \cellcolor{accentblue!28}0.422 & \cellcolor{accentblue!32}1.000 & \cellcolor{accentblue!57}0.022 \\  %
NoW metrical (rigid)$^\S$ & \cellcolor{accentblue!35}1.000 & \cellcolor{accentblue!57}0.064 & \cellcolor{accentblue!48}1.000 & \cellcolor{accentblue!59}0.068 & \cellcolor{accentblue!59}0.990 & \cellcolor{accentblue!47}0.411 & \cellcolor{accentblue!32}1.000 & \cellcolor{accentblue!60}0.021 \\  %
REALY$^\S$ & \cellcolor{accentblue!35}1.000 & \cellcolor{accentblue!52}0.072 & \cellcolor{accentblue!48}1.000 & \cellcolor{accentblue!49}0.119 & \cellcolor{accentred!23}0.950 & \cellcolor{accentred!26}0.498 & \cellcolor{accentblue!32}1.000 & \cellcolor{accentblue!49}0.060 \\
Stirling/ESRC$^\S$ & \cellcolor{accentblue!35}1.000 & \cellcolor{accentblue!48}0.077 & \cellcolor{accentblue!48}1.000 & \cellcolor{accentblue!55}0.080 & \cellcolor{accentred!36}0.893 & \cellcolor{accentred!36}0.545 & \cellcolor{accentblue!32}1.000 & \cellcolor{accentblue!55}0.032 \\  %
ULRSSM, pairwise map & \cellcolor{accentred!31}0.997 & \cellcolor{accentred!25}0.285 & \cellcolor{accentred!34}0.734 & \cellcolor{accentred!31}0.486 & \cellcolor{accentred!44}0.703 & \cellcolor{accentblue!17}0.442 & \cellcolor{accentred!44}0.798 & \cellcolor{accentred!19}0.211 \\
Gromov--Wasserstein & \cellcolor{accentred!50}0.617 & \cellcolor{accentred!50}0.737 & \cellcolor{accentred!48}0.544 & \cellcolor{accentred!50}0.885 & \cellcolor{accentred!38}0.833 & \cellcolor{accentred!50}0.805 & \cellcolor{accentred!38}0.931 & \cellcolor{accentred!50}0.698 \\
\midrule
NICP to a template, mm & \cellcolor{accentred!34}0.992 & \cellcolor{accentblue!41}0.085 & \cellcolor{accentred!25}0.924 & \cellcolor{accentblue!36}0.233 & \cellcolor{accentred!34}0.916 & \cellcolor{accentblue!57}0.314 & \cellcolor{accentred!31}0.996 & \cellcolor{accentblue!33}0.114 \\  %
ULRSSM, map to a template & \cellcolor{accentred!40}0.931 & \cellcolor{accentred!38}0.411 & \cellcolor{accentred!40}0.692 & \cellcolor{accentred!34}0.496 & \cellcolor{accentred!40}0.717 & \cellcolor{accentred!31}0.517 & \cellcolor{accentred!40}0.918 & \cellcolor{accentred!26}0.242 \\  %
Varifold, mm & \cellcolor{accentred!38}0.981 & \cellcolor{accentblue!25}0.187 & \cellcolor{accentred!27}0.833 & \cellcolor{accentblue!31}0.296 & \cellcolor{accentred!29}0.938 & \cellcolor{accentblue!23}0.437 & \cellcolor{accentred!27}0.998 & \cellcolor{accentblue!39}0.108 \\  %
GNM fit$^\dagger$, identity mesh & \cellcolor{accentred!26}0.999 & \cellcolor{accentblue!48}0.077 & \cellcolor{accentblue!31}0.999 & \cellcolor{accentblue!44}0.143 & \cellcolor{accentblue!24}0.974 & \cellcolor{accentblue!52}0.402 & \cellcolor{accentblue!32}1.000 & \cellcolor{accentblue!44}0.095 \\
GNM fit$^\dagger$, size + shape & \cellcolor{accentblue!35}1.000 & \cellcolor{accentblue!44}0.080 & \cellcolor{accentblue!48}1.000 & \cellcolor{accentblue!47}0.133 & \cellcolor{accentblue!31}0.977 & \cellcolor{accentblue!39}0.415 & \cellcolor{accentblue!32}1.000 & \cellcolor{accentblue!47}0.094 \\
FLAME 2023 fit$^\dagger$, identity mesh & \cellcolor{accentblue!35}1.000 & \cellcolor{accentblue!36}0.107 & \cellcolor{accentblue!25}0.998 & \cellcolor{accentblue!39}0.191 & \cellcolor{accentred!31}0.936 & \cellcolor{accentred!21}0.469 & \cellcolor{accentred!31}0.996 & \cellcolor{accentblue!36}0.112 \\
FLAME 2023 fit$^\dagger$, size + shape & \cellcolor{accentblue!35}1.000 & \cellcolor{accentblue!39}0.102 & \cellcolor{accentblue!48}1.000 & \cellcolor{accentblue!41}0.172 & \cellcolor{accentred!27}0.944 & \cellcolor{accentred!23}0.471 & \cellcolor{accentred!31}0.996 & \cellcolor{accentblue!41}0.105 \\
\midrule
ArcFace on normal renders & \cellcolor{accentred!26}0.999 & \cellcolor{accentblue!60}0.052 & \cellcolor{accentblue!21}0.997 & \cellcolor{accentblue!52}0.113 & \cellcolor{accentblue!24}0.974 & \cellcolor{accentblue!60}0.258 & \cellcolor{accentred!36}0.994 & \cellcolor{accentblue!52}0.048 \\  %
LPIPS on depth renders & \cellcolor{accentred!36}0.990 & \cellcolor{accentblue!28}0.184 & \cellcolor{accentred!21}0.959 & \cellcolor{accentblue!25}0.355 & \cellcolor{accentred!25}0.949 & \cellcolor{accentblue!31}0.421 & \cellcolor{accentblue!32}1.000 & \cellcolor{accentblue!31}0.127 \\  %
DINOv2 on depth renders & \cellcolor{accentred!44}0.783 & \cellcolor{accentred!46}0.506 & \cellcolor{accentred!29}0.768 & \cellcolor{accentred!43}0.591 & \cellcolor{accentred!46}0.684 & \cellcolor{accentred!46}0.629 & \cellcolor{accentred!42}0.839 & \cellcolor{accentred!34}0.303 \\  %
CLIP on shaded renders & \cellcolor{accentred!48}0.639 & \cellcolor{accentred!34}0.323 & \cellcolor{accentred!46}0.628 & \cellcolor{accentred!27}0.463 & \cellcolor{accentred!50}0.563 & \cellcolor{accentred!48}0.682 & \cellcolor{accentred!50}0.642 & \cellcolor{accentred!48}0.431 \\  %
DreamSim on shaded renders & \cellcolor{accentred!46}0.761 & \cellcolor{accentred!23}0.284 & \cellcolor{accentred!38}0.705 & \cellcolor{accentred!25}0.433 & \cellcolor{accentred!48}0.621 & \cellcolor{accentred!38}0.551 & \cellcolor{accentred!46}0.721 & \cellcolor{accentred!29}0.259 \\  %
\midrule
Estimated centroid size & \cellcolor{accentred!42}0.831 & \cellcolor{accentblue!31}0.174 & \cellcolor{accentred!50}0.535 & \cellcolor{accentred!48}0.728 & \cellcolor{accentred!42}0.710 & \cellcolor{accentblue!55}0.323 & \cellcolor{accentred!48}0.704 & \cellcolor{accentred!31}0.282 \\  %
\midrule
\multicolumn{9}{@{}l}{\ours{FORMA}\,\oursbadge}\\
\ours{Compact}, $d_F$, original specification, $c{=}1$, s1 & \cellcolor{accentblue!35}1.000 & \cellcolor{accentblue!20}0.199 & \cellcolor{accentblue!48}1.000 & \cellcolor{accentred!20}0.380 & \cellcolor{accentblue!36}0.979 & \cellcolor{accentblue!36}0.419 & \cellcolor{accentblue!32}1.000 & \cellcolor{accentblue!21}0.184 \\  %
\ours{Compact}, $d_F$ cal.$^\dagger$, s1 & \cellcolor{accentblue!35}1.000 & \cellcolor{accentblue!23}0.188 & \cellcolor{accentblue!31}0.999 & \cellcolor{accentred!23}0.406 & \cellcolor{accentblue!43}0.982 & \cellcolor{accentblue!49}0.409 & \cellcolor{accentblue!32}1.000 & \cellcolor{accentblue!25}0.183 \\  %
\ours{Compact}, $d_F$ cal.$^\dagger$, s2 & \cellcolor{accentblue!35}1.000 & \cellcolor{accentblue!17}0.201 & \cellcolor{accentblue!48}1.000 & \cellcolor{accentred!17}0.377 & \cellcolor{accentblue!48}0.984 & \cellcolor{accentblue!43}0.412 & \cellcolor{accentblue!32}1.000 & \cellcolor{accentblue!17}0.195 \\  %
\ours{Full}$^{\mathrm{in}}$, $d_F$ cal.$^\P$ & 1.000 & 0.244 & 1.000 & 0.361 & 0.991 & 0.565 & 0.999 & 0.472 \\  %
\ours{Open}, $d_F$ cal.$^\P$ & \cellcolor{accentred!26}0.999 & \cellcolor{accentred!19}0.248 & \cellcolor{accentred!23}0.951 & \cellcolor{accentred!40}0.579 & \cellcolor{accentred!21}0.958 & \cellcolor{accentred!29}0.515 & \cellcolor{accentblue!32}1.000 & \cellcolor{accentred!46}0.409 \\  %
\ours{DGCNN} (3 seeds)$^{\P}$, $d_F$ cal. & \cellcolor{accentblue!35}1.000 & \cellcolor{accentred!21}0.257 & \cellcolor{accentred!19}0.978 & \cellcolor{accentred!20}0.380 & \cellcolor{accentblue!31}0.977 & \cellcolor{accentblue!25}0.432 & \cellcolor{accentblue!32}1.000 & \cellcolor{accentred!17}0.205 \\
\ours{DGCNN-Open}$^{\P}$, $d_F$ cal. & \cellcolor{accentblue!35}1.000 & \cellcolor{accentred!27}0.287 & \cellcolor{accentblue!21}0.997 & \cellcolor{accentblue!23}0.363 & \cellcolor{accentred!19}0.963 & \cellcolor{accentred!17}0.453 & \cellcolor{accentblue!32}1.000 & \cellcolor{accentred!23}0.240 \\
\midrule
\ours{Compact}, $d_P$, s1 & \cellcolor{accentblue!35}1.000 & \cellcolor{accentred!17}0.208 & \cellcolor{accentblue!48}1.000 & \cellcolor{accentblue!20}0.370 & \cellcolor{accentblue!39}0.980 & \cellcolor{accentblue!33}0.420 & \cellcolor{accentblue!32}1.000 & \cellcolor{accentblue!21}0.184 \\  %
\ours{Compact}, $d_P$, s2 & \cellcolor{accentblue!35}1.000 & \cellcolor{accentblue!33}0.167 & \cellcolor{accentblue!48}1.000 & \cellcolor{accentblue!33}0.234 & \cellcolor{accentblue!43}0.982 & \cellcolor{accentblue!43}0.412 & \cellcolor{accentblue!32}1.000 & \cellcolor{accentblue!28}0.177 \\  %
\ours{Full}$^{\mathrm{in}}$, $d_P$$^\P$ & 1.000 & 0.294 & 1.000 & 0.344 & 0.996 & 0.534 & 1.000 & 0.404 \\  %
\ours{Open}, $d_P$$^\P$ & \cellcolor{accentblue!35}1.000 & \cellcolor{accentred!31}0.309 & \cellcolor{accentred!17}0.994 & \cellcolor{accentred!29}0.484 & \cellcolor{accentblue!20}0.971 & \cellcolor{accentred!26}0.498 & \cellcolor{accentblue!32}1.000 & \cellcolor{accentred!36}0.356 \\  %
\ours{DGCNN} (3 seeds)$^{\P}$, $d_P$ & \cellcolor{accentblue!35}1.000 & \cellcolor{accentred!29}0.289 & \cellcolor{accentblue!17}0.995 & \cellcolor{accentblue!28}0.343 & \cellcolor{accentblue!17}0.970 & \cellcolor{accentblue!20}0.441 & \cellcolor{accentblue!32}1.000 & \cellcolor{accentred!21}0.213 \\
\ours{DGCNN-Open}$^{\P}$, $d_P$ & \cellcolor{accentblue!35}1.000 & \cellcolor{accentred!36}0.331 & \cellcolor{accentblue!31}0.999 & \cellcolor{accentblue!17}0.372 & \cellcolor{accentred!17}0.968 & \cellcolor{accentred!19}0.457 & \cellcolor{accentblue!32}1.000 & \cellcolor{accentred!26}0.242 \\
\bottomrule
\end{tabular*}
\end{table*}

\section{Cross-template comparison}
\label{supp:sec:xtemplate}
A distance should also survive a change of template, not only of discretization. Within a common facial region, FORMA-Compact does: its FR correlation drops by 0.016--0.038, and it matches the same identity across templates almost perfectly. FORMA-Full and FORMA-Open lose more on FaceScape, and no encoder handles a change of mesh extent.

To test this, we resample the same surfaces onto other template connectivities and measure what changes. The benchmark is descriptive and post hoc. It concerns resamplings of the same surfaces, not independently acquired scans.

\begin{table*}[tp]
\centering
\scriptsize
\setlength{\tabcolsep}{2pt}
\caption{\textbf{Changing the mesh} (post hoc). Discretization: the same surface in five variants. Template: the same surface resampled onto other template connectivities, within a common facial region. $\Delta$: FR Spearman for distinct identities in different variants or templates, minus the same one (0: no change; pooled). $\rho_{\mathrm{rank}}$: Spearman between the distances of an identity to the others before and after its own mesh changes (median over identities). Darker red: larger change, on one scale per quantity. Grey: in-domain, not ranked. Template $\Delta$: each FORMA model on the template connectivities unseen by its training recipe (Compact recipe, DGCNN included: six; Open recipe: six, with BFM~2009 instead of FLAME~2023; FORMA-Full: four), and the other methods on the pairs of FORMA-Compact s1. $^\ast$The recipe saw a target template in training (FLAME~2023; for FORMA-Full also HIFI3D and BFM~2019), and its pairs are excluded; on the pairs of FORMA-Compact, DGCNN-Open gives $-$0.007, $-$0.018 and $-$0.008 (Tab.~\ref{supp:tab:xtemplate}). Template $\rho_{\mathrm{rank}}$: all nine connectivities, seen ones included. $^\S$Oracle landmarks. $^\dagger$Refined fit. DGCNN: FORMA with a DGCNN encoder; $^{\mathrm{ind}}$mean of three seeds; $^\ddagger$mean of two. DGCNN on FaceScape: per-cell $\Delta$ $-$0.064 (Tab.~\ref{supp:tab:xdisc}). --: not computed. All methods and intervals: Supp.~\ref{supp:sec:xdisc}, \ref{supp:sec:xtemplate} and~\ref{supp:sec:rankstab}.}
\label{tab:xdisc}
\begin{tabular*}{\textwidth}{@{}l@{\extracolsep{\fill}}cccccccccccc@{}}
\toprule
 & \multicolumn{6}{c}{Changing the discretization} & \multicolumn{6}{c}{Changing the template (common region)}\\
\cmidrule(lr){2-7}\cmidrule(l){8-13}
 & \multicolumn{3}{c}{$\Delta$} & \multicolumn{3}{c}{$\rho_{\mathrm{rank}}\uparrow$} & \multicolumn{3}{c}{$\Delta$} & \multicolumn{3}{c}{$\rho_{\mathrm{rank}}\uparrow$}\\
\cmidrule(lr){2-4}\cmidrule(lr){5-7}\cmidrule(lr){8-10}\cmidrule(l){11-13}
Distance & HIFI3D & FaceScape & FV neutral & HIFI3D & FaceScape & FV neutral & HIFI3D & FaceScape & FV neutral & HIFI3D & FaceScape & FV neutral\\
\midrule
\multicolumn{13}{@{}l}{\textsc{pairwise}}\\
Rigid ICP, mm & \cellcolor{accentred!3}$-$0.016 & \cellcolor{accentred!25}$-$0.158 & $-$0.007 & \cellcolor{accentred!14}0.949 & \cellcolor{accentred!34}0.877 & \cellcolor{accentred!11}0.961 & \cellcolor{accentred!6}$-$0.036 & \cellcolor{accentred!19}$-$0.121 & $+$0.008 & \cellcolor{accentred!11}0.959 & \cellcolor{accentred!13}0.951 & \cellcolor{accentred!20}0.928\\
NoW metrical$^\S$ & \cellcolor{accentred!7}$+$0.045 & \cellcolor{accentred!16}$+$0.103 & \cellcolor{accentred!6}$+$0.035 & 0.992 & \cellcolor{accentred!4}0.985 & 0.993 & \cellcolor{accentred!3}$+$0.016 & \cellcolor{accentred!3}$+$0.017 & \cellcolor{accentred!5}$+$0.032 & \cellcolor{accentred!9}0.968 & \cellcolor{accentred!11}0.958 & \cellcolor{accentred!16}0.942\\
\multicolumn{13}{@{}l}{\textsc{via a template or model}}\\
NICP, template & $-$0.002 & \cellcolor{accentred!4}$-$0.027 & $-$0.001 & 0.992 & \cellcolor{accentred!16}0.941 & \cellcolor{accentred!3}0.990 & \cellcolor{accentred!6}$-$0.035 & \cellcolor{accentred!10}$-$0.060 & \cellcolor{accentred!3}$-$0.017 & \cellcolor{accentred!25}0.907 & \cellcolor{accentred!67}0.754 & \cellcolor{accentred!33}0.878\\
ULRSSM, template & \cellcolor{accentred!20}$-$0.123 & \cellcolor{accentred!38}$-$0.239 & \cellcolor{accentred!27}$-$0.168 & \cellcolor{accentred!30}0.890 & \cellcolor{accentred!70}0.622 & \cellcolor{accentred!51}0.812 & $-$0.014 & \cellcolor{accentred!9}$-$0.054 & $+$0.010 & \cellcolor{accentred!8}0.972 & \cellcolor{accentred!17}0.936 & \cellcolor{accentred!10}0.964\\
GNM fit$^\dagger$ & $-$0.001 & $-$0.007 & $+$0.000 & 0.996 & \cellcolor{accentred!4}0.987 & 0.995 & $-$0.014 & \cellcolor{accentred!3}$-$0.019 & \cellcolor{accentred!4}$-$0.023 & \cellcolor{accentred!10}0.963 & \cellcolor{accentred!7}0.974 & \cellcolor{accentred!13}0.951\\
\multicolumn{13}{@{}l}{\textsc{descriptors and features}}\\
Varifold, mm & \cellcolor{accentred!32}$-$0.199 & \cellcolor{accentred!60}$-$0.378 & \cellcolor{accentred!8}$-$0.048 & \cellcolor{accentred!25}0.910 & \cellcolor{accentred!60}0.780 & \cellcolor{accentred!34}0.874 & $-$0.012 & $-$0.015 & $-$0.013 & \cellcolor{accentred!4}0.984 & \cellcolor{accentred!5}0.980 & \cellcolor{accentred!5}0.980\\
LPIPS (depth) & \cellcolor{accentred!16}$-$0.098 & \cellcolor{accentred!34}$-$0.215 & \cellcolor{accentred!18}$-$0.115 & \cellcolor{accentred!9}0.966 & \cellcolor{accentred!29}0.895 & \cellcolor{accentred!11}0.961 & \cellcolor{accentred!6}$-$0.040 & \cellcolor{accentred!30}$-$0.187 & \cellcolor{accentred!7}$-$0.047 & \cellcolor{accentred!8}0.970 & \cellcolor{accentred!23}0.914 & \cellcolor{accentred!19}0.932\\
Size alone & \cellcolor{accentred!3}$-$0.016 & \cellcolor{accentred!16}$-$0.098 & $-$0.005 & \cellcolor{accentred!11}0.959 & \cellcolor{accentred!70}0.666 & \cellcolor{accentred!25}0.910 & \cellcolor{accentred!3}$-$0.016 & \cellcolor{accentred!14}$-$0.091 & \cellcolor{accentred!4}$-$0.025 & \cellcolor{accentred!10}0.963 & \cellcolor{accentred!70}0.659 & \cellcolor{accentred!49}0.822\\
\midrule
\multicolumn{13}{@{}l}{\ours{FORMA}\,\oursbadge}\\
\ours{Compact} & $-$0.011 & \cellcolor{accentred!7}$-$0.045 & $-$0.011 & \cellcolor{accentred!4}0.987 & \cellcolor{accentred!17}0.938 & \cellcolor{accentred!8}0.972 & \cellcolor{accentred!3}$-$0.016 & \cellcolor{accentred!6}$-$0.038 & \cellcolor{accentred!3}$-$0.020 & \cellcolor{accentred!7}0.973 & \cellcolor{accentred!11}0.959 & \cellcolor{accentred!13}0.954\\
\ours{DGCNN}$^{\mathrm{ind}}$ & $-$0.015 & \cellcolor{accentred!24}$-$0.153 & $-$0.003 & \cellcolor{accentred!6}0.979 & \cellcolor{accentred!27}0.901 & \cellcolor{accentred!7}0.973 & $-$0.009 & \cellcolor{accentred!3}$-$0.021 & \cellcolor{accentred!3}$-$0.016 & \cellcolor{accentred!8}0.969 & \cellcolor{accentred!16}0.942 & \cellcolor{accentred!14}0.948\\
\ours{Full}$^\ast$ & \textcolor{gray}{$-$0.005} & \textcolor{gray}{$-$0.040} & \textcolor{gray}{$-$0.071} & \textcolor{gray}{0.987} & \textcolor{gray}{0.961} & \textcolor{gray}{0.855} & \textcolor{gray}{$-$0.020} & \textcolor{gray}{$-$0.097} & \textcolor{gray}{$-$0.012} & \textcolor{gray}{0.933} & \textcolor{gray}{0.837} & \textcolor{gray}{0.928}\\
\ours{Open}$^\ast$ & $-$0.007 & \cellcolor{accentred!27}$-$0.168 & \cellcolor{accentred!6}$-$0.035 & \cellcolor{accentred!4}0.985 & \cellcolor{accentred!41}0.849 & \cellcolor{accentred!30}0.890 & \cellcolor{accentred!6}$-$0.036 & \cellcolor{accentred!23}$-$0.143 & $-$0.007 & \cellcolor{accentred!13}0.953 & \cellcolor{accentred!38}0.860 & \cellcolor{accentred!15}0.944\\
\ours{DGCNN-Open}$^{\ast\ddagger}$ & $-$0.011 & \cellcolor{accentred!12}$-$0.077 & $-$0.003 & \cellcolor{accentred!6}0.977 & \cellcolor{accentred!18}0.935 & \cellcolor{accentred!9}0.967 & $-$0.010 & \cellcolor{accentred!3}$-$0.020 & $-$0.006 & \cellcolor{accentred!8}0.972 & \cellcolor{accentred!14}0.948 & \cellcolor{accentred!12}0.957\\
\bottomrule
\end{tabular*}
\end{table*}

\minisection{Setup.}
We use the same 100 identities from each of HIFI3D, FaceScape and neutral FaceVerse as in the main benchmark. Correspondence-guided NICP resamples each surface onto nine template connectivities. Transferring a surface onto its own native template measures the cost of the transfer alone. The references FR and SR come from the original geometry.

All methods use the same common facial region. It is an oracle crop, defined by ground-truth registration, which is not available in deployment. The decision criterion was fixed before any distance other than ten rigid-ICP checks had been computed.

\minisection{Main comparison.} We compare the Spearman correlation with FR across templates with that within one transferred template, and call $\Delta$ their difference. This complements Tab.~\ref{tab:xdisc}. The criterion fixed in advance is that the lower bound of the interval of $\Delta$ stays above $-0.05$.

On the six connectivities unseen during training, FORMA-Compact meets the criterion on all three sources, narrowly on FaceScape (Tab.~\ref{supp:tab:xtemplate}). It also retrieves the same identity across templates, with an AUC of at least 0.997 and a rank-1 of at least 0.98, and it ranks the other identities more stably than rigid ICP (Supp.~\ref{supp:sec:rankstab}).

\begin{figure}[tp]
  \centering
  \includegraphics[width=\linewidth]{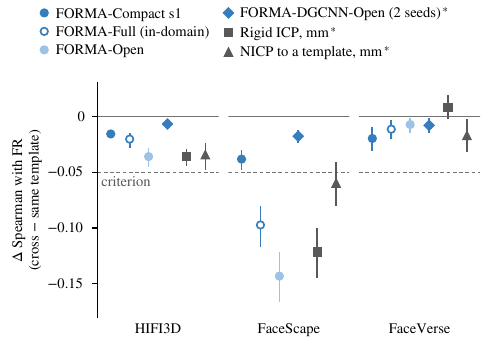}
  \caption{\textbf{Cost of changing the template} (post hoc). Change in Spearman correlation with FR when the two meshes use different template connectivities instead of the same one (common region, unseen connectivities; values of Tab.~\ref{supp:tab:xtemplate}). Bars: paired 95\% intervals. Dashed: criterion fixed in advance, applied to the lower bound. $^\ast$On the pairs of FORMA-Compact.}
  \label{supp:fig:xtemplate_delta}
\end{figure}

On the same pairs, rigid ICP loses as much as FORMA-Compact or more on HIFI3D and FaceScape. On FaceVerse its change has an interval that includes zero. The DGCNN encoders lose least on HIFI3D and FaceScape (Fig.~\ref{supp:fig:xtemplate_delta}).

\minisection{Limits.} Three results are less favorable. First, the larger models lose more. FORMA-Full (in-domain) and FORMA-Open do not meet the criterion on FaceScape, where they lose about 0.10 and 0.15, with or without the excluded transfers (Tabs.~\ref{supp:tab:xtemplate} and~\ref{supp:tab:transfer_sensitivity}).

Second, stricter sets remove the margin of FORMA-Compact. Under two stricter sets defined after the evaluation (S1, where both sides are transferred, and S3, restricted to connectivities unseen by all encoders), it narrowly misses the criterion on FaceScape: $\Delta$ is $-0.043$ and $-0.045$, with lower bounds between $-0.057$ and $-0.0505$ (the latter before rounding). The values for all models are in the code repository.

Third, and most important, the result does not extend to a change of mesh extent. When the template patches also differ in extent (forehead, neck and ears), all encoders lose comparability across templates. On HIFI3D, the rank-1 of the same identity is 0.174 for FORMA-Compact (seed 1) and 0.55 for FORMA-Full, against 0.737 for rigid ICP. The evidence therefore concerns changes of connectivity within the common region, on resampled versions of the same surfaces.

\minisection{Transfer exclusions.}
Some transfers are excluded for quality. A transfer is excluded when one of three quantities exceeds a fixed threshold: its residual to the source surface, its held-out correspondence error, or its fraction of removed vertices. The rule was amended before the encoder embeddings and the evaluation were computed.

One change came after the HIFI3D evaluation. Rank-1 intervals now resample the queries with a fixed gallery, because resampling the galleries inflated rank-1. Point estimates, AUC and Spearman correlations did not change.

Excluding a transfer removes every comparison that contains that mesh, so the connectivities are unevenly represented across sources. Tab.~\ref{supp:tab:transfer_sensitivity} therefore repeats the FR contrast on unseen connectivities with every transfer retained. It shows how sensitive the filtered analysis is to this selection; it does not give uniform coverage. FORMA-Full and FORMA-Open still show the largest losses on FaceScape, and the DGCNN encoders the smallest.

\begin{table}[tp]
\centering\scriptsize
\caption{\textbf{Sensitivity without exclusions, common region}: cross-template minus transferred same-template Spearman with FR on the connectivities unseen by each model, with paired marginal 95\% intervals. Calibrated form distance, 1{,}000 identity-bootstrap replicates. $^{\mathrm{in}}$In-domain: known source generators, new identities. DGCNN: mean of three seeds; DGCNN-Open: mean of two. Analysis with exclusions: Tab.~\ref{supp:tab:xtemplate}. Darker red: larger change, on the scale of Tab.~\ref{tab:xdisc}.}
\label{supp:tab:transfer_sensitivity}
\setlength{\tabcolsep}{1pt}
\begin{tabular*}{\linewidth}{@{}l@{\extracolsep{\fill}}ccc@{}}
\toprule
Model & HIFI3D & FaceScape & FaceVerse\\
\midrule
\multicolumn{4}{@{}l}{\ours{FORMA}\,\oursbadge}\\
\ours{Compact} s1 & \cellcolor{accentred!3}\ci{$-$0.016}{$-$0.020}{$-$0.012} & \cellcolor{accentred!6}\ci{$-$0.037}{$-$0.045}{$-$0.030} & \cellcolor{accentred!3}\ci{$-$0.016}{$-$0.023}{$-$0.010} \\
\ours{Compact} s2 & \cellcolor{accentred!3}\ci{$-$0.017}{$-$0.021}{$-$0.013} & \cellcolor{accentred!5}\ci{$-$0.034}{$-$0.042}{$-$0.028} & \cellcolor{accentred!3}\ci{$-$0.022}{$-$0.031}{$-$0.014} \\
\ours{Full}$^{\mathrm{in}}$ & \cellcolor{accentred!3}\ci{$-$0.020}{$-$0.028}{$-$0.015} & \cellcolor{accentred!15}\ci{$-$0.097}{$-$0.117}{$-$0.080} & \ci{$-$0.011}{$-$0.020}{$-$0.003} \\
\ours{Open} & \cellcolor{accentred!6}\ci{$-$0.036}{$-$0.045}{$-$0.029} & \cellcolor{accentred!24}\ci{$-$0.154}{$-$0.177}{$-$0.133} & \ci{$-$0.009}{$-$0.015}{$-$0.004} \\
\ours{DGCNN} & \ci{$-$0.009}{$-$0.012}{$-$0.006} & \cellcolor{accentred!3}\ci{$-$0.022}{$-$0.029}{$-$0.017} & \ci{$-$0.011}{$-$0.016}{$-$0.006} \\
\ours{DGCNN-Open} & \ci{$-$0.010}{$-$0.014}{$-$0.008} & \cellcolor{accentred!3}\ci{$-$0.019}{$-$0.025}{$-$0.015} & \ci{$-$0.007}{$-$0.011}{$-$0.003} \\
\bottomrule
\end{tabular*}
\end{table}

\minisection{Normal orientation.}
All cross-template inputs use outward normals. The convention matters: correcting an initial inward convention of FORMA-Full and FORMA-Open raised their FaceVerse FR correlations from 0.180 and 0.170 to 0.405 and 0.323 (Supp.~\ref{supp:sec:massive}). FORMA-Compact differs between the two benchmarks. In the main benchmark its FaceVerse inputs use inward normals; here they use outward normals, like the others.

The outward convention can be enforced without knowing the source. Make the face winding consistent, then flip all faces if the area-weighted mean normal has negative $z$ in the canonical face-forward frame. The rule needs the canonical orientation but no source label. It describes the convention used here. It does not remove the different convention of Compact in the main benchmark, and it does not establish automatic transfer across arbitrary input frames.

\begin{table*}[tp]
  \centering
  \scriptsize
  \caption{\textbf{Cross-template comparison within the common facial region}. Same-template and cross-template Spearman correlations with FR, and their difference $\Delta$ (cross minus same) with its interval. Darker red: larger change, on the scale of Tab.~\ref{tab:xdisc}; no shading when the interval includes zero.}
  \label{supp:tab:xtemplate}
  \setlength{\tabcolsep}{2pt}
  \begin{adjustbox}{max width=\textwidth}
\begin{tabular}{@{}lccccccccc@{}}
\toprule
 & \multicolumn{3}{c}{HIFI3D} & \multicolumn{3}{c}{FaceScape} & \multicolumn{3}{c}{FaceVerse} \\
\cmidrule(lr){2-4}\cmidrule(lr){5-7}\cmidrule(lr){8-10}
Distance & same & cross & $\Delta$ [95\% CI] & same & cross & $\Delta$ [95\% CI] & same & cross & $\Delta$ [95\% CI] \\
\midrule
\multicolumn{10}{@{}l}{\ours{FORMA}\,\oursbadge}\\
\ours{Compact}, s1 & 0.763 & 0.748 & \cellcolor{accentred!3}\pd{-0.016}{-0.020}{-0.012} & 0.810 & 0.771 & \cellcolor{accentred!6}\pd{-0.038}{-0.048}{-0.030} & 0.400 & 0.380 & \cellcolor{accentred!3}\pd{-0.020}{-0.031}{-0.009} \\  %
\ours{Compact}, s2 & 0.732 & 0.716 & \cellcolor{accentred!3}\pd{-0.016}{-0.020}{-0.012} & 0.820 & 0.785 & \cellcolor{accentred!6}\pd{-0.035}{-0.045}{-0.027} & 0.374 & 0.341 & \cellcolor{accentred!5}\pd{-0.033}{-0.047}{-0.019} \\  %
\ours{Full}$^{\mathrm{in}}$ & 0.786 & 0.766 & \cellcolor{accentred!3}\pd{-0.020}{-0.028}{-0.015} & 0.828 & 0.731 & \cellcolor{accentred!15}\pd{-0.097}{-0.117}{-0.080} & 0.423 & 0.412 & \pd{-0.012}{-0.021}{-0.003} \\  %
\ours{Open} & 0.845 & 0.809 & \cellcolor{accentred!6}\pd{-0.036}{-0.045}{-0.029} & 0.846 & 0.703 & \cellcolor{accentred!23}\pd{-0.143}{-0.167}{-0.122} & 0.471 & 0.464 & \pd{-0.007}{-0.015}{-0.001} \\
\ours{DGCNN} (3 seeds) & 0.760 & 0.751 & \pd{-0.009}{-0.012}{-0.006} & 0.796 & 0.775 & \cellcolor{accentred!3}\pd{-0.021}{-0.029}{-0.014} & 0.443 & 0.427 & \cellcolor{accentred!3}\pd{-0.016}{-0.024}{-0.008} \\
\ours{DGCNN-Open} (2 seeds)$^\ast$ & 0.839 & 0.832 & \pd{-0.007}{-0.010}{-0.004} & 0.869 & 0.851 & \cellcolor{accentred!3}\pd{-0.018}{-0.024}{-0.012} & 0.477 & 0.469 & \pd{-0.008}{-0.015}{-0.001} \\  %
\midrule
Rigid ICP, mm$^\ast$ & 0.694 & 0.658 & \cellcolor{accentred!6}\pd{-0.036}{-0.045}{-0.029} & 0.722 & 0.601 & \cellcolor{accentred!19}\pd{-0.121}{-0.145}{-0.100} & 0.377 & 0.385 & \pd{+0.008}{-0.003}{+0.019} \\  %
NICP to a template, mm$^\ast$ & 0.512 & 0.477 & \cellcolor{accentred!6}\pd{-0.035}{-0.048}{-0.024} & 0.399 & 0.339 & \cellcolor{accentred!9}\pd{-0.060}{-0.080}{-0.041} & 0.277 & 0.260 & \cellcolor{accentred!3}\pd{-0.017}{-0.032}{-0.002} \\  %
NoW metrical$^{\S\ast}$ & 0.695 & 0.711 & \cellcolor{accentred!3}\pd{+0.016}{+0.011}{+0.021} & 0.695 & 0.712 & \cellcolor{accentred!3}\pd{+0.017}{+0.009}{+0.025} & 0.380 & 0.412 & \cellcolor{accentred!5}\pd{+0.032}{+0.020}{+0.043} \\
\bottomrule
\end{tabular}
  \end{adjustbox}
  \par\smallskip{\footnotesize\raggedright Same and cross: connectivities unseen by the model in training; same-template pairs have both sides transferred. $\Delta$: paired 95\% interval. $^{\mathrm{in}}$In-domain: generators of all three sources seen in training. $^\ast$Pairs of FORMA-Compact s1 (its unseen connectivities); on the connectivities unseen by the Open recipe, FORMA-DGCNN-Open gives $-$0.010, $-$0.020 and $-$0.006 (Tab.~\ref{tab:xdisc}). $^\S$Oracle landmarks (projected from the original mesh).\par}
\end{table*}

\section{Ranking stability across discretizations and templates}
\label{supp:sec:rankstab}
When the mesh of one face changes, its nearest identities should stay the same. FORMA-Compact keeps them as stably as rigid ICP or more stably, as long as the extent of the mesh does not change.

\begin{figure*}[tp]
  \centering
  \includegraphics[width=\textwidth]{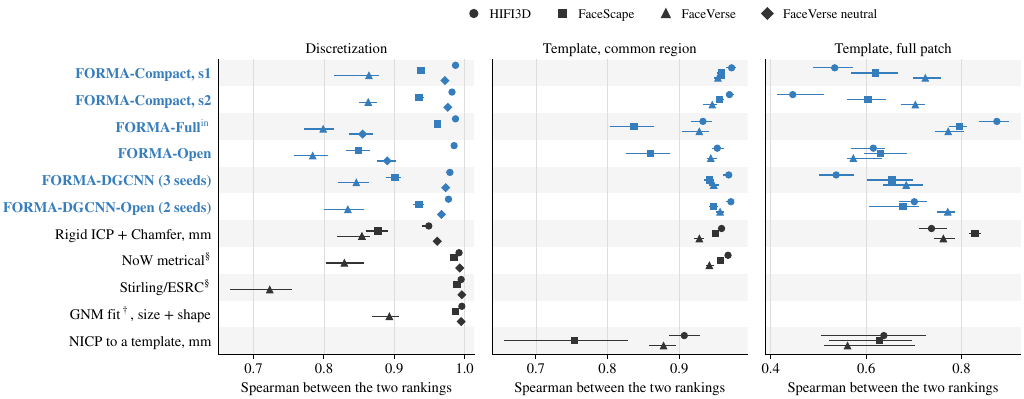}
  \caption{\textbf{Ranking stability when the mesh of one identity changes} (post hoc). For each identity, Spearman correlation between its distances to the other identities when it is meshed in two different discretizations (left) or template connectivities (center: common region, as in Tab.~\ref{supp:tab:xtemplate}; right: full patch, where templates also differ in extent). The other identities stay in the original discretization or native template. Median over identities, with 95\% identity-bootstrap intervals. FORMA uses the calibrated $d_F$. $^{\mathrm{in}}$In-domain. $^\S$Oracle landmarks. $^\dagger$Refined fit. Metrical NoW on the full patch was not computed, because of its cost. Exact values, and the overlap of the 10 nearest identities, are in the code repository.}
  \label{supp:fig:rankstab}
\end{figure*}

We measure this for each identity. We mesh it in two different discretizations or templates and keep the other identities in the original discretization or native template. We then compare the two rankings of the other identities by distance (Fig.~\ref{supp:fig:rankstab}). The analysis is descriptive and post hoc, and it uses only saved distances.

The favorable cases are a change of discretization and a change of connectivity within the common region. In both, FORMA-Compact is as stable as rigid ICP or more stable, and in most settings it is the most stable of the FORMA models. Some baselines are as stable or more stable across discretizations: the morphable-model fits, Stirling/ESRC, and metrical NoW with oracle landmarks. The overlap of the 10 nearest identities follows the same pattern.

The exception is a change of mesh extent, shown in the full-patch panel. There rigid ICP is the more stable choice, in line with the limit of Supp.~\ref{supp:sec:xtemplate}.

\section{FORMA recognition on FaMoS}
\label{supp:sec:famos_zs}
This section gives the recognition results on raw FaMoS scans behind main-paper Secs.~\ref{sec:perception} and~\ref{sec:generalization}. No FORMA model is calibrated for expression here; Supp.~\ref{supp:sec:famos_calibration} adds that calibration.

\begin{figure}[tp]
  \centering
  \includegraphics[width=\linewidth]{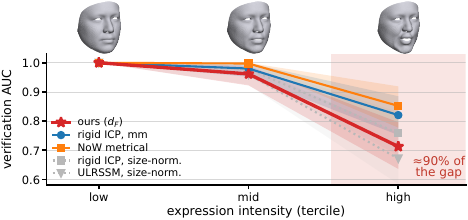}
  \caption{\textbf{Recognition performance varies with expression.} Verification AUC by expression-intensity tercile on FaMoS (15 subjects; 95\% subject-bootstrap bands). Most methods reach ceiling on near-neutral scans; differences grow with expression intensity. Faces are synthetic GNM Head illustrations. Encoder: FORMA-Compact, seed 1, $c=1$.}
  \label{fig:famos_expr}
\end{figure}

Tab.~\ref{tab:famos_size} reports, for each distance, how much recognition gains from keeping size. Tab.~\ref{supp:tab:famos_zs} lists the FORMA models with size kept and removed, including the second seed. With $c=1$ instead of the calibrated $c$, the size-kept results change little: the mAP of FORMA-Compact is 0.664 and 0.641 for the two seeds, against 0.651 and 0.628. Fig.~\ref{fig:famos_expr} splits verification by expression intensity. Most methods reach ceiling on near-neutral scans, and the differences grow with expression.

Rigid ICP remains ahead in mean average precision (mAP). With the calibrated $d_F$, FORMA-Full and FORMA-Open are below it by $0.100$ [$0.040$, $0.170$] and $0.130$ [$0.075$, $0.195$].

\begin{table}[tp]
\centering
\scriptsize
\setlength{\tabcolsep}{1.8pt}
\caption{\textbf{Size in identity recognition} on raw FaMoS scans (15 subjects, 150 scans, 11{,}175 pairs). With size: the distance that keeps size (FORMA: calibrated $d_F$). Gain from size: paired difference to the same distance with size removed (per-mesh normalization; per-pair scaling for NoW; FORMA: $d_P$), with 95\% subject-bootstrap interval. Colors rank the with-size columns; bold: best. Shaded gains: the interval excludes zero. FORMA-Full (in-domain) is not ranked. GW: Gromov--Wasserstein. Compact: seed 1; DGCNN: Compact recipe, mean of three seeds; DGCNN-Open: Open recipe, seed 1. FORMA-Full has seen 74 FaMoS training subjects, none in this test set. Size-removed values and seed 2: Tab.~\ref{supp:tab:famos_zs}.}
\label{tab:famos_size}
\begin{tabular*}{\linewidth}{@{}l@{\extracolsep{\fill}}cccc@{}}
\toprule
 & \multicolumn{2}{c}{Verification AUC $\uparrow$} & \multicolumn{2}{c}{Rank-1 $\uparrow$}\\
\cmidrule(lr){2-3}\cmidrule(l){4-5}
 & with size & gain from size & with size & gain from size\\
\midrule
Rigid ICP & \cellcolor{accentblue!41}0.895 & \cellcolor{accentblue!22}\ci{+0.035}{0.009}{0.066} & \cellcolor{accentblue!47}0.947 & \ci{+0.033}{0.000}{0.073}\\
NoW & \cellcolor{accentblue!60}\textbf{0.918} & \cellcolor{accentblue!22}\ci{+0.040}{0.019}{0.062} & \cellcolor{accentblue!60}\textbf{0.967} & \ci{+0.027}{0.000}{0.060}\\
ULRSSM & \cellcolor{accentred!21}0.869 & \cellcolor{accentblue!22}\ci{+0.062}{0.023}{0.096} & \cellcolor{accentblue!35}0.927 & \cellcolor{accentblue!22}\ci{+0.067}{0.026}{0.107} \\
GW & \cellcolor{accentblue!22}0.872 & \cellcolor{accentblue!22}\ci{+0.061}{0.012}{0.113} & \cellcolor{accentred!50}0.820 & \cellcolor{accentblue!22}\ci{+0.113}{0.053}{0.193} \\
\midrule
\multicolumn{5}{@{}l}{\ours{FORMA}}\\
\quad Compact & \cellcolor{accentred!50}0.816 & \ci{$-$0.014}{$-$0.051}{0.026} & \cellcolor{accentred!31}0.873 & \cellcolor{accentblue!22}\ci{+0.060}{0.013}{0.113} \\
\quad Full & 0.866 & \ci{+0.024}{$-$0.009}{0.059} & 0.880 & \ci{$-$0.027}{$-$0.053}{0.000}\\
\quad Open & \cellcolor{accentred!31}0.860 & \ci{+0.032}{$-$0.003}{0.070} & \cellcolor{accentred!21}0.887 & \ci{+0.020}{$-$0.040}{0.087}\\
\quad DGCNN & \cellcolor{accentred!40}0.844 & \ci{+0.015}{$-$0.020}{0.051} & \cellcolor{accentred!40}0.862 & \ci{+0.038}{$-$0.011}{0.089}\\
\quad DGCNN-Open & \cellcolor{accentblue!41}0.895 & \ci{+0.017}{$-$0.013}{0.046} & \cellcolor{accentblue!22}0.920 & \ci{+0.013}{$-$0.013}{0.040}\\
\bottomrule
\end{tabular*}
\end{table}

\begin{table*}[tp]
  \centering
  \scriptsize
  \caption{\textbf{FORMA models without expression calibration on raw FaMoS scans}, complementing Tab.~\ref{tab:famos_size}: same 15 subjects, 150 scans and 11{,}175 pairs. Size removed: $d_P$. Size kept: $d_F$ with the calibrated $c$ of each model (post hoc, as in Tab.~\ref{tab:famos_size}). FORMA-DGCNN: Compact recipe with a DGCNN encoder, three seeds; the mean is computed per bootstrap replicate. FORMA-DGCNN-Open: Open recipe, two seeds. $^{\mathrm{in}}$FORMA-Full has seen 74 FaMoS training subjects, none of them in this test set. 95\% subject-bootstrap intervals. Colors: rank per column; bold: best per column. The in-domain rows and the DGCNN mean, which is not a model, are not ranked.}
  \label{supp:tab:famos_zs}
  \setlength{\tabcolsep}{3pt}
\begin{tabular}{@{}lcccccccc@{}}
\toprule
 & \multicolumn{2}{c}{rank-1 $\uparrow$} & \multicolumn{2}{c}{mAP $\uparrow$} & \multicolumn{2}{c}{EER $\downarrow$} & \multicolumn{2}{c}{AUC $\uparrow$} \\
\cmidrule(lr){2-3}\cmidrule(lr){4-5}\cmidrule(lr){6-7}\cmidrule(lr){8-9}
Method & size kept & removed & size kept & removed & size kept & removed & size kept & removed \\
\midrule
\multicolumn{9}{@{}l}{\ours{FORMA}\,\oursbadge}\\
\ours{Compact} s1 & \cellcolor{accentblue!16}\ci{0.873}{0.827}{0.927} & \cellcolor{accentred!40}\ci{0.813}{0.753}{0.873} & \cellcolor{accentred!40}\ci{0.651}{0.585}{0.726} & \cellcolor{accentred!31}\ci{0.636}{0.562}{0.716} & \cellcolor{accentred!40}\ci{0.265}{0.210}{0.323} & \cellcolor{accentblue!16}\ci{0.241}{0.187}{0.294} & \cellcolor{accentred!40}\ci{0.816}{0.760}{0.870} & \cellcolor{accentblue!22}\ci{0.830}{0.781}{0.885} \\
\ours{Compact} s2 & \cellcolor{accentred!45}\ci{0.853}{0.807}{0.907} & \cellcolor{accentred!50}\ci{0.800}{0.753}{0.847} & \cellcolor{accentred!50}\ci{0.628}{0.549}{0.712} & \cellcolor{accentred!50}\ci{0.614}{0.539}{0.696} & \cellcolor{accentred!50}\ci{0.283}{0.218}{0.332} & \cellcolor{accentred!50}\ci{0.265}{0.204}{0.320} & \cellcolor{accentred!50}\ci{0.805}{0.743}{0.862} & \cellcolor{accentred!50}\ci{0.808}{0.754}{0.869} \\
\ours{Full}$^{\mathrm{in}}$ & \ci{0.880}{0.820}{0.933} & \ci{0.907}{0.860}{0.953} & \ci{0.722}{0.642}{0.798} & \ci{0.684}{0.611}{0.753} & \ci{0.217}{0.156}{0.274} & \ci{0.225}{0.176}{0.279} & \ci{0.866}{0.807}{0.920} & \ci{0.842}{0.792}{0.895} \\
\ours{Open} & \cellcolor{accentblue!35}\ci{0.887}{0.840}{0.933} & \cellcolor{accentblue!35}\ci{0.867}{0.800}{0.920} & \cellcolor{accentblue!22}\ci{0.692}{0.610}{0.771} & \cellcolor{accentblue!22}\ci{0.647}{0.560}{0.726} & \cellcolor{accentblue!22}\ci{0.222}{0.172}{0.274} & \cellcolor{accentblue!16}\ci{0.241}{0.190}{0.292} & \cellcolor{accentblue!35}\ci{0.860}{0.806}{0.909} & \cellcolor{accentred!26}\ci{0.828}{0.777}{0.878} \\
\ours{DGCNN} s1 & \cellcolor{accentred!31}\ci{0.860}{0.807}{0.913} & \cellcolor{accentblue!16}\ci{0.827}{0.787}{0.873} & \cellcolor{accentblue!35}\ci{0.695}{0.616}{0.777} & \cellcolor{accentblue!35}\ci{0.648}{0.570}{0.732} & \cellcolor{accentblue!35}\ci{0.221}{0.166}{0.287} & \cellcolor{accentblue!35}\ci{0.236}{0.188}{0.277} & \cellcolor{accentblue!22}\ci{0.856}{0.797}{0.911} & \cellcolor{accentblue!35}\ci{0.840}{0.791}{0.889} \\
\ours{DGCNN} s2 & \cellcolor{accentblue!16}\ci{0.873}{0.820}{0.927} & \cellcolor{accentred!31}\ci{0.820}{0.747}{0.893} & \cellcolor{accentred!31}\ci{0.674}{0.582}{0.761} & \cellcolor{accentred!40}\ci{0.635}{0.553}{0.723} & \cellcolor{accentred!31}\ci{0.250}{0.183}{0.308} & \cellcolor{accentred!40}\ci{0.251}{0.197}{0.296} & \cellcolor{accentred!31}\ci{0.836}{0.773}{0.894} & \cellcolor{accentred!40}\ci{0.821}{0.769}{0.876} \\
\ours{DGCNN} s3 & \cellcolor{accentred!45}\ci{0.853}{0.787}{0.920} & \cellcolor{accentblue!16}\ci{0.827}{0.780}{0.880} & \cellcolor{accentred!21}\ci{0.676}{0.592}{0.762} & \cellcolor{accentred!21}\ci{0.641}{0.561}{0.726} & \cellcolor{accentred!21}\ci{0.247}{0.181}{0.307} & \cellcolor{accentred!31}\ci{0.249}{0.196}{0.296} & \cellcolor{accentred!21}\ci{0.841}{0.779}{0.899} & \cellcolor{accentred!26}\ci{0.828}{0.777}{0.884} \\
\quad DGCNN mean & \ci{0.862}{0.809}{0.916} & \ci{0.824}{0.773}{0.878} & \ci{0.682}{0.596}{0.766} & \ci{0.641}{0.559}{0.727} & \ci{0.240}{0.178}{0.298} & \ci{0.245}{0.195}{0.287} & \ci{0.844}{0.784}{0.901} & \ci{0.830}{0.781}{0.882} \\
\ours{DGCNN-Open} s1 & \cellcolor{accentblue!47}\ci{0.920}{0.880}{0.953} & \cellcolor{accentblue!47}\ci{0.907}{0.873}{0.940} & \cellcolor{accentblue!47}\ci{0.742}{0.669}{0.809} & \cellcolor{accentblue!47}\ci{0.719}{0.646}{0.792} & \cellcolor{accentblue!47}\ci{0.192}{0.138}{0.246} & \cellcolor{accentblue!47}\ci{0.208}{0.157}{0.253} & \cellcolor{accentblue!47}\ci{0.895}{0.843}{0.939} & \cellcolor{accentblue!47}\ci{0.879}{0.832}{0.924} \\
\ours{DGCNN-Open} s2 & \cellcolor{accentblue!60}\ci{\textbf{0.933}}{0.900}{0.967} & \cellcolor{accentblue!60}\ci{\textbf{0.933}}{0.900}{0.967} & \cellcolor{accentblue!60}\ci{\textbf{0.770}}{0.695}{0.842} & \cellcolor{accentblue!60}\ci{\textbf{0.739}}{0.664}{0.811} & \cellcolor{accentblue!60}\ci{\textbf{0.181}}{0.123}{0.234} & \cellcolor{accentblue!60}\ci{\textbf{0.196}}{0.148}{0.239} & \cellcolor{accentblue!60}\ci{\textbf{0.905}}{0.853}{0.946} & \cellcolor{accentblue!60}\ci{\textbf{0.885}}{0.840}{0.927} \\
\bottomrule
\end{tabular}
\end{table*}

\subsection{Supervised expression calibration}
\label{supp:sec:famos_calibration}
With identity labels from FaMoS, FORMA-Compact can be calibrated for expression. It then reaches an AUC of 0.993 for both seeds, with rank-1 of 1.000 and 0.993. The experiment is post hoc.

All pipelines are adapted on the same 73 labeled FaMoS training identities, but not with the same capacity. FORMA learns a metric, with linear discriminant analysis (LDA) and within-class covariance normalization (WCCN). Rigid ICP and NoW only select a configuration.

The result holds when calibration and test use disjoint expression sequences. The median AUC is then 0.975 and 0.972 for the two seeds.

The larger models do not improve on FORMA-Compact here. The same procedure gives an AUC of 0.969 for FORMA-Full (in-domain) and 0.970 for FORMA-Open. With disjoint sequences, FORMA-Open has a median AUC of 0.941. We did not compute a paired interval against the baselines in that setting.

These gains come from supervision on this task. They are descriptive, and they do not measure zero-shot performance.

\section{Retrieve, then verify}
\label{supp:sec:retrieve}
The encoder can shortlist candidates for registration. For each query it ranks the gallery, and rigid ICP re-ranks only the top $k$ candidates.

On FaMoS, FORMA-Open followed by rigid ICP on ten candidates finds the right person as often as rigid ICP on all pairs, while it registers about a tenth of them. The mean average precision recovers less.

Tab.~\ref{supp:tab:retrieve_ext} gives all the values, and compares the fits and the rendered features as shortlists.

\begin{table*}[tp]
\centering
\scriptsize
\caption{\textbf{Retrieve, then verify with other shortlists} (post hoc; complements Tab.~\ref{tab:retrieve_main}). Rank-1 and mAP with 95\% subject-bootstrap intervals (1{,}000 replicates). Hybrid: the top 10 of the shortlist re-ranked by rigid ICP with Chamfer distance in millimeters. Pairs: share registered on FaMoS / Ava-256. Time for all pairs of 10{,}000 meshes, as in Tab.~\ref{tab:retrieve_main}: FaMoS-like scan patches / neutral synthetic GNM and ICT meshes. Colors rank the rows within the rank-1 and mAP columns (in-domain rows not ranked); bold: best shortlist on FaMoS. FORMA-DGCNN and FORMA-DGCNN-Open: seed 1, same architecture and time; other seeds and timing details are in the text. $^{\mathrm{in}}$FORMA-Full saw 74 FaMoS training subjects, none in this test set. FORMA-Compact and FORMA-Full have the architecture of FORMA-Open and share its times. $^\dagger$On FaMoS, the fit region was selected by a vote over the 15 evaluated gallery scans, three of which are the same raw acquisitions as three of the 150 evaluated patches.}
\label{supp:tab:retrieve_ext}
\setlength{\tabcolsep}{3pt}
\begin{tabular*}{\textwidth}{@{}l@{\extracolsep{\fill}}cccccc@{}}
\toprule
Shortlist & Rank-1 FaMoS $\uparrow$ & Rank-1 Ava-256 $\uparrow$ & Pairs & mAP FaMoS $\uparrow$ & Time $\downarrow$ & ICP$/$row \\
\midrule
Rigid ICP, all pairs & \cellcolor{accentblue!35}\ci{0.947}{0.913}{0.980} & \cellcolor{accentblue!32}\ci{1.000}{1.000}{1.000} & 100\% / 100\% & \cellcolor{accentblue!49}\ci{0.822}{0.773}{0.873} & 2.4\,d & 1$\times$ \\
\midrule
\multicolumn{7}{@{}l}{\ours{FORMA}\,\oursbadge}\\
\ours{Compact} s1, $c{=}1$ & \cellcolor{accentred!42}\ci{0.853}{0.813}{0.900} & \cellcolor{accentblue!32}\ci{1.000}{1.000}{1.000} & -- & \cellcolor{accentred!37}\ci{0.664}{0.600}{0.739} & 23.7 / 41.6\,min & 146 / 83$\times$ \\
\quad + rigid ICP, $k{=}10$ & \cellcolor{accentred!24}\ci{0.913}{0.867}{0.960} & \cellcolor{accentblue!32}\ci{1.000}{1.000}{1.000} & 9.5\% / 1.4\% & \cellcolor{accentred!29}\ci{0.688}{0.625}{0.759} & 30.7 / 48.6\,min & 113 / 71$\times$ \\
\midrule
\ours{Full}$^{\mathrm{in}}$, cal. & \ci{0.880}{0.820}{0.933} & \ci{0.981}{0.973}{0.989} & -- & \ci{0.722}{0.642}{0.798} & 23.7 / 41.6\,min & 146 / 83$\times$ \\
\quad + rigid ICP, $k{=}10$ & \ci{0.933}{0.907}{0.967} & \ci{1.000}{1.000}{1.000} & 9.2\% / 1.4\% & \ci{0.740}{0.672}{0.803} & 30.7 / 48.6\,min & 113 / 71$\times$ \\
\midrule
\ours{Open} & \cellcolor{accentred!33}\ci{0.887}{0.840}{0.933} & \cellcolor{accentred!37}\ci{0.977}{0.968}{0.985} & -- & \cellcolor{accentred!24}\ci{0.692}{0.610}{0.771} & 23.7 / 41.6\,min & 146 / 83$\times$ \\
\quad + rigid ICP, $k{=}10$ & \cellcolor{accentblue!35}\ci{0.947}{0.907}{0.980} & \cellcolor{accentred!29}\ci{0.999}{0.997}{1.000} & 9.4\% / 1.4\% & \cellcolor{accentblue!22}\ci{0.721}{0.647}{0.792} & 30.7 / 48.6\,min & 113 / 71$\times$ \\
\midrule
\ours{DGCNN} & \cellcolor{accentred!37}\ci{0.860}{0.807}{0.913} & \cellcolor{accentblue!32}\ci{1.000}{1.000}{1.000} & -- & \cellcolor{accentred!20}\ci{0.695}{0.616}{0.777} & 1.0 / 1.25\,min & 3433 / 2763$\times$ \\
\quad + rigid ICP, $k{=}10$ & \cellcolor{accentblue!24}\ci{0.933}{0.900}{0.967} & \cellcolor{accentblue!32}\ci{1.000}{1.000}{1.000} & 9.0\% / 1.4\% & \cellcolor{accentblue!16}\ci{0.718}{0.649}{0.788} & 8.0 / 8.2\,min & 433 / 420$\times$ \\
\midrule
\ours{DGCNN-Open} & \cellcolor{accentred!20}\ci{0.920}{0.880}{0.953} & \cellcolor{accentblue!32}\ci{1.000}{1.000}{1.000} & -- & \cellcolor{accentblue!27}\ci{0.742}{0.669}{0.809} & 1.0 / 1.25\,min & 3433 / 2763$\times$ \\
\quad + rigid ICP, $k{=}10$ & \cellcolor{accentblue!49}\ci{0.953}{0.927}{0.980} & \cellcolor{accentblue!32}\ci{1.000}{1.000}{1.000} & 9.1\% / 1.4\% & \cellcolor{accentblue!32}\ci{0.754}{0.691}{0.818} & 8.0 / 8.2\,min & 433 / 420$\times$ \\
\midrule
GNM fit$^\dagger$ & \cellcolor{accentblue!60}\ci{\textbf{0.960}}{0.933}{0.987} & \cellcolor{accentblue!32}\ci{1.000}{1.000}{1.000} & -- & \cellcolor{accentblue!60}\ci{\textbf{0.840}}{0.770}{0.896} & 57.8\,min / 35.0\,min & 60 / 99$\times$ \\
\quad + rigid ICP, $k{=}10$ & \cellcolor{accentblue!49}\ci{0.953}{0.927}{0.980} & \cellcolor{accentblue!32}\ci{1.000}{1.000}{1.000} & 8.7\% / 1.4\% & \cellcolor{accentblue!54}\ci{0.835}{0.770}{0.888} & 1.1\,h / 41.9\,min & 53 / 82$\times$ \\
\midrule
FLAME 2023 fit$^\dagger$ & \cellcolor{accentblue!16}\ci{0.927}{0.880}{0.967} & \cellcolor{accentblue!32}\ci{1.000}{1.000}{1.000} & -- & \cellcolor{accentblue!38}\ci{0.771}{0.694}{0.836} & 4.5\,h / 13.8\,min & 13 / 250$\times$ \\
\quad + rigid ICP, $k{=}10$ & \cellcolor{accentblue!49}\ci{0.953}{0.927}{0.980} & \cellcolor{accentblue!32}\ci{1.000}{1.000}{1.000} & 8.8\% / 1.4\% & \cellcolor{accentblue!44}\ci{0.781}{0.710}{0.844} & 4.6\,h / 20.8\,min & 13 / 166$\times$ \\
\midrule
DINOv2 (depth) & \cellcolor{accentred!50}\ci{0.793}{0.713}{0.867} & \cellcolor{accentred!50}\ci{0.658}{0.645}{0.671} & -- & \cellcolor{accentred!50}\ci{0.466}{0.405}{0.529} & 9.1\,min & 381$\times$ \\
\quad + rigid ICP, $k{=}10$ & \cellcolor{accentred!29}\ci{0.907}{0.853}{0.953} & \cellcolor{accentred!46}\ci{0.732}{0.717}{0.746} & 9.9\% / 1.5\% & \cellcolor{accentred!46}\ci{0.522}{0.469}{0.579} & 16.0\,min & 215$\times$ \\
\midrule
LPIPS (depth) & \cellcolor{accentred!46}\ci{0.840}{0.767}{0.913} & \cellcolor{accentred!42}\ci{0.928}{0.915}{0.941} & -- & \cellcolor{accentred!42}\ci{0.621}{0.534}{0.707} & 6.1\,min & 567$\times$ \\
\quad + rigid ICP, $k{=}10$ & \cellcolor{accentblue!24}\ci{0.933}{0.900}{0.967} & \cellcolor{accentred!33}\ci{0.984}{0.976}{0.991} & 9.6\% / 1.5\% & \cellcolor{accentred!33}\ci{0.675}{0.595}{0.756} & 13.1\,min & 264$\times$ \\
\bottomrule
\end{tabular*}
\end{table*}

\minisection{Protocol.}
The encoder ranks the gallery for each query, and a verifier re-ranks only the top $k$ candidates. The remaining candidates keep the encoder order. We call this combination the hybrid. The verifier is rigid ICP followed by Chamfer distance in millimeters, as in the main paper.

The plan was fixed before any result was computed, including the encoders, the readings and the values of $k$. It did not designate a primary $k$. The value highlighted here, $k=10$, was therefore chosen post hoc from the pre-specified grid. The analysis is descriptive. It reuses FaMoS distances that had already been computed, and the Ava-256 gallery was added after the plan.

\begin{figure}[tp]
  \centering
  \includegraphics[width=\linewidth]{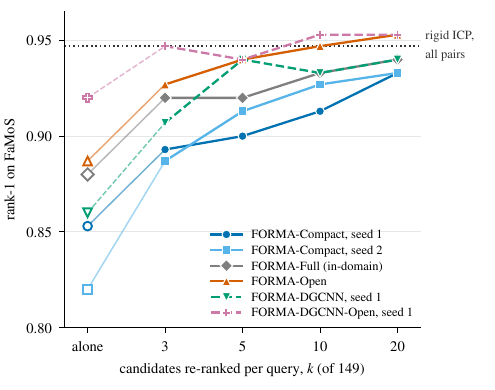}
  \caption{\textbf{Rank-1 on FaMoS when rigid ICP re-ranks the top $k$ encoder candidates}. Hollow markers: each encoder alone. Dotted line: full rigid ICP. Dashed lines: DGCNN encoders. Values of Tab.~\ref{supp:tab:retrieve}.}
  \label{supp:fig:retrieve}
\end{figure}

\minisection{FaMoS.} We use the recognition task of Tab.~\ref{tab:famos_size}: 150 expressive scans of 15 subjects, with each query searched among the other 149 scans. Tab.~\ref{supp:tab:retrieve} and Fig.~\ref{supp:fig:retrieve} report rank-1 as a function of $k$.

With FORMA-Open, a short list is enough: re-ranking ten candidates per query gives the same rank-1 as full rigid ICP. FORMA-Compact needs a longer list. With ten candidates it is still below full rigid ICP, and with twenty the difference has an interval that reaches zero.

For both models the verifier improves on the encoder alone. The saving is large: with ten candidates, the hybrid registers less than a tenth of the scan pairs.

The mean average precision recovers less than rank-1: 0.72 for FORMA-Open with ten candidates, against 0.82 for full rigid ICP. The limit comes from the shortlist, not from the verifier. Each query has nine other scans of the same subject, and only part of them enter the shortlist, so even a perfect re-ranking could not reach full rigid ICP. The hybrid suits finding the best match, not retrieving every scan of a person.

\minisection{Large gallery.} The shortlist remains reliable in a gallery of 1{,}000 meshes. On Ava-256, we search each of the 1{,}000 non-crop meshes of the 200 evaluation subjects among the other 999. The positives are the other four discretizations of the same subject. With ten candidates, every FORMA model matches the rank-1 of full rigid ICP to within 0.001, while the hybrid registers 1.4\% of the pairs (Tab.~\ref{supp:tab:retrieve_ext}).

This setting is much easier than FaMoS: the faces are neutral, and the positives differ only in discretization. It does not show that the shortlist stays reliable under changes of expression.

\minisection{Cost.} The hybrid is about 71 times faster than full rigid ICP. For all pairs of 10{,}000 meshes it takes under an hour, against 2.4 days on the same node. Most of this time is encoding, and the registration of the shortlists adds a few minutes. The encoding time is measured end to end on FORMA-Compact, which has the architecture of FORMA-Open.

The figure is a projection. It assumes that the shortlist keeps its recall in galleries of that size with realistic positives, which we have not measured.

The times of Tab.~\ref{supp:tab:retrieve_ext} follow the same rules. FORMA and the fits on synthetic meshes are measured end to end. The other times are projected: FORMA on scan patches, from the 150 evaluated patches (fixed cost plus per-mesh rate), the fits on patches, the rendered features, rigid ICP on all pairs, and the rigid-ICP verification of the hybrids. The per-pair cost of rigid ICP is timed on HIFI3D pairs.

\minisection{Other seeds.} The other seeds of the DGCNN encoders behave like seed 1 on FaMoS (Tab.~\ref{supp:tab:retrieve}), and on Ava-256 their rank-1 is 1.000 in every case. FORMA-DGCNN on Ava-256 is an additional descriptive analysis, not part of its pre-specified plan.

\begin{table}[tp]
  \centering
  \scriptsize
  \caption{\textbf{Retrieve, then verify on FaMoS}: rank-1 when rigid ICP re-ranks the top $k$ encoder candidates. Full rigid ICP: 0.947 [0.913, 0.980]. $\Delta$: difference from full rigid ICP at $k=10$ and $k=20$, computed before rounding (full rigid ICP: 142 of 150 queries), with 95\% subject-bootstrap interval. $^{\mathrm{in}}$FORMA-Full saw 74 FaMoS training subjects, none in this test set. Shading: the interval of the difference excludes zero. cal.: calibrated $d_F$; s1--s3: seeds.}
  \label{supp:tab:retrieve}
  \setlength{\tabcolsep}{3pt}
\begin{tabular*}{\linewidth}{@{}l@{\extracolsep{\fill}}ccccc@{}}
\toprule
\multicolumn{6}{@{}l}{\textsc{rank-1}} \\
 & alone & $k{=}3$ & $k{=}5$ & $k{=}10$ & $k{=}20$ \\
\midrule
\multicolumn{6}{@{}l}{\ours{FORMA}\,\oursbadge}\\
\ours{Compact} s1, $c{=}1$ & 0.853 & 0.893 & 0.900 & 0.913 & 0.933 \\
\ours{Compact} s2, $c{=}1$ & 0.820 & 0.887 & 0.913 & 0.927 & 0.933 \\
\ours{Open}, cal. & 0.887 & 0.927 & 0.940 & 0.947 & 0.953 \\
\ours{Full}$^{\mathrm{in}}$, cal. & 0.880 & 0.920 & 0.920 & 0.933 & 0.940 \\
\ours{DGCNN} s1, cal. & 0.860 & 0.907 & 0.940 & 0.933 & 0.940 \\
\ours{DGCNN} s2, cal. & 0.873 & 0.880 & 0.893 & 0.920 & 0.933 \\
\ours{DGCNN} s3, cal. & 0.853 & 0.880 & 0.900 & 0.933 & 0.947 \\
\ours{DGCNN-Open} s1, cal. & 0.920 & 0.947 & 0.940 & 0.953 & 0.953 \\
\ours{DGCNN-Open} s2, cal. & 0.933 & 0.953 & 0.960 & 0.960 & 0.953 \\
\midrule
\multicolumn{6}{@{}l}{\textsc{difference from full rigid icp}} \\
 & \multicolumn{3}{c}{$k{=}10$} & \multicolumn{2}{c}{$k{=}20$} \\
\midrule
\ours{Compact} s1, $c{=}1$ & \multicolumn{3}{c}{\cellcolor{accentred!20}\ci{$-$0.033}{$-$0.060}{$-$0.007}} & \multicolumn{2}{c}{\ci{$-$0.013}{$-$0.033}{+0.000}} \\
\ours{Compact} s2, $c{=}1$ & \multicolumn{3}{c}{\ci{$-$0.020}{$-$0.047}{+0.007}} & \multicolumn{2}{c}{\ci{$-$0.013}{$-$0.027}{+0.000}} \\
\ours{Open}, cal. & \multicolumn{3}{c}{\ci{+0.000}{$-$0.020}{+0.020}} & \multicolumn{2}{c}{\ci{+0.007}{+0.000}{+0.020}} \\
\ours{Full}$^{\mathrm{in}}$, cal. & \multicolumn{3}{c}{\ci{$-$0.013}{$-$0.047}{+0.020}} & \multicolumn{2}{c}{\ci{$-$0.007}{$-$0.027}{+0.013}} \\
\ours{DGCNN} s1, cal. & \multicolumn{3}{c}{\ci{$-$0.013}{$-$0.033}{+0.000}} & \multicolumn{2}{c}{\ci{$-$0.007}{$-$0.020}{+0.000}} \\
\ours{DGCNN} s2, cal. & \multicolumn{3}{c}{\ci{$-$0.027}{$-$0.060}{+0.000}} & \multicolumn{2}{c}{\ci{$-$0.013}{$-$0.033}{+0.000}} \\
\ours{DGCNN} s3, cal. & \multicolumn{3}{c}{\ci{$-$0.013}{$-$0.033}{+0.000}} & \multicolumn{2}{c}{\ci{+0.000}{+0.000}{+0.000}} \\
\ours{DGCNN-Open} s1, cal. & \multicolumn{3}{c}{\ci{+0.007}{$-$0.020}{+0.033}} & \multicolumn{2}{c}{\ci{+0.007}{+0.000}{+0.020}} \\
\ours{DGCNN-Open} s2, cal. & \multicolumn{3}{c}{\ci{+0.013}{+0.000}{+0.033}} & \multicolumn{2}{c}{\ci{+0.007}{+0.000}{+0.020}} \\
\bottomrule
\end{tabular*}
\end{table}

\section{Few-shot adaptation}
\label{supp:sec:fewshot}
A few labeled identities from a new domain are enough to adapt FORMA on HIFI3D. Under FR, the adapted head exceeds every adapted competitor from five identities. Under SR, its gain over the unadapted encoder grows with the number of identities. On the other domains the result is weaker.

\minisection{Setup.} We re-fit the linear metric head using $k$ labeled identities from a target domain, together with data from the source generators, which exclude that domain. For each $k\in\{5,10,20,50\}$, we use five draws and evaluate on the remaining identities. Values are means of the five draws, with 95\% subject-bootstrap intervals.

The competitors use the same labeled identities to select a configuration. Rigid ICP chooses between millimeters and size-normalized distances. NoW chooses between its original and metrical variants, with detected landmarks. The morphable-model fits choose among the identity-mesh, coefficient and composed distances of either fit.

\minisection{Results.} On HIFI3D under FR, the adapted head exceeds all three competitor families from five identities, with intervals above zero. Under SR, its gain over the unadapted encoder grows with $k$, and its interval is above zero at $k=50$. Seed 2 agrees.

\begin{center}
\scriptsize
\begin{tabular}{@{}lc@{}}
\toprule
HIFI3D, seed 1 & $\Delta$ [95\% interval]\\
\midrule
\multicolumn{2}{@{}l}{\textsc{fr, adapted head at $k=5$}}\\
$-$ rigid ICP & \pd{+0.162}{+0.113}{+0.215}\\
$-$ NoW & \pd{+0.113}{+0.064}{+0.161}\\
$-$ morphable-model fits & \pd{+0.069}{+0.022}{+0.117}\\
\midrule
\multicolumn{2}{@{}l}{\textsc{sr, adapted head $-$ unadapted encoder}}\\
$k=5$ & \pd{+0.026}{-0.012}{+0.066}\\
$k=50$ & \pd{+0.112}{+0.063}{+0.165}\\
\bottomrule
\end{tabular}
\end{center}

On the other domains, at least one family is not exceeded. On FaMoS recognition, rigid ICP and NoW remain ahead.

One choice deviates from the pre-specified rule. The fits are refined fits, scored with the canonical reading of the composed distance, whereas the rule used the region of each model. The deviation is post hoc. It does not change the $k$ at which the adapted head overtakes each family.

\section{Ranking reconstruction methods}
\label{supp:sec:nowrank}
FORMA can also rank reconstruction methods, and it meets the criterion fixed in advance for this use. Rigid ICP agrees with the benchmark more closely.

The NoW benchmark ranks methods that reconstruct a 3D face from an image, by the error of each reconstruction against a scan of the same person. We ask whether another distance, used in place of the NoW error, puts the methods in the same order. We use five methods, 3DDFA-V2~\cite{3ddfav2}, SynergyNet~\cite{synergynet}, PRNet~\cite{prnet}, 3DDFA-V3~\cite{wang2024tddfav3} and HRN~\cite{lei2023hrn}, on all 352 validation images. For each image, Kendall $\tau$ measures the agreement between the ranking by a distance and the ranking by the original NoW error. We report the mean over the images, with intervals from a bootstrap over subjects.

The FORMA models agree with the NoW ranking, and FORMA-Compact agrees more than raw Chamfer does, with an interval above zero. All of them, with both seeds of FORMA-Compact, meet the pre-specified criterion of an ``informative positive'' agreement. Rigid ICP followed by Chamfer in millimeters agrees more closely.

\begin{center}
\scriptsize
\begin{tabular}{@{}lc@{}}
\toprule
Distance & Kendall $\tau$ [95\% interval]\\
\midrule
\ours{Compact}, $d_P$, seed 1 & \pd{+0.430}{+0.343}{+0.517}\\
\ours{Open}, $d_P$ & \pd{+0.387}{+0.315}{+0.463}\\
\ours{Full}, $d_P$ & \pd{+0.329}{+0.252}{+0.411}\\
Rigid ICP + Chamfer, mm & \pd{0.595}{0.520}{0.675}\\
\midrule
\ours{Compact} $-$ raw Chamfer & \pd{+0.224}{+0.068}{+0.401}\\
\bottomrule
\end{tabular}
\end{center}

Two limits apply. The experiment measures agreement with the size-invariant NoW error. The choice of methods is constrained: three of them were used during method design, three use bases derived from BFM~2009, evaluated for research use only, and methods based on FLAME 2020 are excluded.

\section{Is the evaluation circular?}
\label{supp:sec:circular}
The evaluation tests generalization to new faces. It does not by itself validate the references. FORMA learns to approximate FR and SR from training identities, and it is evaluated against the same types of references on unseen identities. Whether either reference is appropriate for a given task is a separate question. Four checks address it.

First, no method receives the reference correspondences. FR and SR are computed at test time from correspondences specific to each identity, and these are not given to the methods.

Second, the test identities are real and unseen. FORMA-Compact and FORMA-Open are trained on synthetic identities and evaluated on real Ava-256 subjects. The tests of FORMA-Compact were specified before evaluation (Sec.~\ref{sec:ava}).

Third, the reference distances are robust to alternative geometric constructions. On Ava-256, an independent second map of the same template gives reference distances that correlate at 0.996 with ours (32{,}640 pairs; Supp.~\ref{supp:sec:definitions}). On HIFI3D and FaceScape, the effect of removing size persists under 18 alternative alignments and under an alignment-free reference (Supp.~\ref{supp:sec:gtalign}).

Finally, we examine two outcomes that FR and SR do not define. The first is human judgment. In our study, 77\% of responses favor SR when the two references disagree (Sec.~\ref{sec:perception}). The triplets were selected using FR and SR, but the judgments come from the participants. The second is identity. We test whether a distance places two captures of the same person closer than captures of different people, on the 418 near-neutral frames of the 15 FaMoS test subjects (87{,}153 pairs, 5{,}616 of the same person). Every method reaches an AUC of at least 0.999, for both the form and the shape distance. The test is saturated: it shows that each distance is consistent with identity, and it does not rank methods. It is post hoc, with a protocol written before any number was computed, and the captures of one person come from the same session.

These checks do not establish a universally correct reference. FR and SR preserve different geometric information, and their relevance depends on the comparison task.

\section{Cost}
\label{supp:sec:cost}
For all pairs of 10{,}000 meshes, FORMA takes about one minute with DGCNN and tens of minutes with DiffusionNet, like the per-mesh fits and the rendered features. Pairwise methods take from hours to months. This section gives the projected costs, the end-to-end measurements that validate them, and the costs without a GPU.

\minisection{Collection-scale comparison.} All methods were timed on the same node type (Xeon Platinum 8168 and one V100), with one CPU thread per process. The exception is FORMA with GPU operators, which uses 8 host threads, so its CPU figure in Tab.~\ref{supp:tab:cost} understates its CPU use. Pairwise times use 150 HIFI3D pairs with different discretizations, and per-mesh times use 20 meshes per discretization. Each measurement has one warm-up and takes the median of three repetitions. The projections to a collection assume 16 cores and one GPU. They use mean times and are not end-to-end runs.

Per-mesh methods take minutes for all pairs of 10{,}000 meshes, and pairwise methods take from hours to months (Tab.~\ref{supp:tab:cost}). Rigid ICP takes 2.4 days, about a hundred times the cost of FORMA with DiffusionNet. FORMA with DiffusionNet costs about as much as the GNM fit: the projection puts it slightly ahead, and the end-to-end measurement slightly behind. The rows marked e2e in the table are measured end to end, as described below.

The advantage grows with the size of the collection, because pairwise costs are quadratic. For 100 meshes, FORMA and rigid ICP take the same time. For 1{,}000 meshes, rigid ICP takes ten times as long.

The cost of FORMA is almost all in the encoding. The Laplacian eigendecomposition dominates it, at about 0.2\,s per mesh on GPU, while comparing two codes takes microseconds. GPU and CPU operators give the same embeddings up to numerical precision.

The timings include the fixed dataset rotation, but not the landmark canonicalization when a method requires it. For inputs in an unknown frame, this step (render, 2D landmark detector and back-projection) adds about 0.6\,s per mesh, of which 0.4\,s for the detector. The cost is linear in the number of meshes.

\minisection{End-to-end measurement.} We ran the complete FORMA pipeline on 10{,}000 synthetic meshes, on the same node with 16 physical cores and one V100. The pipeline covers loading, canonicalization, operators or sampling, encoding and the comparison of all pairs. It takes 41.6\,min with DiffusionNet and GPU operators and 1.25\,min with DGCNN, measured one after the other in the same allocation.

Both runs use one process with sequential CPU stages, so their ratios against rigid ICP ($83\times$ and $2{,}763\times$) are conservative. Parallel CPU stages would shorten DiffusionNet more than DGCNN, so the ratio between the two encoders favors DGCNN.

The projection for rigid ICP was validated by running all pairs of 50, 100 and 150 synthetic and HIFI3D meshes on 16 physical cores. The measured times stay within 10\% of the projection, except for the smallest HIFI3D set, where mesh loading dominates. Correcting the projection by the measured deviation would lower the factor against FORMA with DiffusionNet from $83\times$ to between $75\times$ and $81\times$.

\minisection{Fits measured end to end.} On the same node type, the refined fits ran on 10{,}000 meshes with 16 single-threaded processes (Tab.~\ref{supp:tab:cost}). The fits cannot use the GPU. Their non-rigid registration uses Open3D built without CUDA, SciPy sparse solvers (SuperLU) and NumPy, and sparse non-rigid ICP takes most of their time. The comparison with FORMA is not at equal parallelism: FORMA runs as one multi-threaded process, and the fits as 16 single-threaded processes.

Tab.~\ref{supp:tab:cost} lists the refined fits only. The standard fits of Tab.~\ref{tab:capabilities} take 29\,min for GNM and 2.1\,h for FLAME. The refined FLAME fit is faster than the standard one, although it is timed from the raw mesh and runs the same registration (similarity ICP and non-rigid ICP, 0.64\,s per mesh). The difference is in the coefficients. The standard fit searches the jaw pose at every iteration and spends 11.6\,s per mesh on them. The refined fit keeps expression and jaw at zero on neutral domains and spends 0.6\,s, including its five model-in-the-loop rounds.

\minisection{Without a GPU.} Without a GPU, the refined fits are faster than FORMA with DiffusionNet, and FORMA-DGCNN remains the fastest. For 10{,}000 meshes, FORMA takes 75.9\,min with DiffusionNet and 9.0\,min with DGCNN.

These times were measured on two 16-core AMD EPYC 7302 nodes. FORMA was measured on the full collection; the fits were measured on 800 meshes and projected to 10{,}000. This node type is slower than the Xeon node, by about 1.8 times on the same fit, so these times are not comparable with those above.

\begin{table}[tp]
  \centering
  \scriptsize
  \caption{\textbf{Cost of all pairs of 10{,}000 meshes}, projected from measured mean component times (not end-to-end runs). All methods are timed on the same node type (Intel Xeon Platinum 8168), one CPU thread per process (FORMA with operators on GPU uses 8 host threads, so its CPU column is an underestimate), median of three timed runs after one warm-up; wall clock assumes 16 CPU cores and one V100 GPU. $\times$ FORMA: wall clock relative to the projection for FORMA with operators on GPU. $^\dagger$Per-mesh model-in-the-loop fit. $^{\mathrm{e2e}}$Measured end to end on 10{,}000 synthetic meshes instead of projected; measured, FORMA with DiffusionNet costs more than the refined fits, and FORMA-DGCNN less. --: not recorded for the end-to-end runs of FORMA.}
  \label{supp:tab:cost}
  \setlength{\tabcolsep}{2pt}
  \begin{tabular*}{\linewidth}{@{}l@{\extracolsep{\fill}}rrrr@{}}
\toprule
Method & CPU (core-h) & GPU (h) & wall clock & $\times$ FORMA \\
\midrule
\ours{FORMA} (operators on GPU) & 0.324 & 0.551 & 34.3\,min & 1.00 \\
\ours{FORMA} (operators on GPU)$^{\mathrm{e2e}}$ & -- & -- & 41.6\,min & 1.21 \\
\ours{FORMA} (operators on CPU) & 14 & 0.0471 & 55.5\,min & 1.62 \\
\ours{DGCNN} & 0.0541 & 0.0122 & 56.2\,s & 0.027 \\
\ours{DGCNN}$^{\mathrm{e2e}}$ & -- & -- & 1.25\,min & 0.036 \\
GNM fit$^{\dagger,\mathrm{e2e}}$ & 8.81 & 0 & 35.0\,min & 1.02 \\
FLAME 2023 fit$^{\dagger,\mathrm{e2e}}$ & 3.51 & 0 & 13.8\,min & 0.40 \\
LPIPS & 0.872 & 0.0469 & 6.1\,min & 0.18 \\
DINOv2 & 0.873 & 0.0965 & 9.1\,min & 0.26 \\
CLIP & 0.863 & 0.0912 & 8.7\,min & 0.25 \\
DreamSim & 0.864 & 0.13 & 11.1\,min & 0.32 \\
Gromov--Wasserstein & 482 & 0 & 30.1\,h & 53 \\
Varifold & 0.045 & 89.5 & 3.7\,d & 157 \\
Rigid ICP + Chamfer & 921 & 0 & 2.4\,d & 101 \\
ULRSSM & 27.4 & 328 & 13.7\,d & 577 \\
NoW metrical (detector) & 10{,}106 & 0 & 26.3\,d & 1{,}106 \\
Pairwise NICP & 37{,}804 & 0 & 98.4\,d & 4{,}136 \\
\bottomrule
\end{tabular*}
\end{table}

\section{Human study}
\label{supp:sec:human}
When form and shape disagree, participants follow shape. The study examines which geometric differences influence the perceived similarity of 3D faces, treating similarity as distance in a face space~\cite{valentine1991unified}. It follows a preregistered protocol, archived with its hash.

The study is completed. Of 74 completed sessions, 4 were excluded for failed attention controls. The 70 retained participants gave 1{,}260 test responses, which cover 347 of the 360 triplets.

\minisection{Stimuli.}
The stimuli are 100 GNM Head identities in metric coordinates. Each is aligned by the same per-identity rigid fit as FR, without per-mesh scaling. Faces are gray, use fixed lighting, and are shown from three views.

Rendered size is proportional to metric size. One orthographic camera is shared by all stimuli and views (2.33 pixels per millimeter), and the Pearson correlation between rendered and metric face height is 0.99998. Centroid size varies by a factor of 1.30 across the 100 identities.

\minisection{Task.}
In each triplet, participants select which of two faces is more similar to a reference face. The trials are cases in which two reference distances disagree on the answer, with relative margins of at least 0.10. There are three strata. The primary one opposes form to shape and tests the role of size (12 trials per session). The other two oppose form to size alone (3 trials), and shape to the legacy normalization by maximum coordinate (3 trials). A session takes about four minutes and also includes 2 practice trials and 2 attention controls.

\minisection{Analysis.}
In each stratum, the outcome is the proportion $q$ of responses that agree with the first of the two references. Standard errors are crossed over participants and triplets. The strata are tested in sequence by gatekeeping, with a nominal threshold of 0.04 calibrated by simulation.

The target is 60 retained participants. Under the conservative assumptions of the protocol, it gives 80\% power for a differential of 0.20 on the primary stratum. The protocol and its hash are in the code repository. The protocol has no amendments; the departures from it are reported below.

\minisection{Results.}
All tests are Satterthwaite $t$ tests. On the primary stratum, participants choose shape: the agreement with FR is $q={}$\ci{0.227}{0.189}{0.266} ($p<10^{-22}$). Size alone does not explain the choices. When form is opposed to size alone, participants choose form ($q={}$\ci{0.910}{0.859}{0.960}).

The third stratum is not confirmed. Shape against the maximum-coordinate normalization gives $q={}$\ci{0.586}{0.490}{0.682} ($p=0.08$), with an interval that includes 0.5.

Descriptively, the mean agreement over all trials is 0.764 for SR, 0.401 for FR and 0.256 for size alone. Agreement among participants is moderate (Fleiss' $\kappa=0.471$~\cite{fleiss1971nominal}).

\minisection{Protocol deviations.}
Two departures from the preregistration concern interim inspection and sample size. First, the authors inspected intermediate estimates at 32 participants and ran a full interim analysis at 55 retained participants. The analysis code, the exclusion rules and the tests did not change between these inspections and the final analysis. Second, collection ended above the target of 60, when the time limit of the collection platform expired. The final analysis includes all 70 retained participants.

Both departures limit the confirmatory interpretation of the two strongly supported strata.

\minisection{Agreement of each distance with participants (post hoc).} Distances that remove size agree with participants; distances that keep it do not. We score each distance by the share of human responses that chose the candidate it places closer to the reference (Tab.~\ref{supp:tab:human_agreement}). The distances are computed on the skin surfaces of the 100 stimulus faces, without the eyeballs shown to participants. Image-based methods use their own renders, not the stimulus images.

On the primary stratum, the distances fall into three groups. Size-normalized distances and image features other than LPIPS agree with two thirds to three quarters of the responses. Among them, the $d_P$ of FORMA reaches the same agreement as SR, for all six encoders. Distances that retain size agree with about a quarter of the responses: the $d_F$ of FORMA, the fits, composed rigid ICP, LPIPS on depth, the varifold distance and size alone. Metric rigid ICP and metrical NoW fall in between.

Three remarks qualify this analysis. It was not preregistered. The majority choice of the other participants, computed leaving one participant out, agrees with 0.72 of the responses on this stratum; it rests on 4.3 responses per triplet and is not an upper bound. GNM Head is a training generator of FORMA and the fitted model of the GNM fit, but none of the 100 study identities is among the GNM identities used for training or calibration. No distance produced ties or failures.

\begin{table*}[tp]
  \centering
  \scriptsize
  \caption{\textbf{Agreement of each distance with human similarity choices} (completed human study, 70 retained participants, 1{,}260 test responses on 347 triplets of 100 GNM Head identities; post hoc). For each triplet, a distance chooses the candidate closer to the reference; agreement is the share of responses that match this choice (ties and failures count as 0.5). Strata: form versus shape (primary; FR agreement equals the preregistered $q$), form versus size alone, shape versus maximum-coordinate normalization; overall: all test responses. 95\% intervals from the participant-by-triplet crossed standard error of the protocol (Satterthwaite $t$). Noise ceiling: leave-one-participant-out majority choice per triplet (ties 0.5); with 4.3, 2.8, 2.7 responses per triplet on average in the three strata, it rests on few votes and is not an upper bound. Reference cells use the intervals of the protocol analysis; $^\circ$reference cells without one, and all other rows, use the same crossed standard error recomputed with a fixed seed. FORMA-DGCNN: Compact recipe, mean of three seeds per response. Stimulus surfaces and renders: see text. Colors: agreement \colorbox{accentblue!33}{above} or \colorbox{accentred!33}{below} 0.5, darker further from 0.5.}
  \label{supp:tab:human_agreement}
  \setlength{\tabcolsep}{3pt}
  \begin{tabular*}{\textwidth}{@{}l@{\extracolsep{\fill}}cccc@{}}
  \toprule
  Distance & Form vs.\ shape & Form vs.\ size alone & Shape vs.\ max.\ coordinate & Overall \\
  \midrule
  \multicolumn{5}{@{}l}{\textsc{references and ceiling}}\\
  FR & \cellcolor{accentred!33}\ci{0.227}{0.189}{0.266} & \cellcolor{accentblue!49}\ci{0.910}{0.859}{0.960} & \cellcolor{accentblue!10}\ci{0.586}{0.494}{0.677}$^\circ$ & \cellcolor{accentred!12}\ci{0.401}{0.360}{0.442}$^\circ$ \\
  SR & \cellcolor{accentblue!33}\ci{0.773}{0.734}{0.811} & \cellcolor{accentblue!49}\ci{0.910}{0.859}{0.960} & \cellcolor{accentblue!10}\ci{0.586}{0.490}{0.682} & \cellcolor{accentblue!32}\ci{0.764}{0.731}{0.798}$^\circ$ \\
  Size alone (reference definition) & \cellcolor{accentred!33}\ci{0.227}{0.189}{0.266} & \cellcolor{accentred!49}\ci{0.090}{0.040}{0.141} & \cellcolor{accentblue!4}\ci{0.533}{0.429}{0.637}$^\circ$ & \cellcolor{accentred!29}\ci{0.256}{0.221}{0.290}$^\circ$ \\
  Noise ceiling (leave-one-out majority) & \cellcolor{accentblue!26}\ci{0.720}{0.673}{0.766} & \cellcolor{accentblue!44}\ci{0.864}{0.794}{0.934} & \cellcolor{accentblue!24}\ci{0.702}{0.619}{0.786} & \cellcolor{accentblue!29}\ci{0.741}{0.704}{0.778} \\
  \midrule
  \multicolumn{5}{@{}l}{\ours{FORMA}\,\oursbadge\ \textit{no pairwise registration after canonicalization}}\\
  \ours{Compact}, s1, $d_F$ & \cellcolor{accentred!31}\ci{0.245}{0.207}{0.283} & \cellcolor{accentblue!49}\ci{0.910}{0.858}{0.961} & \cellcolor{accentblue!14}\ci{0.619}{0.529}{0.709} & \cellcolor{accentred!10}\ci{0.418}{0.376}{0.460} \\
  \ours{Compact}, s1, $d_P$ & \cellcolor{accentblue!33}\ci{0.773}{0.734}{0.812} & \cellcolor{accentblue!49}\ci{0.910}{0.858}{0.961} & \cellcolor{accentblue!13}\ci{0.610}{0.515}{0.704} & \cellcolor{accentblue!32}\ci{0.768}{0.735}{0.801} \\
  \ours{Compact}, s2, $d_F$ & \cellcolor{accentred!30}\ci{0.251}{0.210}{0.292} & \cellcolor{accentblue!49}\ci{0.910}{0.858}{0.961} & \cellcolor{accentblue!10}\ci{0.581}{0.487}{0.675} & \cellcolor{accentred!10}\ci{0.416}{0.374}{0.458} \\
  \ours{Compact}, s2, $d_P$ & \cellcolor{accentblue!33}\ci{0.773}{0.735}{0.810} & \cellcolor{accentblue!49}\ci{0.910}{0.858}{0.961} & \cellcolor{accentblue!15}\ci{0.624}{0.532}{0.716} & \cellcolor{accentblue!33}\ci{0.771}{0.737}{0.804} \\
  \ours{Full}, $d_F$ & \cellcolor{accentred!33}\ci{0.227}{0.188}{0.266} & \cellcolor{accentblue!49}\ci{0.910}{0.858}{0.961} & \cellcolor{accentblue!15}\ci{0.629}{0.535}{0.722} & \cellcolor{accentred!11}\ci{0.408}{0.367}{0.449} \\
  \ours{Full}, $d_P$ & \cellcolor{accentblue!33}\ci{0.773}{0.734}{0.812} & \cellcolor{accentblue!49}\ci{0.910}{0.858}{0.961} & \cellcolor{accentblue!15}\ci{0.629}{0.537}{0.720} & \cellcolor{accentblue!33}\ci{0.771}{0.737}{0.806} \\
  \ours{Open}, $d_F$ & \cellcolor{accentred!33}\ci{0.227}{0.188}{0.266} & \cellcolor{accentblue!49}\ci{0.910}{0.858}{0.961} & \cellcolor{accentblue!10}\ci{0.586}{0.492}{0.679} & \cellcolor{accentred!12}\ci{0.401}{0.360}{0.442} \\
  \ours{Open}, $d_P$ & \cellcolor{accentblue!33}\ci{0.773}{0.734}{0.812} & \cellcolor{accentblue!49}\ci{0.910}{0.858}{0.961} & \cellcolor{accentblue!14}\ci{0.619}{0.526}{0.712} & \cellcolor{accentblue!32}\ci{0.770}{0.736}{0.804} \\
  \ours{DGCNN}, $d_F$ & \cellcolor{accentred!31}\ci{0.240}{0.203}{0.278} & \cellcolor{accentblue!49}\ci{0.910}{0.860}{0.959} & \cellcolor{accentblue!11}\ci{0.590}{0.504}{0.677} & \cellcolor{accentred!11}\ci{0.410}{0.369}{0.451} \\
  \ours{DGCNN}, $d_P$ & \cellcolor{accentblue!33}\ci{0.773}{0.735}{0.812} & \cellcolor{accentblue!49}\ci{0.910}{0.858}{0.961} & \cellcolor{accentblue!13}\ci{0.611}{0.519}{0.703} & \cellcolor{accentblue!32}\ci{0.769}{0.736}{0.802} \\
  \ours{DGCNN-Open}, $d_F$ & \cellcolor{accentred!33}\ci{0.227}{0.188}{0.266} & \cellcolor{accentblue!49}\ci{0.910}{0.858}{0.961} & \cellcolor{accentblue!14}\ci{0.614}{0.523}{0.706} & \cellcolor{accentred!11}\ci{0.406}{0.365}{0.446} \\
  \ours{DGCNN-Open}, $d_P$ & \cellcolor{accentblue!33}\ci{0.773}{0.734}{0.812} & \cellcolor{accentblue!49}\ci{0.910}{0.858}{0.961} & \cellcolor{accentblue!10}\ci{0.581}{0.488}{0.674} & \cellcolor{accentblue!32}\ci{0.763}{0.731}{0.796} \\
  \midrule
  \multicolumn{5}{@{}l}{\textsc{registration and geometry}}\\
  Rigid ICP, mm & \cellcolor{accentred!7}\ci{0.445}{0.393}{0.498} & \cellcolor{accentblue!47}\ci{0.895}{0.841}{0.950} & \cellcolor{accentblue!17}\ci{0.638}{0.548}{0.728} & \cellcolor{accentblue!6}\ci{0.552}{0.508}{0.597} \\
  Rigid ICP, size-normalized & \cellcolor{accentblue!31}\ci{0.758}{0.719}{0.798} & \cellcolor{accentblue!48}\ci{0.900}{0.847}{0.953} & \cellcolor{accentblue!22}\ci{0.681}{0.599}{0.763} & \cellcolor{accentblue!32}\ci{0.769}{0.735}{0.803} \\
  \quad + our composition & \cellcolor{accentred!33}\ci{0.227}{0.188}{0.266} & \cellcolor{accentblue!43}\ci{0.862}{0.795}{0.929} & \cellcolor{accentblue!14}\ci{0.619}{0.528}{0.710} & \cellcolor{accentred!12}\ci{0.398}{0.358}{0.439} \\
  NoW metrical$^\S$ & \cellcolor{accentred!13}\ci{0.395}{0.343}{0.447} & \cellcolor{accentblue!49}\ci{0.905}{0.853}{0.956} & \cellcolor{accentblue!19}\ci{0.657}{0.565}{0.749} & \ci{0.524}{0.479}{0.568} \\
  Varifold, mm & \cellcolor{accentred!32}\ci{0.236}{0.197}{0.275} & \cellcolor{accentblue!46}\ci{0.881}{0.819}{0.943} & \cellcolor{accentblue!9}\ci{0.576}{0.474}{0.678} & \cellcolor{accentred!12}\ci{0.400}{0.359}{0.441} \\
  \midrule
  \multicolumn{5}{@{}l}{\textsc{morphable-model fits}}\\
  GNM fit$^{\dagger}$, identity mesh & \cellcolor{accentred!32}\ci{0.237}{0.198}{0.275} & \cellcolor{accentblue!45}\ci{0.871}{0.806}{0.937} & \cellcolor{accentblue!14}\ci{0.614}{0.524}{0.705} & \cellcolor{accentred!11}\ci{0.406}{0.364}{0.447} \\
  \quad + our composition$^{\dagger}$ & \cellcolor{accentred!31}\ci{0.242}{0.203}{0.280} & \cellcolor{accentblue!46}\ci{0.886}{0.829}{0.942} & \cellcolor{accentblue!11}\ci{0.595}{0.501}{0.690} & \cellcolor{accentred!11}\ci{0.408}{0.367}{0.449} \\
  FLAME 2023 fit$^{\dagger}$, identity mesh & \cellcolor{accentred!32}\ci{0.233}{0.193}{0.274} & \cellcolor{accentblue!45}\ci{0.876}{0.812}{0.940} & \cellcolor{accentblue!11}\ci{0.595}{0.501}{0.689} & \cellcolor{accentred!12}\ci{0.401}{0.360}{0.441} \\
  \quad + our composition$^{\dagger}$ & \cellcolor{accentred!27}\ci{0.276}{0.230}{0.323} & \cellcolor{accentblue!46}\ci{0.886}{0.829}{0.942} & \cellcolor{accentblue!16}\ci{0.633}{0.543}{0.724} & \cellcolor{accentred!8}\ci{0.437}{0.394}{0.480} \\
  \midrule
  \multicolumn{5}{@{}l}{\textsc{rendered features}}\\
  LPIPS (depth) & \cellcolor{accentred!33}\ci{0.227}{0.188}{0.266} & \cellcolor{accentblue!38}\ci{0.814}{0.728}{0.901} & \cellcolor{accentblue!7}\ci{0.562}{0.465}{0.659} & \cellcolor{accentred!14}\ci{0.381}{0.341}{0.421} \\
  DINOv2 (depth) & \cellcolor{accentblue!19}\ci{0.661}{0.610}{0.712} & \cellcolor{accentblue!42}\ci{0.848}{0.774}{0.921} & \cellcolor{accentblue!9}\ci{0.571}{0.475}{0.668} & \cellcolor{accentblue!21}\ci{0.677}{0.637}{0.716} \\
  CLIP (shading) & \cellcolor{accentblue!28}\ci{0.732}{0.691}{0.773} & \cellcolor{accentblue!47}\ci{0.890}{0.831}{0.950} & \cellcolor{accentblue!20}\ci{0.667}{0.583}{0.751} & \cellcolor{accentblue!30}\ci{0.748}{0.715}{0.781} \\
  DreamSim (shading) & \cellcolor{accentblue!31}\ci{0.760}{0.719}{0.800} & \cellcolor{accentblue!47}\ci{0.895}{0.838}{0.953} & \cellcolor{accentblue!23}\ci{0.695}{0.612}{0.779} & \cellcolor{accentblue!33}\ci{0.771}{0.739}{0.804} \\
  ArcFace (normals) & \cellcolor{accentblue!27}\ci{0.725}{0.684}{0.766} & \cellcolor{accentblue!49}\ci{0.910}{0.861}{0.958} & \cellcolor{accentblue!17}\ci{0.638}{0.551}{0.725} & \cellcolor{accentblue!29}\ci{0.741}{0.707}{0.776} \\
  \midrule
  \multicolumn{5}{@{}l}{\textsc{control}}\\
  Size alone & \cellcolor{accentred!33}\ci{0.227}{0.188}{0.266} & \cellcolor{accentred!5}\ci{0.462}{0.343}{0.580} & \ci{0.471}{0.377}{0.566} & \cellcolor{accentred!23}\ci{0.307}{0.268}{0.347} \\
  \bottomrule
  \end{tabular*}
  \par\smallskip\raggedright Split-half agreement of half-sample majorities (1{,}000 random splits, mean [2.5th, 97.5th percentile]): form vs.\ shape 0.782 [0.730, 0.833]; form vs.\ size alone 0.927 [0.864, 0.976]; shape vs.\ max.\ coordinate 0.772 [0.667, 0.875]; overall 0.809 [0.772, 0.848].
\end{table*}

\minisection{Ethics approval and consent.}
The study is an anonymous, non-interventional online questionnaire. Adult volunteers judged the similarity of renderings of synthetic faces. No real person is depicted, and no personal, sensitive or health data were collected. Under the regulations that apply at the authors' institution, a study of this kind does not require approval by an ethics committee, and none was requested.

Every participant gave informed consent. Before starting, each one read what is recorded, that participation is voluntary and can be stopped at any time without consequence, and that anonymous answers may be published in aggregate form. Each participant then confirmed being at least 18 years old and agreeing to take part.

No answer can be linked to a person. The study stored, under a random code, the choices and response times of every trial, the start and end times, and three technical fields: the browser's user-agent string, window size and pixel ratio. Response times were recorded only to detect inattentive answers, and the technical fields only to check that the stimuli were displayed correctly. The answers contain no name, e-mail address, IP address or recruitment identifier.

Answers were submitted through Google Forms, and the page loaded Google Fonts. Google therefore received the usual web requests, including IP addresses, as the study page stated. The authors did not receive or store them.

\section{Licenses}
\label{supp:sec:licences}
The code repository (\url{https://github.com/Pampaj7/FORMA}) releases what the source licenses permit: the code, splits, protocols and aggregated results, and the seeds of the FORMA-Open training views. The weights of the two models trained on open generators are subject to license review. Tab.~\ref{supp:tab:licences} records the source terms of each asset and its redistribution category.
\begin{table}[!htb]
  \centering
  \scriptsize
  \caption{\textbf{Recorded source terms and redistribution categories}. Open-source distance matrices require a rebuilt permitted reference; the evaluated matrices are not declared distributable. Multiface supplies a historical reference template and is excluded from the open core. pending: pending license review. recipe: regeneration recipe only. NC: non-commercial use. review: under review. excl.: excluded. $^a$Plus MPI use restrictions. $^b$Historical template.}
  \label{supp:tab:licences}
  \setlength{\tabcolsep}{2pt}
  \begin{tabular*}{\linewidth}{@{}l@{\extracolsep{\fill}}cccc@{}}
    \toprule
    Source & Meshes & Distances & Coeff./seeds & Weights \\
    \midrule
    GNM Head (Apache-2.0) & yes & yes & yes & pending \\
    ICT-FaceKit Light (MIT) & yes & yes & yes & pending \\
    FLAME 2023 Open (CC~BY~4.0)$^a$ & yes & yes & yes & pending \\
    BFM 2019 & no & unclear & recipe & no \\
    FLAME 2020 (research) & no & no & recipe & no \\
    FaMoS, NoW (research) & no & no/unclear & no & no \\
    FaceScape, HIFI3D, FaceVerse & no & unclear & recipe & unclear \\
    Multiface (CC~BY-NC~4.0)$^b$ & excl. & review & -- & -- \\
    Ava-256 (CC~BY-NC~4.0) & NC & NC & -- & -- \\
    \bottomrule
  \end{tabular*}
\end{table}

\minisection{Models.}
Two models, FORMA-Open and FORMA-DGCNN-Open, are trained on the open core (GNM Head, ICT-FaceKit and FLAME 2023 Open). Their weights are not yet released: their target depends on non-open sources (below), and their release is subject to license review.

The other models depend on restricted sources. FORMA-Compact was trained on BFM, ICT-FaceKit and GNM Head. FORMA-Full additionally used HIFI3D, FaceScape, FaceVerse and FaMoS registrations. BFM forbids redistributing derived models without written permission, and the other sources restrict redistribution.

For the open generators, the repository includes the seed of every training view, from which the meshes are regenerated; meshes and distance matrices are not included. For restricted sources, we provide only instructions for regeneration, where permitted. Permission to distribute source-specific seeds or coefficients remains under review.

\minisection{Evaluated and planned benchmarks.}
The benchmark evaluated here is not freely distributable. It uses the current unified reference space, whose region, mean, area weights and correspondences depend on templates from FLAME 2020, BFM, FaceScape, HIFI3D, FaceVerse, ICT, GNM and Multiface. Multiface supplies a historical template and shares the registered acquisition topology with Ava-256. Its recorded license is CC~BY-NC~4.0.

The planned distributable benchmark would rebuild the reference from permitted open assets and recompute its targets and distance matrices. This reconstruction can change both the target convention and the results. It has not been used for the results of this paper, and no equivalence with the evaluated benchmark is established.

All reported encoders, including both Open models, were supervised in the current reference space, which depends on non-open sources through its definition, not through per-identity data. For this reason the release of the Open weights remains subject to license review or retraining. The FLAME generation uses the 2023 Open release. The separate terms of its face mask are still under review, and the mask is not included.

\minisection{Third-party weights and real-person data.}
The NoW-ranking experiment uses inference weights and bases derived from BFM~2009. They are published by the authors of three reconstruction methods and are used for research evaluation only. No reconstructed mesh or base is redistributed.

Real-person data (FaMoS, Ava-256 and NoW) are used under their licenses. No render of a real person appears in the paper.

{\linespread{0.95}\small
\setlength{\bibsep}{0.4pt plus 0.25pt minus 0.4pt}
\putbib[refs]
}
\end{bibunit}
\end{document}